\documentclass[12pt]{article}

\usepackage{amsmath,amssymb,amsthm,amsfonts,mathtools,mathrsfs,bm}
\usepackage{graphicx,booktabs,multirow,enumerate,enumitem}
\usepackage{algorithm,algpseudocode}
\usepackage{url,verbatim,varwidth,numprint}
\usepackage[flushleft]{threeparttable}
\usepackage{xcolor,longtable,caption,subcaption}
\usepackage[authoryear,round]{natbib}
\usepackage[labeled]{multibib}
\newcites{app}{Appendix References}
\usepackage{placeins,setspace}
\usepackage{chngcntr,apptools}

\algrenewcommand\algorithmicrequire{\textbf{Input:}}
\algrenewcommand\algorithmicensure{\textbf{Output:}}
\let\STATE\State
\let\FOR\For
\let\ENDFOR\EndFor
\let\IF\If
\let\ENDIF\EndIf

\newtheorem{assumption}{Assumption}
\newtheorem{definition}{Definition}
\newcommand{\Date}[1]{\def\@Date{#1}}
\def\today{\number\day~\ifcase\month\or
 January\or February\or March\or April\or May\or June\or
 July\or August\or September\or October\or November\or December\fi~\number\year}

\def\be{\begin{equation}}
\def\ee{\end{equation}}
\def\bea{\begin{eqnarray}}
\def\eea{\end{eqnarray}}
\def\bd{\begin{displaymath}}
\def\ed{\end{displaymath}}
\def\bda{\begin{eqnarray*}}
\def\eda{\end{eqnarray*}}
\def\bsm{\begin{small}}
\def\esm{\end{small}}

\def\t0{\theta_0}

\def\ha1{\widehat \beta_1}

\def\bnt{\begin{enumerate}}
\def\ent{\end{enumerate}}

\def\bsc{\begin{scriptsize}}
\def\esc{\end{scriptsize}}

\newtheorem{theorem}{Theorem}

\newtheorem{lemma}{Lemma}
\newtheorem{corollary}{Corollary}
\newtheorem{proposition}{Proposition}

\theoremstyle{definition}

\newtheorem{example}{Example}

\newcommand{\R}{\mathbb{R}}

\newcommand{\cV}{\mathcal{V}}

\newcommand{\bmm}{\mathbf{m}}

\newcommand{\E}{\mathbb{E}}

\makeatletter
\newcommand{\figcaption}{\def\@captype{figure}\caption}
\newcommand{\tabcaption}{\def\@captype{table}\caption}
\makeatother

\newcommand{\argmin}{{\rm argmin}}

\newcommand{\bA}{{\mathbf A}}

\newcommand{\bG}{{\mathbf G}}
\newcommand{\bH}{{\mathbf H}}
\newcommand{\bI}{{\mathbf I}}
\newcommand{\bJ}{{\mathbf J}}

\newcommand{\bM}{{\mathbf M}}
\newcommand{\bN}{{\mathbf N}}
\newcommand{\bQ}{{\mathbf Q}}
\newcommand{\bP}{{\mathbf P}}
\newcommand{\bR}{{\mathbf R}}
\newcommand{\bS}{{\mathbf S}}
\newcommand{\bU}{{\mathbf U}}
\newcommand{\bV}{{\mathbf V}}

\newcommand{\bX}{{\mathbf X}}
\newcommand{\bY}{{\mathbf Y}}

\newcommand{\ba}{{\mathbf a}}
\newcommand{\bb}{{\mathbf b}}
\newcommand{\bfd}{{\mathbf d}}
\newcommand{\bc}{{\mathbf c}}
\newcommand{\bfe}{{\mathbf e}}

\newcommand{\bg}{{\mathbf g}}

\newcommand{\bs}{{\mathbf s}}
\newcommand{\bu}{{\mathbf u}}
\newcommand{\bv}{{\mathbf v}}
\newcommand{\bw}{{\mathbf w}}
\newcommand{\bx}{{\mathbf x}}
\newcommand{\by}{{\mathbf y}}
\newcommand{\bz}{{\mathbf z}}

\newcommand{\bbeta}  {\boldsymbol{\beta}}

\newcommand{\bepsilonb}{\boldsymbol{\varepsilon}}

\newcommand{\bOmega}{\boldsymbol{\Omega}}

\newcommand{\bSigma}{\boldsymbol{\Sigma}}

\newcommand{\bpi}{\boldsymbol{\pi}}

\newcommand{\bphi} {\boldsymbol{\phi}}

\newcommand{\btheta} {\boldsymbol{\theta}}
\newcommand{\bvartheta}{\boldsymbol{\vartheta}}
\newcommand{\bxi} {\boldsymbol{\xi}}

\newcommand{\bzeta} {\boldsymbol{\zeta}}
\newcommand{\bGamma} {\boldsymbol{\Gamma}}

\newcommand{\bC}{{\mathbf C}}
\newcommand{\bD}{{\mathbf D}}

\makeatletter
\@addtoreset{equation}{section}

\makeatother

\AtAppendix{
  \counterwithin{lemma}{section}
  \counterwithin{table}{section}
  \counterwithin{figure}{section}
}
\usepackage{hyperref}
\hypersetup{hidelinks}
\def\spacingset#1{\renewcommand{\baselinestretch}{#1}\small\normalsize}

\title{Statistical Inference for Differentially Private Decentralized Stochastic Gradient Descent with Random Walk Communication}
\author{
Yuwen Chen\thanks{Department of Statistics and Data Science, 
Xiamen University; Email: \texttt{chenyuwen@stu.xmu.edu.cn}. First author.}
\and
Chendi Wang\thanks{Department of Statistics and Data Science, 
Xiamen University; Email: \texttt{chendi.wang@xmu.edu.cn}. Corresponding author.}
\and
Xintao Xia\thanks{Center for Data Science, Zhejiang University; Email: \texttt{xintaox@zju.edu.cn}. Corresponding author.}
}
\date{}

\makeatletter
\let\jasa@originaltitle\@title
\def\@title{\bfseries\jasa@originaltitle}
\makeatother

\begin{document}
\spacingset{1}
\maketitle
\bigskip

\begin{abstract}
In this paper, we study federated estimation and inference under decentralization and privacy constraints. Although federated learning has been widely studied, statistical inference with finite local datasets of unequal sizes in the more practical setting of full decentralization remains less developed under differential privacy. In this setting, we study decentralized differentially private stochastic gradient descent with random-walk communication, in which each visited client updates a shared parameter vector several times using its local data before passing it to a randomly chosen neighbor. This communication scheme can reduce communication costs and provide privacy amplification. We establish the estimator's asymptotic normality and decompose its limiting covariance to characterize the contributions of local updates, communication between clients, finite local datasets, and privacy noise. Under regularity conditions, the resulting procedure yields asymptotically valid confidence intervals. We further develop an online estimator of the limiting covariance that combines overlapping batch means from the privatized trajectory with a private plug-in correction for sampling uncertainty from finite local datasets. Simulations and an analysis of New York State hospital discharge data illustrate the proposed method's performance.

\end{abstract}

\vfill
\newpage
\spacingset{1.9}

\section{Introduction}
\label{sec:intro}

Federated learning enables clients to estimate shared models while keeping individual-level observations local \citep{mcmahan_2017_communication_efficient_learning}. This capability is particularly important for collaborative research involving confidential data, such as sensitive patient records held by hospitals. For example, \citet{dayan_2021_federated_clinical_outcomes} used federated learning across 20 institutes to predict oxygen requirements in patients with COVID-19 without sharing patient-level data. When participating clients cannot rely on a trusted central aggregation server, decentralized federated learning offers an alternative based on direct communication among clients \citep{warnat_herresthal_2021_swarm_learning}. One simple mechanism for organizing such computation is random walk communication, in which a single parameter vector is updated using the current client's data and then transferred to a neighboring client according to a probabilistic transition rule \citep{hendrikx_2022_principled_framework_design}. At each visit, the active client typically updates the model using stochastic gradient descent (SGD), with gradients estimated from randomly sampled mini-batches of its local data. Beyond point estimation, statistical inference is essential for quantifying uncertainty and drawing scientific conclusions. This requires accounting for uncertainty from finite local datasets and algorithmic randomness, including the dependence induced by random walk communication among heterogeneous clients.

To further protect individual privacy, we consider differential privacy (DP), which limits an adversary's ability to distinguish between any two datasets that differ by a single record based on the released information \citep{dwork_roth_2014}. Since its introduction, DP has become an important framework for data analysis with privacy protection, offering rigorous mathematical guarantees and supporting applications such as data collection at Google and the 2020 U.S. Census \citep{erlingsson_2014_rappor,abowd_2022_census_topdown, doi:10.1073/pnas.2500337122}. Such protection is important because keeping observations locally does not by itself prevent information disclosure through communication \citep{cyffers_2020_privacy_amplification_decentralization, su2026sieve}. A standard approach to achieving DP is to introduce calibrated random perturbations into the learning procedure, as in DP-SGD \citep{abadi_2016_deep_learning_differential_privacy,cyffers_2024_differentially_private_decentralized,xia_2025_statistical_inference_dp_sgd}. Valid inference must therefore account for privacy noise, sampling uncertainty, and algorithmic uncertainty.

We study parameter estimation and statistical inference using DP random walk SGD. Heterogeneous clients hold finite local datasets and perform mini-batch updates at each visit. We allow clients to hold datasets of unequal sizes and perform local updates using mini-batches repeatedly sampled from their respective datasets. Such settings are not directly covered by existing online inference results based on fresh observations. 
We show that confidence intervals based only on the training updates can be too narrow because they overlook uncertainty from finite local datasets. We further develop a method that estimates this missing uncertainty during training and uses it to correct the intervals. The correction requires no additional communication rounds and yields intervals that attain their nominal coverage asymptotically, even when client sample sizes differ substantially.
To the best of our knowledge, this is the first asymptotically valid inference procedure for federated learning that jointly accounts for random walk communication, multiple local updates, repeated use of finite local datasets, and differential privacy.

\subsection{Contributions}

We summarize our three main contributions as follows.

\begin{enumerate}
\item We establish asymptotic normality of the averaged estimator for random walk SGD with heterogeneous clients and multiple local updates per visit. The limiting covariance separates variability from stochastic gradients and random walk communication, clarifying how computation and communication affect statistical efficiency.

\item We extend the asymptotic theory to DP random walk SGD with unequal local sample sizes, which are common in practice. Ignoring unequal local sample sizes can lead to underestimated variances and confidence intervals with coverage below the nominal level. Our covariance decomposition quantifies the joint effects of local sample sizes and client visitation frequencies, providing a basis for valid inference.
 Specifically, we quantify how much uncertainty the training trajectory misses for each client and derive the correction needed for asymptotically valid inference.

\item We construct an online covariance estimator that combines overlapping batch means based on the privatized training trajectory with a private plug-in correction. Overlapping batch means capture variability from stochastic gradients, random walk communication, and privacy noise. The plug-in correction accounts for uncertainty from finite local datasets that is not captured by the centered trajectory alone. The covariance estimator is consistent and yields asymptotically valid Wald confidence intervals.
\end{enumerate}

\subsection{Related work and paper organization}

Our work is related to the literature on statistical inference for SGD. The convergence and statistical properties of SGD have been studied through both asymptotic and finite-sample analyses \citep{bach_2011_non_asymptotic_analysis,rakhlin_2011_making_gradient_descent,toulis_2014_asymptotic_finite_sample}. Polyak--Ruppert averaging provides a foundation for asymptotically efficient estimation with independent observations \citep{polyak_1992_acceleration_stochastic_approximation}. Building on it, plug-in and batch-means methods estimate the asymptotic covariance along the optimization trajectory \citep{chen_2016_statistical_inference_model,zhu_2020_online_covariance_matrix}. Bootstrap and random-scaling procedures provide alternative approaches to uncertainty quantification \citep{fang_2018_online_bootstrap_confidence,lee_2021_fast_robust_online}.

Another line of related work considers federated learning and statistical inference under Markovian dependence. Server-based methods aggregate client updates at a central server \citep{mcmahan_2017_communication_efficient_learning,karimireddy_2020_scaffold}, whereas decentralized methods rely on direct communication among neighboring clients \citep{boyd_2006_randomized_gossip_algorithms}. For local SGD with parallel client updates, \citet{li_2022_statistical_estimation_online} establish a functional central limit theorem and develop plug-in and random-scaling inference procedures. In decentralized networks, \citet{gu_2024_decentralized_federated_inference} establish asymptotic normality and construct confidence regions for averaged SGD and one-step estimators, while \citet{du_wang_2026_penalized_empirical_likelihood} develop an approach based on penalized empirical likelihood. Another class of algorithms passes a single model sequentially among clients, often through a random walk \citep{lopes_2007_incremental_adaptive_strategies,johansson_2009_randomized_incremental_subgradient,hendrikx_2022_principled_framework_design}. The resulting dependence connects these methods to stochastic optimization under Markovian sampling \citep{duchi_2011_ergodic_mirror_descent, sun_2018_markov_chain_gradient,even_2023_stochastic_gradient_descent}. For inference under such dependence, \citet{li_2023_online_statistical_inference} establish a functional central limit theorem and inference procedures for nonlinear stochastic approximation, and \citet{roy_2023_online_covariance_estimation} study covariance estimation for SGD using overlapping batch means. However, these results do not address the sampling uncertainty arising from finite local datasets of potentially unequal sizes. 

Our work also contributes to the literature on estimation and inference under DP. Additional randomization can strengthen privacy protection. For example, randomized subsampling can amplify privacy \citep{wang_2019_subsampled_renyi_dp}. For decentralized algorithms, privacy amplification and accounting have been studied under network privacy \citep{cyffers_2020_privacy_amplification_decentralization,cyffers2022muffliato,cyffers_2024_differentially_private_decentralized}. More recently, \citet{li_su_wang_long_su_2025_mitigating_privacy_utility_tradeoff} develop privacy-accounting methods that accommodate random walk communication and multiple local updates. Turning to statistical inference, \citet{wang_2019_dp_confidence_intervals_erm} construct private confidence intervals for empirical risk minimizers obtained through output perturbation.  \citet{avella_medina_2023_noisy_optimization} construct private confidence regions using noisy optimization and private estimation of the asymptotic covariance. \citet{xia_2025_statistical_inference_dp_sgd} establish asymptotic normality and develop inference procedures for DP-SGD with randomized subsampling from a finite dataset. Compared with existing results, our analysis additionally accounts for dependence induced by random walk communication among heterogeneous clients.

The remainder of the paper is organized as follows. Section~\ref{sec:setting} introduces the statistical framework, random walk SGD, and DP. Section~\ref{sec:population_to_finite_samples} derives the asymptotic distributions and covariance decompositions of the proposed estimator. Section~\ref{sec:main_results} develops private covariance estimators and constructs confidence intervals. Section~\ref{sec:simulation} presents simulation studies and an application to real data. Section~\ref{sec:conclusion} concludes with directions for future research. Proofs and implementation details are provided in the supplementary material (SM).

\section{Random Walk SGD and Differential Privacy}
\label{sec:setting}

We first introduce the parameter of interest. Consider a decentralized network of $M$ clients indexed by $\cV=\{1,\ldots,M\}$, which jointly estimate a shared parameter $\btheta\in\mathbb R^d$ without a central aggregation server \citep{nedi_2009_distributed_subgradient_methods,shi_2014_extra_exact_first}. At client $i$, let $\bX_i\in\mathcal X$ denote the covariate vector and $Y_i\in\mathcal Y$ the corresponding response. The local observation $Z_i=(\bX_i,Y_i)$ follows a joint distribution $P_i$ on the product space $\mathcal Z=\mathcal X\times\mathcal Y$. The distributions $P_i$ may differ across clients, allowing for population heterogeneity. 

Let $\bpi=(\pi_1,\ldots,\pi_M)^\top$ be a vector of prescribed client weights, with $\pi_i>0$ and $\sum_{i=1}^M\pi_i=1$. Define the global population risk and the target parameter as $f(\btheta):=\sum_{i=1}^M \pi_i f_i(\btheta)$, where $f_i(\btheta):=\E\{\ell(\btheta,i,Z_i)\}$ is the population risk of client $i$. The weights $\pi_i$ specify the relative contributions of the client populations to the objective. Our target parameter is $\btheta^\star:=\argmin_{\btheta\in\mathbb R^d} f(\btheta)$. Under regularity conditions, $\btheta^\star$ is uniquely defined and satisfies $\nabla f(\btheta^\star)=\sum_{i=1}^M \pi_i\E_{Z_i\sim P_i}[\nabla_{\btheta}\ell(\btheta^\star,i,Z_i)]=0.$

\subsection{Communication graph and random walk SGD algorithm}

To estimate the target parameter $\btheta^\star$, we use random walk SGD on a communication graph $\mathcal G=(\cV,\mathcal E)$, where each node represents a client and each edge permits a transfer between clients. The model moves according to a Markov chain with transition matrix $\bP=(p_{ij})$, where $p_{ij}=0$ whenever $i\ne j$ and $(i,j)\notin\mathcal E$, and self-transitions are allowed. We choose $\bP$ to have stationary distribution $\bpi$, so that the long-run client visitation frequencies match the prescribed objective weights. Such a Markov chain can be constructed to be irreducible and aperiodic for any strictly positive $\bpi$; see Lemma~\ref{lem:prescribed_stationary_weights} in SM~\ref{app:proof_prescribed_stationary_weights}.

Let $S_t$ denote the active client at communication round $t$, with $p_{ij}=\Pr(S_{t+1}=j\mid S_t=i)$. At each round, the active client receives the current parameter, performs SGD updates, and passes the updated parameter to the next client \citep{mao_2018_walkman_communication_efficient}. Figure~\ref{fig:fl-illustration2} (SM \ref{app:supplementary_details}) shows example communication graphs. The transition matrix determines both the stationary client weights and the serial dependence of the visitation process. Consequently, different transition matrices with the same stationary distribution can lead to different asymptotic covariances \citep{hu_2022_efficiency_ordering_stochastic,cyffers_2024_differentially_private_decentralized,li_su_wang_long_su_2025_mitigating_privacy_utility_tradeoff}. We summarize the conditions on the client visitation process in the following assumption.


\begin{assumption}[Random walk communication]
\label{ass:routing_setup}
The client visitation process $\{S_t\}_{t\ge1}$ is an exogenous, time-homogeneous, irreducible, and aperiodic Markov chain on $\cV$, with transition matrix $\bP$ and stationary distribution $\bpi$. The process is generated independently of the observations and the randomness used in local computation.
\end{assumption}

At communication round $t$, the active client $S_t$ performs $K$ SGD updates, indexed by $k=0,\ldots,K-1$. Let $B_{t,k}=(Z_{t,k,1},\ldots,Z_{t,k,b})$ denote the mini-batch of $b$ local observations used in the $k$th update. For $S_t=i$, the corresponding mini-batch gradient is $H(\btheta,i,B_{t,k}):=\sum_{r=1}^b\nabla_{\btheta}\ell(\btheta,i,Z_{t,k,r})/b$. Starting from a deterministic $\btheta_0$, the iterates follow the recursion
\begin{equation}
\label{eq:rw_local_sgd_recursion}
    \btheta_{t,0}:=\btheta_{t-1},\quad
    \btheta_{t,k+1}=\btheta_{t,k}-\eta_t H(\btheta_{t,k},S_t,B_{t,k})\text{ for } k=0,\ldots,K-1,
\end{equation}
and $\btheta_t:=\btheta_{t,K}$, where $\eta_t>0$ is the step size. We consider the Polyak--Ruppert average \citep{polyak_1992_acceleration_stochastic_approximation}, $\bar\btheta_T:=T^{-1}\sum_{t=1}^T\btheta_t$, as the final estimator for inference.

\subsection{Differential privacy}

We use \textit{differential privacy} to provide record-level privacy protection during estimation and inference \citep{dwork_roth_2014}. Let $\mathcal D=(\mathcal D_1,\ldots,\mathcal D_M)$ denote the collection of local datasets. Two datasets $\mathcal D$ and $\mathcal D'$ are neighboring if they differ in exactly one record at one client, while all other samples remain unchanged.

\begin{definition}[Differential privacy]
\label{def:differential_privacy}
For $\varepsilon\ge0$ and $\delta\in[0,1)$, a randomized mechanism $\mathcal M(\cdot)$ satisfies $(\varepsilon,\delta)$-differential privacy if, for every pair of neighboring datasets $\mathcal D,\mathcal D'$ and every measurable set $A$ in its output space, $\Pr\{\mathcal M(\mathcal D)\in A\}\le e^\varepsilon\Pr\{\mathcal M(\mathcal D')\in A\}+\delta$, where the probabilities are taken over all randomness of the mechanism.
\end{definition}

In our setting, $\mathcal M(\mathcal D)$ is the released information, including all transmitted model iterates and data-dependent summaries used for inference. Client sample sizes and proportions, the transition matrix $\bP$, and the stationary distribution $\bpi$ are public. The definition implies that DP algorithms are typically randomized. A standard approach introduces random perturbations calibrated to the sensitivity and the privacy budget \citep{dwork_roth_2014}. Randomized subsampling can further amplify privacy under appropriate sampling and disclosure conditions \citep{wang_2019_subsampled_renyi_dp}. Privacy amplification through random walk communication has also been established under network privacy notions \citep{cyffers_2024_differentially_private_decentralized}. These mechanisms make DP algorithms more practical but complicate statistical inference. Data reuse and dependence between client visits affect the estimator's distribution. Valid inference must therefore account jointly for privacy perturbations, stochastic-gradient variability, communication-induced dependence, and uncertainty from finite local datasets.

\section{Asymptotic Theory with Unequal Local Sample Sizes}
\label{sec:population_to_finite_samples}

This section develops asymptotic theory for differentially private
random walk stochastic gradient descent (DP-RW-SGD). We first establish asymptotic normality under population sampling to characterize variability from stochastic gradients and random walk communication. We then extend the analysis to repeated sampling from finite local datasets, showing how unequal local sample sizes contribute to the limiting covariance. Finally, we incorporate privacy perturbations and characterize their joint effects with algorithmic and finite-data variability. Throughout the analysis, we treat $M$, $d$, $K$, and $b$ as fixed and impose the following regularity and step-size conditions.

\begin{assumption}[Loss function regularity]
\label{ass:sample_level_regularity}
There exist constants $\mu,L_H,L_J>0$, an exponent $\alpha_0\ge4$, and an open neighborhood $\Theta_0$ of $\btheta^\star$ such that the following conditions hold.
\begin{enumerate}
\item For every $i\in\cV$ and $\btheta\in\mathbb R^d$,
$\ell(\btheta,i,Z_i)$ is integrable. For every $(i,z)\in\cV\times\mathcal Z$, $\ell(\cdot,i,z)$ is twice continuously differentiable and  $\E_{Z_i\sim P_i}\ell(\cdot,i,Z_i)$ is $\mu$-strongly convex on $\mathbb R^d$.
\item There exist measurable functions $L_i:\mathcal Z\to[0,\infty)$ such that $\max_i\E L_i(Z_i)^{\alpha_0}\le L_H^{\alpha_0}$ and $\|\nabla_{\btheta}\ell(\btheta,i,z)-\nabla_{\btheta}\ell(\bvartheta,i,z)\| \le L_i(z)\|\btheta-\bvartheta\|$, for any $ i\in\cV,\ z\in\mathcal Z$ and $\btheta,\bvartheta\in\mathbb R^d.$
\item The gradients at $\btheta^\star$ satisfy $\max_{1\le i\le M}\E_{Z_i\sim P_i}\|\nabla_{\btheta}\ell(\btheta^\star,i,Z_i)\|^{\alpha_0}<\infty$.
\item The population Hessians are uniformly Lipschitz continuous on $\Theta_0$: for all $\btheta,\bvartheta\in\Theta_0$ and $i\in\cV$, 
$
 \|\E\nabla_{\btheta}^2\ell(\btheta,i,Z_i)-\E\nabla_{\btheta}^2\ell(\bvartheta,i,Z_i)\|_{\rm op}
 \le L_J\|\btheta-\bvartheta\|.
$
\end{enumerate}
\end{assumption}

\begin{assumption}
\label{ass:stepsize}
The step size satisfies $\eta_t=\eta_0 t^{-\alpha}$ for $t\ge1$, where $\eta_0>0$ and $\alpha\in(1/2,1)$.
\end{assumption}

Assumption~\ref{ass:sample_level_regularity} combines strong convexity of client objectives and Lipschitz gradients with local Hessian smoothness and gradient moment bounds. Such conditions are commonly used in stochastic approximation and covariance estimation \citep{kushner_2003_stochastic_approximation_recursive,li_2023_online_statistical_inference,roy_2023_online_covariance_estimation}. Examples include linear regression and ridge-regularized logistic regression \citep{chen_2016_statistical_inference_model}. Assumption~\ref{ass:stepsize} adopts polynomially decaying step sizes commonly used with Polyak--Ruppert averaging \citep{polyak_1992_acceleration_stochastic_approximation,roy_2023_online_covariance_estimation}. The restriction $\alpha\in(1/2,1)$ ensures $\sum_{t\ge1}\eta_t=\infty$ and $\sum_{t\ge1}\eta_t^2<\infty$, balancing decay for averaging with control of stochastic fluctuations.

We derive the asymptotic distribution of the DP-RW-SGD estimator in \textit{three} steps to isolate the contribution of each uncertainty source. First, we study the nonprivate algorithm with fresh mini-batches drawn from each client population. Second, we extend the nonprivate analysis to finite local datasets of potentially unequal sizes and quantify the additional sampling variability. Finally, we derive the asymptotic distribution under DP and identify how DP perturbations contribute to the asymptotic covariance.

\subsection{Infinite-population sampling regime}
\label{subsec:algorithmic_clt_population_oracle}

We first consider fresh draws from each client population to isolate effects due to stochastic gradients and the random walk. For the covariance formulas, write $\bG:=\nabla^2 f(\btheta^\star)$, and define $\bu_i:=\E_{Z_i\sim P_i}\{\nabla_{\btheta}\ell(\btheta^\star,i,Z_i)\}$, and $\bSigma_i:=\operatorname{Var}_{Z_i\sim P_i}\{\nabla_{\btheta}\ell(\btheta^\star,i,Z_i)\}$. At the global target $\btheta^\star$, $\bu_i$ is the mean gradient on client $i$, and $\bSigma_i$ measures how individual gradients on that client vary around $\bu_i$. The following theorem establishes asymptotic normality of random walk SGD (RW-SGD).

\begin{theorem}[Algorithmic CLT in the population-sampling case]
\label{thm:algorithmic_clt_population_oracle}
Suppose Assumptions~\ref{ass:routing_setup}, \ref{ass:sample_level_regularity} and \ref{ass:stepsize} hold. Consider the RW-SGD \eqref{eq:rw_local_sgd_recursion} in the population-sampling case. Then
$$
    \sqrt T(\bar\btheta_T-\btheta^\star)\stackrel{d}{\to}\bphi_{\rm alg},
    \quad
    \bphi_{\rm alg}\sim N(0,\bOmega_{\rm alg}),\text{ where }\bOmega_{\rm alg}:=\bG^{-1}\bigg\{\frac1K \bS_{\rm loc}+\bS_{\rm rw}\bigg\}\bG^{-\top},
$$
$$
   \bS_{\rm loc}:=\sum_{i=1}^M\frac{\pi_i}{b}\bSigma_i,\text{ } \bS_{\rm rw}:=\bM_u(\bD_\pi+\bD_\pi \bR_{\rm rw}+\bR_{\rm rw}^\top \bD_\pi)\bM_u^\top.
$$
Here $\bS_{\rm loc}$ is the within-client stochastic gradient component, and $\bS_{\rm rw}$ is the random walk component. Here $b$ is the mini-batch size, $K$ is the number of local updates, $\bR_{\rm rw}:=(\bI_M-\bP+\mathbf1\bpi^\top)^{-1}-\bI_M$, $\bM_u:=[\bu_1,\ldots,\bu_M]\in\R^{d\times M}$, and $\bD_\pi:=\operatorname{diag}(\pi_1,\ldots,\pi_M)$.
\end{theorem}

The covariance decomposition in Theorem~\ref{thm:algorithmic_clt_population_oracle} shows that random walk communication affects the asymptotic distribution in two distinct ways. At a fixed trajectory length $T$, the first component $K^{-1}\bS_{\rm loc}$ from local stochastic gradient noise decreases as the number of local updates $K$ increases, because each run uses $TKb$ fresh samples for gradient evaluations. The second component, $\bS_{\rm rw}$, is specific to random walk communication. It is the long-run variance of client mean gradients evaluated at the global target $\btheta^\star$ along the random walk. If $\bu_i=0$, then $\bS_{\rm rw}=0$. When $\bS_{\rm rw}$ is nonzero, the random walk creates a variance floor that persists even in the absence of within-client stochastic gradient noise ($\bS_{\rm loc}=0$). It is worth noting that this random walk effect is absent from centralized SGD analysis.

The population-sampling theorem provides a useful starting point for inference in federated learning. However, the theorem omits the sampling uncertainty that arises because each local dataset contains only finite samples from $P_i$. In practice, each client repeatedly draws samples from a \textit{finite} local dataset. The following example illustrates why this additional uncertainty matters for inference on the population target $\btheta^\star$.

\begin{figure}[!htbp]
\centering
\includegraphics[width=0.8\textwidth]{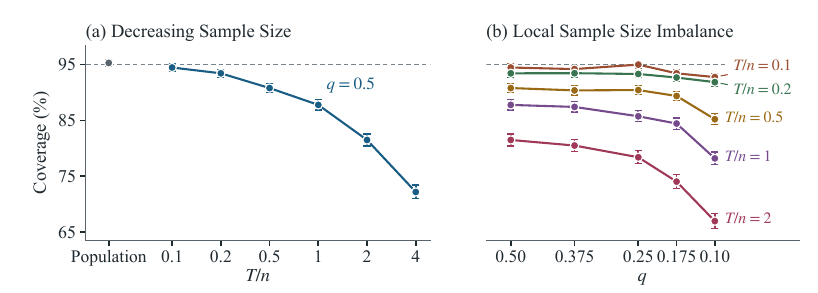}
\caption{Empirical coverage of nominal $95\%$ Wald intervals for $\theta^\star$ using Theorem \ref{thm:algorithmic_clt_population_oracle}. \\Panel (a) varies $n$ with equal local sample sizes. Panel (b) varies $q$ for values of $T/n$.}
\label{fig:two_client_mc_coverage}
\end{figure}

\begin{example}[Finite-dataset effect]
\label{ex:two_client_finite_dataset}
We consider two clients with squared loss and data distributions $N(-1/2,1)$ and $N(1/2,1)$. The stationary weights are fixed at $\bpi=(1/2,1/2)^\top$, so that $\theta^\star=0$. We compare population sampling with finite local datasets under different total sample sizes and different degrees of imbalance in sample sizes across clients. Let \(q=n_1/n\) denote the first client’s share of the total sample, so that $\lvert q-1/2\rvert$ measures the degree of imbalance. For each case, we fix $T=10{,}000$ and estimate the coverage of nominal $95\%$ Wald intervals for $\theta^\star$ based on the covariance from Theorem~\ref{thm:algorithmic_clt_population_oracle}. 
Figure~\ref{fig:two_client_mc_coverage} shows that coverage is close to the nominal $95\%$ level under population sampling, which verifies the theoretical results. However, with finite local datasets, coverage declines as the total sample size decreases or as the imbalance in sample sizes across clients increases. This undercoverage illustrates why the intervals need to account for sampling uncertainty from finite local datasets, motivating the correction in the next subsection.

\end{example}

\subsection{Finite-dataset joint asymptotics}
\label{subsec:sampling_regimes}

To account for finite local sample sizes, we now draw mini-batches from each client’s observed dataset. For client $i$, this dataset consists of $n_i$ independent observations drawn from its population $P_i$: $\mathcal D_{i}=\{Z_{i1},\ldots,Z_{in_i}\}$, where $Z_{ij}\overset{\mathrm{i.i.d.}}{\sim}P_i$, and the client datasets are mutually independent. Let $n=\sum_{i=1}^M n_i$ denote the total sample size, and $q_{i,n}:=n_i/n$, $q_{i,n}\stackrel{n\to\infty}{\longrightarrow} q_i$, where $c_q\le q_i\le1-c_q$ for $i=1,\ldots,M$. The quantity $q_{i,n}$ is the observed sample ratio, whereas $q_i$ denotes its asymptotic limit. We further require $q_i$ to be bounded away from zero across clients, excluding vanishing clients asymptotically. We then characterize how unequal client sample sizes affect inference for RW-SGD when client distributions differ. This practical federated setting also complements existing work on weighted distributed inference for heterogeneous data blocks \citep{gu_2023_distributed_statistical_inference}.

At round $t$, let $i=S_t$ be the selected client. For each local update $k$, draw $b$ indices uniformly without replacement from $\{1,\ldots,n_i\}$. Denote the selected indices by $I_{t,k}$ and the corresponding mini-batch by $B_{t,k}:=\{Z_{ij}:j\in I_{t,k}\}$. Given the client datasets and the sequence of visited clients $(S_1,\ldots,S_t)$, the mini-batch draws are independent across updates. The mini-batch gradient is the average of the gradients over the selected records,
\begin{equation}
\label{eq:finite_gradient}
    H(\btheta,i,B_{t,k}):=\frac{1}{b}\sum_{j\in I_{t,k}}\nabla_{\btheta}\ell(\btheta,i,Z_{ij}).
\end{equation}
The update therefore follows \eqref{eq:rw_local_sgd_recursion}, with mini-batches drawn from the client's finite dataset. The following theorem shows how sampling uncertainty from finite local datasets contributes to the asymptotic covariance of the averaged RW-SGD estimator.

\begin{theorem}[CLT with finite local samples]
\label{thm:population_clt}
Suppose Assumptions~\ref{ass:routing_setup},
\ref{ass:sample_level_regularity}, and \ref{ass:stepsize} hold, and that mini-batches are sampled uniformly without replacement within each update, as in \eqref{eq:finite_gradient}. As $n,T\to\infty$ with $T/n\to\tau\in[0,\infty)$, the RW-SGD recursion \eqref{eq:rw_local_sgd_recursion} satisfies $\sqrt T(\bar\btheta_T-\btheta^\star)\stackrel{d}{\to} N(0,\bOmega_{\rm alg}+\tau\bOmega_{\rm sam}),$ where $\bOmega_{\rm sam}=\bG^{-1}\big[\sum_{i=1}^M\frac{\pi_i^2}{q_i}\cdot\bSigma_i\big]\bG^{-\top}$.
\end{theorem}

Theorem~\ref{thm:population_clt} extends Theorem~\ref{thm:algorithmic_clt_population_oracle} to finite local datasets. The limiting covariance has two components. The first component, $\bOmega_{\rm alg}$, is the same as the algorithmic covariance from the population-sampling theorem. The additional term $\tau\bOmega_{\rm sam}$ captures finite-sample variation because each client has only a finite sample from its population. The factor $\pi_i^2/q_i$ reflects the mismatch between the inferential weight $\pi_i$ assigned to client $i$ in the population objective and the limiting sample fraction $q_i$. A larger stationary weight $\pi_i$ means that the random walk communication visits client $i$ more frequently, while a smaller sample share $q_i$ means that the client holds relatively few observations. Thus, a large $\pi_i$ and a small $q_i$ together increase the client’s contribution to the sampling variance.

When $T/n\to\infty$, the algorithmic fluctuation is negligible on the $\sqrt{n}$ scale. The proposed estimator therefore shares the first-order sampling error of the estimator based on all data. The following corollary gives their common limiting distribution.

\begin{corollary}[Sampling-dominated finite-dataset limit]
\label{cor:sampling_dominated_clt}
Suppose the conditions of Theorem~\ref{thm:population_clt} hold except that the scaling condition is $T/n\to\infty$. Then
$
    \sqrt n(\bar\btheta_T-\btheta^\star)\stackrel{d}{\to}N(0,\bOmega_{\rm sam}).
$
\end{corollary}

The corollary illustrates the tradeoff between statistical accuracy and computational cost. With a sufficiently long trajectory, RW-SGD attains the asymptotic efficiency of the full-sample estimator. Furthermore, when $T/n\to0$, the algorithm uses only $TKb=o(n)$ record-level gradient evaluations. This regime corresponds to estimation with a massive dataset under a limited computational budget \citep{wang2018optimal}.

\subsection{Differentially private RW-SGD}
\label{subsec:privatized_random_walk_inference}

Having accounted for algorithmic and sampling variability, we now study how differential privacy affects the limiting distribution of the averaged estimator. At each local update, we add an independent Gaussian perturbation $N(0,\bGamma_{n,T})$ to the mini-batch gradient in \eqref{eq:rw_local_sgd_recursion}, where $\bGamma_{n,T}=\sigma_{n,T}^2 \bI_d$. Although this modification is simple, the noise calibration depends on how the mini-batches are sampled. At each local update on client $i$, the algorithm samples $b$ of its $n_i$ records uniformly without replacement and keeps the selected indices private. Accounting for this privacy amplification by subsampling can reduce the Gaussian noise scale $\sigma_{n,T}$ needed to meet a fixed privacy budget for the transmitted trajectory \citep{wang_2019_subsampled_renyi_dp}. We summarize the full procedure in Algorithm~\ref{alg:rw_dp_sgd}.

\begin{algorithm}[H]
\caption{Differentially private
random walk stochastic gradient descent}
\label{alg:rw_dp_sgd}
\begin{algorithmic}[1]
\STATE \textbf{Input:} clients $\cV=\{1,\ldots,M\}$; transition matrix $\bP$; number of local updates $K$; batch size $b$; step sizes $\{\eta_t\}_{t=1}^T$; Gaussian covariance $\bGamma_{n,T}$; initial parameter $\btheta_0$; initial client $S_1$.
\FOR{$t=1,\ldots,T$}
    \STATE Set $i=S_t$ and $\btheta_{t,0}=\btheta_{t-1}$.
    \FOR{$k=0,\ldots,K-1$}
        \STATE Draw $B_{t,k}$ from client $i$ using the sampling rule in Section~\ref{subsec:sampling_regimes}.
        \STATE Draw $\bzeta_{t,k}^{(n,T)}\sim
        N(0,\bGamma_{n,T})$ and update $\btheta_{t,k+1}=\btheta_{t,k}-\eta_t (H(\btheta_{t,k},i,B_{t,k})+\bzeta_{t,k}^{(n,T)}).$
    \ENDFOR
    \STATE Set $\btheta_t=\btheta_{t,K}$.
    \STATE Draw $S_{t+1}\sim p_{S_t,\cdot}$ and pass $\btheta_t$ to client $S_{t+1}$.
\ENDFOR
\STATE \textbf{Output:} trajectory $\{\btheta_t\}_{t=1}^T$ and average $\bar\btheta_T=T^{-1}\sum_{t=1}^T\btheta_t$.
\end{algorithmic}
\end{algorithm}

For brevity, Algorithm~\ref{alg:rw_dp_sgd} omits the privacy superscript. In the analysis below, we write $\btheta_t^{\rm priv}$ for the private iterate at round $t$ and $\bar\btheta_T^{\rm priv}$ for the Polyak--Ruppert average of these iterates. Given a fixed privacy budget, the scale $\sigma_{n,T}$ depends on the client sample sizes and the trajectory length $T$. For a fixed privacy budget, increasing $T$ increases the number of gradient queries $KT$ and generally requires more noise per step. Conversely, when the mini-batch size $b$ is fixed and all client sample sizes grow, the sampling fractions $b/n_i$ decrease. This strengthens privacy amplification by subsampling.

We first present the privacy guarantee for the released parameter trajectory. To state the guarantee, we define the sensitivity of the mini-batch gradient as the largest change in its value, measured in Euclidean norm, when one record is replaced. We then use the sensitivity bound $\Delta_{\rm DP}$, together with the client sample sizes, $b$, $K$, and $T$, to calibrate the noise scale $\sigma_{n,T}$ to the prescribed privacy budget $(\varepsilon_{\rm tr},\delta_{\rm tr})$.

\begin{definition}[\(\ell_2\)-sensitivity]
\label{def:l2_sensitivity}
For a deterministic vector-valued function $\mathcal Q(\cdot)$, its \\
$\ell_2$-sensitivity is $\sup_{\mathcal D,\mathcal D'}\|\mathcal Q(\mathcal D)-\mathcal Q(\mathcal D')\|_2$, where $\mathcal D$ and $\mathcal D'$ are neighboring datasets.
\end{definition}

Sensitivity is a standard measure for calibrating noise in differential privacy \citep{dwork_roth_2014}. We impose the following uniform bound on the gradient sensitivity.

\begin{assumption}[Bounded gradient sensitivity]
\label{ass:dp_sensitivity}
Uniformly over $i\in\cV$ and $\btheta\in \Theta = \mathbb R^d$, $H(\btheta,i,\cdot)$ has $\ell_2$-sensitivity at most $\Delta_{\rm DP}>0$.
\end{assumption}

Bounded sensitivity is a standard assumption in private optimization \citep{bassily_2014_private_erm,xia_2025_statistical_inference_dp_sgd}. For many smooth loss functions, the bound can be verified directly when the iterates are constrained to a compact parameter set $\Theta$ and the samples lie in a compact data domain. The continuity of the per-record gradient then gives a uniform norm bound $C$. Replacing one record in a mini-batch of size $b$ changes its average gradient by at most $2C/b$, so we may take $\Delta_{\rm DP}=2C/b$. Clipping each gradient to norm $C$ also ensures this bound. Let $\gamma$ denote the largest sampling fraction across clients, where $\gamma:=\max_{i\in\cV}b/n_i$. For a noise multiplier $z:=\sigma_{n,T}/\Delta_{\rm DP}>0$ and an even integer $\ell\ge 2$, define 
$$\mathsf B_z(\ell) :=\sum_{r=0}^{\ell}(-1)^{\ell-r}\binom{\ell}{r} \exp\bigg\{\frac{r(r-1)}{2z^2}\bigg\}.$$
For each integer order $\lambda\ge 2$, the R\'enyi differential privacy (RDP) cost of a single local update is bounded by \citep{wang_2019_subsampled_renyi_dp}
\begin{equation}
\label{eq:fixed_size_gaussian_rdp}
\begin{aligned}
    \rho(\lambda;\gamma,z)
    :=\frac{1}{\lambda-1}\log\Bigg[1
    &+\gamma^2\binom{\lambda}{2}
      \min\left\{4(e^{1/z^2}-1),\,2e^{1/z^2}\right\}\\
    &+4\sum_{j=3}^{\lambda}\gamma^j\binom{\lambda}{j}
      \left\{
        \mathsf B_z\!\left(2\lfloor j/2\rfloor\right)
        \mathsf B_z\!\left(2\lceil j/2\rceil\right)
      \right\}^{1/2}\Bigg].
\end{aligned}
\end{equation} 
Composing this bound over the $KT$ local updates and converting the result to $(\varepsilon_{\rm tr},\delta_{\rm tr})$-differential privacy yields the following guarantee for the trajectory.

\begin{proposition}[Privacy of the DP-RW-SGD]
\label{prop:trajectory_dp_guarantee}
Suppose Assumption~\ref{ass:dp_sensitivity} holds, and fix a privacy budget $\varepsilon_{\rm tr}>0$ and $\delta_{\rm tr}\in(0,1)$. If the Gaussian noise scale $\sigma_{n,T}>0$ satisfies
\begin{equation}
\label{eq:trajectory_dp_calibration}
    KT\rho\bigg(\lambda;\gamma,\frac{\sigma_{n,T}}{\Delta_{\rm DP}}\bigg)+\frac{\log(1/\delta_{\rm tr})}{\lambda-1}\le\varepsilon_{\rm tr},
\end{equation}
for some integer $\lambda\ge2$, then Algorithm~\ref{alg:rw_dp_sgd} is $(\varepsilon_{\rm tr},\delta_{\rm tr})$-differentially private.
\end{proposition}

We next show how privacy noise affects the mean-square error of the proposed estimator.

\begin{proposition}
\label{prop:private_pr_mse_explicit}
Suppose Assumptions~\ref{ass:routing_setup}--\ref{ass:dp_sensitivity} hold. Let $0<\varepsilon\le 1$, and $\delta=o(n^{-1})$. For all sufficiently large $n$, the output of Algorithm~\ref{alg:rw_dp_sgd} is $(\varepsilon,\delta)$-differentially private if
\begin{equation}
\label{eq:private_pr_noise_envelope}
    \sigma_{n,T}\ge C\bigg\{\frac{\log(1/\delta)}{\varepsilon\log\big(1+n\varepsilon/\log(1/\delta)\big)}+\frac{T\log(1/\delta)}{n^2\varepsilon^2}\bigg\}^{1/2},
\end{equation}
where $C$ is a constant. If equality in \eqref{eq:private_pr_noise_envelope} holds and $T \gtrsim n^2\varepsilon/\{\log(1+n\varepsilon/\log(1/\delta))\}$, then
\begin{equation*}
    \mathbb E\bigl\|\bar\btheta_T^{\rm priv}-\btheta^\star\bigr\|^2\lesssim\frac{1}{n}+\frac{\log(1/\delta)}{n^2\varepsilon^2}\bigg(1+\frac{T^{2-2\alpha}\log(1/\delta)}{n^2\varepsilon^2}\bigg).
\end{equation*}
If, in addition, $T^{2-2\alpha}\log(1/\delta)=o(n^2\varepsilon^2)$, then $\mathbb E\bigl\|\bar\btheta_T^{\rm priv}-\btheta^\star\bigr\|^2\lesssim 1/n+\log(1/\delta)/(n^2\varepsilon^2)$.
\end{proposition}

Proposition~\ref{prop:private_pr_mse_explicit} gives a sufficient order for the Gaussian noise scale. With the proper noise scale and sufficiently many iterations, the mean-square error bound has three terms. The first term is the statistical error from finite samples. The second term has the same dependence on $n$, $\varepsilon$, and $\delta$ as the minimax lower bound \citep{cai_2021_cost_of_privacy}. The third term reflects the cost of protecting a longer trajectory. The remainder is negligible provided $T$ grows slowly enough. We next study the asymptotic distribution of the proposed estimator.

\begin{theorem}[CLT with finite samples and privacy]
\label{thm:privatized_population_clt}
Suppose the conditions of  Theorem~\ref{thm:population_clt} hold. Choose the Gaussian noise scale to satisfy Proposition~\ref{prop:trajectory_dp_guarantee}, and assume that $\sigma_{n,T}^2\to\sigma_\infty^2<\infty$ as $n,T\to\infty$ with $T/n\to\tau\in[0,\infty)$. Then, the averaged estimator satisfies $\sqrt{T}\bigl(\bar\btheta_T^{\rm priv}-\btheta^\star\bigr)\stackrel{d}{\to} N\big(0,\bOmega_{\rm tot}\big)$, where $\bOmega_{\rm tot}:= \bOmega_{\rm alg}+\tau\bOmega_{\rm sam}+\bOmega_{\rm priv}$ and $\bOmega_{\rm priv}:= \sigma_\infty^2\bG^{-1}\bG^{-\top}/K$.
\end{theorem}

Theorem~\ref{thm:privatized_population_clt} extends the nonprivate asymptotic distribution in Theorem~\ref{thm:population_clt} by adding the covariance term $\bOmega_{\rm priv}$. The following corollary gives conditions under which the private and nonprivate estimators have the same asymptotic distribution.

\begin{corollary}
\label{cor:dp_calibration_rate}
Suppose the conditions for the final bound in
Proposition~\ref{prop:private_pr_mse_explicit} hold. If $T/n\to\infty$ and $\log(1/\delta)=o(n\varepsilon^2)$, then $\sqrt n\big(\bar\btheta_T^{\rm priv}-\btheta^\star\big)\stackrel{d}{\to}N(0,\bOmega_{\rm sam})$.
\end{corollary}

\section{Private Online Inference}
\label{sec:main_results}

We develop online Wald confidence intervals for the target parameter. We first estimate the trajectory covariance from the privatized iterates using online overlapping batch means (OBM), which incurs no additional privacy loss. When finite-sample uncertainty also matters, we then add a private plug-in correction based on additional private estimates. We use the resulting variance estimate to construct Wald confidence intervals.

\subsection{Online batch-means covariance estimation}
\label{subsec:online_covariance}

Motivated by the online batch-means methods of \citet{zhu_2020_online_covariance_matrix} and \citet{roy_2023_online_covariance_estimation}, we use overlapping batch means to estimate $\bOmega_{\rm traj} := \bOmega_{\rm alg}+\bOmega_{\rm priv}$ directly from the privatized iterates. This covariance captures randomness from local stochastic gradients, random walk, and privacy noise.

Let $1=a_1<a_2<\cdots$ denote the block starting iterations. Choose the endpoints so that $a_m\asymp m^\beta$ and $a_{m+1}-a_m\asymp m^{\beta-1}$, where $\beta>1/(1-\alpha)$ and $\alpha$ is the step-size exponent. At iteration $t$, the batch begins at $a(t):=\max\{a_m:a_m\le t\}$ and ends at $t$, so its length is $l_t:=t-a(t)+1$. Let $A_T:=\sum_{t=1}^T l_t$ denote the sum of the batch lengths. For a sequence $\{\btheta_t\}$ with average $\bar \btheta_T=T^{-1}\sum_{k=1}^T \btheta_k$, define the centered batch sum $W_t(\btheta):=\sum_{k=a(t)}^t(\btheta_k-\bar \btheta_T)$. The OBM estimator is
\begin{equation}
\label{eq:obm_general}
    \widehat\bOmega_T^{\rm BM}(\btheta)
    :=\frac{1}{A_T}\sum_{t=1}^T W_t(\btheta)W_t(\btheta)^\top.
\end{equation}
Algorithm~\ref{alg:online_plugin_correction} in the SM shows how to update the estimator using running summaries that travel with the parameter iterate. This implementation requires no additional communication rounds or storage of the full trajectory. The following theorem establishes consistency for the trajectory covariance $\bOmega_{\rm traj}$.

\begin{theorem}[Consistency of the online OBM estimator]
\label{thm:trajectory_obm_consistency}
Suppose Assumptions~\ref{ass:routing_setup}--\ref{ass:stepsize} hold. Assume that the noise variances $\sigma_{n,T}^2$ are uniformly bounded and converge to $\sigma_\infty^2$ as $n,T\to\infty$. Construct the OBM estimator from the iterates of Algorithm~\ref{alg:rw_dp_sgd}. Then, as $n,T\to\infty$ with $T=O(n^2)$, we have $\big\|\widehat\bOmega_T^{\rm BM}(\btheta^{\rm priv}) - \bOmega_{\rm traj}\big\|_{\rm op}\stackrel{p}{\to}0.$
\end{theorem}
Theorem~\ref{thm:trajectory_obm_consistency} shows that OBM consistently estimates the trajectory covariance $\bOmega_{\rm traj}$. When $T/n\to0$, this covariance suffices for inference on the population target. When variation across finite client datasets also contributes at first order, we account for it using the online plug-in correction developed later. The following corollary shows that computing the OBM estimator incurs no additional privacy loss.

\begin{corollary}[Privacy guarantee of the online OBM estimator]
\label{cor:obm_postprocessing_dp}
Suppose the conditions of Proposition~\ref{prop:trajectory_dp_guarantee} hold. The OBM summaries incur no privacy loss beyond $(\varepsilon_{\rm tr},\delta_{\rm tr})$.
\end{corollary}

\subsection{Private online plug-in estimator for finite-sample correction}
\label{subsec:finite_sample_plugin_correction}

To account for subsampling variation, we supplement OBM with a plug-in estimator of $\bOmega_{\rm sam}=\bG^{-1}\bS_{\rm sam}\bG^{-\top}$ and $\bS_{\rm sam}=\sum_{i=1}^M\pi_i^2/q_i\cdot\bSigma_i$. The stationary weights $\pi_i$ are public, and we use the observed sample shares $q_{i,n}=n_i/n$, which are also public, in place of their limits $q_i$. It remains to estimate each client's gradient covariance $\bSigma_i$ and expected Hessian $\bG_i=\E_{Z_i\sim P_i}\{\nabla_{\btheta}^2\ell(\btheta^\star,i,Z_i)\}$, where $\bG=\sum_{i=1}^M\pi_i \bG_i$.

We need newly sampled data to estimate the client Hessians and gradient covariances along the random walk. At round $t$, after computing $\bar\btheta_t^{\rm priv}$, the active client $i=S_t$ draws a fresh index set $I_t^{\rm plug}$ uniformly from the size-$b$ subsets of $\{1,\ldots,n_i\}$. For each $j\in I_t^{\rm plug}$, let $\bg_{t,ij}:=\nabla_{\btheta}\ell(\bar\btheta_t^{\rm priv},i,Z_{ij})$ and $\bH_{t,ij}:=\nabla_{\btheta}^2\ell(\bar\btheta_t^{\rm priv},i,Z_{ij})$. The client jointly privatizes the mini-batch averages of the gradients, their outer products, and the Hessians by
\begin{equation}
\label{eq:plugin_joint_query}
 \operatorname{vec}[\widetilde \bmm_t,\widetilde \bQ_t,\widetilde \bG_t]:=\frac1b\sum_{j\in I_t^{\rm plug}}\operatorname{vec}[\bg_{t,ij},\bg_{t,ij}\bg_{t,ij}^{\top},\bH_{t,ij}]+\bxi_t^{\rm plug},
\end{equation}
where $\bxi_t^{\rm plug}\sim N(0,\bGamma_{{\rm plug},n,T})$ and $\bGamma_{{\rm plug},n,T}=\sigma_{{\rm plug},n,T}^2 \bI_{d+2d^2}$. The client uses only the privatized quantities to update summaries. Let $N_{t,i}:=\sum_{s=1}^t \mathbf{1}\{S_s=i\}$ denote the number of visits to client $i$ through round $t$. For $N_{t,i}>0$, define client averages by
$$
    \big(\widehat \bmm_{t,i}^{\rm loc},\widehat \bQ_{t,i}^{\rm loc},\widehat \bG_{t,i}^{\rm loc}\big):=\frac{1}{N_{t,i}}\sum_{\substack{1\le s\le t\\ S_s=i}}\big(\widetilde \bmm_s,\widetilde \bQ_s,\widetilde \bG_s\big).
$$
Client $i$ estimates its gradient covariance by $\widehat\bSigma_{t,i}^{\rm loc} = \widehat \bQ_{t,i}^{\rm loc} - \widehat \bmm_{t,i}^{\rm loc}(\widehat \bmm_{t,i}^{\rm loc})^\top$. The random walk carries the weighted Hessian and covariance estimates $\widehat \bG_t^{\rm tran}= \sum_{i=1}^M \pi_i \widehat \bG_{t,i}^{\rm loc}$ and $\widehat \bS_{{\rm sam},t}^{\rm tran}= \sum_{i=1}^M \pi_i^2/q_{i,n}\cdot\widehat\bSigma_{t,i}^{\rm loc}$. The resulting plug-in estimator is $\widehat\bOmega_t^{\rm plug} = (\widehat \bG_t^{\rm tran})^{-1}\widehat \bS_{{\rm sam},t}^{\rm tran}(\widehat \bG_t^{\rm tran})^{-\top}$. See more details of its online update in SM. The following proposition establishes a privacy guarantee for the full procedure by accounting jointly for the training and the plug-in. 

\begin{proposition}[Privacy of the DP-RW-SGD with covariance estimation]
\label{prop:plug_in_dp_guarantee}
Suppose the conditions of Proposition~\ref{prop:trajectory_dp_guarantee} hold. Let $\Delta_{\rm plug}$ bound the $\ell_2$-sensitivity of the full query vector in \eqref{eq:plugin_joint_query}. Fix $\varepsilon>0$ and $\delta\in(0,1)$. If the noise scales $\sigma_{n,T}>0$ and $\sigma_{{\rm plug},n,T}>0$ satisfy
\begin{equation}
\label{eq:plugin_dp_calibration}
    KT\rho\bigg(\lambda;\gamma,\frac{\sigma_{n,T}}{\Delta_{\rm DP}} \bigg) + T\rho\bigg(\lambda;\gamma,\frac{\sigma_{{\rm plug},n,T}}{\Delta_{\rm plug}}\bigg) + \frac{\log(1/\delta)}{\lambda-1} \le \varepsilon
\end{equation}
for some integer $\lambda\ge2$, then the parameter estimates and variance estimates are $(\varepsilon,\delta)$-DP.
\end{proposition}

Alternatively, by composition, we can split the privacy budget $(\varepsilon,\delta)=(\varepsilon_{\rm tr},\delta_{\rm tr})+(\varepsilon_{\rm plug},\delta_{\rm plug})$ between training and plug-in covariance estimation. The following theorem shows that the private plug-in estimator consistently estimates $\bOmega_{\rm sam}$.

\begin{theorem}[Consistency of the private online plug-in estimator]
\label{thm:online_plugin_finite_sample_correction}
Suppose the conditions of either Theorem~\ref{thm:privatized_population_clt} or Corollary~\ref{cor:dp_calibration_rate} hold.  If $\sigma_{{\rm plug},n,T}^2/T\to0$ as $n,T\to\infty$, then $\widehat\bOmega_T^{\rm plug}\xrightarrow{p}\bOmega_{\rm sam}$.
\end{theorem}

Under the conditions of Theorem \ref{thm:online_plugin_finite_sample_correction} and Proposition~\ref{prop:plug_in_dp_guarantee}, the whole procedure is $(\varepsilon,\delta)$-differentially private and $\widehat\bOmega_T^{\rm plug}$ consistently estimates $\bOmega_{\rm sam}$. For example, fix $0<\varepsilon_{\rm plug}\le1$ and set $\delta_{\rm plug}=n^{-a}$ for fixed $a>1$. Choosing $\sigma_{{\rm plug},n,T}^2=C_{\rm plug}(1+T\log n/n^2)$ with sufficiently large $C_{\rm plug}$ ensures joint $(\varepsilon_{\rm plug},\delta_{\rm plug})$-DP and ensures consistent estimation of the sampling covariance without restricting $T/n$.

\subsection{Total covariance estimator and Wald confidence intervals}
\label{subsec:total_covariance_wald}

For a fixed loading vector $\bc\in\mathbb{R}^d$, we construct a confidence interval for $\bc^\top\btheta^\star$ by estimating the variance of $\bc^\top\bar\btheta_T^{\rm priv}$. Under Theorem~\ref{thm:privatized_population_clt}, its two first-order contributions are
$$
    \underbrace{\frac{\bc^\top\bOmega_{\rm traj}\bc}{T}}_{\text{trajectory variation}}+\underbrace{\frac{\bc^\top\bOmega_{\rm sam}\bc}{n}}_{\text{finite-sample variation}}.
$$
OBM estimates the trajectory covariance, and the private plug-in estimator estimates the sampling covariance. The ratio $T/n$ determines which contributions enter the limiting variance. When $T/n\to0$, trajectory variation dominates, and OBM alone suffices. When $T/n\to\tau\in(0,\infty)$, both contributions enter at the same order. On the $\sqrt T$ scale, their combined covariance is estimated by $\widehat\bOmega_{\rm tot,T} := \widehat\bOmega_T^{\rm BM}(\btheta^{\rm priv})  + T/n\widehat\bOmega_T^{\rm plug}$. When $T/n\to\infty$, Corollary~\ref{cor:dp_calibration_rate} shows that trajectory variation is negligible on the $\sqrt n$ scale under its privacy calibration conditions, so the plug-in estimator alone suffices.

\begin{corollary}[Wald confidence intervals]
\label{cor:finite_sample_corrected_wald}
Define the estimated variance $\widehat V_c$ of $\bc^\top\bar\btheta_T^{\rm priv}$ as $T^{-1}\bc^\top\widehat\bOmega_T^{\rm BM}(\btheta^{\rm priv})\bc$ when $T/n\to0$, $T^{-1}\bc^\top\widehat\bOmega_{\rm tot,T}\bc$ when $T/n\to\tau\in(0,\infty)$, and $n^{-1}\bc^\top\widehat\bOmega_T^{\rm plug}\bc$ when $T/n\to\infty$. Suppose the conditions of Theorem~\ref{thm:privatized_population_clt} hold when $T/n$ converges to a finite limit, and those of Corollary~\ref{cor:dp_calibration_rate} hold when $T/n\to\infty$. For each covariance estimator used in $\widehat V_c$, also impose the corresponding consistency conditions: Theorem~\ref{thm:trajectory_obm_consistency} for OBM and Theorem~\ref{thm:online_plugin_finite_sample_correction} for the plug-in estimator. Finally, assume that the limiting contrast variance is positive in the corresponding regime. Let $z_{1-\alpha_{\rm CI}/2}$ denote the $(1-\alpha_{\rm CI}/2)$-quantile of the standard normal distribution. Then, $\mathrm{CI}_{c,1-\alpha_{\rm CI}}:=[\bc^\top\bar\btheta_T^{\rm priv}\;\pm\; z_{1-\alpha_{\rm CI}/2}\sqrt{\widehat V_c}]$ has asymptotic coverage $1-\alpha_{\rm CI}$ for $\bc^\top\btheta^\star$.

\end{corollary}

The choice of variance estimator also determines the privacy cost of inference. OBM uses only the privatized trajectory. When the sampling contribution must be estimated, the plug-in correction adds one private local estimate per round and transmits its summaries within the existing communication rounds.

\section{Numerical Studies}
\label{sec:simulation}

In the theoretical analysis above, Assumption~\ref{ass:dp_sensitivity} and Proposition~\ref{prop:plug_in_dp_guarantee} directly assume uniform sensitivity bounds for the query. In practice, one can clip per-record gradients \citep{abadi_2016_deep_learning_differential_privacy} or, for bounded data and smooth losses, project the iterates onto a public compact convex set $\Theta$ \citep{bassily_2014_private_erm}. We use projected DP-RW-SGD updates to ensure privacy in the simulations, with the update given in \eqref{eq:projected_local_update} of the SM. The following proposition extends the preceding privacy and inference results to projected updates.

\begin{proposition}[Projected updates]
\label{prop:projected_private_inference}
Suppose $\Theta$ is compact and convex with
$\btheta^\star\in\operatorname{int}(\Theta)$, and take
$\Theta$ as the parameter domain in
Assumptions~\ref{ass:sample_level_regularity}
and~\ref{ass:dp_sensitivity} and
Proposition~\ref{prop:plug_in_dp_guarantee}.
Under the respective conditions, the joint privacy guarantee
and the following inferential results extend to the projected
algorithm:
(i) Theorems~\ref{thm:privatized_population_clt}--\ref{thm:online_plugin_finite_sample_correction}
when $T/n$ converges to a finite limit;
(ii) 
Corollary~\ref{cor:dp_calibration_rate} and plug-in consistency
in Theorem~\ref{thm:online_plugin_finite_sample_correction}
when $T/n\to\infty$.
Consequently, Corollary~\ref{cor:finite_sample_corrected_wald}
remains valid under its corresponding conditions.
\end{proposition}

We first assess the coverage and length of private confidence intervals in simulations, then apply the proposed method to New York hospital discharge data.

\subsection{Simulation studies}
\label{subsec:simulation_studies}

We first compare the coverage and length of private confidence intervals in linear and logistic regression under the balanced regime, where both trajectory and finite-sample uncertainty contribute to the limiting variance. We also consider two substantially different ratios of trajectory length to sample size under the logistic model. Both models use $M=5$ clients with sample shares $(q_1,\ldots,q_5)=(0.10,0.15,0.20,0.25,0.30)$ and target weights $\pi_i=1/5$. The random walk starts in stationarity with transition matrix $\bP=0.5\bI_5+0.5\mathbf{1}\bpi^\top$. The three covariates are independent, each distributed as $\max\{-1,\min(Z,1)\}$ for $Z\sim N(0,1)$. At each visit, the active client takes $K=5$ noisy local updates, projecting each onto a public Euclidean ball. Training and plug-in queries use independent mini-batches of size $b=4$, sampled without replacement within each batch. For each $(n,T)$ pair below, we jointly calibrate the full training and inference procedure to the privacy budget $(\varepsilon,\delta_n)=(1,n^{-1.1})$.

We compare four nominal $95\%$ Wald intervals for the first coordinate of $\btheta^\star$. The \emph{Proposed} interval combines online overlapping batch means (OBM) with the private plug-in sampling correction, as in Corollary~\ref{cor:finite_sample_corrected_wald}. The \emph{Theory} method evaluates the covariance formula using population moments at $\btheta^\star$ and the calibrated training noise variance, as in Theorem~\ref{thm:privatized_population_clt}. The \emph{OBM-only} and \emph{Plug-in-only} intervals use the trajectory and sampling components, respectively. We compare the  \emph{Proposed} interval with \emph{Theory} to assess how online estimation of the asymptotic covariance affects coverage and average interval length. Finally, comparing \emph{Proposed} with \emph{OBM-only} and \emph{Plug-in-only} shows the effects of omitting finite-sample and trajectory uncertainty, respectively. For each $(n,T)$ pair, we use 2,000 replications. In the long-trajectory and data-rich designs, we fix $T/n=100$ and $T/n=0.01$, respectively.

\textit{Linear regression.}
Let $\bv=3^{-1/2}(1,1,1)^\top$ and $(s_1,\ldots,s_5)=(-1/2,-1/4,0,1/4,1)$. At client $i$, the response follows $Y=\bX^\top\bbeta_i+\xi$, where $\bbeta_i=2.2s_i\bv$ and $\xi\sim\operatorname{Unif}[-\sqrt{3},\sqrt{3}]$. In the balanced design, we fix $T/n=5$ and vary $n$ from $300{,}000$ to $400{,}000$. 

\textit{Logistic regression.}
Using the same $\bv$ and $s_i$ as in the linear model, we generate $Y\mid\bX,i\sim\operatorname{Bernoulli}\{\operatorname{expit}(\bX^\top\bbeta_i)\}$, where $\bbeta_i=4s_i\bv$. We use unregularized logistic loss. In the balanced design, we fix $T/n=10$ and vary $n$ from $300{,}000$ to $400{,}000$.

\begin{figure}[!htbp]
\centering
\includegraphics[width=0.8\textwidth]{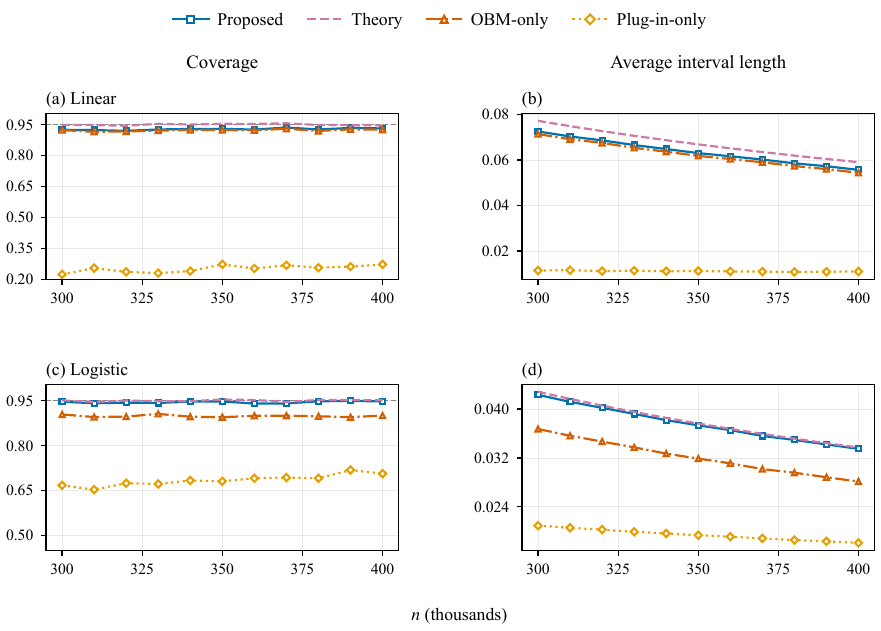}
\setstretch{1}
\caption{Coverage and average length of nominal $95\%$ intervals for the first coordinate of $\btheta^\star$. Panels (a) and (b) show linear regression; panels (c) and (d) show logistic regression.}
\label{fig:main_coverage_length}
\end{figure}
In Figure~\ref{fig:main_coverage_length}, the \emph{Proposed} intervals attain coverage near the nominal level, with modest undercoverage that is more apparent in linear regression. Their average lengths closely track those of \emph{Theory}, although they are shorter, consistent with finite-horizon underestimation of the trajectory variance by OBM. The \emph{OBM-only} intervals nearly coincide with \emph{Proposed} in linear regression, where trajectory variability dominates, but show more pronounced undercoverage in logistic regression, where the sampling correction contributes more. The \emph{Plug-in-only} intervals are substantially shorter and undercover in both models, highlighting the importance of accounting for trajectory uncertainty. Average interval lengths decrease with $n$ at fixed
model-specific ratios $T/n$.

\begin{figure}[!htbp]
\centering
\includegraphics[width=0.8\textwidth]{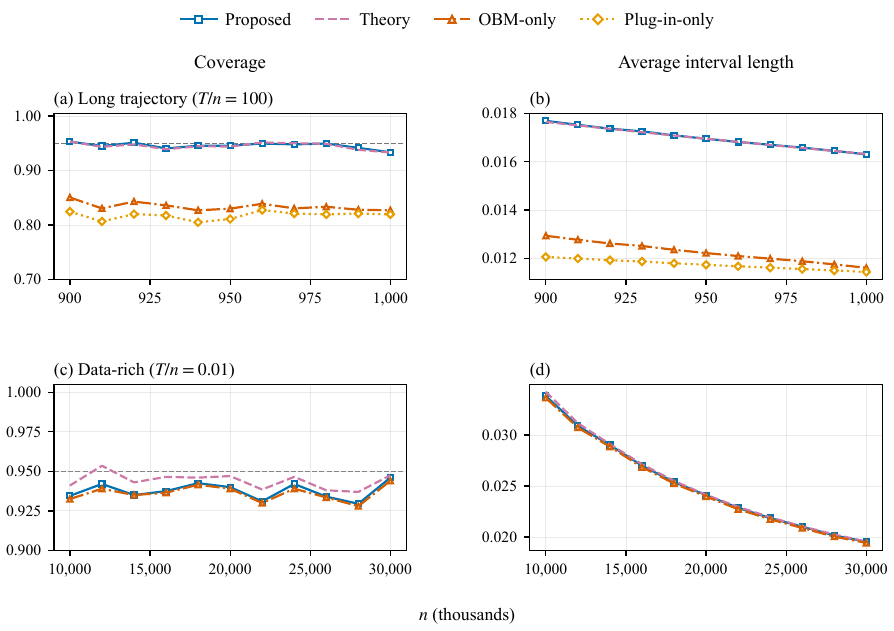}
\setstretch{1}
\caption{Panels (a) and (b) show logistic regression results in the long-trajectory regime ($T/n=100$), while panels (c) and (d) show logistic regression results in the data-rich regime ($T/n=0.01$).}
\label{fig:additional_linear_regimes}
\end{figure}

Figure~\ref{fig:additional_linear_regimes} presents the two additional logistic regression designs. In the long-trajectory design ($T/n=100$), the \emph{Proposed} intervals attain near-nominal coverage and have average lengths closely matching those of \emph{Theory}. Both \emph{OBM-only} and \emph{Plug-in-only} substantially undercover, indicating that both variance contributions remain important at these finite sample sizes. In the data-rich design ($T/n=0.01$), \emph{Proposed} and \emph{OBM-only} nearly coincide in coverage and average length, reflecting the small sampling contribution. The Q--Q plots in Figure~\ref{fig:gaussian_regime_qq} support the approximate normality of the \emph{Proposed} estimator.

\subsection{Real data analysis}
\label{subsec:sparcs_real_data}

We apply the proposed private estimation and inference procedure to the 2024 inpatient discharge data from the New York Statewide Planning and Research Cooperative System (SPARCS). The New York State Department of Health releases these de-identified administrative records in a centralized file \citep{nysdoh_sparcs_2024}. We analyze $n=1{,}811{,}511$ elective and emergency discharges with a recorded hospital Health Service Area (HSA), age group, and gender recorded as female or male. To emulate decentralized estimation, we treat the eight HSAs as clients and choose a transition matrix whose stationary distribution matches their sample fractions. The outcome of interest is in-hospital death, recorded for 48,799 discharges (2.69\%).

Our target is the population least-squares coefficient vector for in-hospital death in this cohort. We fit a linear regression model with an intercept, four age-group indicators, and indicators for male gender and emergency admission. The reference categories are ages 18--29, female, and elective admission. DP-RW-SGD runs for $T=2{,}000{,}000$ communication rounds, with $K=5$ projected local updates per visit and mini-batch size $b=64$; a public 2023 fit supplies the initialization and projection center. Since $T/n\approx1.104$, we use the balanced-regime covariance estimator, which combines trajectory-based OBM with the private online plug-in correction. The training and inference noise scales are fixed before the run and jointly calibrated to $(4,n^{-1.1})$-DP under within-HSA record-level replace-one adjacency, conditional on the public inputs and HSA sample sizes.

\begin{table}[ht!]
\centering
\caption{Linear regression analysis of in-hospital death in the 2024 SPARCS discharge data. Estimates, standard errors, and confidence limits are reported in percentage points.}
\label{tab:sparcs_private_inference}
\begingroup
\small
\setlength{\tabcolsep}{4pt}
\begin{tabular}{llrrlr}
\toprule
Variable & Method & Estimate & SE & 95\% CI & \(p\)-value \\
\midrule
\multirow{2}{*}{Age 70 or older}
 & Centralized oracle & 4.500 & 0.030 & $[4.442,4.558]$ & $<0.001$ \\
 & Proposed           & 4.615 & 0.457 & $[3.719,5.512]$ & $<0.001$ \\
\addlinespace
\multirow{2}{*}{Male}
 & Centralized oracle & 0.354 & 0.025 & $[0.305,0.403]$ & $<0.001$ \\
 & Proposed           & 0.392 & 0.225 & $[-0.050,0.833]$ & $0.082$ \\
\addlinespace
\multirow{2}{*}{Emergency admission}
 & Centralized oracle & 1.095 & 0.024 & $[1.049,1.141]$ & $<0.001$ \\
 & Proposed           & 1.156 & 0.322 & $[0.525,1.787]$ & $<0.001$ \\
\bottomrule
\end{tabular}
\endgroup
\end{table}

Table~\ref{tab:sparcs_private_inference} compares the proposed and centralized estimates for three prespecified contrasts. The proposed procedure uses DP-RW-SGD for point estimation and our online covariance estimator for inference. The centralized oracle fits the same linear model to the pooled data by ordinary least squares and uses a sandwich covariance estimator with scores centered within each HSA. The proposed estimates closely agree with their centralized counterparts, with all three centralized estimates falling within the corresponding private confidence intervals. The proposed intervals are substantially wider, reflecting the additional uncertainty arising from stochastic gradients, random walk communication, and privacy perturbations. Despite this loss of precision, the positive associations of older age and emergency admission with in-hospital mortality remain statistically significant. In contrast, the evidence for the male contrast is no longer conclusive at the nominal 5\% level. These results show the proposed method preserves the main substantive findings of the centralized analysis while accounting for the additional sources of uncertainty inherent in private decentralized estimation.

\section{Conclusion}
\label{sec:conclusion}

We addressed estimation and inference for population parameters in decentralized federated learning with finite local datasets of unequal sizes under differential privacy. We established asymptotic normality of the averaged DP-RW-SGD estimator. We decomposed its limiting covariance into contributions from local stochastic gradients, random walk communication, finite local datasets, and privacy noise. We further developed an online covariance estimator that combines overlapping batch means from the privatized random walk trajectory with a private plug-in correction. Under the stated assumptions, this estimator is consistent and yields Wald confidence intervals with asymptotically nominal coverage.

Future work includes extending the proposed framework to personalized federated learning, where clients borrow information from one another to improve estimation of their own target parameters. An important question is how to balance the benefits of information sharing against client heterogeneity while maintaining valid inference. Another direction is multi-task learning, where multiple related targets are estimated jointly. This extension would require a covariance analysis that accounts for dependence across tasks and supports joint inference. We also plan to study robust estimation for data with outliers or heavy tails. The goal is to develop robust updates and online covariance estimators that retain differential privacy and yield confidence intervals with asymptotically valid coverage.

\section*{Data availability}
The studied 2024 SPARCS de-identified inpatient discharge data are publicly available from the New York State Department of Health through Health Data NY (dataset \texttt{sf4k-39ay}) at \url{https://health.data.ny.gov/d/sf4k-39ay}. The 2023 public reference file (dataset \texttt{46xm-urtu}) is available at \url{https://health.data.ny.gov/d/46xm-urtu}.

\section*{Declaration of generative AI use}
The authors used generative AI for language editing, manuscript organization, and code development. The authors reviewed all AI-assisted material and take full responsibility for the manuscript's accuracy, originality, and integrity.

\bibliographystyle{refstyle}
\bibliography{reference}
\label{compression:body_end}

\appendix


\makeatletter
\renewenvironment{proof}[1][\proofname]{\par
  \pushQED{\qed}%
  \normalfont\topsep6\p@\@plus6\p@\relax
  \trivlist
  \item[\hskip\labelsep\normalfont\bfseries #1\@addpunct{.}]\ignorespaces
}{%
  \popQED\endtrivlist\@endpefalse
}
\makeatother

\section*{Guide to the Supplementary Material}

Appendix~\ref{app:supplementary_details} provides calculations for the two-client example and illustrations of communication graphs. Appendix~\ref{app:privacy_guarantees} details the online covariance updates and proves the privacy guarantees for training and inference. Appendix~\ref{app:shared_framework} develops the technical lemmas, including empirical-to-population expansions, linearization of shadow recursions, and coupling arguments. Appendices~\ref{app:central_limit_theory}, \ref{app:covariance_consistency}, and~\ref{app:wald_coverage} provide proofs of the central limit theorems, consistency of the covariance estimators, and asymptotic coverage of the Wald intervals, respectively. Appendices~\ref{app:supplementary_simulations}--\ref{app:sparcs_supplement} provide additional details on the simulations and real-data analysis. Additional references for the supplement are listed in \emph{Appendix References}.

\paragraph{Notation.}
For vectors, $\|\cdot\|=\|\cdot\|_2$ denotes the Euclidean norm. For real matrices, $\|\bA\|_{\rm op}:=\sup_{\|\bx\|_2=1}\|\bA\bx\|_2$ and $\|\bA\|_F:=\{\operatorname{tr}(\bA^\top\bA)\}^{1/2}$ denote the operator and Frobenius norms, respectively. The symbols $\stackrel{p}{\to}$ and $\stackrel{d}{\to}$ denote convergence in probability and distribution. For random vectors $\bX_n$ and a positive deterministic sequence $a_n$, the relations $\bX_n=O_p(a_n)$ and $\bX_n=o_p(a_n)$ mean that $\|\bX_n\|_2/a_n$ is bounded in probability and converges to zero in probability, respectively. For positive sequences, $a_n\asymp b_n$ means that $c\le a_n/b_n\le C$ for all sufficiently large $n$, where $0<c\le C<\infty$ are independent of $n$. For probability measures $\mu$ and $\nu$ on the same measurable space, the total variation distance is $\|\mu-\nu\|_{\rm TV}:=\sup_A|\mu(A)-\nu(A)|$, where the supremum is over all measurable sets.

\section{Supplementary Examples and Calculations}
\label{app:supplementary_details}

This appendix provides additional calculations and simulation results. It also includes illustrations of communication graphs and Q–Q plots for the simulations in Section \ref{subsec:simulation_studies}.


\subsection{Calculations and Monte Carlo study for the two-client example}
\label{app:two_client_finite_dataset_example}

We consider two clients with  $N(-1/2,1)$ and $N(1/2,1)$ under squared loss. The stationary weights are fixed at $\bpi=(1/2,1/2)^\top$, giving the population target $\theta^\star=0$. We compare population sampling with sampling from finite local datasets, varying the total sample size $n$ and the first client's sample share $q=n_1/n$. For each configuration, we conduct $5{,}000$ independent replications and construct nominal $95\%$ Wald intervals using only the algorithmic covariance in Theorem~\ref{thm:algorithmic_clt_population_oracle}. Figure~\ref{fig:two_client_mc_coverage} shows near-nominal coverage under population sampling, but greater undercoverage as the total sample size decreases relative to the trajectory length or local sample sizes become more unequal. The finite-sample correction in Section~\ref{subsec:sampling_regimes} accounts for this additional sampling uncertainty.

To isolate the sampling uncertainty from finite local datasets, we consider squared loss and equal client weights, so $\theta^\star=0$ and $\theta^\star_{\mathcal D}=(\bar Z_1+\bar Z_2)/2$. For independent client samples of sizes $n_1=qn$ and $n_2=(1-q)n$, where $q\in(0,1)$, we obtain $n\operatorname{Var}(\theta^\star_{\mathcal D}-\theta^\star)=\frac14\{q^{-1}+(1-q)^{-1}\}=:\Omega_{\rm sam}(q)$. For fixed $n$, this exact identity shows that greater imbalance increases the variance of the empirical target.

The transition matrix, stationary distribution, and corresponding resolvent are given by
$$
    \bP=\begin{pmatrix}3/4&1/4\\1/4&3/4\end{pmatrix},
    \quad \bpi=(1/2,1/2)^\top,
    \quad \bR_{\rm rw}
    =
    \begin{pmatrix}
        1/2&-1/2\\
        -1/2&1/2
    \end{pmatrix}.
$$
At the population target $\theta^\star=0$, we have $G=1$, $u_1=1/2$, $u_2=-1/2$, and $\Sigma_1=\Sigma_2=1$. Hence, $S_{\rm loc}=1$ and $S_{\rm rw}=3/4$. For $K=1$, Theorem~\ref{thm:algorithmic_clt_population_oracle} gives $\Omega_{\rm alg}=G^{-1}(S_{\rm loc}+S_{\rm rw})G^{-1}=7/4$. As the first client’s sample share $q$ and the ratio $\tau=T/n$ change, the variance of $\sqrt T(\bar\theta_T-\theta^\star)$ is $V(q,\tau)=7/4+\tau\Omega_{\rm sam}(q)$.

The intervals in Figure~\ref{fig:two_client_mc_coverage} use only the algorithmic variance and take the form $\mathcal I_T^{\rm pop}=[\bar\theta_T\pm z_{0.975}\sqrt{7/(4T)}]$. With finite local datasets, their asymptotic coverage is $c(q,\tau)=2\Phi\{z_{0.975}\sqrt{(7/4)/V(q,\tau)}\}-1$, which decreases as $\tau$ increases or $q$ moves away from $1/2$.

The Monte Carlo study uses $T=10{,}000$, $K=b=1$, $\theta_0=0$, and $\eta_t=2t^{-0.501}$. The random walk starts from its stationary distribution. Under population sampling, each update uses a fresh observation from the visited client's population. For finite-dataset sampling, we generate independent local datasets of sizes $n_1=qn$ and $n_2=(1-q)n$. Each update samples one observation uniformly from the active client's dataset, with indices resampled independently across updates. We regenerate both the datasets and the entire trajectory for each replication. The six finite-dataset configurations reported in Table~\ref{tab:two_client_mc_coverage} are
$$
(q,T/n)\in\{(0.50,0.1),(0.10,0.1),(0.50,1),(0.25,1),(0.10,1),(0.50,4)\}.
$$

Table~\ref{tab:two_client_mc_coverage} reports the  variance, asymptotic coverage, and empirical coverage from the Monte Carlo study. The intervals in the final column quantify Monte Carlo uncertainty in the empirical coverage estimates.

\begin{table}[!htbp]
\centering
\caption{Coverage of nominal $95\%$ Wald intervals based only on the algorithmic variance in the two-client example.}
\label{tab:two_client_mc_coverage}
\footnotesize
\setlength{\tabcolsep}{4pt}
\begin{tabular}{@{}lccccc@{}}
\toprule
Setting & \(q\) & \(T/n\) & \(V(q,\tau)\) & Normal (\%) & Monte Carlo (\%) \\
\midrule
Population sampling       & --   & --   & 1.750 & 95.0 & 95.3 [94.7, 95.9] \\
Data-rich, balanced       & 0.50 & 0.1  & 1.850 & 94.3 & 94.5 [93.8, 95.1] \\
Data-rich, imbalanced     & 0.10 & 0.1  & 2.028 & 93.1 & 92.8 [92.0, 93.5] \\
Finite, balanced          & 0.50 & 1    & 2.750 & 88.2 & 87.8 [86.9, 88.7] \\
Finite, moderately imbalanced
                           & 0.25 & 1    & 3.083 & 86.0 & 85.7 [84.8, 86.7] \\
Finite, imbalanced        & 0.10 & 1    & 4.528 & 77.7 & 78.2 [77.1, 79.3] \\
Data-poor, balanced       & 0.50 & 4    & 5.750 & 72.0 & 72.2 [70.9, 73.4] \\
\bottomrule
\end{tabular}
\end{table}

The asymptotic coverage closely matches the empirical coverage. Larger $T/n$ and greater imbalance in local sample sizes increase the omitted term $\tau\Omega_{\rm sam}(q)$, leading to greater undercoverage. 

\subsection{Examples of communication graphs}

\begin{figure}[ht]
    \centering
    \includegraphics[width=0.8\linewidth]{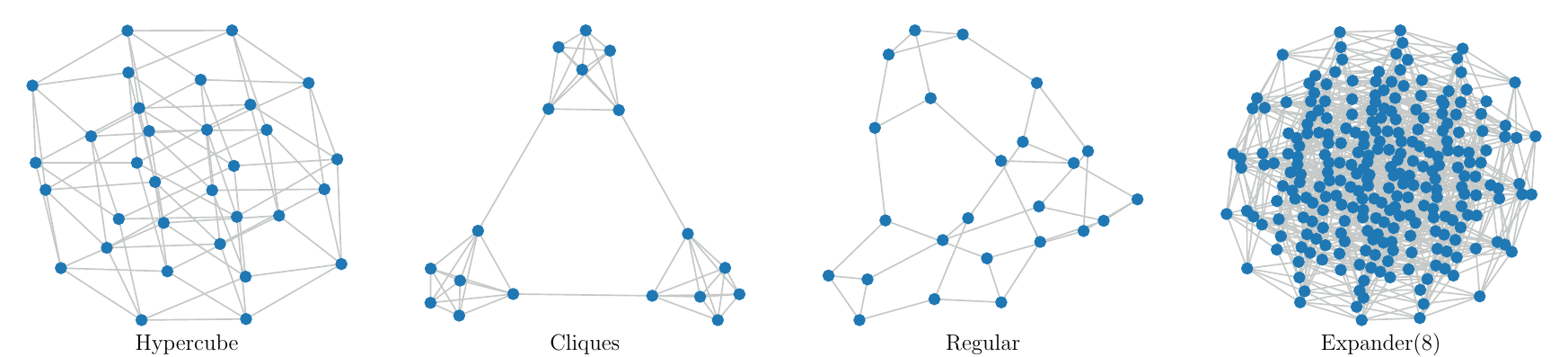}
    \caption{Examples of communication graphs for random walk SGD.}
    \label{fig:fl-illustration2}
\end{figure}

Figure~\ref{fig:fl-illustration2} illustrates four communication graphs: a hypercube, interconnected cliques, a regular graph, and an expander graph. Nodes represent clients, and edges indicate permitted transfers of the parameter vector.
Those communication graphs are widely used in decentralized federated learning literature, cf., \cite{li_su_wang_long_su_2025_mitigating_privacy_utility_tradeoff}.

\subsection{Q--Q plots}

\begin{figure}[!ht]
\centering
\includegraphics[width=0.5\textwidth]{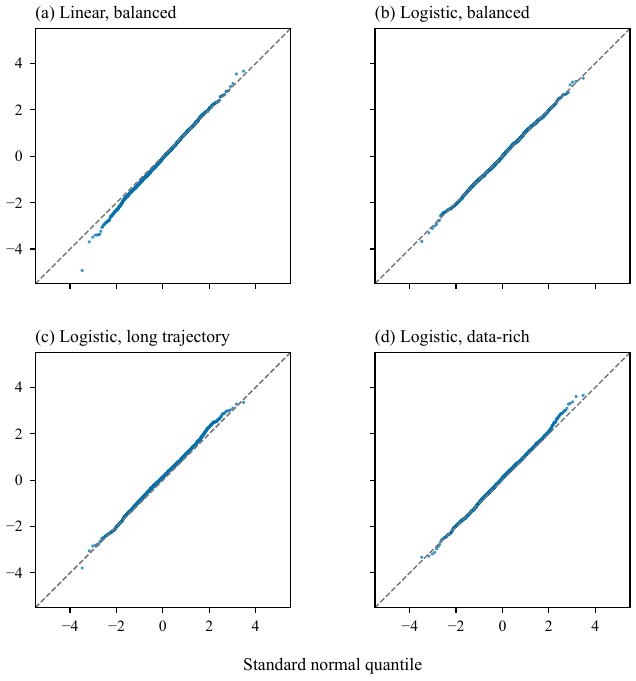}
\setstretch{1}
\caption{Normal Q--Q plots of the studentized first-coordinate Proposed estimator. }
\label{fig:gaussian_regime_qq}
\end{figure}

\section{Differential Privacy Guarantees and Online Covariance Updates}
\label{app:privacy_guarantees}

We prove Propositions~\ref{prop:trajectory_dp_guarantee} and~\ref{prop:plug_in_dp_guarantee} and give the online updates for OBM and the private plug-in estimator. We use differential privacy as defined in Definition~\ref{def:differential_privacy}. Recall that $\gamma=\gamma_{\max}=\max_{i\in\cV}(b/n_i)$ is the largest sampling fraction across clients.

\edef\proofstretchsaved{\the\emergencystretch}\emergencystretch=2em
\subsection{Proof of Proposition~\ref{prop:trajectory_dp_guarantee}}
\label{app:trajectory_privacy_accounting}

We use the per-query RDP bound $\rho$ in \eqref{eq:fixed_size_gaussian_rdp}. RDP costs add under adaptive composition, and an order-$\lambda$ RDP bound of $r$ implies $(r+\log(1/\delta)/(\lambda-1),\delta)$-DP \citep{mironov_2017_renyi_dp}.

\begin{proof}
Let
$Y_{t,k} :=H(\btheta_{t,k},S_t,B_{t,k}) +\bzeta_{t,k}^{(n,T)}$
denote the noisy gradient at local update $(t,k)$, and let
$Y_{<(t,k)}$ denote all preceding noisy gradients.
Condition on
$S_{1:T}=s_{1:T}$ and $Y_{<(t,k)}=y_{<(t,k)}$.
Under this conditioning, the current iterate
$\btheta_{t,k} =\btheta_0 -\sum_{r=1}^{t-1}\eta_r \sum_{j=0}^{K-1}y_{r,j} -\eta_t\sum_{j=0}^{k-1}y_{t,j}$
is identical under neighboring datasets
$\mathcal D$ and $\mathcal D'$.

By Assumption~\ref{ass:dp_sensitivity},
$b/n_{s_t}\le\gamma$, and
\citet[Theorem~21 and Lemma~31]
{wang_2019_subsampled_renyi_dp},
for every integer $\lambda\ge2$, we have
$
D_\lambda\bigl( \mathcal L_{\mathcal D}(Y_{t,k}\mid s_{1:T},y_{<(t,k)}) \,\big\|\, \mathcal L_{\mathcal D'}(Y_{t,k}\mid s_{1:T},y_{<(t,k)}) \bigr) \le \rho\left(\lambda;\gamma, \frac{\sigma_{n,T}}{\Delta_{\rm DP}}\right).
$
Let $Y=\{Y_{t,k}:1\le t\le T,\,0\le k<K\}$.
By adaptive composition,
$
D_\lambda\bigl( \mathcal L_{\mathcal D}(Y\mid S_{1:T}=s_{1:T}) \,\big\|\, \mathcal L_{\mathcal D'}(Y\mid S_{1:T}=s_{1:T}) \bigr) \le KT \rho\left(\lambda;\gamma, \frac{\sigma_{n,T}}{\Delta_{\rm DP}}\right).
$
Since $S_{1:T}$ is independent of the data, the same
bound holds for $(S_{1:T},Y)$.
The result follows from
\eqref{eq:trajectory_dp_calibration},
RDP-to-DP conversion, and post-processing, since
$\btheta_t =\btheta_0-\sum_{r=1}^t\eta_r \sum_{k=0}^{K-1}Y_{r,k}$ for $t=1,\ldots,T$.
\end{proof}

\subsection{Online covariance updates and proof of
Proposition~\ref{prop:plug_in_dp_guarantee}}
\label{app:online_plugin_algorithm}

We use the notation of Section~\ref{subsec:finite_sample_plugin_correction}. After the round-$t$ training updates, client $i=S_t$ draws a fresh index set $I_t^{\rm plug}$ uniformly from all size-$b$ subsets of $\{1,\ldots,n_i\}$, independently of all training batches and previous plug-in batches, and keeps the indices undisclosed. Evaluating the joint query \eqref{eq:plugin_joint_query} at $\bar\btheta_t^{\rm priv}$ yields the noisy blocks $(\widetilde\bmm_t,\widetilde\bQ_t,\widetilde\bG_t)$. The Gaussian noise has covariance $\bGamma_{{\rm plug},n,T}=\sigma_{{\rm plug},n,T}^2\bI_{d+2d^2}$ and is independent across rounds and of all batches, training noise, and the routing process. Algorithm~\ref{alg:online_plugin_correction} adds this noise before updating any local average or transmitted aggregate. In the empirical proofs below, we write $\bar\btheta_{t,\mathcal D}$ for $\bar\btheta_t^{\rm priv}$.

The PR average and OBM summaries are computed solely from the privatized iterates. Initialize $\bar\btheta_0^{\rm priv}$ and $l_0,\bU_0,A_0,L_{2,0},\bV_0,\bC_0$ to zero. The block starting indices $a_m$, lengths $l_t$, and normalization $A_t$ are defined in Section~\ref{subsec:online_covariance}. After obtaining $\btheta_t^{\rm priv}$,
perform the following online updates.
\begin{equation}
\label{eq:online_obm_summary_updates}
\begin{aligned}
 \bar\btheta_t^{\rm priv}
 &=\frac{t-1}{t}\bar\btheta_{t-1}^{\rm priv}+\frac1t\btheta_t^{\rm priv},\\
 (l_t,\bU_t)
 &=\begin{cases}
 (1,\btheta_t^{\rm priv}),&t=a_m\text{ for some }m,\\
 (l_{t-1}+1,\bU_{t-1}+\btheta_t^{\rm priv}),&\text{otherwise},
 \end{cases}\\
 A_t&=A_{t-1}+l_t,\quad L_{2,t}=L_{2,t-1}+l_t^2,\\
 \bV_t&=\bV_{t-1}+\bU_t\bU_t^\top,\quad
 \bC_t=\bC_{t-1}+l_t\bU_t.
\end{aligned}
\end{equation}
The running block sum is $\bU_t=\sum_{k=a(t)}^t\btheta_k^{\rm priv}$. At horizon $T$, the corresponding centered sum is $W_t(\btheta^{\rm priv})=\bU_t-l_t\bar\btheta_T^{\rm priv}$ for $1\le t\le T$. Substituting this expression into \eqref{eq:obm_general} and expanding yields the following online covariance estimator:
\begin{equation}
\label{eq:online_obm_summary_covariance}
 \widehat\bOmega_t^{\rm BM}(\btheta^{\rm priv})
 =A_t^{-1}\{\bV_t+L_{2,t}\bar\btheta_t^{\rm priv}
                 (\bar\btheta_t^{\rm priv})^\top
 -\bC_t(\bar\btheta_t^{\rm priv})^\top
 -\bar\btheta_t^{\rm priv}\bC_t^\top\}.
\end{equation}

For the online plug-in sampling correction, initialize the local states $N_{0,i},\widehat\bmm_{0,i}^{\rm loc},\widehat\bQ_{0,i}^{\rm loc},\widehat\bG_{0,i}^{\rm loc}$ to zero at each client and set the transmitted matrices to zero. Inactive clients retain their states. When client $i=S_t$ is visited, set $N_{t,i}=N_{t-1,i}+1$ and update its local estimates using the noisy blocks $(\widetilde\bmm_t,\widetilde\bQ_t,\widetilde\bG_t)$ defined above:
\begin{equation}
\label{eq:online_plugin_local_updates}
\begin{aligned}
 &(\widehat \bmm_{t,i}^{\rm loc},\widehat \bQ_{t,i}^{\rm loc},
                              \widehat \bG_{t,i}^{\rm loc})
 =\left(1-\frac1{N_{t,i}}\right)
   (\widehat \bmm_{t-1,i}^{\rm loc},\widehat \bQ_{t-1,i}^{\rm loc},
                              \widehat \bG_{t-1,i}^{\rm loc})
   +\frac1{N_{t,i}}(\widetilde \bmm_t,\widetilde \bQ_t,\widetilde \bG_t),\\
 &\widehat\bSigma_{t,i}^{\rm loc}
 =\widehat \bQ_{t,i}^{\rm loc}
   -\widehat \bmm_{t,i}^{\rm loc}(\widehat \bmm_{t,i}^{\rm loc})^\top.
\end{aligned}
\end{equation}

Only this client's contributions change, so the transmitted aggregates are updated by
\begin{equation}
\label{eq:online_plugin_token_updates}
\begin{aligned}
 \widehat \bG_t^{\rm tran}
 &=\widehat \bG_{t-1}^{\rm tran}
   +\pi_i(\widehat \bG_{t,i}^{\rm loc}-\widehat \bG_{t-1,i}^{\rm loc}) \quad\text{and}\\
 \widehat \bS_{{\rm sam},t}^{\rm tran}
 &=\widehat \bS_{{\rm sam},t-1}^{\rm tran}
   +\frac{\pi_i^2}{q_{i,n}}
      (\widehat\bSigma_{t,i}^{\rm loc}-\widehat\bSigma_{t-1,i}^{\rm loc}).
\end{aligned}
\end{equation}

\begin{algorithm}[H]
\caption{One-round DP-RW-SGD, online OBM, and online private plug-in correction}
\label{alg:online_plugin_correction}
\footnotesize
\begin{algorithmic}[1]
\STATE \textbf{Input:} round \(t\), active client \(i=S_t\), previous
private iterate and PR average, the six OBM summaries, block starts,
and the training inputs of Algorithm~\ref{alg:rw_dp_sgd}.
\STATE \textbf{Optional plug-in input:} local plug-in state, transmitted
matrices, public \(\pi_i,q_{i,n},b\), and
\(\bGamma_{{\rm plug},n,T}\).
\STATE Execute \(K\) local updates of
Algorithm~\ref{alg:rw_dp_sgd} at client \(i\) to obtain
\(\btheta_t^{\rm priv}\); delay its routing and transmission step.
\STATE Update the PR average and OBM summaries by
\eqref{eq:online_obm_summary_updates}.
\IF{the plug-in sampling correction is used}
 \STATE Draw a fresh index set \(I_t^{\rm plug}\) uniformly from the
 size-\(b\) subsets of \(\{1,\ldots,n_i\}\), independently of all previous
 and training batches.
 \STATE Evaluate \(\bg_{t,ij}\) and \(\bH_{t,ij}\) at
 \(\bar\btheta_t^{\rm priv}\) for \(j\in I_t^{\rm plug}\).
 \STATE Draw independent
 \(\bxi_t^{\rm plug}\sim N(0,\bGamma_{{\rm plug},n,T})\) and form
 the noisy blocks \(\widetilde \bmm_t,\widetilde \bQ_t,\widetilde \bG_t\)
 defined above before updating any state.
 \STATE Increment \(N_{t,i}\) and apply
 \eqref{eq:online_plugin_local_updates} and
 \eqref{eq:online_plugin_token_updates}.
 \STATE Keep the updated local state at client \(i\);
 other clients' local states are unchanged.
\ENDIF
\STATE Draw \(S_{t+1}\sim p_{i,\cdot}\) and send to client \(S_{t+1}\) one token carrying
\(\btheta_t^{\rm priv}\), \(\bar\btheta_t^{\rm priv}\), and the six OBM
summaries; include both aggregate matrices when the correction is used.
\STATE \textbf{Output:} the updated token and
\(\widehat\bOmega_t^{\rm BM}(\btheta^{\rm priv})\) from
\eqref{eq:online_obm_summary_covariance}; the plug-in estimator is
formed from the two aggregates as in the main text.
\end{algorithmic}
\end{algorithm}

Then, telescoping the updates gives $\widehat\bG_t^{\rm tran}=\sum_{j=1}^M\pi_j\widehat\bG_{t,j}^{\rm loc}$ and $\widehat\bS_{{\rm sam},t}^{\rm tran}=\sum_{j=1}^M(\pi_j^2/q_{j,n})\widehat\bSigma_{t,j}^{\rm loc}$, thereby implementing the estimators in the main text using only local increments. Algorithm~\ref{alg:online_plugin_correction} summarizes the complete procedure.

\label{app:plug_in_privacy_accounting}
\begin{proof}[Proof of Proposition~\ref{prop:plug_in_dp_guarantee}]
Let $Y_{t,k}$ be the noisy gradient defined in the proof
of Proposition~\ref{prop:trajectory_dp_guarantee}, and let
$U_t:=\operatorname{vec} [\widetilde\bmm_t,\widetilde\bQ_t,\widetilde\bG_t]$
denote the noisy plug-in output in \eqref{eq:plugin_joint_query}.
Condition on
$S_{1:T}=s_{1:T}$, $Y_{1:t}=y_{1:t}$, and $U_{1:t-1}=u_{1:t-1}$,
where $Y_{1:t}=(Y_{r,k})_{1\le r\le t,\,0\le k<K}$.
Then $i=s_t$ and
$\bar\btheta_t^{\rm priv} =\btheta_0-\frac1t\sum_{r=1}^t (t-r+1)\eta_r\sum_{k=0}^{K-1}y_{r,k}$
are fixed and identical under neighboring datasets.

By the same argument as in the proof of
Proposition~\ref{prop:trajectory_dp_guarantee},
the conditional order-$\lambda$ RDP cost of $U_t$
is bounded by
$\rho\left(\lambda;\gamma, \frac{\sigma_{{\rm plug},n,T}}{\Delta_{\rm plug}}\right)$.
By adaptive composition, the total order-$\lambda$
RDP cost of $(Y_{1:T},U_{1:T})$ is at most
$
KT\rho\left(\lambda;\gamma, \frac{\sigma_{n,T}}{\Delta_{\rm DP}}\right) +T\rho\left(\lambda;\gamma, \frac{\sigma_{{\rm plug},n,T}}{\Delta_{\rm plug}}\right).
$
Then, we obtain the result follows from \eqref{eq:plugin_dp_calibration},
RDP-to-DP conversion, and post-processing.
\end{proof}

\section{Technical Lemmas}
\label{app:shared_framework}

Our analysis of RW-SGD with finite local datasets is based on
the decomposition
$
\bar\btheta_{T,\mathcal D}-\btheta^\star =(\bar\btheta_{T,\mathcal D}-\btheta^\star_{\mathcal D}) +(\btheta^\star_{\mathcal D}-\btheta^\star).
$
The first term measures the algorithmic error relative to the
empirical minimizer, and the second measures the sampling error
due to finite local datasets. After showing the existence
of a random walk with the prescribed stationary client weights
(Section~\ref{app:proof_prescribed_stationary_weights}),
we study the empirical objectives
(Section~\ref{app:proof_sample_level_empirical_regularity})
and derive the limiting distribution of the second term
after scaling by $\sqrt n$
(Section~\ref{app:proof_empirical_to_population}).

To analyze the first term, we introduce a shadow recursion
that considers all $K$ local gradients at the same parameter
within each communication round
(Section~\ref{app:shadow_recursions}).
This simplifies the analysis of successive local updates
while keeping the dependence between random walk client visits.
We use the Poisson equation to account for this dependence
and give moment bounds for the shadow iterates
(Section~\ref{app:proof_shadow_fclt}).
By comparing the original and shadow iterates under the
same random walk client visits, mini-batches, and Gaussian perturbations,
we obtain the corresponding bounds for the original algorithm
(Section~\ref{app:proof_original_shadow_coupling}).
These results are used to prove the mean squared error bound
(Section~\ref{app:private_pr_mse_explicit}),
asymptotic normality, and consistency of the online
covariance estimators.

\subsection{Prescribed stationary client weights}
\label{app:proof_prescribed_stationary_weights}

\begin{lemma}[Prescribed stationary client weights]
\label{lem:prescribed_stationary_weights}
Let $\bw=(w_1,\ldots,w_M)^\top$ be a strictly positive probability vector.
On any connected undirected communication graph, there exists an irreducible
and aperiodic transition matrix $\bP_w$, supported on the graph edges and
self-loops, such that $\bw^\top\bP_w=\bw^\top$. Consequently, $\bw$ can be used
as the long-run visitation distribution, yielding the objective
$f_w(\btheta):=\sum_{i=1}^M w_i f_i(\btheta)$.
\end{lemma}

\begin{proof}
Choose a symmetric irreducible proposal matrix $\bQ=(q_{ij})$ supported on the
edges and self-loops of the connected undirected graph, with
$q_{ii}\ge1/2$. For $i\ne j$, define
$P_w(i,j) := q_{ij}\min\left\{1,\frac{w_j}{w_i}\right\}$ and $P_w(i,i) := 1-\sum_{j\ne i}P_w(i,j)$.
Because the off-diagonal proposal mass is at most $1/2$,
$P_w(i,i)\ge1/2$. Moreover, symmetry of $\bQ$ gives
$w_iP_w(i,j) = q_{ij}\min(w_i,w_j) = w_jP_w(j,i)$.
Thus $\bP_w$ satisfies detailed balance with respect to $\bw$, so
$\bw^\top \bP_w=\bw^\top$. Strict positivity of $\bw$ and connectivity imply
irreducibility, while the positive self-loop probabilities imply
aperiodicity. Finally, $P_w(i,j)=0$ whenever $q_{ij}=0$, so the random walk
only moves between adjacent clients or stays at the current client.
\end{proof}

\subsection{Empirical consequences of sample-level regularity}
\label{app:proof_sample_level_empirical_regularity}

To analyze SGD with finite local datasets, we first examine
how Assumption~\ref{ass:sample_level_regularity} applies to
the empirical objectives. We prove the existence and
local uniqueness of the empirical minimizer, bound its
distance from $\btheta^\star$, and derive bounds on the
empirical gradients and the conditional moments of the
mini-batch gradients.

Let $\mathcal D_n=\{Z_{ij}:1\le i\le M,\ 1\le j\le n_i\}$
and $\mathcal F_{D_n}:=\sigma(\mathcal D_n)$.
Conditional on $\mathcal F_{D_n}$, the local datasets are fixed,
and the remaining randomness comes from the client visitation
process, mini-batch sampling, and any Gaussian perturbations.
Define the empirical client objectives and their weighted
average by
$f_{i,\mathcal D}(\btheta) :=\frac1{n_i}\sum_{j=1}^{n_i}\ell(\btheta,i,Z_{ij})$ and $f_{\mathcal D}(\btheta) :=\sum_{i=1}^M\pi_i f_{i,\mathcal D}(\btheta)$.

Let $\btheta^\star_{\mathcal D}$ denote the unique solution of $g_{\mathcal D}(\btheta)=0$ in a fixed, sufficiently small ball centered at $\btheta^\star$. Lemma~\ref{lem:sample_level_empirical_regularity} establishes that a unique solution exists in this ball with probability tending to one.
\begin{center}
\begingroup
\setlength{\tabcolsep}{4pt}
\renewcommand{\arraystretch}{1.15}
\begin{tabular}{@{}lll@{}}
\toprule
Setting & Gradient & Hessian \\
\midrule
Population, client $i$
& $g_i(\btheta):=\nabla f_i(\btheta)=\E\nabla_{\btheta}\ell(\btheta,i,Z_i)$
& $G_i(\btheta):=\E\nabla_{\btheta}^2\ell(\btheta,i,Z_i)$ \\
Population, aggregate
& $g(\btheta):=\sum_i\pi_i g_i(\btheta)=\nabla f(\btheta)$
& $G(\btheta):=\sum_i\pi_iG_i(\btheta)$ \\
Empirical, client $i$
& $g_{i,\mathcal D}(\btheta):=\frac1{n_i}\sum_j\nabla_{\btheta}\ell(\btheta,i,Z_{ij})$
& $G_{i,\mathcal D}(\btheta):=\frac1{n_i}\sum_j\nabla_{\btheta}^2\ell(\btheta,i,Z_{ij})$ \\
Empirical, aggregate
& $g_{\mathcal D}(\btheta):=\sum_i\pi_i g_{i,\mathcal D}(\btheta)=\nabla f_{\mathcal D}(\btheta)$
& $G_{\mathcal D}(\btheta):=\sum_i\pi_iG_{i,\mathcal D}(\btheta)$ \\
\bottomrule
\end{tabular}
\endgroup
\end{center}
Write $m_{i,\mathcal D}(\btheta):=g_{i,\mathcal D}(\btheta)-g_i(\btheta)$ for the unmodified empirical gradient error. The client's second moments and root quantities are defined in the following table.
\begin{center}
\begingroup
\setlength{\tabcolsep}{4pt}
\renewcommand{\arraystretch}{1.15}
\begin{tabular}{@{}ll@{}}
\toprule
Setting & Definitions \\
\midrule
Population
& $Q_i(\btheta):=\E[\nabla_{\btheta}\ell(\btheta,i,Z_i) \nabla_{\btheta}\ell(\btheta,i,Z_i)^\top]$ \\
& $\bu_i:=g_i(\btheta^\star)$ and $\bSigma_i:=Q_i(\btheta^\star)-\bu_i\bu_i^\top$ \\
Empirical
& $Q_{i,\mathcal D}(\btheta):=\frac1{n_i}\sum_j \nabla_{\btheta}\ell(\btheta,i,Z_{ij}) \nabla_{\btheta}\ell(\btheta,i,Z_{ij})^\top$ \\
& $\bu_{i,\mathcal D}:=g_{i,\mathcal D}(\btheta^\star_{\mathcal D})$ and $\bSigma_{i,\mathcal D}:=Q_{i,\mathcal D}(\btheta^\star_{\mathcal D}) -\bu_{i,\mathcal D}\bu_{i,\mathcal D}^\top$ \\
\bottomrule
\end{tabular}
\endgroup
\end{center}
Write $\bG:=G(\btheta^\star)$ and $\bG_{\mathcal D}:=G_{\mathcal D}(\btheta^\star_{\mathcal D})$. The population root satisfies $g(\btheta^\star)=0$. Throughout, identities including the empirical root are understood on the event $E_n$ in Lemma~\ref{lem:sample_level_empirical_regularity}, on which $g_{\mathcal D}(\btheta^\star_{\mathcal D})=0$ and $\bG_{\mathcal D}$ is invertible. We extend $\bG_{\mathcal D}^{-1}$ by zero on $E_n^c$. The symbols $\Pr_{\mathcal D}$ and $\E_{\mathcal D}$ denote probability and expectation conditional on the local datasets.

\begin{lemma}[Empirical gradient increments]
\label{lem:empirical_gradient_increments}
On a fixed ball $\mathcal B_0=\overline B(\btheta^\star,r_0)\subset\Theta_0$,
put $\nu_n=\sqrt{\log(n)/n}$, $n\ge3$. Under
Assumption~\ref{ass:sample_level_regularity} and $n_i/n\to q_i>0$,
with probability tending to one, simultaneously for all clients and
$\btheta\in\mathcal B_0$, we have
\begin{equation}
\label{eq:empirical_gradient_increment_bound}
\bigl\|\bigl(g_{i,\mathcal D}(\btheta)-g_i(\btheta)\bigr) -\bigl(g_{i,\mathcal D}(\btheta^\star)-g_i(\btheta^\star)\bigr)\bigr\| \le C\{\nu_n\|\btheta-\btheta^\star\|+n^{-2}\}.
\end{equation}
\end{lemma}

\begin{proof}
Fix $i$. Let $\varsigma_1,\ldots,\varsigma_{n_i}$ be independent signs,
independent of the data, with
$\Pr(\varsigma_j=1)=\Pr(\varsigma_j=-1)=1/2$.
Write $\E_{\varsigma}$ for expectation over these signs with the data fixed.

First, for $0<r\le r_0$, symmetrization gives
$
    \E\sup_{\|\btheta-\btheta^\star\|\le r} \bigl\|\bigl(g_{i,\mathcal D}(\btheta)-g_i(\btheta)\bigr) -\bigl(g_{i,\mathcal D}(\btheta^\star)-g_i(\btheta^\star)\bigr)\bigr\|^4\le C\E\E_{\varsigma} \sup_{\|\btheta-\btheta^\star\|\le r} \left\|\frac1{n_i}\sum_{j=1}^{n_i}\varsigma_j \left[\nabla_{\btheta}\ell(\btheta,i,Z_{ij}) -\nabla_{\btheta}\ell(\btheta^\star,i,Z_{ij})\right]\right\|^4.
$
For every coordinate $s$ and $\lambda\in\mathbb R$, the envelope and
$\cosh(u)\le\exp(u^2/2)$ imply
$
\E_{\varsigma}\exp\!\left[ \frac{\lambda}{n_i}\sum_{j=1}^{n_i}\varsigma_j \{\partial_{\theta_s}\ell(\btheta,i,Z_{ij}) -\partial_{\theta_s}\ell(\bvartheta,i,Z_{ij})\}\right]\le\exp\!\left[ \frac{\lambda^2\|\btheta-\bvartheta\|^2}{2n_i^2} \sum_{j=1}^{n_i}L_i(Z_{ij})^2\right].
$

Next, use successive nets of mesh $r2^{-k}$ on the ball, starting at
$\btheta^\star$, with at most $C2^{kd}$ points at level $k$.
Connect each point to a nearest point in the preceding net.
Each link has length at most $Cr2^{-k}$.
A union bound over the links and integration of the sub-Gaussian tail
against $4u^3du$ bound the conditional $L^4$ norm of their maximum
coordinate increment by
$\frac{Cr2^{-k}\sqrt{1+kd}}{n_i} \left(\sum_{j=1}^{n_i}L_i(Z_{ij})^2\right)^{1/2}$.

The random sum vanishes at $\btheta^\star$. Telescoping along these links,
Minkowski's inequality, and $\sum_{k\ge0}2^{-k}\sqrt{1+kd}<\infty$ then give
$$
\E_{\varsigma}\sup_{\|\btheta-\btheta^\star\|\le r} \left\|\frac1{n_i}\sum_{j=1}^{n_i}\varsigma_j \left[\nabla_{\btheta}\ell(\btheta,i,Z_{ij}) -\nabla_{\btheta}\ell(\btheta^\star,i,Z_{ij})\right]\right\|^4 \le\frac{Cr^4}{n_i^4} \left(\sum_{j=1}^{n_i}L_i(Z_{ij})^2\right)^2.
$$
Here fixed $d$ allows coordinatewise bounds to control the vector norm;
sample Lipschitz continuity extends the net bounds to the whole ball.

Since
$\E\left(\sum_{j=1}^{n_i}L_i(Z_{ij})^2\right)^2 \le n_i\sum_{j=1}^{n_i}\E L_i(Z_{ij})^4\le Cn_i^2$,
symmetrization yields
\begin{equation}
\label{eq:empirical_increment_fourth_moment}
\E\sup_{\|\btheta-\btheta^\star\|\le r} \bigl\|\bigl(g_{i,\mathcal D}(\btheta)-g_i(\btheta)\bigr) -\bigl(g_{i,\mathcal D}(\btheta^\star)-g_i(\btheta^\star)\bigr) \bigr\|^4\le Cr^4/n_i^2.
\end{equation}

Next, apply Markov's inequality at radii $r_02^{-k}$ down to a radius at most
$n^{-2}$. Since $n_i\asymp n$, the failure probability at each radius
for  $C\nu_n r_02^{-k}$ is at most
$C/(n_i^2\nu_n^4)=O((\log n)^{-2})$.
There are $O(\log n)$ radii, so their total failure probability is
$O((\log n)^{-1})$. For intermediate radii use the next larger ball,
whose radius is at most twice the distance to $\btheta^\star$.

Finally, by the law of large numbers,
$\Pr\!\left\{\max_i\frac1{n_i}\sum_jL_i(Z_{ij})\le L_H+1\right\}\to1$.
On this event the Lipschitz bound controls the increment error by
$(2L_H+1)n^{-2}$ whenever $\|\btheta-\btheta^\star\|\le n^{-2}$.
Fixed $M$ completes the simultaneous bound.
\end{proof}

\begin{lemma}[Empirical consequences of sample-level regularity]
\label{lem:sample_level_empirical_regularity}
Suppose Assumption~\ref{ass:sample_level_regularity} and the sampling
condition in Section~\ref{subsec:sampling_regimes} hold.
Put $\nu_n=\sqrt{\log(n)/n}$ for $n\ge3$.
There exist fixed $r,C>0$ and events $E_n$ with $\Pr(E_n)\to1$
on which the following statements hold.
\begin{enumerate}[label=(\roman*),leftmargin=*,nosep,topsep=2pt]
\item The empirical score has a unique zero
$\btheta^\star_{\mathcal D}$ in $B(\btheta^\star,r)$.
Writing $\mathbf{h}_n:=\btheta^\star_{\mathcal D}-\btheta^\star$,
we have $\|\mathbf{h}_n\|\le\nu_n$ and
$\bG_{\mathcal D}\succeq(\mu/2)\bI_d$.

\item The empirical moments satisfy
\begin{equation}
\label{eq:empirical_root_moment_bound}
 \max_i\frac1{n_i}\sum_j
 \{\|\nabla_{\btheta}\ell(\btheta^\star,i,Z_{ij})\|^{\alpha_0}
 +L_i(Z_{ij})^{\alpha_0}\}\le C.
\end{equation}

\item For $1\le q\le4$ and $\bx\in\mathbb R^d$,
\begin{equation}
\label{eq:uniform_empirical_inputs}
 \sup_{\mathcal D\in E_n}\max_i
 \E_{\mathcal D}\{\|H(\btheta^\star_{\mathcal D}+\bx,i,B)\|^q
 \mid S_t=i\}\le C_q(1+\|\bx\|^q).
\end{equation}

\item For $\bx\in\mathbb R^d$,
\begin{equation}
\label{eq:empirical_population_drift_bound}
 \|g_{\mathcal D}(\btheta^\star_{\mathcal D}+\bx)-\bG\bx\|
 \le C\{\|\bx\|^2+\nu_n\|\bx\|+\nu_n^2\}.
\end{equation}
\end{enumerate}
\end{lemma}
\begin{proof}
By Assumption~\ref{ass:sample_level_regularity}.2,
$\|\nabla_{\btheta}^2\ell(\btheta,i,z)\|_{\rm op}\le L_i(z)$.
The integrable envelopes justify differentiation under expectation, and
Assumption~\ref{ass:sample_level_regularity}.1 gives
$G_i(\btheta)\succeq\mu\bI_d$ and $\bG\succeq\mu\bI_d$.
Choose $r>0$ with $\overline B(\btheta^\star,3r)\subset\Theta_0$.
By Lemma~\ref{lem:uniform_empirical_moment_llns}, with probability
tending to one, we have
$\min_{1\le i\le M} \inf_{\btheta\in\overline B(\btheta^\star,3r)} \lambda_{\min}\{G_{i,\mathcal D}(\btheta)\} \ge\frac{\mu}{2}$.
Independence and $g(\btheta^\star)=0$ imply
$\E\|g_{\mathcal D}(\btheta^\star)\|^2 =\sum_i\frac{\pi_i^2}{n_i}\operatorname{tr}(\bSigma_i) \le C/n$.
Thus $\|g_{\mathcal D}(\btheta^\star)\|=O_p(n^{-1/2})$.
Since $\sqrt n\,\nu_n=\sqrt{\log n}$ tends to infinity, with probability
tending to one,
$\|g_{\mathcal D}(\btheta^\star)\| <\min\{\mu r/4,\mu\nu_n/2\}$.

For each $i$, the law of large numbers gives
$
\frac1{n_i}\sum_j \{\|\nabla_{\btheta}\ell(\btheta^\star,i,Z_{ij})\|^{\alpha_0} +L_i(Z_{ij})^{\alpha_0}\}\stackrel{p}{\to} \E\{\|\nabla_{\btheta}\ell(\btheta^\star,i,Z_i)\|^{\alpha_0} +L_i(Z_i)^{\alpha_0}\}<\infty.
$
Since $M$ is fixed, there exists a constant $C>0$
such that \eqref{eq:empirical_root_moment_bound}
holds with probability tending to one.

Let $E_n$ be the event on which the above Hessian and score bounds,
\eqref{eq:empirical_root_moment_bound}, and
\eqref{eq:empirical_gradient_increment_bound} on
$\overline B(\btheta^\star,2r)$ all hold.
By the preceding bounds and Lemma~\ref{lem:empirical_gradient_increments},
$\Pr(E_n)$ tends to one. We work on $E_n$ below.

To prove (i), note that
$G_{\mathcal D}(\btheta)=\sum_i\pi_iG_{i,\mathcal D}(\btheta) \succeq(\mu/2)\bI_d$ on $\overline B(\btheta^\star,3r)$.
For every $\bx$ with $\|\bx\|=r$, we have
$
\langle\bx,g_{\mathcal D}(\btheta^\star+\bx)\rangle =\langle\bx,g_{\mathcal D}(\btheta^\star)\rangle +\int_0^1\bx^\top G_{\mathcal D}(\btheta^\star+s\bx)\bx\,ds\ge\frac{\mu}{2}r^2-r\|g_{\mathcal D}(\btheta^\star)\|>0.
$
Thus moving toward $\btheta^\star$ from any boundary point
decreases $f_{\mathcal D}$ for a sufficiently small step.
The minimum on $\overline B(\btheta^\star,r)$ is therefore attained
in the interior. By convexity, the minimizer
$\btheta^\star_{\mathcal D}$ is the unique zero of $g_{\mathcal D}$
in $B(\btheta^\star,r)$.

Recall that $\mathbf{h}_n=\btheta^\star_{\mathcal D}
-\btheta^\star$.
Since $g_{\mathcal D}(\btheta^\star_{\mathcal D})=0$,
we have
$\frac{\mu}{2}\|\mathbf{h}_n\|^2 \le\int_0^1\mathbf{h}_n^\top G_{\mathcal D}(\btheta^\star+s\mathbf{h}_n)\mathbf{h}_n\,ds=-\langle\mathbf{h}_n,g_{\mathcal D}(\btheta^\star)\rangle \le\|\mathbf{h}_n\|\,\|g_{\mathcal D}(\btheta^\star)\|$.
Hence $\|\mathbf{h}_n\|\le(2/\mu)\|g_{\mathcal D}(\btheta^\star)\| \le\nu_n$ on $E_n$. Also,
$\bG_{\mathcal D}=G_{\mathcal D}(\btheta^\star_{\mathcal D}) \succeq(\mu/2)\bI_d$.
Since $\Pr(E_n)$ tends to one and $\|g_{\mathcal D}(\btheta^\star)\|=O_p(n^{-1/2})$,
we get
\begin{equation}
\label{eq:empirical_root_rate}
\|\mathbf{h}_n\|=O_p(n^{-1/2})\quad\text{and}\quad \Pr(\|\mathbf{h}_n\|>\nu_n)\le\Pr(E_n^c)\to0.
\end{equation}
Part (ii) holds by the definition of $E_n$.

For (iii), Assumption~\ref{ass:sample_level_regularity} gives
$\|\nabla_{\btheta}\ell(\btheta^\star_{\mathcal D}+\bx,i,z)\| \le\|\nabla_{\btheta}\ell(\btheta^\star,i,z)\| +L_i(z)(\nu_n+\|\bx\|)$.
Since $1\le q\le4\le\alpha_0$ and $\nu_n\le1$, Jensen's inequality,
uniform batch sampling, and \eqref{eq:empirical_root_moment_bound} give
$
\E_{\mathcal D}\{\|H(\btheta^\star_{\mathcal D}+\bx,i,B)\|^q \mid S_t=i\} \le\frac1{n_i}\sum_j \|\nabla_{\btheta}\ell(\btheta^\star_{\mathcal D}+\bx,i,Z_{ij})\|^q\le C_q(1+\|\bx\|^q).
$
The bound is uniform over $i$ and $\mathcal D\in E_n$,
which proves \eqref{eq:uniform_empirical_inputs}.

For (iv), first suppose $\|\bx\|\le r$.
Both $\btheta^\star_{\mathcal D}$ and $\btheta^\star_{\mathcal D}+\bx$
lie in $\overline B(\btheta^\star,2r)$.
Since $g_{\mathcal D}(\btheta^\star_{\mathcal D})=0$, we have
$
g_{\mathcal D}(\btheta^\star_{\mathcal D}+\bx)-\bG\bx =g(\btheta^\star_{\mathcal D}+\bx)-g(\btheta^\star_{\mathcal D})-\bG\bx +(g_{\mathcal D}-g)(\btheta^\star_{\mathcal D}+\bx) -(g_{\mathcal D}-g)(\btheta^\star_{\mathcal D}).
$
By Assumption~\ref{ass:sample_level_regularity}.4,
$$
\begin{aligned}
    &\|g(\btheta^\star_{\mathcal D}+\bx)-g(\btheta^\star_{\mathcal D})-\bG\bx\|=\left\|\int_0^1 [G(\btheta^\star+\mathbf{h}_n+s\bx)-\bG]\bx\,ds\right\|\\
    &\quad\le L_J\|\mathbf{h}_n\|\,\|\bx\|+\tfrac12 L_J\|\bx\|^2 \le L_J\nu_n\|\bx\|+\tfrac12 L_J\|\bx\|^2.
\end{aligned}
$$
For the last two terms in the decomposition, subtract
$(g_{\mathcal D}-g)(\btheta^\star)$ from both terms.
Applying \eqref{eq:empirical_gradient_increment_bound} at the two
points and summing with weights $\pi_i$ gives
$
\|(g_{\mathcal D}-g)(\btheta^\star_{\mathcal D}+\bx) -(g_{\mathcal D}-g)(\btheta^\star_{\mathcal D})\|\le C\{\nu_n\|\mathbf{h}_n+\bx\| +\nu_n\|\mathbf{h}_n\|+n^{-2}\} \le C\{\nu_n\|\bx\|+\nu_n^2\}.
$
These two bounds prove \eqref{eq:empirical_population_drift_bound}
for $\|\bx\|\le r$.

For $\|\bx\|>r$, Assumption~\ref{ass:sample_level_regularity}.2
and \eqref{eq:empirical_root_moment_bound} give, for all
$\btheta,\bvartheta\in\mathbb R^d$,
$\|g_{i,\mathcal D}(\btheta)-g_{i,\mathcal D}(\bvartheta)\| \le\left(\frac1{n_i}\sum_j L_i(Z_{ij})\right) \|\btheta-\bvartheta\|\le C\|\btheta-\bvartheta\|$.
The same bound holds for $g_{\mathcal D}$. Thus
$
\|g_{\mathcal D}(\btheta^\star_{\mathcal D}+\bx)-\bG\bx\| \le\|g_{\mathcal D}(\btheta^\star_{\mathcal D}+\bx) -g_{\mathcal D}(\btheta^\star_{\mathcal D})\|+\|\bG\bx\|\le(C+L_H)\|\bx\| \le\frac{C+L_H}{r}\|\bx\|^2.
$
Enlarging $C$ if necessary proves \eqref{eq:empirical_population_drift_bound}.
\end{proof}

\subsection{Empirical-to-population expansion}
\label{app:proof_empirical_to_population}

With finite local datasets, inference on $\btheta^\star$
requires accounting for the difference between the empirical
minimizer $\btheta^\star_{\mathcal D}$ and the population
minimizer $\btheta^\star$. We first give uniform laws
of large numbers for the gradients, Hessians, and gradient
outer products. We then derive the limiting distribution of
$\sqrt n(\btheta^\star_{\mathcal D}-\btheta^\star)$ and show
that the empirical Hessian and covariance matrices converge
to their population counterparts. These results are used
to derive the conditional central limit theorem and the
consistency of the online plug-in estimator.

\begin{lemma}[Uniform empirical score, Hessian, and second-moment laws]
\label{lem:uniform_empirical_moment_llns}
Suppose Assumption~\ref{ass:sample_level_regularity} holds. Let
$\mathcal B\subset\mathbb R^d$ be a compact ball containing $\btheta^\star$.
Then, simultaneously for all $i\in\cV$, we have
\begin{equation}
\label{eq:uniform_hessian_lln}
\sup_{\btheta\in\mathcal B}\bigl\{ \|g_{i,\mathcal D}(\btheta)-g_i(\btheta)\| +\|G_{i,\mathcal D}(\btheta)-G_i(\btheta)\|_{\rm op} +\|Q_{i,\mathcal D}(\btheta)-Q_i(\btheta)\|_{\rm op}\bigr\}\stackrel{p}{\to}0.
\end{equation}
\end{lemma}

\begin{proof}
Choose $r_0$ with $\mathcal B\subset\overline B(\btheta^\star,r_0)$.
For the sample gradients defining $g_i$ and $g_{i,\mathcal D}$, by Assumption~\ref{ass:sample_level_regularity}.2,
we have
$$
\begin{aligned}
    &\sup_{\btheta\in\mathcal B} \|\nabla_{\btheta}\ell(\btheta,i,z)\| \le\|\nabla_{\btheta}\ell(\btheta^\star,i,z)\| +r_0L_i(z)\quad\text{and}\\
    &\|\nabla_{\btheta}\ell(\btheta,i,z) -\nabla_{\btheta}\ell(\bvartheta,i,z)\| \le L_i(z)\|\btheta-\bvartheta\|.
\end{aligned}
$$
For the outer products defining $Q_i$ and
$Q_{i,\mathcal D}$, the above bounds and
$\|aa^\top-bb^\top\|_{\rm op} \le(\|a\|+\|b\|)\|a-b\|$ give
$$
\begin{aligned}
    &\sup_{\btheta\in\mathcal B} \|\nabla_{\btheta}\ell(\btheta,i,z) \nabla_{\btheta}\ell(\btheta,i,z)^\top\|_{\rm op} \le \{\|\nabla_{\btheta}\ell(\btheta^\star,i,z)\| +r_0L_i(z)\}^2\quad\text{and}\\
    &\Bigl\| \nabla_{\btheta}\ell(\btheta,i,z) \nabla_{\btheta}\ell(\btheta,i,z)^\top -\nabla_{\btheta}\ell(\bvartheta,i,z) \nabla_{\btheta}\ell(\bvartheta,i,z)^\top \Bigr\|_{\rm op}\\
    &\quad\le 2L_i(z) \{\|\nabla_{\btheta}\ell(\btheta^\star,i,z)\| +r_0L_i(z)\} \|\btheta-\bvartheta\|, \qquad \btheta,\bvartheta\in\mathcal B.
\end{aligned}
$$
Since $\alpha_0\ge4$, Assumption~\ref{ass:sample_level_regularity}.2--3
and the Cauchy--Schwarz inequality imply that
all the above envelopes and Lipschitz factors are integrable.
The pointwise law of large numbers on a finite net, together with the
bounds between net points, gives the uniform limits for
$g_{i,\mathcal D}$ and $Q_{i,\mathcal D}$.

For the Hessian, define, for $s>0$,
$\omega_i(z,s)= \sup_{\substack{\btheta,\bvartheta\in\mathcal B\\ \|\btheta-\bvartheta\|\le s}} \|\nabla_{\btheta}^2\ell(\btheta,i,z) -\nabla_{\btheta}^2\ell(\bvartheta,i,z)\|_F$.
A countable dense subset makes $\omega_i$ measurable.
Since $\btheta\mapsto\nabla_{\btheta}^2\ell(\btheta,i,z)$ is continuous,
it is uniformly continuous on the compact ball $\mathcal B$. Thus,
for $P_i$-almost every $z$,
$\lim_{s\downarrow0}\omega_i(z,s)=0$ and $0\le\omega_i(z,s)\le2\sqrt d\,L_i(z)$.
By dominated convergence, $\E\omega_i(Z_i,s)$ tends to zero as $s\downarrow0$.
For a finite $s$-net $\{\bvartheta_1,\ldots,\bvartheta_N\}$ of $\mathcal B$, we have
$
\sup_{\btheta\in\mathcal B} \|G_{i,\mathcal D}(\btheta)-G_i(\btheta)\|_{\rm op} \le\max_{1\le k\le N} \|G_{i,\mathcal D}(\bvartheta_k)-G_i(\bvartheta_k)\|_{\rm op} +\frac1{n_i}\sum_j\omega_i(Z_{ij},s)+\E\omega_i(Z_i,s).
$
For fixed $s$, the first term tends to zero in probability and the
empirical average tends to $\E\omega_i(Z_i,s)$.
Letting $n\to\infty$ and then $s\downarrow0$ proves
\eqref{eq:uniform_hessian_lln}. Fixed $M$ gives all limits simultaneously.
\end{proof}

For the next conditional convergence results,
by \eqref{eq:uniform_hessian_lln} in
Lemma~\ref{lem:uniform_empirical_moment_llns},
we may further restrict $E_n$ to a subset,
still denoted by $E_n$, such that
$\Pr(E_n)$ tends to one and
$\sup_{\mathcal D\in E_n} \sup_{\btheta\in\mathcal B} \|G_{\mathcal D}(\btheta)-G(\btheta)\|_{\rm op} \to0$.

\begin{lemma}[Empirical-to-population expansion]
\label{lem:empirical_to_population}
Suppose Assumption~\ref{ass:sample_level_regularity} and the
sampling condition in Section~\ref{subsec:sampling_regimes} hold.
Then
$$
\sqrt n(\btheta^\star_{\mathcal D}-\btheta^\star)\stackrel{d}{\to} N(0,\bOmega_{\rm sam})\quad\text{and}\quad \bOmega_{\rm sam}=\bG^{-1}\left[\sum_{i=1}^M\frac{\pi_i^2}{q_i}\bSigma_i\right]\bG^{-\top}.
$$
\end{lemma}

\begin{proof}
Set $\bxi_{ij}=\nabla_{\btheta}\ell(\btheta^\star,i,Z_{ij})-g_i(\btheta^\star)$.
The independent client CLTs and $n_i/n\to q_i>0$ give
\begin{equation}
\label{eq:empirical_score_clt}
\sqrt n\,g_{\mathcal D}(\btheta^\star) =\sum_i\pi_i\sqrt{n/n_i}\,n_i^{-1/2}\sum_j\bxi_{ij} \stackrel{d}{\to} N\left(0,\sum_i\frac{\pi_i^2}{q_i}\bSigma_i\right).
\end{equation}
Set $\mathbf{h}_n=\btheta^\star_{\mathcal D}-\btheta^\star$ and, on $E_n$, let
$\bJ_n:=\int_0^1G_{\mathcal D}(\btheta^\star+s\mathbf{h}_n)\,ds$.
Then $0=g_{\mathcal D}(\btheta^\star)+\bJ_n\mathbf{h}_n$.
By \eqref{eq:empirical_root_rate}, $\mathbf{h}_n=O_p(n^{-1/2})$.
Weighting \eqref{eq:uniform_hessian_lln} by $\pi_i$ and using
Assumption~\ref{ass:sample_level_regularity}.4 gives
$\|\bJ_n-\bG\|_{\rm op} \le\sup_{\btheta\in\mathcal B} \|G_{\mathcal D}(\btheta)-G(\btheta)\|_{\rm op} +L_J\|\mathbf{h}_n\|\stackrel{p}{\to}0$.
Since $\bG\succeq\mu \bI_d$ and $\Pr(E_n)$ tends to one,
$\sqrt n\,\mathbf{h}_n=-\bJ_n^{-1}\sqrt n\,g_{\mathcal D}(\btheta^\star)$ on
$E_n$. The preceding independent client CLTs and Slutsky's theorem prove the lemma.
\end{proof}

\begin{lemma}[Continuity of empirical Hessian and root covariances]
\label{lem:empirical_curvature_covariance_continuity}
Under the conditions of Lemma~\ref{lem:empirical_to_population}, for each
$i\in\cV$,
$\bG_{\mathcal D}\stackrel{p}{\to}\bG$, $\bG_{\mathcal D}^{-1}\stackrel{p}{\to}\bG^{-1}$,
$\bu_{i,\mathcal D}\stackrel{p}{\to}\bu_i$, and $\bSigma_{i,\mathcal D}\stackrel{p}{\to}\bSigma_i$.
\end{lemma}

\begin{proof}
By
Lemma~\ref{lem:empirical_to_population},
$\btheta^\star_{\mathcal D}\stackrel{p}{\to}\btheta^\star$.  Considering the three
uniform laws in Lemma~\ref{lem:uniform_empirical_moment_llns} at this random
point, and using Assumptions~\ref{ass:sample_level_regularity}.2 and~\ref{ass:sample_level_regularity}.4
and the root moments in Lemma~\ref{lem:sample_level_empirical_regularity},
gives
$\bG_{\mathcal D}\stackrel{p}{\to}\bG$, $\bu_{i,\mathcal D}\stackrel{p}{\to}\bu_i$, and $\bSigma_{i,\mathcal D}\stackrel{p}{\to}\bSigma_i$.
Since $\bG\succ0$, Weyl's inequality and the inverse identity imply
$\bG_{\mathcal D}^{-1}\stackrel{p}{\to}\bG^{-1}$.
\end{proof}

Assumption~\ref{ass:sample_level_regularity}.1 ensures that
each population objective $f_i$ is globally strongly convex.
For the empirical objective $f_{i,\mathcal D}$, however,
Lemma~\ref{lem:sample_level_empirical_regularity} only guarantees
strong convexity in a neighborhood of $\btheta^\star$ with
probability tending to one. Since the SGD iterates may leave
this neighborhood, we modify the loss outside a sufficiently
large ball around $\btheta^\star$ so that the resulting empirical
objectives are globally strongly convex. This allows us to
obtain moment bounds and asymptotic normality for the modified
iterates. The original and modified iterates coincide until they
leave the ball, and we later control the probability of this
event as the radius increases.

\begin{lemma}[Modification of the empirical loss outside a ball]
\label{lem:empirical_ball_modification}
Under the conditions of Lemma~\ref{lem:sample_level_empirical_regularity},
let $r$ and $E_n$ be as in that lemma.
Fix $R\ge R_0$, where $R_0\ge1$ is sufficiently large that
$\btheta_0$ and $\overline B(\btheta^\star,3r)$ lie in
$B(\btheta^\star,R_0/4)$.
Let $0\le\psi_R\le1$ be a smooth function equal to one
on $\overline B(\btheta^\star,R)$ and zero outside
$B(\btheta^\star,2R)$, with $\|\nabla\psi_R\|\le C/R$
and $\|\nabla^2\psi_R\|_{\rm op}\le C/R^2$.
For each $i\in\cV$, define
$$
\begin{aligned}
    &D_i(\btheta) :=f_{i,\mathcal D}(\btheta)-f_i(\btheta) -f_{i,\mathcal D}(\btheta^\star)+f_i(\btheta^\star)\quad\text{and}\\
    &\ell^{(R)}(\btheta,i,z) :=\ell(\btheta,i,z)-(1-\psi_R(\btheta))D_i(\btheta).
\end{aligned}
$$
Write $f_{i,\mathcal D}^{(R)}=n_i^{-1}\sum_j \ell^{(R)}(\cdot,i,Z_{ij})$,
$g_{i,\mathcal D}^{(R)}=\nabla f_{i,\mathcal D}^{(R)}$,
and $g_{\mathcal D}^{(R)}=\sum_i\pi_i g_{i,\mathcal D}^{(R)}$.

Then, for each fixed $R\ge R_0$, there exist events
$E_n^{(R)}\subseteq E_n$ with $\Pr(E_n^{(R)})$ tending to one. On these events, the following statements hold for all $i\in\cV$.
\begin{enumerate}[label=(\roman*),leftmargin=*,nosep,topsep=2pt]
\item The empirical objective $f_{i,\mathcal D}^{(R)}$ is
$(\mu/2)$-strongly convex on $\mathbb R^d$.

\item For all $\btheta,\bvartheta\in\mathbb R^d$ and $z\in\mathcal Z$,
$\|\nabla_{\btheta}\ell^{(R)}(\btheta,i,z) -\nabla_{\btheta}\ell^{(R)}(\bvartheta,i,z)\| \le\{L_i(z)+C\}\|\btheta-\bvartheta\|$,
where $\max_i n_i^{-1}\sum_j\{L_i(Z_{ij})+C\}^{\alpha_0}\le C'$
for constants $C,C'$ independent of $n$, $R$, and
$\mathcal D\in E_n^{(R)}$.

\item On $\overline B(\btheta^\star,R)$,
$\ell^{(R)}(\btheta,i,z)$ and its first two derivatives
coincide with those of $\ell(\btheta,i,z)$.
\end{enumerate}
In particular, $g_{\mathcal D}^{(R)}(\btheta^\star_{\mathcal D})=0$
and, for every $\bx\in\mathbb R^d$, we have
$\|g_{\mathcal D}^{(R)}(\btheta^\star_{\mathcal D}+\bx) -\bG\bx\|\le C\{\|\bx\|^2+\nu_n\|\bx\|+\nu_n^2\}$.
\end{lemma}

\begin{proof}
By definition, $\nabla D_i=g_{i,\mathcal D}-g_i$,
$\nabla^2D_i=G_{i,\mathcal D}-G_i$, and
$f_{i,\mathcal D}^{(R)}(\btheta) =f_i(\btheta)+\psi_R(\btheta)D_i(\btheta) +f_{i,\mathcal D}(\btheta^\star)-f_i(\btheta^\star)$.
For (i), let $\mathcal B=\overline B(\btheta^\star,2R)$.
Since $D_i(\btheta^\star)=0$, the mean value theorem gives
$\sup_{\btheta\in\mathcal B}|D_i(\btheta)| \le2R\sup_{\btheta\in\mathcal B} \|g_{i,\mathcal D}(\btheta)-g_i(\btheta)\|$.
Differentiating twice yields
$\nabla^2 f_{i,\mathcal D}^{(R)}-G_i =\psi_R\nabla^2D_i+\nabla\psi_R(\nabla D_i)^\top +\nabla D_i(\nabla\psi_R)^\top+D_i\nabla^2\psi_R$.
Thus, by the bounds on $\nabla\psi_R$ and $\nabla^2\psi_R$
and \eqref{eq:uniform_hessian_lln}, for each fixed $R$,
$
\sup_{\btheta\in\mathcal B} \|\nabla^2 f_{i,\mathcal D}^{(R)}(\btheta)-G_i(\btheta)\|_{\rm op}\le\sup_{\btheta\in\mathcal B} \|G_{i,\mathcal D}(\btheta)-G_i(\btheta)\|_{\rm op} +\frac{C}{R}\sup_{\btheta\in\mathcal B} \|g_{i,\mathcal D}(\btheta)-g_i(\btheta)\|\to_p0.
$
Outside $\mathcal B$, $\psi_R=0$ and hence
$\nabla^2 f_{i,\mathcal D}^{(R)}(\btheta)=G_i(\btheta)$.
Define
$
E_n^{(R)}:=E_n\cap\left\{ \max_i\sup_{\btheta\in\mathcal B} \|\nabla^2 f_{i,\mathcal D}^{(R)}(\btheta) -G_i(\btheta)\|_{\rm op}\le\mu/2\right\}.
$
Since $M$ is fixed, $\Pr(E_n^{(R)})$ tends to one.
On $E_n^{(R)}$, Assumption~\ref{ass:sample_level_regularity}.1
gives $\nabla^2 f_{i,\mathcal D}^{(R)}(\btheta) \succeq G_i(\btheta)-(\mu/2)\bI_d\succeq(\mu/2)\bI_d$
for all $\btheta\in\mathbb R^d$.

For (ii), Assumption~\ref{ass:sample_level_regularity}.2
and \eqref{eq:empirical_root_moment_bound} give
$\|G_{i,\mathcal D}(\btheta)\|_{\rm op} \le n_i^{-1}\sum_jL_i(Z_{ij})\le C$
and $\|G_i(\btheta)\|_{\rm op}\le\E L_i(Z_i)\le L_H$.
On $E_n^{(R)}$, we also have
$\|\nabla^2 f_{i,\mathcal D}^{(R)}(\btheta)\|_{\rm op} \le L_H+\mu/2$.
Since $\ell^{(R)}(\btheta,i,z)-\ell(\btheta,i,z) =f_{i,\mathcal D}^{(R)}(\btheta)-f_{i,\mathcal D}(\btheta)$, we have
$
\|\nabla_{\btheta}^2\ell^{(R)}(\btheta,i,z)\|_{\rm op} \le\|\nabla_{\btheta}^2\ell(\btheta,i,z)\|_{\rm op} +\|\nabla^2 f_{i,\mathcal D}^{(R)}(\btheta)\|_{\rm op} +\|G_{i,\mathcal D}(\btheta)\|_{\rm op} \le L_i(z)+C.
$
The gradient bound in (ii) follows from the mean value theorem,
and \eqref{eq:empirical_root_moment_bound} gives
$$\max_i\frac1{n_i}\sum_j\{L_i(Z_{ij})+C\}^{\alpha_0} \le2^{\alpha_0-1}\left\{ \max_i\frac1{n_i}\sum_jL_i(Z_{ij})^{\alpha_0}+
C^{\alpha_0}\right\}\le C'$$.

Part (iii) follows from $\psi_R=1$ on
$\overline B(\btheta^\star,R)$.
Since $\btheta^\star_{\mathcal D}\in B(\btheta^\star,r)$,
$g_{\mathcal D}^{(R)}(\btheta^\star_{\mathcal D}) =g_{\mathcal D}(\btheta^\star_{\mathcal D})=0$.
The sample gradients and Hessians at $\btheta^\star_{\mathcal D}$
are unchanged, and hence so are the empirical gradient
covariances and Hessians at this point.

For $\|\bx\|\le r$, we have
$\|\btheta^\star_{\mathcal D}+\bx-\btheta^\star\| \le\|\mathbf h_n\|+\|\bx\|\le2r<R$.
Thus $g_{\mathcal D}^{(R)}(\btheta^\star_{\mathcal D}+\bx) =g_{\mathcal D}(\btheta^\star_{\mathcal D}+\bx)$,
and the desired bound follows from
\eqref{eq:empirical_population_drift_bound}.
For $\|\bx\|>r$, (ii) gives
$
    \|g_{\mathcal D}^{(R)}(\btheta^\star_{\mathcal D}+\bx)-\bG\bx\|\le\|g_{\mathcal D}^{(R)}(\btheta^\star_{\mathcal D}+\bx) -g_{\mathcal D}^{(R)}(\btheta^\star_{\mathcal D})\| +\|\bG\bx\|
\le(C+L_H)\|\bx\|\le(C+L_H)r^{-1}\|\bx\|^2.
$

Combining the two cases completes the proof.
\end{proof}

In the following analysis, we fix $R\ge R_0$ and work on
$E_n^{(R)}$ for the empirical iterates. We use the superscript
$(R)$ for quantities computed from $\ell^{(R)}$, with constants
independent of $R$. Since $\ell^{(R)}$ and $\ell$ coincide near
$\btheta^\star_{\mathcal D}$, we keep the original notation
for the empirical minimizer, Hessian, client gradients, and
covariances at this point. We use $\mu/2$ as the strong convexity
parameter and obtain the results for the original iterates
by \eqref{eq:empirical_path_comparison}. For population sampling,
we use $\ell$ throughout.

\subsection{Common analytic tools}

We first give several bounds used in the
analysis of the SGD iterates. We show how convexity
controls the distance between two iterates after a gradient
update and how the resulting bounds extend to multiple updates.
Finally, we derive a second-moment
bound for weighted sums along the random walk, which we use
to study client visitation frequencies and covariance estimation.

Let $f$ be $\mu$-strongly convex with an $L$-Lipschitz gradient.
Since
$\langle\bx-\by,\nabla f(\bx)-\nabla f(\by)\rangle \ge\mu\|\bx-\by\|^2$
and $\|\nabla f(\bx)-\nabla f(\by)\|\le L\|\bx-\by\|$,
for any $\bx,\by\in\mathbb R^d$ and $0<\eta\le\mu/L^2$,
\begin{equation}
\label{eq:monotone_contraction}
\|\bx-\by-\eta\{\nabla f(\bx)-\nabla f(\by)\}\|^2 \le(1-2\mu\eta+L^2\eta^2)\|\bx-\by\|^2 \le(1-\mu\eta)\|\bx-\by\|^2.
\end{equation}

By Assumption~\ref{ass:sample_level_regularity}
and Lemma~\ref{lem:empirical_ball_modification},
this bound applies to $g_i$ with $\mu$ and, on
$E_n^{(R)}$, to $g_{i,\mathcal D}^{(R)}$ with $\mu/2$.
Since $\eta_t$ tends to zero, both $\eta_t$ and $K\eta_t$
satisfy the step size condition for sufficiently large $t$.

\begin{lemma}[Contraction products and convolutions]
\label{lem:contraction_convolution}
Suppose Assumption~\ref{ass:stepsize} holds. Fix $c>0$ and a deterministic
$t_0\ge1$ such that $c\eta_t\le1/2$ for all $t>t_0$.
Write $Q_{a:t}:=\prod_{j=a}^t(1-c\eta_j)$.
For $p=2,3$,
$Q_{t_0+1:t}\le Ce^{-c't^{1-\alpha}}$ and
$\sum_{j=t_0+1}^tQ_{j+1:t}\eta_j^p\le Cc^{-1}\eta_t^{p-1}$.
Consequently, a nonnegative sequence satisfying
$x_t\le(1-c\eta_t)x_{t-1}+B\eta_t^p$, $B\ge0$, gives
$x_t\le Ce^{-c't^{1-\alpha}}x_{t_0}+CBc^{-1}\eta_t^{p-1}$.

\end{lemma}
\begin{proof}
The product bound follows from $1-u\le e^{-u}$. For $j\le t/2$,
$Q_{j+1:t}\le e^{-c' t^{1-\alpha}}$ and
$\sum_j\eta_j^p<\infty$. For $j>t/2$,
$\eta_j\asymp\eta_t$ and
$\sum_{j>t/2}Q_{j+1:t}\eta_j^p \le C\eta_t^p\sum_{r\ge0}e^{-cr\eta_t} \le Cc^{-1}\eta_t^{p-1}$.
Iteration proves the claimed recursion bound.
\end{proof}

\begin{lemma}[Weighted moments of a finite-state chain]
\label{lem:weighted_chain_moment}
Let $Z_t$ be a finite-state Markov chain with kernel $\bP$, invariant law
$\pi$, and
$\kappa=1+\sum_{r\ge1}\sup_i\|P^r(i,\cdot)-\pi\|_{\rm TV}<\infty$.
For a bounded vector-valued function $h$ with $\sum_i\pi_i h(i)=0$,
write $\|h\|_\infty=\max_i\|h(i)\|_2$. Then, for deterministic weights
$w_a,\ldots,w_b$,
$\E\left\|\sum_{t=a}^bw_th(Z_t)\right\|^2 \le C\kappa\|h\|_\infty^2\sum_{t=a}^bw_t^2$,
uniformly over the initial law.
\end{lemma}
\begin{proof}
For $s<t$, $|\E\langle h(Z_s),h(Z_t)\rangle|\le C\|h\|_\infty^2\sup_i\|P^{t-s}(i,\cdot)-\pi\|_{\rm TV}$
by centering and the Markov property.
Expand the squared norm, bound diagonal terms by $\|h\|_\infty^2$,
and use $2|w_sw_t|\le w_s^2+w_t^2$ for the off-diagonal terms.
\end{proof}

\subsection{Shadow recursions}
\label{app:shadow_recursions}

In Algorithm~\ref{alg:rw_dp_sgd}, each active client performs
$K$ successive local updates, with each gradient evaluated
at the parameter obtained from the preceding update.
To simplify the analysis, we introduce a shadow recursion
that computes all $K$ gradients at the parameter received
at the beginning of each communication round. This allows us
to express the $K$ local updates as a single update at each
communication round. The original and shadow recursions use
the same initial parameter, random walk client visits, mini-batches,
and Gaussian perturbations.

For the original algorithm, we write $\btheta_t=\btheta_t^{\rm priv}$
for the iterate under population sampling and
$\btheta_{t,\mathcal D}$ for the iterate under empirical sampling.
For notational simplicity, we omit the dependence of
$\bzeta_{t,k}$ on $n$ and $T$. The Gaussian perturbations
$\bzeta_{t,k}\sim N(0,\bGamma_{n,T})$ are independent, so their
sum within each round satisfies
$\bzeta_t:=\sum_{k=0}^{K-1}\bzeta_{t,k}\sim N(0,K\bGamma_{n,T})$.
Setting $\bGamma_{n,T}=0$ gives the corresponding nonprivate
recursions.

\begin{definition}[Shadow recursions]
\label{def:shadow_recursions}
Under population sampling, let $\bvartheta_0=\btheta_0$ and
\begin{equation}
\label{eq:shadow_recursion}
\bvartheta_t=\bvartheta_{t-1} -\eta_t\left\{\sum_{k=0}^{K-1} H(\bvartheta_{t-1},S_t,B_{t,k})+\bzeta_t\right\}, \quad t\ge1.
\end{equation}
Under empirical sampling, $\bvartheta_{t,\mathcal D}$ follows
\eqref{eq:shadow_recursion} with mini-batches drawn from
the local datasets. The corresponding mean gradients summed
over $K$ local updates are $Kg$ and $Kg_{\mathcal D}$,
respectively.

For fixed $R\ge R_0$, define
$H^{(R)}(\btheta,i,B):=b^{-1}\sum_{z\in B} \nabla_{\btheta}\ell^{(R)}(\btheta,i,z)$,
where $\ell^{(R)}$ is defined in
Lemma~\ref{lem:empirical_ball_modification}.
Replacing $H$ by $H^{(R)}$ in the empirical recursion
gives $\bvartheta_{t,\mathcal D}^{(R)}$.
\end{definition}

Let $\bar\bvartheta_T$, $\bar\bvartheta_{T,\mathcal D}$,
and $\bar\bvartheta_{T,\mathcal D}^{(R)}$ denote the
corresponding PR averages. Define the estimation errors by
$\bfe_t:=\bvartheta_t-\btheta^\star$,
$\bfe_{t,\mathcal D}:=\bvartheta_{t,\mathcal D} -\btheta^\star_{\mathcal D}$,
    and
$\bfe_{t,\mathcal D}^{(R)}:=\bvartheta_{t,\mathcal D}^{(R)} -\btheta^\star_{\mathcal D}$.
Under empirical sampling, we condition on the local datasets.

We next establish moment bounds for the shadow iterates
and derive a linear approximation for their PR averages
(Lemmas~\ref{lem:unified_shadow_moment_rates}
and~\ref{lem:shadow_pr_linearization}).
We then bound the difference between the original and
shadow iterates to obtain the corresponding asymptotic
results for the original algorithm
(Lemma~\ref{lem:unified_original_shadow_coupling}).

\subsection{Poisson representation and shadow moment bounds}
\label{app:proof_shadow_fclt}

The Poisson representation gives moment bounds and averaged linearization
for the shadow recursions
\citepapp{benveniste_2012_adaptive_algorithms_stochastic,borkar_2008_stochastic_approximation_dynamical}.
These results support the following asymptotic-normality and
covariance-estimation proofs.

Recall that the $\bzeta_{t,k}$ are independent Gaussian perturbations,
independent of the route and mini-batches, with
$\bzeta_t=\sum_{k=0}^{K-1}\bzeta_{t,k}$,
$\bzeta_{t,k}\sim N(0,\bGamma_{n,T})$, and $\bzeta_t\sim N(0,K\bGamma_{n,T})$.
For both sampling branches, define the augmented state
$\mathsf Z_t:=(S_t,B_{t,0},\ldots,B_{t,K-1},\bzeta_t)$.
For a generic state
$\mathsf z=(s,B_0,\ldots,B_{K-1},\bzeta)$, with $\bzeta\in\mathbb R^d$, set
$\mathcal H(\btheta,\mathsf z) :=\sum_{k=0}^{K-1}H(\btheta,s,B_k)$ and
$\chi(\btheta,\mathsf z) :=\mathcal H(\btheta,\mathsf z)+\bzeta-Kg(\btheta)$.
Then \eqref{eq:shadow_recursion} is the standard one-step stochastic approximation
\begin{equation}
\label{eq:shadow_augmented_sa}
\bvartheta_t =\bvartheta_{t-1} -\eta_t\{\mathcal H(\bvartheta_{t-1},\mathsf Z_t)+\bzeta_t\} =\bvartheta_{t-1} -\eta_t\{Kg(\bvartheta_{t-1})+\chi(\bvartheta_{t-1},\mathsf Z_t)\}.
\end{equation}
The augmented state collects the route, batch, and Gaussian randomness.
For the unmodified empirical branch, use $g_{\mathcal D}$ and subscript
$\mathcal D$. For the modified branch, use
$\mathcal H^{(R)}=\sum_kH^{(R)}$ and
$\chi_{\mathcal D}^{(R)}=\mathcal H^{(R)}+\bzeta-Kg_{\mathcal D}^{(R)}$.

\begin{lemma}[Augmented Markov representation of the shadow recursion]
\label{lem:shadow_augmented_chain}
Suppose Assumptions~\ref{ass:routing_setup} and
\ref{ass:sample_level_regularity} hold. For the population branch, let
$\mathcal Q_i^{(b)}=P_i^{\otimes b}$ and fix $\bGamma\succeq0$ within a row,
so that $\bzeta_t\sim N(0,K\bGamma)$.
Choose $r>0$ with $\overline B(\btheta^\star,r)\subset\Theta_0$. Then, we have
\begin{enumerate}[label=(\roman*),leftmargin=*,nosep,topsep=2pt]
\item $\mathsf Z_t$ is a time-homogeneous Markov chain with kernel
$P_{\rm aug}\{\mathsf z,\{j\}\times dB'_0\cdots dB'_{K-1}\times d\bzeta'\} =p_{sj}\prod_{k=0}^{K-1}\mathcal Q_j^{(b)}(dB'_k)N(0,K\bGamma)(d\bzeta')$.
\item Its invariant distribution is
$\pi_{\rm aug}=\sum_{i=1}^M\pi_i\delta_i\otimes \{\mathcal Q_i^{(b)}\}^{\otimes K}\otimes N(0,K\bGamma)$.
\item The augmented chain is uniformly geometrically ergodic.
\item Its invariant mean update is $Kg(\btheta)$, with root $\btheta^\star$
and root derivative $K\bG$. For $\btheta\in\overline B(\btheta^\star,r)$,
$\|Kg(\btheta)-K\bG(\btheta-\btheta^\star)\|
\le\frac{KL_J}{2}\|\btheta-\btheta^\star\|^2$.
\end{enumerate}
Conditionally on a realized dataset, (i)--(iii) hold after replacing
$\mathcal Q_i^{(b)}$ by the uniform without-replacement law
$\mathcal Q_{i,\mathcal D}^{(b)}$. Denote the resulting kernel by
$P_{{\rm aug},\mathcal D}$. Its invariant mean update is $Kg_{\mathcal D}(\btheta)$,
with root $\btheta^\star_{\mathcal D}$ and root derivative $K\bG_{\mathcal D}$.
For the modified branch the kernel is unchanged, the mean is
$Kg_{\mathcal D}^{(R)}$, and the root and root derivative are unchanged.
On $E_n^{(R)}$, Lemma~\ref{lem:empirical_ball_modification} gives
$\|Kg_{\mathcal D}^{(R)}(\btheta^\star_{\mathcal D}+\bx)-K\bG\bx\| \le C\{\|\bx\|^2+\nu_n\|\bx\|+\nu_n^2\}$ for every $\bx\in\mathbb R^d$.
\end{lemma}
\begin{proof}
We first consider population sampling with fixed $\bGamma$.

\textit{(i)} Given $S_t=s$, the next active client is
$S_{t+1}=j$ with probability $p_{sj}$. Conditional on
$S_{t+1}=j$, the $K$ mini-batches are drawn independently
from $\mathcal Q_j^{(b)}$, and
$\bzeta_{t+1}\sim N(0,K\bGamma)$ is independent of the
mini-batches and the preceding iterates.
Thus the conditional distribution of $\mathsf Z_{t+1}$
depends on the past only through $S_t$, giving the
transition kernel in (i).

\textit{(ii)} Let
$\mu_j:=\{\mathcal Q_j^{(b)}\}^{\otimes K}\otimes N(0,K\bGamma)$
denote the joint distribution of the $K$ mini-batches and
the Gaussian perturbation conditional on the active client
being $j$. Since $\bpi^\top\bP=\bpi^\top$, for any measurable
set $A$ of mini-batches and Gaussian perturbations,
$(\pi_{\rm aug}P_{\rm aug})(\{j\}\times A) =\sum_{i=1}^M\pi_i p_{ij}\mu_j(A) =\pi_j\mu_j(A) =\pi_{\rm aug}(\{j\}\times A)$.
Hence $\pi_{\rm aug}$ is invariant.

\textit{(iii)} Starting from $\mathsf z$ with active client
$s$, the probability of visiting client $j$ after $n$ steps
is $(\bP^n)_{sj}$. Given this visit, the mini-batches and
Gaussian perturbation have distribution $\mu_j$, independently
of the preceding visits. Thus, for $n\ge1$, we have
$P_{\rm aug}^n(\mathsf z,\cdot) =\sum_{j=1}^M(\bP^n)_{sj}\delta_j\otimes\mu_j$ and $\pi_{\rm aug}=\sum_{j=1}^M\pi_j\delta_j\otimes\mu_j$.
Since both distributions have the same conditional
distribution $\mu_j$ for each client $j$, their total
variation distance is determined by the client probabilities.
In particular,
$\|P_{\rm aug}^n(\mathsf z,\cdot)-\pi_{\rm aug}\|_{\rm TV} =\frac12\sum_{j=1}^M|(\bP^n)_{sj}-\pi_j| =\|\bP^n(s,\cdot)-\bpi\|_{\rm TV}$.
By Assumption~\ref{ass:routing_setup}, the client visitation
process is a finite-state, irreducible, and aperiodic Markov
chain. Hence, for some $C>0$ and $\rho\in(0,1)$,
$\sup_{\mathsf z} \|P_{\rm aug}^n(\mathsf z,\cdot)-\pi_{\rm aug}\|_{\rm TV} =\max_s\|\bP^n(s,\cdot)-\bpi\|_{\rm TV} \le C\rho^n$.

\textit{(iv)} Since $\bzeta\sim N(0,K\bGamma)$, we have
$\E\bzeta=0$. Also, for $B_k\sim\mathcal Q_i^{(b)}$,
$\E H(\btheta,i,B_k) =\frac1b\sum_{j=1}^b \E_{Z_i\sim P_i}\nabla_{\btheta}\ell(\btheta,i,Z_i) =g_i(\btheta)$.
Under $\pi_{\rm aug}$, client $i$ is visited with probability
$\pi_i$. Hence,
$\E_{\pi_{\rm aug}}\{\mathcal H(\btheta,\mathsf Z)+\bzeta\} =\sum_{i=1}^M\pi_i\sum_{k=0}^{K-1}g_i(\btheta) =K\sum_{i=1}^M\pi_i g_i(\btheta)=Kg(\btheta)$.
Since $g(\btheta^\star)=0$ and $G(\btheta^\star)=\bG$,
the root and its derivative are $\btheta^\star$ and
$K\bG$, respectively. For
$\btheta\in\overline B(\btheta^\star,r)$, let
$\bx=\btheta-\btheta^\star$. Then, by
Assumption~\ref{ass:sample_level_regularity}.4,
$$
\|Kg(\btheta)-K\bG\bx\| =K\left\|\int_0^1 \{G(\btheta^\star+s\bx)-\bG\}\bx\,ds\right\|\le KL_J\|\bx\|^2\int_0^1s\,ds =\frac{KL_J}{2}\|\bx\|^2.
$$

Next, conditional on $\mathcal D$, the proofs of (i)--(iii)
remain valid with $\mathcal Q_i^{(b)}$ replaced by
$\mathcal Q_{i,\mathcal D}^{(b)}$.
Since each observation is included in a uniformly sampled
mini-batch with probability $b/n_i$, we have
$\E_{\mathcal D}H(\btheta,i,B_k) =\frac1b\sum_{j=1}^{n_i}\frac{b}{n_i} \nabla_{\btheta}\ell(\btheta,i,Z_{ij}) =g_{i,\mathcal D}(\btheta)$.
Thus the corresponding mean update is $Kg_{\mathcal D}(\btheta)$,
with root $\btheta^\star_{\mathcal D}$ and derivative
$K\bG_{\mathcal D}$ on $E_n$.

For the modified iterates, replacing $H$ by $H^{(R)}$ does not change the distribution
of random walk client visits, mini-batches, or Gaussian perturbations.
Hence the transition kernel remains $P_{{\rm aug},\mathcal D}$,
and the mean update becomes $Kg_{\mathcal D}^{(R)}(\btheta)$.
By Lemma~\ref{lem:empirical_ball_modification}, the root
and its derivative remain unchanged, and on $E_n^{(R)}$,
$\|Kg_{\mathcal D}^{(R)}(\btheta^\star_{\mathcal D}+\bx) -K\bG\bx\| \le C\{\|\bx\|^2+\nu_n\|\bx\|+\nu_n^2\}$ for $\bx\in\mathbb R^d$.
\end{proof}

By Lemma~\ref{lem:shadow_augmented_chain},
$\E_{\pi_{\rm aug}}\chi(\btheta,\mathsf Z)=0$ for any fixed
$\btheta$. However, since successive random walk client visits are dependent,
$\E\{\chi(\btheta,\mathsf Z_t)\mid\mathsf Z_{t-1}\}$
is generally nonzero. To account for this dependence, we use
the Poisson equation to decompose the gradient noise into
a martingale difference and a remainder.

For fixed $\btheta$, define
$(P_{\rm aug}U)(\btheta,\mathsf z) :=\int U(\btheta,\mathsf z')P_{\rm aug}(\mathsf z,d\mathsf z') =\E\{U(\btheta,\mathsf Z_{t+1})\mid\mathsf Z_t=\mathsf z\}$
whenever the integral is finite.
The following lemma shows the existence of a solution
to the Poisson equation and provides the bounds needed to
study the moments of the shadow iterates.

\begin{lemma}[Poisson solution and uniform regularity]
\label{lem:shadow_poisson_regularity}
Suppose Assumptions~\ref{ass:routing_setup} and
\ref{ass:sample_level_regularity} hold, and
$\sup_{n,T}\|\bGamma_{n,T}\|_{\rm op}<\infty$.
For each fixed $(n,T)$, there is a function $U$ such that,
for all $\btheta,\bvartheta\in\mathbb R^d$ and $1\le q\le4$,
the following statements hold.
\begin{enumerate}[label=(\roman*),leftmargin=*,nosep,topsep=2pt]
\item The centered Poisson equation is
\begin{equation}
\label{eq:shadow_poisson_equation}
 U(\btheta,\mathsf z)-(P_{\rm aug}U)(\btheta,\mathsf z)=\chi(\btheta,\mathsf z)
 \quad\text{and}\quad \int U(\btheta,\mathsf z)\,\pi_{\rm aug}(d\mathsf z)=0.
\end{equation}

\item The increments of $U$ satisfy
\begin{equation}
\label{eq:shadow_poisson_increment_bounds}
 \sup_{\mathsf z}\int\|U(\btheta,\mathsf z')-U(\bvartheta,\mathsf z')\|^qP_{\rm aug}(\mathsf z,d\mathsf z')
 \le C_q\|\btheta-\bvartheta\|^q.
\end{equation}

\item The conditional mean satisfies
\begin{equation}
\label{eq:shadow_poisson_mean_lipschitz}
 \sup_{\mathsf z}\|(P_{\rm aug}U)(\btheta,\mathsf z)-(P_{\rm aug}U)(\bvartheta,\mathsf z)\|
 \le C\|\btheta-\bvartheta\|.
\end{equation}

\item The moment bounds are
\begin{equation}
\label{eq:shadow_poisson_moment_growth}
\begin{aligned}
    &\sup_{\mathsf z}\int\|U(\btheta,\mathsf z')\|^qP_{\rm aug}(\mathsf z,d\mathsf z')\le C_q(1+\|\btheta-\btheta^\star\|^q)\quad\text{and}\\
    &\sup_{\mathsf z}\|(P_{\rm aug}U)(\btheta,\mathsf z)\|^q \le C_q(1+\|\btheta-\btheta^\star\|^q).
\end{aligned}
\end{equation}
\end{enumerate}
The unmodified empirical versions use $U_{\mathcal D},\chi_{\mathcal D}$
and root $\btheta^\star_{\mathcal D}$. Replacing $H,g_{i,\mathcal D}$ by
$H^{(R)},g_{i,\mathcal D}^{(R)}$ defines $U_{\mathcal D}^{(R)}$ and
$\chi_{\mathcal D}^{(R)}$.
\end{lemma}
\begin{proof}
We first consider population sampling and write
$M_g(\btheta):=[g_1(\btheta),\ldots,g_M(\btheta)]$.

\textit{(i)} For $r\ge1$, given $\mathsf Z_t=\mathsf z$
with active client $s$, the probability that $S_{t+r}=j$
is $(\bP^r)_{sj}$. Conditional on $S_{t+r}=j$, the expected
sum of the $K$ mini-batch gradients is $Kg_j(\btheta)$
and $\E\bzeta_{t+r}=0$. Hence,
$
    (P_{\rm aug}^r\chi)(\btheta,\mathsf z) =\E\{\chi(\btheta,\mathsf Z_{t+r})\mid\mathsf Z_t=\mathsf z\} =K\sum_{j=1}^M(\bP^r)_{sj}g_j(\btheta)-Kg(\btheta)
    =K\sum_{j=1}^M\{(\bP^r)_{sj}-\pi_j\}g_j(\btheta).
$
By Assumption~\ref{ass:routing_setup}, the series
$\bR_{\rm rw}=\sum_{r=1}^{\infty}(\bP^r-\mathbf1\bpi^\top)$
converges absolutely. Summing over $r$ gives
\begin{equation}
\label{eq:population_explicit_poisson_solution}
U(\btheta,\mathsf z) :=\sum_{r=0}^{\infty}(P_{\rm aug}^r\chi)(\btheta,\mathsf z) =\chi(\btheta,\mathsf z) +KM_g(\btheta)\bR_{\rm rw}^\top\mathbf e_s,
\end{equation}
where $\mathbf e_s$ is the $s$th coordinate vector in
$\mathbb R^M$. Applying $P_{\rm aug}$ to both sides yields
\begin{equation}
\label{eq:shadow_poisson_operator}
(P_{\rm aug}U)(\btheta,\mathsf z) =\sum_{r=1}^{\infty}(P_{\rm aug}^r\chi)(\btheta,\mathsf z) =KM_g(\btheta)\bR_{\rm rw}^\top\mathbf e_s.
\end{equation}
Subtracting \eqref{eq:shadow_poisson_operator} from
\eqref{eq:population_explicit_poisson_solution} gives
$U-P_{\rm aug}U=\chi$.
Moreover, by Lemma~\ref{lem:shadow_augmented_chain},
$\E_{\pi_{\rm aug}}\chi(\btheta,\mathsf Z)=0$.
Since $\bpi^\top\bP^r=\bpi^\top$, we have
$\bpi^\top\bR_{\rm rw}=0$, and hence
$\E_{\pi_{\rm aug}}U(\btheta,\mathsf Z) =KM_g(\btheta)\bR_{\rm rw}^\top\bpi=0$.
This proves \eqref{eq:shadow_poisson_equation}.

\textit{(ii)} By Assumption~\ref{ass:sample_level_regularity}.2,
$\|g_i(\btheta)-g_i(\bvartheta)\| \le L_H\|\btheta-\bvartheta\|$ for all $i$, and the same
bound holds for $g$. Since
$\max_s\sum_j|(\bR_{\rm rw})_{sj}|<\infty$, we have
$\|K\{M_g(\btheta)-M_g(\bvartheta)\} \bR_{\rm rw}^\top\mathbf e_s\| \le KL_H\sum_j|(\bR_{\rm rw})_{sj}| \|\btheta-\bvartheta\| \le C\|\btheta-\bvartheta\|$.
For the mini-batch gradients, Jensen's inequality and
Assumption~\ref{ass:sample_level_regularity}.2 give
$
\sup_{\mathsf z}\int \|\mathcal H(\btheta,\mathsf z')-\mathcal H(\bvartheta,\mathsf z')\|^q P_{\rm aug}(\mathsf z,d\mathsf z')  \le K^q\max_i\E L_i(Z_i)^q \|\btheta-\bvartheta\|^q \le C_q\|\btheta-\bvartheta\|^q.
$
Since the same $\bzeta'$ appears in both terms, we have
$\chi(\btheta,\mathsf z')-\chi(\bvartheta,\mathsf z') =\mathcal H(\btheta,\mathsf z')-\mathcal H(\bvartheta,\mathsf z') -K\{g(\btheta)-g(\bvartheta)\}$.
Substituting these bounds into
\eqref{eq:population_explicit_poisson_solution} gives
$\sup_{\mathsf z}\int \|U(\btheta,\mathsf z')-U(\bvartheta,\mathsf z')\|^q P_{\rm aug}(\mathsf z,d\mathsf z') \le C_q\|\btheta-\bvartheta\|^q$.

\textit{(iii)} Taking $q=1$ in
\eqref{eq:shadow_poisson_increment_bounds} gives
$
    \sup_{\mathsf z} \|(P_{\rm aug}U)(\btheta,\mathsf z) -(P_{\rm aug}U)(\bvartheta,\mathsf z)\|
\le\sup_{\mathsf z}\int \|U(\btheta,\mathsf z')-U(\bvartheta,\mathsf z')\| P_{\rm aug}(\mathsf z,d\mathsf z') \le C\|\btheta-\bvartheta\|.
$

\textit{(iv)} We first bound the $q$th moment of $U$
at $\btheta^\star$. By Assumption~\ref{ass:sample_level_regularity}.3,
Jensen's inequality, and $\bzeta'\sim N(0,K\bGamma)$, we have
$\sup_{\mathsf z}\int \|\mathcal H(\btheta^\star,\mathsf z')\|^q P_{\rm aug}(\mathsf z,d\mathsf z') \le K^q\max_i \E\|\nabla_{\btheta}\ell(\btheta^\star,i,Z_i)\|^q \le C_q$.
Also, $\E\|\bzeta'\|^q\le C_q$ under the assumed uniform
bound on $\|\bGamma_{n,T}\|_{\rm op}$.
Since $g(\btheta^\star)=0$ and
$\max_i\|g_i(\btheta^\star)\|=\max_i\|\bu_i\|<\infty$,
\eqref{eq:population_explicit_poisson_solution} gives
$\sup_{\mathsf z}\int\|U(\btheta^\star,\mathsf z')\|^q P_{\rm aug}(\mathsf z,d\mathsf z')\le C_q$.
For any $\btheta\in\mathbb R^d$, using
$\|a+b\|^q\le2^{q-1}(\|a\|^q+\|b\|^q)$
and \eqref{eq:shadow_poisson_increment_bounds}, we obtain
$
    \sup_{\mathsf z}\int\|U(\btheta,\mathsf z')\|^q P_{\rm aug}(\mathsf z,d\mathsf z')
    \le2^{q-1}\sup_{\mathsf z}\int \|U(\btheta,\mathsf z')-U(\btheta^\star,\mathsf z')\|^q P_{\rm aug}(\mathsf z,d\mathsf z')+C_q
    \le C_q(1+\|\btheta-\btheta^\star\|^q).
$

The second bound in \eqref{eq:shadow_poisson_moment_growth}
follows from Jensen's inequality, hence, 
$\|(P_{\rm aug}U)(\btheta,\mathsf z)\|^q \le\int\|U(\btheta,\mathsf z')\|^q P_{\rm aug}(\mathsf z,d\mathsf z')$.

Under empirical sampling, the client transition matrix
$\bP$ and hence $\bR_{\rm rw}$ remain unchanged.
Replacing $g_i$, $g$, and $\btheta^\star$ by
$g_{i,\mathcal D}$, $g_{\mathcal D}$, and
$\btheta^\star_{\mathcal D}$, respectively, gives the
corresponding Poisson solution in
\eqref{eq:population_explicit_poisson_solution}.
On $E_n$, \eqref{eq:empirical_root_moment_bound} and
\eqref{eq:uniform_empirical_inputs} give
$
\max_i\frac1{n_i}\sum_j L_i(Z_{ij})^q\le C_q \; \text{and} \;\max_i\E_{\mathcal D} \{\|H(\btheta^\star_{\mathcal D},i,B)\|^q\mid S_t=i\} \le C_q.
$
In particular, $\max_i\|\bu_{i,\mathcal D}\|\le C$.
These bounds replace the corresponding population moment
bounds in (ii)--(iv), uniformly over $\mathcal D\in E_n$.

For the modified empirical recursion,
Lemma~\ref{lem:empirical_ball_modification} gives the
gradient Lipschitz bound $L_i(z)+C$ and
$H^{(R)}(\btheta^\star_{\mathcal D},i,B) =H(\btheta^\star_{\mathcal D},i,B)$.
Thus the same conclusions hold uniformly over
$\mathcal D\in E_n^{(R)}$ and $R\ge R_0$.
\end{proof}
We next specify the information available before each
communication round and each local update. This distinction
allows us to account for the dependence between successive
random walk client visits and the randomness from mini-batch sampling
and Gaussian perturbations within each round.

\paragraph{Conditioning across communication rounds.}
Let $\mathcal G_t$ contain all information from the initial
iterates, random walk client visits, training mini-batches, and Gaussian
perturbations through round $t$. Specifically,
$\mathcal G_t:=\mathcal G_0\vee \sigma\{S_s,B_{s,k},\bzeta_{s,k}: 1\le s\le t,\ 0\le k<K\}$,
where $\mathcal G_0$ is generated by the initial iterates
and any fixed initial client.
Under empirical sampling, we also include the local datasets
in $\mathcal G_0$ and condition on them throughout.

By Lemma~\ref{lem:shadow_augmented_chain}, for any integrable
function $h$ and $t\ge2$,
$\E\{h(\mathsf Z_t)\mid\mathcal G_{t-1}\} =(P_{\rm aug}h)(\mathsf Z_{t-1})$.
Here $S_t$ is not included in $\mathcal G_{t-1}$, so the
conditional expectation averages over the next active client,
the mini-batches, and the Gaussian perturbations.
Under empirical sampling, $P_{\rm aug}$ is replaced by
$P_{{\rm aug},\mathcal D}$.

\paragraph{Conditioning within a communication round.}
To analyze the $k$th local update at round $t$, define
$\mathcal F_{t,k}:=\mathcal G_{t-1}\vee \sigma\{S_t,(B_{t,j},\bzeta_{t,j}):0\le j<k\}$,
for
$0\le k\le K$.
Thus $\mathcal F_{t,0}=\mathcal G_{t-1}\vee\sigma(S_t)$
and $\mathcal F_{t,K}=\mathcal G_t$.
Given $\mathcal F_{t,k}$, the active client $S_t$, the
current iterate $\btheta_{t,k}$, and the shadow iterate
$\bvartheta_{t-1}$ are fixed, whereas $B_{t,k}$ and
$\bzeta_{t,k}$ have yet to be drawn. Hence, for any
$\mathcal F_{t,k}$-measurable $\btheta$ and $0\le k<K$,
$\E\{H(\btheta,S_t,B_{t,k})\mid\mathcal F_{t,k}\} =g_{S_t}(\btheta)$
and
$\E(\bzeta_{t,k}\mid\mathcal F_{t,k})=0$.
Under empirical sampling, the corresponding conditional
mean gradient is $g_{S_t,\mathcal D}(\btheta)$.
These identities are used below to compare the original
and shadow iterates.

\paragraph{Martingale differences.}
Recall that $\chi(\btheta,\mathsf Z_t)$ generally has
nonzero conditional mean given $\mathcal G_{t-1}$.
Using the solution $U$ to the Poisson equation in
Lemma~\ref{lem:shadow_poisson_regularity}, define, for $t\ge2$,
\begin{equation}
\label{eq:poisson_martingale_definition}
\mathcal M_t(\btheta) :=U(\btheta,\mathsf Z_t) -(P_{\rm aug}U)(\btheta,\mathsf Z_{t-1})\quad\text{and}\quad \bM_t:=\mathcal M_t(\btheta^\star),
\end{equation}
and set $\bM_1:=0$.
For any $\mathcal G_{t-1}$-measurable $\btheta$
where $U(\btheta,\mathsf Z_t)$ is integrable, we have
$\E\{\mathcal M_t(\btheta)\mid\mathcal G_{t-1}\} =\E\{U(\btheta,\mathsf Z_t)\mid\mathcal G_{t-1}\} -(P_{\rm aug}U)(\btheta,\mathsf Z_{t-1})=0$.
By \eqref{eq:shadow_poisson_equation},
$\chi(\btheta,\mathsf Z_t) =\mathcal M_t(\btheta) +(P_{\rm aug}U)(\btheta,\mathsf Z_{t-1}) -(P_{\rm aug}U)(\btheta,\mathsf Z_t)$.
This decomposition separates the martingale difference
from two successive evaluations of $P_{\rm aug}U$.
We use it below to derive moment bounds for the shadow
iterates and a linear approximation for their PR averages.

Under empirical sampling, define
$\mathcal M_{t,\mathcal D}(\btheta)$ and
$\mathcal M_{t,\mathcal D}^{(R)}(\btheta)$ as in
\eqref{eq:poisson_martingale_definition}, replacing $U$
by $U_{\mathcal D}$ and $U_{\mathcal D}^{(R)}$, respectively,
and using $P_{{\rm aug},\mathcal D}$ in both cases.
By Lemma~\ref{lem:empirical_ball_modification}, the original
and modified sample gradients coincide at
$\btheta^\star_{\mathcal D}$. Thus, on $E_n^{(R)}$,
\eqref{eq:population_explicit_poisson_solution} gives
$U_{\mathcal D}^{(R)}(\btheta^\star_{\mathcal D},\mathsf z) =U_{\mathcal D}(\btheta^\star_{\mathcal D},\mathsf z)$,
and hence
$\mathcal M_{t,\mathcal D}^{(R)}(\btheta^\star_{\mathcal D}) =\mathcal M_{t,\mathcal D}(\btheta^\star_{\mathcal D}) =:\bM_{t,\mathcal D}$.
We therefore use the same notation for these martingale
differences and their covariance matrices.

\begingroup\interlinepenalty=10000
\begin{lemma}[Unified shadow moment rates]
\label{lem:unified_shadow_moment_rates}
Suppose Assumptions~\ref{ass:routing_setup},
\ref{ass:sample_level_regularity}, and~\ref{ass:stepsize} hold, and
$\sup_{n,T}\|\bGamma_{n,T}\|_{\rm op}<\infty$. For $1\le t\le T$, we have
\begin{enumerate}[label=(\roman*),leftmargin=*,nosep,topsep=2pt]
\item $\E\|\bvartheta_t-\btheta^\star\|^2\le C\eta_t$ and
$\E\|\bvartheta_t-\btheta^\star\|^4\le C\eta_t^2$.
\item For each fixed $R\ge R_0$, use the modified empirical shadow
recursion $\bvartheta_{t,\mathcal D}^{(R)}$ in
Definition~\ref{def:shadow_recursions}.
On the events $E_n^{(R)}$ of Lemma~\ref{lem:empirical_ball_modification},
$\sup_{\mathcal D\in E_n^{(R)}}\E_{\mathcal D} \|\bvartheta^{(R)}_{t,\mathcal D}-\btheta^\star_{\mathcal D}\|^p \le C\eta_t^{p/2}$ for $p=2,4$.
\end{enumerate}
\end{lemma}
\endgroup
\begin{proof}
Recall $\bfe_t=\bvartheta_t-\btheta^\star$. For $t\ge1$ and $\bx\in\mathbb R^d$,
define
$\bfe_t':=\bfe_t-\eta_t(P_{\rm aug}U)(\btheta^\star,\mathsf Z_t)$ and $D_t(\bx):=\mathcal H(\btheta^\star+\bx,\mathsf Z_t) -\mathcal H(\btheta^\star,\mathsf Z_t)$.
By \eqref{eq:shadow_poisson_operator},
$\|(P_{\rm aug}U)(\btheta^\star,\mathsf Z_t)\| =\|K\bM_u\bR_{\rm rw}^{\top}\mathbf e_{S_t}\| \le K\max_i\|\bu_i\|\max_{1\le s\le M} \sum_j|(\bR_{\rm rw})_{sj}|\le C$.
Hence
\begin{equation}
\label{eq:shifted_shadow_error_difference}
\|\bfe_t-\bfe_t'\|\le C\eta_t.
\end{equation}
For $t\ge2$, $g(\btheta^\star)=0$,
\eqref{eq:shadow_poisson_equation}, and
\eqref{eq:poisson_martingale_definition} give
$\mathcal H(\btheta^\star,\mathsf Z_t)+\bzeta_t =\chi(\btheta^\star,\mathsf Z_t) =\bM_t +(P_{\rm aug}U)(\btheta^\star,\mathsf Z_{t-1}) -(P_{\rm aug}U)(\btheta^\star,\mathsf Z_t)$.
Substituting into \eqref{eq:shadow_recursion} yields
\begin{equation}
\label{eq:unified_shifted_shadow_recursion}
\bfe_t'=\bfe_{t-1}'-\eta_tD_t(\bfe_{t-1}')-\eta_t\bM_t+\boldsymbol{\rho}_t,
\end{equation}
where
$\boldsymbol{\rho}_t={}(\eta_{t-1}-\eta_t) (P_{\rm aug}U)(\btheta^\star,\mathsf Z_{t-1}) -\eta_t\{D_t(\bfe_{t-1})-D_t(\bfe_{t-1}')\}$.

Assumption~\ref{ass:sample_level_regularity}.2 gives, for $\bv,\bw\in\mathbb R^d$,
$\|D_t(\bv)-D_t(\bw)\| \le\left\{\frac1b\sum_{k=0}^{K-1} \sum_{z\in B_{t,k}}L_{S_t}(z)\right\}\|\bv-\bw\|$.
The batches are freshly sampled given $S_t$. Thus, for $q=2,4$,
\begin{equation}
\label{eq:shadow_batch_lipschitz_moments}
\E\!\left[ \left\{\frac1b\sum_{k=0}^{K-1}\sum_{z\in B_{t,k}}L_{S_t}(z)\right\}^{q} \,\middle|\,\mathcal G_{t-1}\right] \le K^q\max_i\E L_i(Z_i)^q\le C_q.
\end{equation}
Since $|\eta_{t-1}-\eta_t|\le Ct^{-\alpha-1}\le C\eta_t^2$,
$\eta_{t-1}\asymp\eta_t$ and \eqref{eq:shifted_shadow_error_difference}, we have 
$\E(\|\boldsymbol{\rho}_t\|^q\mid\mathcal G_{t-1}) \le C\{|\eta_{t-1}-\eta_t|^q +\eta_t^q\|\bfe_{t-1}-\bfe_{t-1}'\|^q\} \le C\eta_t^{2q}$.
Also, \eqref{eq:shadow_poisson_moment_growth} gives
$
\E(\|\bM_t\|^q\mid\mathcal G_{t-1}) \le2^{q-1}\E\{\|U(\btheta^\star,\mathsf Z_t)\|^q \mid\mathcal G_{t-1}\} +2^{q-1}\|(P_{\rm aug}U)(\btheta^\star,\mathsf Z_{t-1})\|^q \le C_q.
$
Hence,
\begin{equation}
\label{eq:shifted_shadow_remainder_moments}
\E(\|\boldsymbol{\rho}_t\|^q\mid\mathcal G_{t-1})\le C\eta_t^{2q}\quad\text{and}\quad \E(\|\bM_t\|^q\mid\mathcal G_{t-1})\le C,\quad q=2,4.
\end{equation}

Since $\bfe_{t-1}'$ is $\mathcal G_{t-1}$-measurable, population client
strong convexity gives, for $t\ge2$,
$
\left\langle \bfe_{t-1}', \E[D_t(\bfe_{t-1}')\mid\mathcal G_{t-1}]\right\rangle =K\sum_iP_{S_{t-1},i} \left\langle \bfe_{t-1}',g_i(\btheta^\star+\bfe_{t-1}') -g_i(\btheta^\star)\right\rangle \ge K\mu\|\bfe_{t-1}'\|^2.
$
Since $\bfe_{t-1}'$ is $\mathcal G_{t-1}$-measurable,
\eqref{eq:shadow_batch_lipschitz_moments} also gives
$\E\{\|D_t(\bfe_{t-1}')\|^q\mid\mathcal G_{t-1}\} \le C_q\|\bfe_{t-1}'\|^q$ for $q=2,4$.
Using $\E(\bM_t\mid\mathcal G_{t-1})=0$ in
\eqref{eq:unified_shifted_shadow_recursion}, we obtain
$$
\begin{aligned}
    &\left\langle \bfe_{t-1}', \E(\bfe_t'-\bfe_{t-1}'\mid\mathcal G_{t-1})\right\rangle \le-K\mu\eta_t\|\bfe_{t-1}'\|^2 +C\eta_t^2\|\bfe_{t-1}'\|\quad\text{and}\\
    &\E\{\|\bfe_t'-\bfe_{t-1}'\|^q\mid\mathcal G_{t-1}\} \le C_q\eta_t^q(1+\|\bfe_{t-1}'\|^q),\quad q=2,4.
\end{aligned}
$$
For $p=2,4$, apply
$\|\ba+\bb\|^p\le\|\ba\|^p+p\|\ba\|^{p-2}\langle \ba,\bb\rangle +C_p\{\|\ba\|^{p-2}\|\bb\|^2+\|\bb\|^p\}$
with $\ba=\bfe_{t-1}'$ and $\bb=\bfe_t'-\bfe_{t-1}'$. For large $t$, this gives
$
\E(\|\bfe_t'\|^p\mid\mathcal G_{t-1}) \le{}(1-pK\mu\eta_t+C\eta_t^2)\|\bfe_{t-1}'\|^p +C\eta_t^2\|\bfe_{t-1}'\|^{p-2}+C\eta_t^p +C\eta_t^2\|\bfe_{t-1}'\|^{p-1}.
$
Young's inequality bounds the last term by
$C\eta_t^2\|\bfe_{t-1}'\|^{p-1} \le\frac{pK\mu}{2}\eta_t\|\bfe_{t-1}'\|^p+C\eta_t^{p+1}$.
Choose $t_0\ge2$ so that the resulting coefficient of
$\|\bfe_{t-1}'\|^p$ is at most $1-c\eta_t$ for $t>t_0$.
Then
\begin{equation}
\label{eq:unified_shadow_conditional_moment}
\E(\|\bfe_t'\|^p\mid\mathcal G_{t-1}) \le(1-c\eta_t)\|\bfe_{t-1}'\|^p +C\eta_t^2\|\bfe_{t-1}'\|^{p-2}+C\eta_t^p.
\end{equation}
For $p=2$, taking expectations yields
$\E\|\bfe_t'\|^2\le(1-c\eta_t)\E\|\bfe_{t-1}'\|^2+C\eta_t^2$.
Lemma~\ref{lem:contraction_convolution}, with exponent $2$, gives
$\E\|\bfe_t'\|^2\le C\eta_t$. Consequently,
$
\E\|\bfe_t'\|^4 \le(1-c\eta_t)\E\|\bfe_{t-1}'\|^4 +C\eta_t^2\E\|\bfe_{t-1}'\|^2+C\eta_t^4 \le(1-c\eta_t)\E\|\bfe_{t-1}'\|^4+C\eta_t^3.
$
The same lemma, with exponent $3$, gives
$\E\|\bfe_t'\|^4\le C\eta_t^2$. 
Finally,
$\E\|\bfe_t\|^p\le2^{p-1}\E\|\bfe_t'\|^p+C\eta_t^p$ for $p=2,4$,
proves both population bounds.

For the finitely many initial steps, the global gradient envelope and
bounded Gaussian moments give
$\E\|\bfe_t\|^4\le C\{1+\E\|\bfe_{t-1}\|^4\}$ for $1\le t\le t_0$.
Since $\bfe_0=\btheta_0-\btheta^\star$ is deterministic,
$\max_{t\le t_0}\E\|\bfe_t\|^4<\infty$; enlarging $C$ covers these steps.

On $E_n^{(R)}$, \eqref{eq:empirical_root_moment_bound} and \eqref{eq:uniform_empirical_inputs} give, for $q=2,4$,
$\max_i\frac1{n_i}\sum_jL_i(Z_{ij})^q\le C_q$ and $\max_i\E_{\mathcal D} \{\|H^{(R)}(\btheta^\star_{\mathcal D},i,B)\|^q\mid S_t=i\}\le C_q$.
It follows that $\max_i\|\bu_{i,\mathcal D}\|\le C$. Thus
\eqref{eq:shadow_poisson_operator} also gives
$\sup_{\mathcal D\in E_n^{(R)}}\sup_{\mathsf z} \|(P_{{\rm aug},\mathcal D}U^{(R)}_{\mathcal D}) (\btheta^\star_{\mathcal D},\mathsf z)\|\le C$.

For the modified empirical gradients,
Lemma~\ref{lem:empirical_ball_modification} gives the preceding
conditional mean inequality with $\mu/2$ in place of $\mu$.
Use the envelopes $L_i+C$ from that lemma in the batch Lipschitz
estimates and their empirical moments remain uniformly bounded.
Thus \eqref{eq:shadow_batch_lipschitz_moments}--
\eqref{eq:unified_shadow_conditional_moment} hold conditionally with common
constants and root $\btheta^\star_{\mathcal D}$.
Since $\|\btheta_0-\btheta^\star_{\mathcal D}\| \le\|\btheta_0-\btheta^\star\|+\nu_n$ on $E_n^{(R)}$, 
the same recursions give both empirical bounds.
\end{proof}

To study the PR averages, we approximate the mean update
$Kg(\btheta^\star+\bx)$ by its linear term $K\bG\bx$.
The resulting approximation error is
$Kg(\btheta^\star+\bx)-K\bG\bx$.
Under empirical sampling, we use the same linear term
to approximate $Kg_{\mathcal D}^{(R)}(\btheta^\star_{\mathcal D}+\bx)$.
The following lemma bounds the second moments of these
approximation errors, which are used in the analysis of
the PR averages and the online covariance estimators.

\begin{lemma}[Nonlinear drift remainder bounds]
\label{lem:shadow_drift_remainder}
Under the conditions of Lemma~\ref{lem:unified_shadow_moment_rates}, define
$\mathfrak r(\bx):=Kg(\btheta^\star+\bx)-K\bG\bx$ and
$\mathfrak r^{(R)}_{\mathcal D}(\bx):=Kg_{\mathcal D}^{(R)}(\btheta^\star_{\mathcal D}+\bx)-K\bG\bx$
for $\bx\in\mathbb R^d$. For $1\le t\le T$, we have the following conclusions.
\begin{enumerate}[label=(\roman*),leftmargin=*,nosep,topsep=2pt]
\item For the population recursion,
\begin{equation}
\label{eq:drift_remainder_rates}
 \E\|\mathfrak r(\bvartheta_t-\btheta^\star)\|^2 \le C\eta_t^2.
\end{equation}
\item For the modified empirical recursion, on $E_n^{(R)}$,
$\sup_{\mathcal D\in E_n^{(R)}} (\E_{\mathcal D}\|\mathfrak r^{(R)}_{\mathcal D} (\bvartheta^{(R)}_{t,\mathcal D}-\btheta^\star_{\mathcal D})\|^2)^{1/2} \le C\{\eta_t+\nu_n\eta_t^{1/2}+\nu_n^2\}$.
\end{enumerate}
\end{lemma}

\begin{proof}
Assumptions~\ref{ass:sample_level_regularity}.4 and~\ref{ass:sample_level_regularity}.2 give, respectively,
$\|\mathfrak r(\bx)\|\le \frac{KL_J}{2}\|\bx\|^2$ for $\|\bx\|\le r$ and $\|\mathfrak r(\bx)\|\le 2KL_H\|\bx\|$ for $\bx\in\mathbb R^d$, where $r>0$ is fixed. The modified drift bound follows from
Lemma~\ref{lem:empirical_ball_modification}.
Splitting at $\|\bvartheta_t-\btheta^\star\|=r$ and using
Lemma~\ref{lem:unified_shadow_moment_rates} gives
$
    \E\|\mathfrak r(\bvartheta_t-\btheta^\star)\|^2
    \le C\E\left\{ \|\bvartheta_t-\btheta^\star\|^4 \mathbf1_{\{\|\bvartheta_t-\btheta^\star\|\le r\}} +\|\bvartheta_t-\btheta^\star\|^2 \mathbf1_{\{\|\bvartheta_t-\btheta^\star\|>r\}}\right\}
    \le C(1+r^{-2})\E\|\bvartheta_t-\btheta^\star\|^4 \le C\eta_t^2.
$
Cauchy--Schwarz gives the first-moment bound.
For $g_{\mathcal D}^{(R)}$, the drift bound in
Lemma~\ref{lem:empirical_ball_modification} and the second and fourth
moment rates give the conditional bound.\qedhere
\end{proof}

\begingroup\interlinepenalty=10000
\begin{lemma}[Polyak--Ruppert linearization for the shadow recursion]
\label{lem:shadow_pr_linearization}
Suppose that Assumptions~\ref{ass:routing_setup},
\ref{ass:sample_level_regularity}, and~\ref{ass:stepsize} hold
and that $\sup_{n,T}\|\bGamma_{n,T}\|_{\rm op}<\infty$.
Then the following statements hold.

\begin{enumerate}[label=(\roman*),leftmargin=*,nosep,topsep=2pt]
\item For the shadow recursions in Definition~\ref{def:shadow_recursions} and
root martingales in \eqref{eq:poisson_martingale_definition},
$$
\sqrt T(\bar\bvartheta_T-\btheta^\star) =-(K\bG)^{-1}\frac1{\sqrt T}\sum_{t=1}^T\bM_t+\bR_T,
$$
where
$\E\|\bR_T\|\le C\{T^{1/2-\alpha}+T^{-(1-\alpha)/2}\}\longrightarrow0$.

\item On $E_n^{(R)}$,
\begin{equation}
\label{eq:uniform_empirical_linear_representation_shared}
\sqrt T(\bar\bvartheta^{(R)}_{T,\mathcal D}-\btheta^\star_{\mathcal D}) =-(K\bG)^{-1}\frac1{\sqrt T}\sum_{t=1}^T\bM_{t,\mathcal D} +\bR^{(R)}_{T,\mathcal D},
\end{equation}
with
\begin{equation}
\label{eq:uniform_empirical_pr_remainder}
 \sup_{\mathcal D\in E_n^{(R)}} 
 \bigl(\E_{\mathcal D}\|\bR^{(R)}_{T,\mathcal D}\|^2\bigr)^{1/2} 
 \le C\{T^{1/2-\alpha}+T^{-(1-\alpha)/2}+\nu_n^2\sqrt T\}.
\end{equation}

\item The empirical average satisfies
\begin{equation}
\label{eq:empirical_average_unscaled_bound}
 \sup_{\mathcal D\in E_n^{(R)}} 
 \bigl(\E_{\mathcal D}\|\bar\bvartheta^{(R)}_{T,\mathcal D} -\btheta^\star_{\mathcal D}\|^2\bigr)^{1/2} 
 \le C\{T^{-1/2}+\nu_n^2\}.
\end{equation}
\end{enumerate}
\end{lemma}
\endgroup

\begin{proof}
Recall that $\bfe_t=\bvartheta_t-\btheta^\star$ and
$\bfe^{(R)}_{t,\mathcal D} =\bvartheta^{(R)}_{t,\mathcal D}-\btheta^\star_{\mathcal D}$.
The shadow update is
\begin{equation}
\label{eq:shadow_error_recursion}
\bfe_t=\bfe_{t-1}-\eta_t\{Kg(\btheta^\star+\bfe_{t-1}) +\chi(\bvartheta_{t-1},\mathsf Z_t)\}.
\end{equation}
Using $Kg(\btheta^\star+\bfe)=K\bG\bfe+\mathfrak r(\bfe)$,
summation gives
$
K\bG\sum_{t=1}^T\bfe_{t-1} =\sum_{t=1}^T\eta_t^{-1}(\bfe_{t-1}-\bfe_t) -\sum_{t=1}^T\mathfrak r(\bfe_{t-1}) -\sum_{t=1}^T\chi(\bvartheta_{t-1},\mathsf Z_t).
$
Using Abel summation yields
$
K\bG\sum_{t=1}^T\bfe_{t-1} =\eta_1^{-1}\bfe_0-\eta_T^{-1}\bfe_T +\sum_{t<T}(\eta_{t+1}^{-1}-\eta_t^{-1})\bfe_t -\sum_{t=1}^T\mathfrak r(\bfe_{t-1}) -\sum_{t=1}^T\chi(\bvartheta_{t-1},\mathsf Z_t).
$
For $t\ge2$, the Poisson decomposition is
$$
\chi(\bvartheta_{t-1},\mathsf Z_t) =\mathcal M_t(\btheta^\star+\bfe_{t-1}) +(P_{\rm aug}U)(\bvartheta_{t-1},\mathsf Z_{t-1}) -(P_{\rm aug}U)(\bvartheta_{t-1},\mathsf Z_t).
$$
Write
$\widetilde{\bM}_t=\mathcal M_t(\btheta^\star+\bfe_{t-1})-\bM_t$.
Equation~\eqref{eq:poisson_martingale_definition} gives
$\E(\widetilde{\bM}_t\mid\mathcal G_{t-1})=0$.
Summing the coboundaries and using
$\sum_{t=1}^T\bfe_t=\sum_{t=1}^T\bfe_{t-1}+\bfe_T-\bfe_0$ gives the exact remainder
\begin{equation}
\label{eq:shadow_pr_explicit_remainder}
\bR_T=\frac{(K\bG)^{-1}}{\sqrt T} \left\{\bR_T^{\rm step}-\sum_{t=1}^T\mathfrak r(\bfe_{t-1}) -\sum_{t=2}^T\widetilde{\bM}_t -\bR_T^{\rm shift}+\bR_T^{\rm end}\right\},
\end{equation}
where the three longer terms are
$$
\begin{aligned}
    &\bR_T^{\rm step}=-\eta_T^{-1}\bfe_T+\sum_{t<T}(\eta_{t+1}^{-1}-\eta_t^{-1})\bfe_t,\\
    &\bR_T^{\rm shift}=\sum_{t=2}^{T-1}\{(P_{\rm aug}U)(\bvartheta_t,\mathsf Z_t) -(P_{\rm aug}U)(\bvartheta_{t-1},\mathsf Z_t)\},\quad\text{and}\\
    &\bR_T^{\rm end}=\eta_1^{-1}\bfe_0+K\bG(\bfe_T-\bfe_0)-\chi(\bvartheta_0,\mathsf Z_1) -(P_{\rm aug}U)(\bvartheta_1,\mathsf Z_1)\\
    &\quad+(P_{\rm aug}U)(\bvartheta_{T-1},\mathsf Z_T).
\end{aligned}
$$
We bound the five contributions in this order.

Since $|\eta_{t+1}^{-1}-\eta_t^{-1}|\le Ct^{\alpha-1}$ and
$\bigl(\E\|\bfe_t\|^2\bigr)^{1/2}\le Ct^{-\alpha/2}$, we have
$T^{-1/2}\bigl(\E\|\bR_T^{\rm step}\|^2\bigr)^{1/2} \le CT^{-1/2}\left\{T^{\alpha/2}+\sum_{t<T}t^{\alpha/2-1}\right\} \le CT^{-(1-\alpha)/2}$.
The drift estimate \eqref{eq:drift_remainder_rates} in
Lemma~\ref{lem:shadow_drift_remainder} gives
$T^{-1/2}\bigl(\E\left\|\sum_{t=1}^T\mathfrak r(\bfe_{t-1})\right\|^2\bigr)^{1/2} \le CT^{-1/2}\left(1+\sum_{t\le T}\eta_t\right) \le CT^{1/2-\alpha}$.

For $\widetilde{\bM}_t$, note that 
$
\E(\|\widetilde{\bM}_t\|^2\mid\mathcal G_{t-1}) \le\E\!\left[ \|U(\bvartheta_{t-1},\mathsf Z_t) -U(\btheta^\star,\mathsf Z_t)\|^2 \mid\mathcal G_{t-1}\right] \le C\|\bfe_{t-1}\|^2
$ by its conditional zero mean and 
\eqref{eq:shadow_poisson_increment_bounds}.
Thus
$\E\left\|T^{-1/2}\sum_{t=2}^T\widetilde{\bM}_t\right\|^2 =\frac1T\sum_{t=2}^T\E\|\widetilde{\bM}_t\|^2 \le\frac CT\sum_{t<T}\E\|\bfe_t\|^2\le CT^{-\alpha}$.

For $\bR_T^{\rm shift}$, \eqref{eq:shadow_recursion},
\eqref{eq:shadow_poisson_moment_growth}, and
Lemma~\ref{lem:unified_shadow_moment_rates} give
$\bigl(\E\|\bfe_t-\bfe_{t-1}\|^2\bigr)^{1/2} =\eta_t\bigl(\E\|\mathcal H(\bvartheta_{t-1},\mathsf Z_t) +\bzeta_t\|^2\bigr)^{1/2} \le C\eta_t$.
By \eqref{eq:shadow_poisson_mean_lipschitz}, we obtain
$T^{-1/2}\bigl(\E\|\bR_T^{\rm shift}\|^2\bigr)^{1/2} \le CT^{-1/2}\sum_{t=2}^{T-1}\eta_t\le CT^{1/2-\alpha}$.

For $\bR_T^{\rm end}$, since $\bvartheta_0=\btheta_0$
is fixed, $\|\bfe_0\|=\|\btheta_0-\btheta^\star\|\le C$.
By Assumption~\ref{ass:sample_level_regularity}.2--3
and the bounded Gaussian covariance,
$\E\|\chi(\bvartheta_0,\mathsf Z_1)\|^2\le C$.
Lemma~\ref{lem:unified_shadow_moment_rates} gives
$\sup_{0\le t\le T}\E\|\bfe_t\|^2\le C$.
Thus, by \eqref{eq:shadow_poisson_moment_growth},
$
\E\|(P_{\rm aug}U)(\bvartheta_1,\mathsf Z_1)\|^2 +\E\|(P_{\rm aug}U)(\bvartheta_{T-1},\mathsf Z_T)\|^2 \le C(1+\E\|\bfe_1\|^2+\E\|\bfe_{T-1}\|^2)\le C.
$

Combining these bounds and using $\|\bG\|_{\rm op}\le L_H$
gives
$T^{-1/2}(\E\|\bR_T^{\rm end}\|^2)^{1/2}\le CT^{-1/2}$.
Since $\alpha\in(1/2,1)$ and $T\ge1$, we obtain
$T^{-\alpha/2}+T^{-1/2}\le2T^{-(1-\alpha)/2}$.
Combining these estimates in \eqref{eq:shadow_pr_explicit_remainder},
with $\|(K\bG)^{-1}\|_{\rm op}\le(K\mu)^{-1}$, yields
$\E\|\bR_T\|\le\bigl(\E\|\bR_T\|^2\bigr)^{1/2} \le C\{T^{1/2-\alpha}+T^{-(1-\alpha)/2}\}\to0$.

On $E_n^{(R)}$, the empirical bounds in
\eqref{eq:shadow_poisson_increment_bounds}--\eqref{eq:shadow_poisson_moment_growth}
and Lemma~\ref{lem:unified_shadow_moment_rates} give the conditional
estimates for $\bR_T^{\rm step}$, $\widetilde{\bM}_t$,
$\bR_T^{\rm shift}$, and $\bR_T^{\rm end}$.
Using the empirical drift bound in Lemma~\ref{lem:shadow_drift_remainder}
in \eqref{eq:shadow_pr_explicit_remainder}, we obtain 
\begin{align*}
    \sup_{\mathcal D\in E_n^{(R)}} \bigl(\E_{\mathcal D}\|\bR^{(R)}_{T,\mathcal D}\|^2\bigr)^{1/2} 
    &\le C\Bigl\{T^{-(1-\alpha)/2}+T^{-\alpha/2}+T^{-1/2} +T^{-1/2}\sum_{t=1}^{T-1} (\eta_t+\nu_n\eta_t^{1/2}+\nu_n^2)\Bigr\}
    \\
    &\le C\{T^{1/2-\alpha}+T^{-(1-\alpha)/2}+\nu_n^2\sqrt T\},
\end{align*}
where the last inequality uses
$\nu_nT^{(1-\alpha)/2} \le\tfrac12T^{1/2-\alpha}+\tfrac12\nu_n^2\sqrt T$.

Finally, the root martingales satisfy
$\sup_{\mathcal D\in E_n^{(R)}}\E_{\mathcal D} \left\|\sum_{t=1}^T\bM_{t,\mathcal D}\right\|^2 =\sup_{\mathcal D\in E_n^{(R)}}\sum_{t=1}^T \\\E_{\mathcal D}\|\bM_{t,\mathcal D}\|^2\le CT$.
Therefore, \eqref{eq:uniform_empirical_linear_representation_shared} gives
\begin{align*}
    \sup_{\mathcal D\in E_n^{(R)}} \bigl(\E_{\mathcal D}\|\bar \bfe^{(R)}_{T,\mathcal D}\|^2\bigr)^{1/2} &\le CT^{-1/2}+T^{-1/2}\sup_{\mathcal D\in E_n^{(R)}} \bigl(\E_{\mathcal D}\|\bR^{(R)}_{T,\mathcal D}\|^2\bigr)^{1/2}
  \\
  &\le C\{T^{-1/2}+T^{-\alpha}+T^{-1+\alpha/2}+\nu_n^2\} \le C\{T^{-1/2}+\nu_n^2\}.
\end{align*}

The population calculation gives
$\bigl(\E\|\bar \bfe_T\|^2\bigr)^{1/2}\le CT^{-1/2}$ by setting $\nu_n=0$.
\end{proof}

\subsection{Private finite-time stability}
\label{app:proof_finite_time_stability}

Lemma~\ref{lem:shadow_pr_linearization} establishes a linear
approximation for the PR averages of the shadow iterates.
To obtain the corresponding results for the original DP-RW-SGD
iterates, we need to control the difference between the two
recursions. As a first step, we give a second-moment
bound for the shadow iterates that holds uniformly over
$1\le t\le T$. We make the dependence on the Gaussian noise
covariance $\bGamma_{n,T}$ explicit, allowing the noise
level to vary with the sample size and the number of iterations.

\begin{lemma}[Finite-time stability of the shadow recursions]
\label{lem:shadow_finite_time_stability}
Suppose Assumptions~\ref{ass:routing_setup},
\ref{ass:sample_level_regularity}, and~\ref{ass:stepsize} hold. Then,
$
\sup_{1\le s\le T}\E\|\bvartheta_s-\btheta^\star\|^2 \le C\{1+\operatorname{tr}(\bGamma_{n,T})\}.
$
For each fixed $R\ge R_0$, the modified empirical shadow recursion in
Definition~\ref{def:shadow_recursions} satisfies
$
\sup_{\mathcal D\in E_n^{(R)}}\sup_{1\le s\le T} \E_{\mathcal D}\|\bvartheta^{(R)}_{s,\mathcal D} -\btheta^\star_{\mathcal D}\|^2 \le C\{1+\operatorname{tr}(\bGamma_{n,T})\}.
$
\end{lemma}
\begin{proof}
We first consider population sampling. Recall that
$\bfe_t=\bvartheta_t-\btheta^\star$ and
$\bu_i=g_i(\btheta^\star)$. Define
$\bepsilonb_t:=\frac1K\sum_{k=0}^{K-1} \{H(\bvartheta_{t-1},S_t,B_{t,k}) -g_{S_t}(\bvartheta_{t-1})+\bzeta_{t,k}\}$.
Then \eqref{eq:shadow_recursion} gives
$\bfe_t=\bfe_{t-1}-K\eta_t \{g_{S_t}(\bvartheta_{t-1})+\bepsilonb_t\}$.
Given $\mathcal F_{t,0}$, both $S_t$ and
$\bvartheta_{t-1}$ are fixed, so
$\E(\bepsilonb_t\mid\mathcal F_{t,0})=0$.
By Assumption~\ref{ass:sample_level_regularity}.2--3,
$\|\nabla_{\btheta}\ell(\bvartheta_{t-1},i,z)\| \le\|\nabla_{\btheta}\ell(\btheta^\star,i,z)\| +L_i(z)\|\bfe_{t-1}\|$.
Thus Jensen's inequality and
$\E\|\bzeta_{t,k}\|^2=\operatorname{tr}(\bGamma_{n,T})$
give
$\E(\|\bepsilonb_t\|^2\mid\mathcal F_{t,0}) \le C\{1+\|\bfe_{t-1}\|^2+\operatorname{tr}(\bGamma_{n,T})\}$.
Since $\E(\bepsilonb_t\mid\mathcal F_{t,0})=0$, we obtain
$\E(\|\bfe_t\|^2\mid\mathcal F_{t,0}) =\|\bfe_{t-1}-K\eta_t g_{S_t}(\bvartheta_{t-1})\|^2 +K^2\eta_t^2\E(\|\bepsilonb_t\|^2\mid\mathcal F_{t,0})$.

For sufficiently large $t$, $K\eta_t\le\mu/L_H^2$.
Applying \eqref{eq:monotone_contraction} with
$\bx=\bvartheta_{t-1}$, $\by=\btheta^\star$ and
$F=g_{S_t}$,  we obtain
$\|\bfe_{t-1}-K\eta_t \{g_{S_t}(\bvartheta_{t-1})-\bu_{S_t}\}\|^2 \le(1-K\mu\eta_t)\|\bfe_{t-1}\|^2$.
Since $\max_i\|\bu_i\|<\infty$, Young's inequality yields
\begin{align*}
    \|\bfe_{t-1}-K\eta_t g_{S_t}(\bvartheta_{t-1})\|^2
    &\le(1+K\mu\eta_t/2)(1-K\mu\eta_t)\|\bfe_{t-1}\|^2 +(1+2/(K\mu\eta_t))K^2\eta_t^2\|\bu_{S_t}\|^2
    \\
    &\le(1-K\mu\eta_t/2)\|\bfe_{t-1}\|^2+C\eta_t.
\end{align*}

Combining these bounds and taking expectations gives
$\E\|\bfe_t\|^2 \le(1-K\mu\eta_t/2+C\eta_t^2)\E\|\bfe_{t-1}\|^2 +C\eta_t+C\eta_t^2\{1+\operatorname{tr}(\bGamma_{n,T})\}$.
Since $\eta_t$ tends to zero, for some fixed $t_0$ and $c>0$,
consider $x_t:=\E\|\bfe_t\|^2$ satisfying
$x_t\le(1-c\eta_t)x_{t-1} +C\eta_t\{1+\operatorname{tr}(\bGamma_{n,T})\}$ for $t>t_0$,
where $0\le c\eta_t\le1$. Hence
$x_t\le\max\left\{x_{t-1}, \frac{C}{c}\{1+\operatorname{tr}(\bGamma_{n,T})\}\right\}$.
For $t\le t_0$, the bound
$\|g_i(\bvartheta_{t-1})\|\le\|\bu_i\|+L_H\|\bfe_{t-1}\|$
and the conditional second-moment bound for $\bepsilonb_t$
give $x_t\le Cx_{t-1}+C\{1+\operatorname{tr}(\bGamma_{n,T})\}$.
Since $\btheta_0$ and $t_0$ are fixed, induction yields
$\sup_{1\le t\le T}x_t\le C\{1+\operatorname{tr}(\bGamma_{n,T})\}$.

For empirical sampling, Assumption~\ref{ass:sample_level_regularity}.2
and \eqref{eq:empirical_root_moment_bound} give, on $E_n$,
\begin{equation}
\label{eq:stability_empirical_lipschitz_inputs}
\begin{aligned}
    \|g_{i,\mathcal D}(\btheta)-g_{i,\mathcal D}(\bvartheta)\| &\le\left\{\frac1{n_i}\sum_jL_i(Z_{ij})\right\} \|\btheta-\bvartheta\|\le C\|\btheta-\bvartheta\|,\\   &\max_i\frac1{n_i}\sum_jL_i(Z_{ij})^2\le C.
\end{aligned}
\end{equation}
On $E_n^{(R)}$, Lemma~\ref{lem:empirical_ball_modification}
ensures that $f_{i,\mathcal D}^{(R)}$ is $(\mu/2)$-strongly
convex and that the sample gradients are Lipschitz with
constants $L_i(z)+C$. Since $H^{(R)}=H$ at
$\btheta^\star_{\mathcal D}$,
\eqref{eq:uniform_empirical_inputs} with $\bx=0$ gives
$\max_i\E_{\mathcal D} \{\|H^{(R)}(\btheta^\star_{\mathcal D},i,B)\|^2 \mid S_t=i\}\le C$.
Together with \eqref{eq:stability_empirical_lipschitz_inputs}
and Jensen's inequality, this implies
$\E_{\mathcal D}\{\|H^{(R)}(\btheta,i,B)\|^2\mid S_t=i\} \le C(1+\|\btheta-\btheta^\star_{\mathcal D}\|^2)$.
Thus, replacing $g_i$, $\btheta^\star$, and $\mu$ by
$g_{i,\mathcal D}^{(R)}$, $\btheta^\star_{\mathcal D}$,
and $\mu/2$, respectively, gives the same recursion for
$x_t=\E_{\mathcal D}\|\bfe_{t,\mathcal D}^{(R)}\|^2$.
Since $\|\btheta_0-\btheta^\star_{\mathcal D}\| \le\|\btheta_0-\btheta^\star\|+\nu_n$,
the same induction gives the desired bound uniformly
over $\mathcal D\in E_n^{(R)}$.
\end{proof}

\subsection{Original-to-shadow coupling and stability transfer}
\label{app:proof_original_shadow_coupling}

Having established the moment bounds for the shadow iterates,
we now examine how closely they approximate the original DP-RW-SGD iterates. The two recursions differ only in the points
at which the $K$ local gradients are evaluated.
We bound the difference between the two iterates
and show that, under bounded Gaussian covariance, their
PR averages are asymptotically equivalent on the $\sqrt T$ scale.

\begin{lemma}[Unified original-to-shadow coupling]
\label{lem:unified_original_shadow_coupling}
\interlinepenalty=10000
Suppose Assumptions~\ref{ass:routing_setup},
\ref{ass:sample_level_regularity}, and \ref{ass:stepsize} hold. Use the original
and shadow recursions coupled as in Definition~\ref{def:shadow_recursions}.

\begin{enumerate}[label=(\roman*),leftmargin=*,nosep,topsep=2pt]
\item For the population sampling branch,
$\E\|\btheta_t-\bvartheta_t\|^2 \le C\eta_t^2 \{1+\operatorname{tr}(\bGamma_{n,T})\}$.
For the modified empirical recursions, on the events $E_n^{(R)}$ in
Lemma~\ref{lem:empirical_ball_modification},
$\sup_{\mathcal D\in E_n^{(R)}} \E_{\mathcal D} \|\btheta^{(R)}_{t,\mathcal D}-\bvartheta^{(R)}_{t,\mathcal D}\|^2 \le C\eta_t^2\{1+\operatorname{tr}(\bGamma_{n,T})\}$.

\item If $\sup_{n,T}\|\bGamma_{n,T}\|_{\rm op}<\infty$, then
$\sqrt T(\bar\btheta_T-\bar\bvartheta_T)=o_p(1)$,
with the corresponding uniform conditional statement for
$\bar\btheta^{(R)}_{T,\mathcal D}-\bar\bvartheta^{(R)}_{T,\mathcal D}$.
\end{enumerate}
\end{lemma}

\begin{proof}
\textit{(i)} We first consider population sampling.
To compare the two recursions after each local update, define
\begin{equation}
\label{eq:intermediate_shadow_update}
\bvartheta_{t,0}:=\bvartheta_{t-1}\quad\text{and}\quad \bvartheta_{t,k+1}:=\bvartheta_{t,k} -\eta_t\{H(\bvartheta_{t-1},S_t,B_{t,k})+\bzeta_{t,k}\},\quad 0\le k<K.
\end{equation}
Thus $\bvartheta_{t,K}=\bvartheta_t$.
Let $\boldsymbol\delta_{t,k}:=\btheta_{t,k}-\bvartheta_{t,k}$
denote the difference after $k$ local updates, so that
$\boldsymbol\delta_{t,0}=\btheta_{t-1}-\bvartheta_{t-1}$
and $\boldsymbol\delta_{t,K}=\btheta_t-\bvartheta_t$.
Since both recursions use the same Gaussian perturbation,
subtracting their updates and adding and subtracting
$H(\bvartheta_{t,k},S_t,B_{t,k})$ give
\begin{equation}
\label{eq:local_update_difference}
\begin{aligned}
    \boldsymbol\delta_{t,k+1} &=\boldsymbol\delta_{t,k} -\eta_t\{H(\btheta_{t,k},S_t,B_{t,k}) -H(\bvartheta_{t,k},S_t,B_{t,k})\}\\
    &\quad-\eta_t\{H(\bvartheta_{t,k},S_t,B_{t,k}) -H(\bvartheta_{t-1},S_t,B_{t,k})\}.
\end{aligned}
\end{equation}

We first bound the squared norm of the first line in
\eqref{eq:local_update_difference}.
Given $\mathcal F_{t,k}$, both $\btheta_{t,k}$ and
$\bvartheta_{t,k}$ are fixed. By
Assumption~\ref{ass:sample_level_regularity}.1--2, we obtain
$$
\begin{aligned}
    &\langle\boldsymbol\delta_{t,k}, g_{S_t}(\btheta_{t,k})-g_{S_t}(\bvartheta_{t,k})\rangle \ge\mu\|\boldsymbol\delta_{t,k}\|^2\quad\text{and}\\
    &\E\!\left[\|H(\btheta_{t,k},S_t,B_{t,k}) -H(\bvartheta_{t,k},S_t,B_{t,k})\|^2 \,\middle|\,\mathcal F_{t,k}\right] \le L_H^2\|\boldsymbol\delta_{t,k}\|^2.
\end{aligned}
$$
Since the conditional mean of $H(\btheta,S_t,B_{t,k})$
is $g_{S_t}(\btheta)$ for any $\mathcal F_{t,k}$-measurable
$\btheta$, expanding the square gives
\begin{equation}
\label{eq:coupling_batch_noise_bound}
\E\!\left[\|\boldsymbol\delta_{t,k} -\eta_t\{H(\btheta_{t,k},S_t,B_{t,k}) -H(\bvartheta_{t,k},S_t,B_{t,k})\}\|^2 \,\middle|\,\mathcal F_{t,k}\right]  \le(1-2\mu\eta_t+L_H^2\eta_t^2) \|\boldsymbol\delta_{t,k}\|^2.
\end{equation}

To bound the second line in \eqref{eq:local_update_difference},
we first control the distance between $\bvartheta_{t,k}$
and $\bvartheta_{t-1}$. By
Assumption~\ref{ass:sample_level_regularity}.2--3
and Jensen's inequality,
$
\E\|H(\btheta,i,B)\|^2 \le2\max_j\E\|\nabla_{\btheta}\ell(\btheta^\star,j,Z_j)\|^2 +2L_H^2\|\btheta-\btheta^\star\|^2 \le C(1+\|\btheta-\btheta^\star\|^2).
$
Since $\bzeta_{t,k}$ is independent of $B_{t,k}$,
$\E\bzeta_{t,k}=0$, and
$\E\|\bzeta_{t,k}\|^2=\operatorname{tr}(\bGamma_{n,T})$, we obtain
$
\E\!\left[\|H(\bvartheta_{t-1},S_t,B_{t,k})+\bzeta_{t,k}\|^2 \,\middle|\,\mathcal F_{t,0}\right] \le C(1+\|\bvartheta_{t-1}-\btheta^\star\|^2) +\operatorname{tr}(\bGamma_{n,T}).
$
By \eqref{eq:intermediate_shadow_update},
$\bvartheta_{t,k}-\bvartheta_{t-1} =-\eta_t\sum_{j=0}^{k-1} \{H(\bvartheta_{t-1},S_t,B_{t,j})+\bzeta_{t,j}\}$.
Using $\|\sum_{j=1}^k a_j\|^2\le k\sum_{j=1}^k\|a_j\|^2$
and Lemma~\ref{lem:shadow_finite_time_stability}, we obtain
\begin{equation}
\label{eq:within_round_shadow_bound}
\E\|\bvartheta_{t,k}-\bvartheta_{t-1}\|^2 \le C\eta_t^2\{1+\E\|\bvartheta_{t-1}-\btheta^\star\|^2 +\operatorname{tr}(\bGamma_{n,T})\} \le C\eta_t^2\{1+\operatorname{tr}(\bGamma_{n,T})\}.
\end{equation}
Since $\bvartheta_{t,k}$ and $\bvartheta_{t-1}$ are
$\mathcal F_{t,k}$-measurable,
Assumption~\ref{ass:sample_level_regularity}.2 gives
\begin{equation}
\label{eq:coupling_freezing_bound}
\begin{aligned}
    &\eta_t\sum_{k=0}^{K-1} \left(\E\|H(\bvartheta_{t,k},S_t,B_{t,k}) -H(\bvartheta_{t-1},S_t,B_{t,k})\|^2\right)^{1/2}\\
    &\quad\le\eta_t L_H\sum_{k=0}^{K-1} \left(\E\|\bvartheta_{t,k}-\bvartheta_{t-1}\|^2\right)^{1/2} \le C\eta_t^2\sqrt{1+\operatorname{tr}(\bGamma_{n,T})}.
\end{aligned}
\end{equation}

We now combine the bounds over the $K$ local updates.
Since $\eta_t$ tends to zero, choose fixed $c>0$ and $t_0$ such that
$\sqrt{1-2\mu\eta_t+L_H^2\eta_t^2}\le1-c\eta_t$
and $0<c\eta_t\le1/2$ for $t>t_0$.
Applying Minkowski's inequality to
\eqref{eq:local_update_difference} and using
\eqref{eq:coupling_batch_noise_bound} gives
$
    \left(\E\|\boldsymbol\delta_{t,k+1}\|^2\right)^{1/2} \le(1-c\eta_t) \left(\E\|\boldsymbol\delta_{t,k}\|^2\right)^{1/2}+\eta_t\left(\E\|H(\bvartheta_{t,k},S_t,B_{t,k}) -H(\bvartheta_{t-1},S_t,B_{t,k})\|^2\right)^{1/2}.
$
Iterating over $k=0,\ldots,K-1$, using
$(1-c\eta_t)^K\le1-c\eta_t$ and
\eqref{eq:coupling_freezing_bound}, we obtain
\begin{equation}
\label{eq:round_coupling_recursion}
\left(\E\|\btheta_t-\bvartheta_t\|^2\right)^{1/2} \le(1-c\eta_t) \left(\E\|\btheta_{t-1}-\bvartheta_{t-1}\|^2\right)^{1/2}+C\eta_t^2\sqrt{1+\operatorname{tr}(\bGamma_{n,T})}.
\end{equation}

For $t\le t_0$, the original DP-RW-SGD update and the bound on
$\E\|H(\btheta,i,B)\|^2$ give
$\E\|\btheta_{t,k+1}-\btheta^\star\|^2 \le C\{1+\E\|\btheta_{t,k}-\btheta^\star\|^2 +\operatorname{tr}(\bGamma_{n,T})\}$.
Since $\btheta_0$ is fixed, $\|\btheta_0-\btheta^\star\|^2\le C$.
Iterating over the first $Kt_0$ local updates gives
$\max_{1\le t\le t_0}\E\|\btheta_t-\btheta^\star\|^2 \le C\{1+\operatorname{tr}(\bGamma_{n,T})\}$.
Together with Lemma~\ref{lem:shadow_finite_time_stability},
this yields, for $t\le t_0$,
$\E\|\btheta_t-\bvartheta_t\|^2 \le2\E\|\btheta_t-\btheta^\star\|^2 +2\E\|\bvartheta_t-\btheta^\star\|^2\le C\{1+\operatorname{tr}(\bGamma_{n,T})\}$.
Since $\min_{1\le t\le t_0}\eta_t>0$,
\begin{equation}
\label{eq:initial_coupling_bound}
\max_{1\le t\le t_0}\eta_t^{-2} \E\|\btheta_t-\bvartheta_t\|^2 \le C\{1+\operatorname{tr}(\bGamma_{n,T})\}.
\end{equation}

For $t>t_0$, iterating \eqref{eq:round_coupling_recursion}
and applying Lemma~\ref{lem:contraction_convolution}
with $p=2$ and \eqref{eq:initial_coupling_bound} give
$
    \left(\E\|\btheta_t-\bvartheta_t\|^2\right)^{1/2} \le Q_{t_0+1:t} \left(\E\|\btheta_{t_0}-\bvartheta_{t_0}\|^2\right)^{1/2} +C\sqrt{1+\operatorname{tr}(\bGamma_{n,T})} \sum_{s=t_0+1}^tQ_{s+1:t}\eta_s^2
    \le C\sqrt{1+\operatorname{tr}(\bGamma_{n,T})} \{e^{-c't^{1-\alpha}}+\eta_t\}\le C\eta_t\sqrt{1+\operatorname{tr}(\bGamma_{n,T})},
$
where the last inequality follows from
$e^{-c't^{1-\alpha}}=O(\eta_t)$.
Squaring both sides proves (i) under population sampling.

For the modified empirical recursion, define
$\bvartheta^{(R)}_{t,k,\mathcal D}$ as in
\eqref{eq:intermediate_shadow_update}, replacing $H$ by
$H^{(R)}$. On $E_n^{(R)}$,
Lemma~\ref{lem:empirical_ball_modification} gives
$(\mu/2)$-strong convexity of $f_{i,\mathcal D}^{(R)}$
and the gradient Lipschitz bound $L_i(z)+C$.
By \eqref{eq:stability_empirical_lipschitz_inputs}
and \eqref{eq:uniform_empirical_inputs} with $q=2$,
for any fixed $\btheta,\bvartheta\in\mathbb R^d$, we obtain
$
    \E_{\mathcal D} \{\|H^{(R)}(\btheta,i,B)-H^{(R)}(\bvartheta,i,B)\|^2 \mid S_t=i\} 
    \le C\|\btheta-\bvartheta\|^2 \quad\text{and}\quad
    \E_{\mathcal D} \{\|H^{(R)}(\btheta,i,B)\|^2\mid S_t=i\} \le C(1+\|\btheta-\btheta^\star_{\mathcal D}\|^2).
$
Thus \eqref{eq:coupling_batch_noise_bound} holds conditionally
on $\mathcal D$ with $\mu$ replaced by $\mu/2$ and $L_H^2$
by $C$. The empirical bound in
Lemma~\ref{lem:shadow_finite_time_stability} then gives
\eqref{eq:within_round_shadow_bound} and
\eqref{eq:coupling_freezing_bound} for the modified iterates.
Consequently, \eqref{eq:round_coupling_recursion} holds
with conditional expectations and constants independent
of $\mathcal D\in E_n^{(R)}$.
Since $\|\btheta_0-\btheta^\star_{\mathcal D}\| \le\|\btheta_0-\btheta^\star\|+\nu_n$,
\eqref{eq:initial_coupling_bound} also holds uniformly
over $E_n^{(R)}$.
Applying Lemma~\ref{lem:contraction_convolution} with $p=2$
yields
$\sup_{\mathcal D\in E_n^{(R)}}\E_{\mathcal D} \|\btheta^{(R)}_{t,\mathcal D} -\bvartheta^{(R)}_{t,\mathcal D}\|^2 \le C\eta_t^2\{1+\operatorname{tr}(\bGamma_{n,T})\}$.

\textit{(ii)} Since
$\operatorname{tr}(\bGamma_{n,T}) \le d\sup_{n,T}\|\bGamma_{n,T}\|_{\rm op}<\infty$,
Minkowski's inequality and (i) give
$$
\left(\E\|\sqrt T(\bar\btheta_T-\bar\bvartheta_T)\|^2\right)^{1/2} \le\frac1{\sqrt T}\sum_{t=1}^T \left(\E\|\btheta_t-\bvartheta_t\|^2\right)^{1/2} \le\frac C{\sqrt T}\sum_{t=1}^T\eta_t \le CT^{1/2-\alpha}\to0
$$
by $\eta_t=\eta_0t^{-\alpha}$ and $\alpha>1/2$.
Similarly,
$$\sup_{\mathcal D\in E_n^{(R)}} \left(\E_{\mathcal D}\|\sqrt T (\bar\btheta^{(R)}_{T,\mathcal D} -\bar\bvartheta^{(R)}_{T,\mathcal D})\|^2\right)^{1/2} \le CT^{1/2-\alpha}\to0.$$
Both conclusions follow from Markov's inequality.
\end{proof}

\paragraph{Comparison with the unmodified empirical trajectory.}
We now show that the results for the modified iterates also
apply to the original loss $\ell$. Suppose
$\sup_{n,T}\|\bGamma_{n,T}\|_{\rm op}<\infty$ and use the
same initial parameter, random walk client visits, mini-batches, and
Gaussian perturbations for both losses.
By Lemmas~\ref{lem:unified_shadow_moment_rates}
and~\ref{lem:unified_original_shadow_coupling},
uniformly over $\mathcal D\in E_n^{(R)}$,
$\E_{\mathcal D}\|\bvartheta^{(R)}_{t,\mathcal D} -\btheta^\star_{\mathcal D}\|^4\le C\eta_t^2$ and $\E_{\mathcal D}\|\btheta^{(R)}_{t,\mathcal D} -\bvartheta^{(R)}_{t,\mathcal D}\|^2\le C\eta_t^2$.
Moreover, since
$\btheta^{(R)}_{t,k,\mathcal D}-\btheta^{(R)}_{t-1,\mathcal D} =-\eta_t\sum_{j=0}^{k-1} \{H^{(R)}(\btheta^{(R)}_{t,j,\mathcal D},S_t,B_{t,j}) +\bzeta_{t,j}\}$,
the conditional second-moment bound for $H^{(R)}$ in the
proof of Lemma~\ref{lem:unified_original_shadow_coupling}
and the fixed number $K$ of local updates give
$\max_{0\le k\le K}\E_{\mathcal D} \|\btheta^{(R)}_{t,k,\mathcal D} -\btheta^{(R)}_{t-1,\mathcal D}\|^2\le C\eta_t^2$.

Since $\|\btheta^\star_{\mathcal D}-\btheta^\star\|\le\nu_n$
and $\sum_{t\ge1}\eta_t^2<\infty$, the triangle inequality,
Markov's inequality, and a union bound give
$$
\Pr_{\mathcal D}\!\left\{ \max_{t\le T}\|\bvartheta^{(R)}_{t,\mathcal D} -\btheta^\star\|>R \ \text{or} 
\max_{t\le T,\,k\le K} \|\btheta^{(R)}_{t,k,\mathcal D}-\btheta^\star\|>R \right\}
\le C\sum_{t\ge1}\eta_t^2 (R^{-4}+R^{-2})\le C/R^2.
$$

By Lemma~\ref{lem:empirical_ball_modification},
$H^{(R)}(\btheta,i,B)=H(\btheta,i,B)$ whenever
$\|\btheta-\btheta^\star\|\le R$.
Thus the modified and unmodified iterates coincide as long
as they remain in this ball. Consequently,
\begin{equation}
\label{eq:empirical_path_comparison}
\sup_{\mathcal D\in E_n^{(R)}}\Pr_{\mathcal D}\!\left\{ (\btheta^{(R)}_{t,k,\mathcal D},\bvartheta^{(R)}_{t,\mathcal D}) \ne(\btheta_{t,k,\mathcal D},\bvartheta_{t,\mathcal D}) \text{ for some }t\le T,\ k\le K\right\} \le C/R^2.
\end{equation}
Whenever all iterates remain in the ball, their PR averages
and OBM estimates coincide. Since the ball is convex,
the PR averages also remain in the ball, so the online
plug-in estimates coincide when computed using the same
mini-batches and Gaussian perturbations.
We can therefore prove convergence in probability and
in distribution for the original iterates by first letting
$n,T\to\infty$ for fixed $R$ and then letting $R\to\infty$.
\subsection{Proof of Proposition~\ref{prop:private_pr_mse_explicit}}
\label{app:private_pr_mse_explicit}

Equation~\eqref{eq:empirical_path_comparison} bounds the probability
that the original and modified iterates differ. To bound the mean
squared error, we also need to control the size of the error on
that event. We therefore work directly with the original private
iterates. We first bound their moments for any noise variance.
We then determine a sufficient variance for privacy and substitute
it into the bound for the PR average.

Throughout this subsection, write $\bfe_t=\btheta_t^{\rm priv}-\btheta^\star$
and $V=1+d\sigma_{n,T}^2$.

\begin{samepage}
\begin{lemma}[Unconditional moments of the original recursion]
\label{lem:actual_private_pr_moments}
Suppose Assumptions~\ref{ass:routing_setup}--\ref{ass:dp_sensitivity} hold.
Use the finite-dataset sampling regime of
Section~\ref{subsec:sampling_regimes}, with $n_i/n\to q_i>0$, in
Algorithm~\ref{alg:rw_dp_sgd}. For all sufficiently large $n$ and
$1\le t\le T$, the original iterates satisfy
\begin{align}
 &\E\|\btheta_t^{\rm priv}-\btheta^\star\|^2
   \le C\{(1+d\sigma_{n,T}^2)\eta_t+n^{-1}\}\quad\text{and}
   \label{eq:actual_private_second_moment}\\
 &\E\|\btheta_t^{\rm priv}-\btheta^\star\|^4
   \le C\{(1+d\sigma_{n,T}^2)^2\eta_t^2+n^{-2}\}.
   \label{eq:actual_private_fourth_moment}
\end{align}
\end{lemma}
\end{samepage}

\begin{proof}
It suffices to prove \eqref{eq:actual_private_fourth_moment}, since
$\E\|\bfe_t\|^2\le(\E\|\bfe_t\|^4)^{1/2}$.
We first bound the iterates at all local updates. We then compare
the $K$ gradients in each round with those evaluated at its initial
parameter and use the Poisson equation to account for dependent
random walk client visits.

\smallskip\noindent\textit{Step 1.}
Recall $m_{i,\mathcal D}=g_{i,\mathcal D}-g_i$.
Replacing $z$ by $z'$ in a batch changes its mean gradient by
$\{\nabla_{\btheta}\ell(\btheta,i,z)-\nabla_{\btheta}\ell(\btheta,i,z')\}/b$.
By Assumption~\ref{ass:dp_sensitivity}, averaging first over
$z'\sim P_i$ and then over the local observations gives
\begin{equation}
\label{eq:sensitivity_global_gradient_growth}
\|\nabla_{\btheta}\ell(\btheta,i,z)-g_i(\btheta)\|\le b\Delta_{\rm DP}\quad\text{and}\quad \|m_{i,\mathcal D}(\btheta)\|\le b\Delta_{\rm DP}.
\end{equation}
The first bound also holds with $H(\btheta,i,B)$ in place of
$\nabla_{\btheta}\ell(\btheta,i,z)$ for every batch $B$.

Fix $\mathcal D$ and the random walk client visits $S_{1:T}$. In round $t$,
write $i=S_t$ and recall that $\bu_i=g_i(\btheta^\star)$.
Adding and subtracting $g_i(\btheta_{t,k}^{\rm priv})-\bu_i$
in the local update gives
$$
    \btheta_{t,k+1}^{\rm priv}-\btheta^\star =\btheta_{t,k}^{\rm priv}-\btheta^\star -\eta_t\{g_i(\btheta_{t,k}^{\rm priv})-g_i(\btheta^\star)\}
    -\eta_t\{H(\btheta_{t,k}^{\rm priv},i,B_{t,k}) -g_i(\btheta_{t,k}^{\rm priv})+\bu_i\}-\eta_t\bzeta_{t,k}.
$$
For $\eta_t\le\mu/L_H^2$, \eqref{eq:monotone_contraction} with
$F=g_i$ and \eqref{eq:sensitivity_global_gradient_growth} give
$$
    \|\btheta_{t,k}^{\rm priv}-\btheta^\star -\eta_t\{g_i(\btheta_{t,k}^{\rm priv})-g_i(\btheta^\star)\}\| \le\sqrt{1-\mu\eta_t}\,\|\btheta_{t,k}^{\rm priv}-\btheta^\star\| \le(1-\mu\eta_t/2)\|\btheta_{t,k}^{\rm priv}-\btheta^\star\| 
$$
and
$$
    \|H(\btheta_{t,k}^{\rm priv},i,B_{t,k})-g_i(\btheta_{t,k}^{\rm priv})+\bu_i\| \le b\Delta_{\rm DP}+\max_j\|\bu_j\|.
$$

To see how these bounds accumulate, let
$x_{t,k}=(\E_{\mathcal D}[\|\btheta_{t,k}^{\rm priv}-\btheta^\star\|^4 \mid S_{1:T}])^{1/4}$. Since
$\E\|\bzeta_{t,k}\|^4=d(d+2)\sigma_{n,T}^4\le 3V^2$,
Minkowski's inequality gives
$
x_{t,k+1} \le(1-\mu\eta_t/2)x_{t,k}+C\eta_t\sqrt V =(1-\mu\eta_t/2)x_{t,k} +\frac{\mu\eta_t}{2}\,\frac{2C\sqrt V}{\mu} \le\max\{x_{t,k},2C\sqrt V/\mu\}.
$
The last inequality holds because the two weights are nonnegative
and sum to one. 
Choose a fixed $t_0$ such that $\eta_t\le\mu/L_H^2$
for $t>t_0$. For $t\le t_0$, the Lipschitz bound on $g_i$ gives
$x_{t,k+1}\le(1+L_H\eta_t)x_{t,k}+C\eta_t\sqrt V$.
Starting from $x_{1,0}=\|\btheta_0-\btheta^\star\|$, at most $Kt_0$
such updates give $x_{t,k}\le C\sqrt V$. Since $x_{t+1,0}=x_{t,K}$,
the maximum bound extends this estimate to all $t\le T$.

For the displacement within a round, use
$\|H(\btheta,i,B)\|\le b\Delta_{\rm DP}+\|\bu_i\|+ L_H\|\btheta-\btheta^\star\|$. Summing the first $k$ updates gives
$\left(\E_{\mathcal D}[\|\btheta_{t,k}^{\rm priv} -\btheta_{t-1}^{\rm priv}\|^4\mid S_{1:T}]\right)^{1/4} \le\eta_t\sum_{j<k}(L_H x_{t,j}+C\sqrt V)\le C\eta_t\sqrt V$.
Thus, uniformly in the datasets and random walk client visits,
\begin{equation}
\label{eq:private_local_fourth}
\begin{aligned}
    &\max_{1\le t\le T,\,0\le k\le K} \E_{\mathcal D}[\|\btheta_{t,k}^{\rm priv}-\btheta^\star\|^4\mid S_{1:T}] \le CV^2\quad\text{and}\\
    &\max_{0\le k\le K} \E_{\mathcal D}[\|\btheta_{t,k}^{\rm priv}-\btheta_{t-1}^{\rm priv}\|^4\mid S_{1:T}] \le C\eta_t^4 V^2.
\end{aligned}
\end{equation}

\smallskip\noindent\textit{Step 2.}
As in Lemma~\ref{lem:unified_original_shadow_coupling}, evaluate
all $K$ gradients at the start of the round and keep the difference
explicit. Summing the local updates gives
\begin{equation}
\label{eq:actual_frozen_round_for_mse}
\bfe_t=\bfe_{t-1}-\eta_t\{K g_{S_t}(\btheta_{t-1}^{\rm priv}) +K m_{S_t,\mathcal D}(\btheta_{t-1}^{\rm priv})+\bxi_t\} +\bA_t,
\end{equation}
where
$
    \bxi_t:=\sum_{k<K} \{H(\btheta_{t-1}^{\rm priv},S_t,B_{t,k}) -g_{S_t,\mathcal D}(\btheta_{t-1}^{\rm priv})+\bzeta_{t,k}\} 
$
and
$
    \bA_t:=-\eta_t\sum_{k<K} \{H(\btheta_{t,k}^{\rm priv},S_t,B_{t,k}) -H(\btheta_{t-1}^{\rm priv},S_t,B_{t,k})\}.
$
Uniform batch sampling and independent Gaussian noise give
$\E_{\mathcal D}(\bxi_t\mid\mathcal F_{t,0})=0$.
By \eqref{eq:sensitivity_global_gradient_growth}, each difference
$H-g_{S_t,\mathcal D}$ has norm at most $2b\Delta_{\rm DP}$, so
$\E_{\mathcal D}(\|\bxi_t\|^4\mid\mathcal F_{t,0})\le CV^2$.

For $i=S_t$, the current batch is drawn after both evaluation
points in $\bA_t$ are known. By Jensen's inequality and
Assumption~\ref{ass:sample_level_regularity}.2,
$$
\E_{\mathcal D}\!\left[ \|H(\btheta_{t,k}^{\rm priv},i,B_{t,k})-H(\btheta_{t-1}^{\rm priv},i,B_{t,k})\|^4 \,\middle|\,\mathcal F_{t,k},S_{1:T}\right]  \\\le\|\btheta_{t,k}^{\rm priv}-\btheta_{t-1}^{\rm priv}\|^4 \frac1{n_i}\sum_j L_i(Z_{ij})^4.
$$
Taking expectations conditional on $\mathcal D,S_{1:T}$ and
using \eqref{eq:private_local_fourth} for each $k$ gives
$$
    \E_{\mathcal D}[\|\bA_t\|^4\mid S_{1:T}] \le C\eta_t^4\sum_{k<K} \E_{\mathcal D}[\|\btheta_{t,k}^{\rm priv}-\btheta_{t-1}^{\rm priv}\|^4 \mid S_{1:T}]\,\frac1{n_i}\sum_j L_i(Z_{ij})^4
    \le C\eta_t^8 V^2\,\frac1{n_i}\sum_j L_i(Z_{ij})^4.
$$
Since $S_t$ is independent of the data and $\max_i\E L_i(Z_i)^4<\infty$,
averaging over $\mathcal D,S_{1:T}$ and applying Cauchy--Schwarz gives
\begin{equation}
\label{eq:actual_frozen_round_remainder_moments}
\E\|\bA_t\|^4\le C\eta_t^8 V^2\quad\text{and}\quad \E\|\bA_t\|^2\le(\E\|\bA_t\|^4)^{1/2}\le C\eta_t^4 V.
\end{equation}

\smallskip\noindent\textit{Step 3.}
We now account for the difference between empirical and population
gradients. On a fixed ball $\mathcal B=\overline B(\btheta^\star,r)$,
put $\beta_{\mathcal D}=\max_i\sup_{\btheta\in\mathcal B} \|m_{i,\mathcal D}(\btheta)\|$. At $\btheta^\star$, independence and
Assumption~\ref{ass:sample_level_regularity}.3 give
$\E\|m_{i,\mathcal D}(\btheta^\star)\|^4\le C(n_i+n_i^2)/n_i^4$,
since only terms with four equal indices or two pairs remain
in the fourth-moment expansion. By \eqref{eq:empirical_increment_fourth_moment},
$
\E\beta_{\mathcal D}^4 \le 8\sum_i\left\{\E\|m_{i,\mathcal D}(\btheta^\star)\|^4+ \E\sup_{\btheta\in\mathcal B} \|m_{i,\mathcal D}(\btheta)-m_{i,\mathcal D}(\btheta^\star)\|^4\right\} \le C\sum_i(1+r^4)/n_i^2\le C/n^2,
$
where $M$ is fixed and $n_i/n\to q_i>0$.

The gradient $\bu_{S_t}$ need not have mean zero given $S_{t-1}$.
To obtain a term with conditional mean zero, we use the same
correction as in \eqref{eq:shadow_poisson_operator}. Let
$v(i)=K\sum_j(\bR_{\rm rw})_{ij}\bu_j$ and
$\bfe_t'=\bfe_t-\eta_tv(S_t)$. Since $\sum_i\pi_i\bu_i=0$ and
$\bP\bR_{\rm rw}=\bR_{\rm rw}-(\bP-\mathbf1\bpi^\top)$, we obtain
$\sum_jp_{ij}\{K\bu_j+v(j)\}=v(i)$. For $t\ge2$, put
$\bN_t=K\bu_{S_t}+v(S_t)-v(S_{t-1})+\bxi_t$.
Since $\mathcal G_{t-1}\subseteq\mathcal F_{t,0}$, Step 2 gives
$\E_{\mathcal D}(\bxi_t\mid\mathcal G_{t-1})=0$. Hence
$\E_{\mathcal D}(\bN_t\mid\mathcal G_{t-1}) =\sum_j p_{S_{t-1},j}\{K\bu_j+v(j)\}-v(S_{t-1})=0$.
Substituting into \eqref{eq:actual_frozen_round_for_mse} gives

\begin{align*}
\bfe_t'={}&\bfe_{t-1}'
 -K\eta_t\{g_{S_t}(\btheta^\star+\bfe_{t-1}')-\bu_{S_t}\}
 -\eta_t\bN_t\\
&-K\eta_t m_{S_t,\mathcal D}(\btheta_{t-1}^{\rm priv})
 +(\eta_{t-1}-\eta_t)v(S_{t-1})+\bA_t\\
&-K\eta_t\{g_{S_t}(\btheta_{t-1}^{\rm priv})
 -g_{S_t}(\btheta^\star+\bfe_{t-1}')\}.
\end{align*}
Since $\eta_t=\eta_0t^{-\alpha}$, $\alpha<1$, and
$\btheta_{t-1}^{\rm priv}-\btheta^\star-\bfe_{t-1}'
=\eta_{t-1}v(S_{t-1})$,
\begin{align*}
 |\eta_{t-1}-\eta_t|\,\|v(S_{t-1})\|
 &\le Ct^{-\alpha-1}\le C\eta_t^2,\\
 K\eta_t\|g_{S_t}(\btheta_{t-1}^{\rm priv})
 -g_{S_t}(\btheta^\star+\bfe_{t-1}')\|
 &\le C\eta_t\eta_{t-1}\le C\eta_t^2.
\end{align*}

Since $\eta_t=\eta_0t^{-\alpha}$ and $\alpha<1$, we have 
$
|\eta_{t-1}-\eta_t|\,\|v(S_{t-1})\|\le Ct^{-\alpha-1}\le C\eta_t^2\;\text{and}\;
K\eta_t\|g_{S_t}(\btheta_{t-1}^{\rm priv}) -g_{S_t}(\btheta^\star+\bfe_{t-1}')\| \le K L_H\eta_t\eta_{t-1}\max_i\|v(i)\|\le C\eta_t^2.
$

For any fixed $a>0$, choose $r$ sufficiently large that
$r\ge\eta_1\max_i\|v(i)\|+b\Delta_{\rm DP}/a$.
Outside $\mathcal B$, $\|\bfe_{t-1}'\|\ge r-\eta_1\max_i\|v(i)\|$.
Thus inside and outside the ball, respectively, we have the bounds
$\beta_{\mathcal D}$ and $a\|\bfe_{t-1}'\|$ for the empirical error.
In particular,
$\|m_{S_t,\mathcal D}(\btheta_{t-1}^{\rm priv})\| \le\beta_{\mathcal D}+a\|\bfe_{t-1}'\|$.

\smallskip\noindent\textit{Step 4.}
We now show how the moment bound decreases with $t$.
We use the fourth-power expansion from the proof of
\eqref{eq:unified_shadow_conditional_moment}. For any vectors $x,y$,
$\|x+y\|^4\le\|x\|^4+4\|x\|^2\langle x,y\rangle +C\{\|x\|^2\|y\|^2+\|y\|^4\}$.
Take $x=\bfe_{t-1}'$ and $y=\bfe_t'-\bfe_{t-1}'$.
Because $x$ is $\mathcal G_{t-1}$-measurable,
$\E[\|x\|^2\langle x,\bN_t\rangle]=0$.
By strong convexity,
$\langle x,g_{S_t}(\btheta^\star+x)-\bu_{S_t}\rangle\ge\mu\|x\|^2$.
Substituting the recursion in Step 3 therefore gives
\begin{align*}
 4\E[\|x\|^2\langle x,y\rangle]
 &\le -4K(\mu-a)\eta_t\E\|x\|^4
 +4K\eta_t\E(\|x\|^3\beta_{\mathcal D})+4\E\{\|x\|^3(C\eta_t^2+\|\bA_t\|)\}.
\end{align*}

For any small $\epsilon>0$, Young's inequality gives
\begin{align*}
 &\eta_t\|x\|^3\beta_{\mathcal D}
 \le\epsilon\eta_t\|x\|^4
 +C_\epsilon\eta_t\beta_{\mathcal D}^4,\\
 &\|x\|^3(C\eta_t^2+\|\bA_t\|)
 \le\epsilon\eta_t\|x\|^4
 +C_\epsilon\eta_t^{-3}(\eta_t^8+\|\bA_t\|^4).
\end{align*}
By \eqref{eq:private_local_fourth} with $k=K$,
$\E\|y\|^4\le C\E\|\btheta_t^{\rm priv}-\btheta_{t-1}^{\rm priv}\|^4 +C(\eta_t^4+\eta_{t-1}^4)\max_i\|v(i)\|^4\le C\eta_t^4V^2$.
Thus $\E(\|x\|^2\|y\|^2)\le\epsilon\eta_t\E\|x\|^4+ C_\epsilon\eta_t^{-1}\E\|y\|^4$. The two error terms satisfy
$\eta_t^{-3}(\eta_t^8+\E\|\bA_t\|^4)\le C\eta_t^5 V^2$ and $\eta_t^{-1}\E\|y\|^4\le C\eta_t^3 V^2$
by \eqref{eq:actual_frozen_round_remainder_moments} and the bound on $\E\|y\|^4$.
Taking $a<\mu/2$ and then $\epsilon$ sufficiently small, we obtain
for large $t$, using $\E\beta_{\mathcal D}^4\le C/n^2$,
$\E\|\bfe_t'\|^4\le(1-c\eta_t)\E\|\bfe_{t-1}'\|^4+ C\eta_t n^{-2}+C\eta_t^3 V^2$.

For $A\ge C/c$, let $x_t=\max\{\E\|\bfe_t'\|^4-A/n^2,0\}$.
Since $(1-c\eta_t)A/n^2+C\eta_t/n^2\le A/n^2$, we have 
$x_t\le(1-c\eta_t)x_{t-1}+C\eta_t^3V^2$ when $0\le c\eta_t\le1/2$.
Apply Lemma~\ref{lem:contraction_convolution} with $p=3$.
The initial fourth moments are $O(V^2)$ by \eqref{eq:private_local_fourth}.
The contribution of these initial moments is at most
$CV^2e^{-c' t^{1-\alpha}}\le CV^2\eta_t^2$.
Thus $\E\|\bfe_t'\|^4\le C(V^2\eta_t^2+n^{-2})$.
Since $\|\bfe_t-\bfe_t'\|\le C\eta_t$, the same bound holds for
$\bfe_t$, proving \eqref{eq:actual_private_fourth_moment} and hence
\eqref{eq:actual_private_second_moment}.
\end{proof}

\begin{proof}[Proof of Proposition~\ref{prop:private_pr_mse_explicit}]
We first choose the noise variance to meet the privacy budget.
We then bound the mean squared error of the PR average for any
variance and substitute the calibrated value.

\smallskip\noindent\textit{Step 1.}
Set $L=\log(1/\delta)$ and $\lambda=2+\lceil2L/\varepsilon\rceil$,
so $L/(\lambda-1)\le\varepsilon/2$.
We show that the single-query bound in \eqref{eq:fixed_size_gaussian_rdp}
satisfies
\begin{equation}
\label{eq:rdp_envelope_with_threshold}
z^2\ge C\{1+\lambda/\log(1+1/(\lambda\gamma))\} \quad\Longrightarrow\quad \rho(\lambda;\gamma,z)\le C'\lambda\gamma^2/z^2.
\end{equation}
For $Z\sim N(0,1)$, let $R_z=\exp\{Z/z-1/(2z^2)\}$.
The binomial formula gives $\mathsf B_z(p)=\E(R_z-1)^p$ for even $p$.
Since $\E R_z^{2p}=\exp\{p(2p-1)/z^2\}$ and
$\E|Z|^{2p}=(2p-1)!!\le(2p)^p$, the inequality
$|e^x-1|\le |x|(1+e^x)$ and Cauchy--Schwarz give, for $z\ge1$, 
$
\{\E|R_z-1|^p\}^{1/p} \le\{\E|Z/z-1/(2z^2)|^{2p}\}^{1/(2p)} \{1+(\E R_z^{2p})^{1/(2p)}\} \le C\sqrt p\,z^{-1}e^{p/z^2}.
$
Inside the logarithm in \eqref{eq:fixed_size_gaussian_rdp}, the term
with $j=2$ is at most $C(\lambda\gamma/z)^2$ since
$e^{1/z^2}-1\le(e-1)/z^2$.
For $3\le j\le\lambda$, put $p_-=2\lfloor j/2\rfloor$ and
$p_+=2\lceil j/2\rceil$. Using $p_-+p_+=2j$ and
$\binom{\lambda}{j}\le(e\lambda/j)^j$, we obtain
$
4\gamma^j\binom{\lambda}{j} \{\mathsf B_z(p_-)\mathsf B_z(p_+)\}^{1/2} \le 4(e\lambda\gamma/j)^j(C\sqrt j/z)^j e^{(p_-^2+p_+^2)/(2z^2)} \le 4\{C\lambda\gamma/(z\sqrt j)\}^j e^{2j^2/z^2}.
$

Put $h=\log(1+1/(\lambda\gamma))$.
Since $j^2\le3\lambda(j-2)$, the condition in
\eqref{eq:rdp_envelope_with_threshold} gives
$2j^2/z^2\le h(j-2)/4$ for a sufficiently large constant.
Also, $(\lambda\gamma)^2 e^{h/2}\le\sqrt2(1+\lambda/h)$.
For $\lambda\gamma\le1$ the left side is at most $\sqrt2$,
and otherwise use $h\le1/(\lambda\gamma)$ and $\gamma\le1$.
Increasing the constant in the condition makes
$C\lambda\gamma e^{h/4}/z\le1/2$.
For a suitable constant $C_1$, the sum over $j\ge3$ is therefore at most
$C(\lambda\gamma/z)^2\sum_{j=3}^\lambda \left(\frac{C_1\lambda\gamma e^{h/4}}z\right)^{j-2} \le C(\lambda\gamma/z)^2\sum_{j=3}^\infty 2^{-(j-2)}$.
Using $\log(1+x)\le x$ and dividing by $\lambda-1$ proves
\eqref{eq:rdp_envelope_with_threshold}.

Taking $z=\sigma_{n,T}/\Delta_{\rm DP}$,  if
$
\sigma_{n,T}^2\ge C\Delta_{\rm DP}^2 \left\{1+\frac{\lambda}{\log(1+1/(\lambda\gamma))} +\frac{KT\lambda\gamma^2}{\varepsilon}\right\}
$ , we have 
$KT\rho(\lambda;\gamma,z)\le\varepsilon/2.$ 
Since $\gamma\le C/n$, $\lambda\asymp L/\varepsilon$, and
$L\ge\log n$ eventually, the right side is bounded above by
$C\{L/[\varepsilon\log(1+n\varepsilon/L)]+TL/(n^2\varepsilon^2)\}$.
Here we used $\log(1+x/c)\ge c^{-1}\log(1+x)$ for $c\ge1$.
Proposition~\ref{prop:trajectory_dp_guarantee} therefore gives
$(\varepsilon,\delta)$-DP under \eqref{eq:private_pr_noise_envelope}.

\smallskip\noindent\textit{Step 2.}
We separate the sampling error at $\btheta^\star$ from the
variation across random walk client visits. Keep $\bxi_t$ and $\bA_t$
from \eqref{eq:actual_frozen_round_for_mse} and define
$\bmm_{\mathcal D}^\star :=\sum_i\pi_i m_{i,\mathcal D}(\btheta^\star) =g_{\mathcal D}(\btheta^\star)$ and $h_{i,\mathcal D}(\btheta) :=K\{g_i(\btheta)-g(\btheta) +m_{i,\mathcal D}(\btheta^\star)-\bmm_{\mathcal D}^\star\}$.
Then $\sum_i\pi_i h_{i,\mathcal D}(\btheta)=0$ and
$Kg_{i,\mathcal D}(\btheta)=Kg(\btheta)+K\bmm_{\mathcal D}^\star+ h_{i,\mathcal D}(\btheta)+K\{m_{i,\mathcal D}(\btheta)-m_{i,\mathcal D}(\btheta^\star)\}$.
As in the proof of Lemma~\ref{lem:shadow_pr_linearization},
divide \eqref{eq:actual_frozen_round_for_mse} by $\eta_t$ and use
$\sum_{t=1}^T\eta_t^{-1}(\bfe_{t-1}-\bfe_t) =\eta_1^{-1}\bfe_0-\eta_T^{-1}\bfe_T+ \sum_{t<T}(\eta_{t+1}^{-1}-\eta_t^{-1})\bfe_t$.
Since $\sum_{t=1}^T\bfe_{t-1}=\sum_{t=1}^T\bfe_t+\bfe_0-\bfe_T$,
we obtain
\begin{equation}
\label{eq:private_sampling_exact_decomposition}
\begin{aligned}
    &K\bG(\bar{\btheta}_T^{\rm priv}-\btheta^\star)+K\bmm_{\mathcal D}^\star\\
    &=\frac1T\left\{\eta_1^{-1}\bfe_0-\eta_T^{-1}\bfe_T +\sum_{t<T}(\eta_{t+1}^{-1}-\eta_t^{-1})\bfe_t+K\bG(\bfe_T-\bfe_0)\right\}\\
    &\quad-\frac KT\sum_{t=1}^T \{g(\btheta_{t-1}^{\rm priv})-\bG\bfe_{t-1}\}\\
    &\quad-\frac KT\sum_{t=1}^T \{m_{S_t,\mathcal D}(\btheta_{t-1}^{\rm priv}) -m_{S_t,\mathcal D}(\btheta^\star)\}\\
    &\quad-\frac1T\sum_{t=1}^T \{h_{S_t,\mathcal D}(\btheta_{t-1}^{\rm priv})+\bxi_t\} +\frac1T\sum_{t=1}^T\eta_t^{-1}\bA_t.
\end{aligned}
\end{equation}

We bound the terms on the right in the next two steps.

\smallskip\noindent\textit{Step 3.}
To account for dependent random walk client visits, apply the calculation
in \eqref{eq:population_explicit_poisson_solution}--\eqref{eq:shadow_poisson_operator}
to $h_{i,\mathcal D}$. Specifically, set
$U_{\mathcal D}^h(\btheta,i)=h_{i,\mathcal D}(\btheta) +\sum_j(\bR_{\rm rw})_{ij}h_{j,\mathcal D}(\btheta)$.
Then $(\bP U_{\mathcal D}^h)(\btheta,i) =\sum_j(\bR_{\rm rw})_{ij}h_{j,\mathcal D}(\btheta)$.
Both functions are uniformly Lipschitz in $\btheta$ and bounded
by $C(1+\|\btheta-\btheta^\star\|)$, since $h_{i,\mathcal D}$ is
$2KL_H$-Lipschitz and
$\|h_{i,\mathcal D}(\btheta^\star)\|\le K\|\bu_i\|+2Kb\Delta_{\rm DP}$
by \eqref{eq:sensitivity_global_gradient_growth}.

For $t\ge2$, define
$\bM_{t,\mathcal D}^h :=U_{\mathcal D}^h(\btheta_{t-1}^{\rm priv},S_t) -(\bP U_{\mathcal D}^h)(\btheta_{t-1}^{\rm priv},S_{t-1})$ and $\bM_{1,\mathcal D}^h:=0$.
By construction,
$\E_{\mathcal D}(\bM_{t,\mathcal D}^h\mid\mathcal G_{t-1})=0$
and $\E_{\mathcal D}(\bxi_t\mid\mathcal F_{t,0})=0$.
Since $\mathcal G_{t-1}\subseteq\mathcal F_{t,0}$, the sum
$\bM_{t,\mathcal D}^h+\bxi_t$ also has conditional mean zero
given $\mathcal G_{t-1}$. By \eqref{eq:actual_private_second_moment}
and the bound on $\bxi_t$ above, its second moment is at most $CV$.
The cross terms for distinct rounds vanish upon conditioning on the
information available before the later round. Hence
$\E\left\|\sum_{t=1}^T(\bM_{t,\mathcal D}^h+\bxi_t)\right\|^2 =\sum_{t=1}^T\E\|\bM_{t,\mathcal D}^h+\bxi_t\|^2\le CTV$.

As in \eqref{eq:shadow_pr_explicit_remainder}, summing
$h=U_{\mathcal D}^h-\bP U_{\mathcal D}^h$ gives, for $T\ge2$,
$
    \sum_{t=1}^T h_{S_t,\mathcal D}(\btheta_{t-1}^{\rm priv}) =\sum_{t=2}^T\bM_{t,\mathcal D}^h+h_{S_1,\mathcal D}(\btheta_0) +(\bP U_{\mathcal D}^h)(\btheta_1^{\rm priv},S_1) -(\bP U_{\mathcal D}^h)(\btheta_{T-1}^{\rm priv},S_T)+\sum_{t=2}^{T-1} \{(\bP U_{\mathcal D}^h)(\btheta_t^{\rm priv},S_t) -(\bP U_{\mathcal D}^h)(\btheta_{t-1}^{\rm priv},S_t)\}.
$
Since 
$
\left(\E\|(\bP U_{\mathcal D}^h)(\btheta_t^{\rm priv},S_t) -(\bP U_{\mathcal D}^h)(\btheta_{t-1}^{\rm priv},S_t)\|^2\right)^{1/2} \le C\left(\E\|\btheta_t^{\rm priv}-\btheta_{t-1}^{\rm priv}\|^4\right)^{1/4} \le C\eta_t\sqrt V,
$ by  \eqref{eq:private_local_fourth} with $k=K$ and the Lipschitz
bound on $\bP U_{\mathcal D}^h$, 
summing then gives $C\sqrt V\sum_{t<T}\eta_t\le C\sqrt V\,T^{1-\alpha}$.
The initial term $h_{S_1,\mathcal D}(\btheta_0)$ is bounded, and
$\E\|(\bP U_{\mathcal D}^h)(\btheta_s^{\rm priv},S_j)\|^2 \\\le C(1+\E\|\bfe_s\|^2)\le CV$ for $(s,j)=(1,1),(T-1,T)$.

For the terms involving the step sizes, the bound
$|\eta_{t+1}^{-1}-\eta_t^{-1}|\le Ct^{\alpha-1}$ and
\eqref{eq:actual_private_second_moment} imply
\[
\begin{aligned}
 &\eta_T^{-1}(\E\|\bfe_T\|^2)^{1/2}
 +\sum_{t<T}|\eta_{t+1}^{-1}-\eta_t^{-1}|
       (\E\|\bfe_t\|^2)^{1/2}\\
 &\quad\le C\Bigl\{\sqrt V\Bigl(T^{\alpha/2}
 +{\textstyle\sum_{t<T}}t^{\alpha/2-1}\Bigr)
 +n^{-1/2}\Bigl(T^\alpha+{\textstyle\sum_{t<T}}t^{\alpha-1}\Bigr)\Bigr\}
 \le C(\sqrt V\,T^{\alpha/2}+n^{-1/2}T^\alpha).
\end{aligned}
\]
Using Minkowski's inequality, $\|\bG\|_{\rm op}\le L_H$ and
\eqref{eq:actual_frozen_round_remainder_moments}, we obtain
\begin{equation}
\label{eq:actual_pr_unconditional_terms}
\begin{aligned}
    &\left(\E\left\|\frac1T\sum_{t=1}^T \{h_{S_t,\mathcal D}(\btheta_{t-1}^{\rm priv})+\bxi_t\} \right\|^2\right)^{1/2} \le C\sqrt V(T^{-1/2}+T^{-\alpha}+T^{-1}),\\
    &\frac1T\left(\E\left\|\eta_1^{-1}\bfe_0-\eta_T^{-1}\bfe_T +\sum_{t<T}(\eta_{t+1}^{-1}-\eta_t^{-1})\bfe_t+K\bG(\bfe_T-\bfe_0) \right\|^2\right)^{1/2}\\
    &\qquad\le C\{\sqrt V\,T^{-1+\alpha/2}+n^{-1/2}T^{\alpha-1}+T^{-1}\},\quad\text{and}\\
    &\left(\E\left\|\frac1T\sum_{t=1}^T\eta_t^{-1}\bA_t\right\|^2\right)^{1/2} \le\frac1T\sum_{t=1}^T\eta_t^{-1}(\E\|\bA_t\|^2)^{1/2} \le C\sqrt V\,T^{-\alpha}.
\end{aligned}
\end{equation}

\smallskip\noindent\textit{Step 4.}
By independence,
$\E\|\bmm_{\mathcal D}^\star\|^2 =\sum_i(\pi_i^2/n_i)\operatorname{tr}(\bSigma_i)\le C/n$.
Recall $\mathcal B$ and $\beta_{\mathcal D}$ from the proof of
Lemma~\ref{lem:actual_private_pr_moments}.
Inside $\mathcal B$, the difference
$m_{i,\mathcal D}(\btheta)-m_{i,\mathcal D}(\btheta^\star)$
has norm at most $2\beta_{\mathcal D}$. Outside $\mathcal B$,
\eqref{eq:sensitivity_global_gradient_growth} bounds its norm by
$2b\Delta_{\rm DP}\le C\|\btheta-\btheta^\star\|^2$.
Using also the Taylor bound in the proof of
Lemma~\ref{lem:shadow_drift_remainder}, we obtain
$\max_i\|m_{i,\mathcal D}(\btheta)-m_{i,\mathcal D}(\btheta^\star)\| \le2\beta_{\mathcal D}+C\|\btheta-\btheta^\star\|^2$ and $\|g(\btheta)-\bG(\btheta-\btheta^\star)\| \le C\|\btheta-\btheta^\star\|^2$.
By Minkowski's inequality, \eqref{eq:actual_private_fourth_moment},
and $\E\beta_{\mathcal D}^2\le(\E\beta_{\mathcal D}^4)^{1/2}\le C/n$, we have
$$
\begin{aligned}
    &\left(\E\left\|\frac KT\sum_{t=1}^T \{g(\btheta_{t-1}^{\rm priv})-\bG\bfe_{t-1}\}\right\|^2\right)^{1/2}+\left(\E\left\|\frac KT\sum_{t=1}^T \{m_{S_t,\mathcal D}(\btheta_{t-1}^{\rm priv})-m_{S_t,\mathcal D}(\btheta^\star)\} \right\|^2\right)^{1/2}\\
    &\le 2K(\E\beta_{\mathcal D}^2)^{1/2} +\frac CT\sum_{t=1}^T(\E\|\bfe_{t-1}\|^4)^{1/2}\\
    &\le Cn^{-1/2}+\frac CT\left\{\|\bfe_0\|^2+ \sum_{t=1}^{T-1}(V\eta_t+n^{-1})\right\} \le C(n^{-1/2}+VT^{-\alpha}).
\end{aligned}
$$
Since $1/2<\alpha<1$, both $T^{-\alpha}$ and $T^{-1+\alpha/2}$
are at most $T^{-1/2}$, and $T^{\alpha-1}\le1$.
Substituting into \eqref{eq:private_sampling_exact_decomposition}
and using \eqref{eq:actual_pr_unconditional_terms} and
$\|(K\bG)^{-1}\|_{\rm op}\le1/(K\mu)$ gives
$(\E\|\bar\btheta_T^{\rm priv}-\btheta^\star\|^2)^{1/2} \le C\{n^{-1/2}+\sqrt{V/T}+VT^{-\alpha}\}$.
Squaring gives
\begin{equation}
\label{eq:private_pr_mse_before_calibration}
\E\|\bar{\btheta}_T^{\rm priv}-\btheta^\star\|^2 \le C\{n^{-1}+(1+d\sigma_{n,T}^2)/T +(1+d\sigma_{n,T}^2)^2T^{-2\alpha}\}.
\end{equation}
Finally, choose equality in \eqref{eq:private_pr_noise_envelope}.
The assumed lower bound on $T$ gives
$L/\{\varepsilon\log(1+n\varepsilon/L)\}\le CTL/(n^2\varepsilon^2)$.
Since $L\ge\log n$, $\varepsilon\le1$, and $d$ is fixed,
$L/\{\varepsilon\log(1+n\varepsilon/L)\}\ge\log n/\log(1+n)$ for large $n$.
It follows that
$V\le CTL/(n^2\varepsilon^2)$. Substituting into
\eqref{eq:private_pr_mse_before_calibration} yields
$
\E\|\bar{\btheta}_T^{\rm priv}-\btheta^\star\|^2 \le C\left\{\frac1n+\frac{L}{n^2\varepsilon^2} +\frac{T^{2-2\alpha}L^2}{n^4\varepsilon^4}\right\}.
$
If, in addition, $T^{2-2\alpha}L=o(n^2\varepsilon^2)$, the last
term is $o\{L/(n^2\varepsilon^2)\}$, proving the final assertion.
\end{proof}

\section{Central Limit Theory}
\label{app:central_limit_theory}

Building on the results in Appendix~\ref{app:shared_framework},
we establish asymptotic normality of the PR averages under
population and empirical sampling. We first derive the
covariance matrices of the martingale differences and apply
the martingale central limit theorem to the shadow iterates.
We then extend these results to the original DP-RW-SGD iterates.
For finite local datasets, we combine the algorithmic and
sampling errors to characterize the limiting distribution
around $\btheta^\star$ and examine how it depends on $T/n$
and the Gaussian noise variance.

\subsection{Covariance matrices of the martingale differences}

By Lemma~\ref{lem:shadow_pr_linearization}, the limiting
distribution of the PR average is determined by the sum of
the martingale differences evaluated at the corresponding
minimizer. We therefore first derive their covariance matrices
under population and empirical sampling, accounting for the
variation from mini-batch sampling, random walk client visits, and
Gaussian perturbations.

Under empirical sampling, the covariance matrices corresponding
to $\bS_{\rm loc}$, $\bS_{\rm rw}$, and $\bOmega_{\rm alg}$
in Theorem~\ref{thm:algorithmic_clt_population_oracle}
are defined by
$$
\begin{aligned}
    &\bS_{{\rm loc},\mathcal D} =\sum_{i=1}^M\pi_i\frac{n_i-b}{b(n_i-1)} \bSigma_{i,\mathcal D},\\
    &\bS_{{\rm rw},\mathcal D} =\bM_{u,\mathcal D} (\bD_\pi+\bD_\pi\bR_{\rm rw} +\bR_{\rm rw}^\top\bD_\pi)\bM_{u,\mathcal D}^\top,\quad\text{and}\\
    &\bOmega_{{\rm alg},\mathcal D} =\bG_{\mathcal D}^{-1} \{K^{-1}\bS_{{\rm loc},\mathcal D} +\bS_{{\rm rw},\mathcal D}\}\bG_{\mathcal D}^{-\top},
\end{aligned}
$$
where $\bM_{u,\mathcal D}=[\bu_{1,\mathcal D},\ldots, \bu_{M,\mathcal D}]$.

For fixed $K$, suppose the Gaussian perturbation at each
local update has covariance $\bGamma\succeq0$, as in
Definition~\ref{def:shadow_recursions}.
Since the $K$ perturbations within each round are independent,
their sum has covariance $K\bGamma$.
The corresponding covariance matrices for the PR averages
are
\begin{equation}
\label{eq:finite_row_covariance_targets}
\bOmega(\bGamma) =\bOmega_{\rm alg} +K^{-1}\bG^{-1}\bGamma\bG^{-\top}\quad\text{and}\quad \bOmega_{\mathcal D}(\bGamma) =\bOmega_{{\rm alg},\mathcal D} +K^{-1}\bG_{\mathcal D}^{-1}\bGamma \bG_{\mathcal D}^{-\top}.
\end{equation}

For the Gaussian perturbations in Algorithm~\ref{alg:rw_dp_sgd},
$\bGamma_{n,T}=\sigma_{n,T}^2\bI_d$.
When $\sigma_{n,T}^2\to\sigma_\infty^2$, we have
$\bGamma_\infty=\sigma_\infty^2\bI_d$, and hence
$\bOmega(\bGamma_\infty) =\bOmega_{\rm alg} +\frac{\sigma_\infty^2}{K}\bG^{-1}\bG^{-\top} =\bOmega_{\rm alg}+\bOmega_{\rm priv} =\bOmega_{\rm traj}$.

\begingroup\interlinepenalty=10000\begin{lemma}[Covariance matrices of the martingale differences]
\label{lem:root_covariance_identification}
For any fixed Gaussian covariance $\bGamma\succeq0$, recall from
\eqref{eq:poisson_martingale_definition} that
$\bM_t=\mathcal M_t(\btheta^\star)$ and
$\bM_{t,\mathcal D}=\mathcal M_{t,\mathcal D}(\btheta^\star_{\mathcal D})$
for $t\ge2$. Under the corresponding stationary distributions,
their covariance matrices are
\begin{equation}
\label{eq:empirical_root_covariance_decomposition}
\begin{aligned}
    &\bS_{\rm root}(\bGamma) :=\E_{\pi_{\rm aug}}(\bM_t\bM_t^\top) =K\bS_{\rm loc}+K^2\bS_{\rm rw}+K\bGamma\quad\text{and}\\
    &\bS_{{\rm root},\mathcal D}(\bGamma) :=\E_{\pi_{{\rm aug},\mathcal D}} (\bM_{t,\mathcal D}\bM_{t,\mathcal D}^\top) =K\bS_{{\rm loc},\mathcal D}+K^2\bS_{{\rm rw},\mathcal D}+K\bGamma.
\end{aligned}
\end{equation}
Consequently, $(K\bG)^{-1}\bS_{\rm root}(\bGamma)(K\bG)^{-\top} =\bOmega(\bGamma)$ and
$(K\bG_{\mathcal D})^{-1}\bS_{{\rm root},\mathcal D}(\bGamma) (K\bG_{\mathcal D})^{-\top}=\bOmega_{\mathcal D}(\bGamma)$.
\end{lemma}
\endgroup

\begin{proof}
We first consider population sampling. Recall that
$\bu_i=g_i(\btheta^\star)$,
$\bM_u=[\bu_1,\ldots,\bu_M]$, and
$\bD_\pi=\operatorname{diag}(\pi_1,\ldots,\pi_M)$.
Since $\E\{U(\btheta^\star,\mathsf Z_t)\mid\mathcal G_{t-1}\} =(P_{\rm aug}U)(\btheta^\star,\mathsf Z_{t-1})$,
expanding $\E_{\pi_{\rm aug}}(\bM_t\bM_t^\top)$ under
stationarity gives
$
\bS_{\rm root}(\bGamma) =\E_{\pi_{\rm aug}}\{U(\btheta^\star,\mathsf Z) U(\btheta^\star,\mathsf Z)^\top\}-\E_{\pi_{\rm aug}}\{(P_{\rm aug}U)(\btheta^\star,\mathsf Z) (P_{\rm aug}U)(\btheta^\star,\mathsf Z)^\top\}.
$
By \eqref{eq:population_explicit_poisson_solution}--\eqref{eq:shadow_poisson_operator}
and $g(\btheta^\star)=0$, we have 
$U(\btheta^\star,\mathsf z)=\mathcal H(\btheta^\star,\mathsf z) +\bzeta+K\bM_u\bR_{\rm rw}^\top\mathbf e_s$
and $(P_{\rm aug}U)(\btheta^\star,\mathsf z) =K\bM_u\bR_{\rm rw}^\top\mathbf e_s$.

Conditional on $S=i$, the $K$ independent mini-batches give
$\E(\mathcal H\mid S=i)=K\bu_i$ and
$\operatorname{Var}(\mathcal H\mid S=i)=K\bSigma_i/b$,
where $\mathcal H=\mathcal H(\btheta^\star,\mathsf Z)$.
Since $\bzeta\sim N(0,K\bGamma)$ is independent of the
mini-batches and client visits,
$\E_{\pi_{\rm aug}}\{(\mathcal H+\bzeta)(\mathcal H+\bzeta)^\top\} =\frac Kb\sum_i\pi_i\bSigma_i +K^2\bM_u\bD_\pi\bM_u^\top+K\bGamma$.
Moreover, since $\sum_i\pi_i\bu_i\mathbf e_i^\top=\bM_u\bD_\pi$
and $\E\bzeta=0$,
$\E_{\pi_{\rm aug}}\{(\mathcal H+\bzeta) (K\bM_u\bR_{\rm rw}^\top\mathbf e_S)^\top\} =K^2\bM_u\bD_\pi\bR_{\rm rw}\bM_u^\top$.
Adding this cross term and its transpose yields
$
\bS_{\rm root}(\bGamma) =K\bS_{\rm loc}+K\bGamma +K^2\bM_u(\bD_\pi+\bD_\pi\bR_{\rm rw} +\bR_{\rm rw}^\top\bD_\pi)\bM_u^\top =K\bS_{\rm loc}+K^2\bS_{\rm rw}+K\bGamma.
$

Under empirical sampling, recall that
$\bu_{i,\mathcal D}=g_{i,\mathcal D}(\btheta^\star_{\mathcal D})$
and $\bM_{u,\mathcal D}=[\bu_{1,\mathcal D},\ldots,\bu_{M,\mathcal D}]$.
Since each mini-batch is sampled uniformly without replacement
and the $K$ mini-batches are conditionally independent,
$\E_{\mathcal D}(\mathcal H\mid S=i)=K\bu_{i,\mathcal D}$ and $\operatorname{Var}_{\mathcal D}(\mathcal H\mid S=i) =K\frac{n_i-b}{b(n_i-1)}\bSigma_{i,\mathcal D}$,
where $\mathcal H=\mathcal H(\btheta^\star_{\mathcal D},\mathsf Z)$.
By Assumption~\ref{ass:routing_setup}, the client visitation
process is independent of the local datasets, so $\bP$, $\bpi$,
and $\bR_{\rm rw}$ remain unchanged.
Replacing $\bM_u$ and $\bSigma_i/b$ by $\bM_{u,\mathcal D}$
and $\{(n_i-b)/(b(n_i-1))\}\bSigma_{i,\mathcal D}$,
respectively, gives the second identity in
\eqref{eq:empirical_root_covariance_decomposition}.

Finally, by \eqref{eq:finite_row_covariance_targets}, we have
$
    (K\bG)^{-1}\bS_{\rm root}(\bGamma)(K\bG)^{-\top} =\bOmega_{\rm alg}+K^{-1}\bG^{-1}\bGamma\bG^{-\top} =\bOmega(\bGamma)\;\text{and}\;
    (K\bG_{\mathcal D})^{-1}\bS_{{\rm root},\mathcal D}(\bGamma) (K\bG_{\mathcal D})^{-\top} =\bOmega_{{\rm alg},\mathcal D} +K^{-1}\bG_{\mathcal D}^{-1}\bGamma\bG_{\mathcal D}^{-\top} =\bOmega_{\mathcal D}(\bGamma).
$
\end{proof}

\subsection{Population and empirical shadow CLTs}
\begin{proposition}[Population shadow CLT with Gaussian perturbations]
\label{prop:population_shadow_clt}
Suppose Assumptions~\ref{ass:routing_setup},
\ref{ass:sample_level_regularity}, and~\ref{ass:stepsize} hold.
Under population sampling, consider the shadow recursion in
Definition~\ref{def:shadow_recursions}. For each $T$, let
$\bzeta_{t,k}\sim N(0,\bGamma_T)$ independently for
$1\le t\le T$ and $0\le k<K$, where the deterministic
covariance matrix $\bGamma_T\succeq0$ converges to $\bGamma_\infty$ as $T\to\infty$. Then
$$
\sqrt T(\bar\bvartheta_T-\btheta^\star) \stackrel{d}{\to} N\left(0,\bOmega_{\rm alg} +K^{-1}\bG^{-1}\bGamma_\infty\bG^{-\top}\right).
$$
In particular, $\bGamma_T=0$ for all $T$ gives the nonprivate
population CLT. When the noise covariance depends on both
$n$ and $T$, the result applies along any sequence $n=n(T)$
such that $\bGamma_T=\bGamma_{n(T),T}\to\bGamma_\infty$.
\end{proposition}

\begin{proof}
Since $\bGamma_T$ converges to $\bGamma_\infty$, we have
$\sup_T\|\bGamma_T\|_{\rm op}<\infty$.
By Lemma~\ref{lem:shadow_pr_linearization}, we have
\begin{equation}
\label{eq:population_shadow_linear_representation}
\sqrt T(\bar\bvartheta_T-\btheta^\star) =-(K\bG)^{-1}\frac1{\sqrt T}\sum_{t=1}^T\bM_t+o_p(1),
\end{equation}
where $\bM_t$ is defined in
\eqref{eq:poisson_martingale_definition}.
For notational simplicity, we suppress the dependence of
$\bM_t$ and $\mathsf Z_t$ on $T$.
Since $\E(\bM_t\mid\mathcal G_{t-1})=0$, it suffices to
verify the conditional Lindeberg condition and the convergence
of the conditional covariance matrices.

\smallskip
\noindent\textit{(i) Conditional Lindeberg condition.}
By \eqref{eq:shadow_poisson_moment_growth} with
$\btheta=\btheta^\star$ and $q=4$, we have
$\E(\|\bM_t\|^4\mid\mathcal G_{t-1}) \le8\E\{\|U(\btheta^\star,\mathsf Z_t)\|^4 \mid\mathcal G_{t-1}\}+8\|(P_{\rm aug}U)(\btheta^\star,\mathsf Z_{t-1})\|^4 \le C$
for $t\ge2$, uniformly in $T$.
Since $\bM_1=0$, for every $\varepsilon>0$,
\begin{equation}
\label{eq:root_lindeberg_bound}
\frac1T\sum_{t=1}^T \E\!\left[\|\bM_t\|^2 \mathbf1\{\|\bM_t\|>\varepsilon\sqrt T\} \,\middle|\,\mathcal G_{t-1}\right]  \le\frac1{\varepsilon^2T^2} \sum_{t=2}^T\E(\|\bM_t\|^4\mid\mathcal G_{t-1}) \le\frac C{\varepsilon^2T}\to0.
\end{equation}

\smallskip
\noindent\textit{(ii) Convergence of the conditional covariance.}
For each client $i$ and each $t\ge2$, define
$\bC_i:=\left. \E(\bM_t\bM_t^\top\mid S_{t-1}=i) \right|_{\bGamma_T=0}$.
Equations~\eqref{eq:population_explicit_poisson_solution} and~\eqref{eq:shadow_poisson_operator} give
$\bM_t=\mathcal H(\btheta^\star,\mathsf Z_t) +K\bM_u\bR_{\rm rw}^\top (\mathbf e_{S_t}-\mathbf e_{S_{t-1}})+\bzeta_t$.
Given $\mathcal G_{t-1}$, the distribution of $S_t$ depends
only on $S_{t-1}$, and the mini-batches are drawn independently
conditional on $S_t$. Since $\bzeta_t\sim N(0,K\bGamma_T)$
is independent of the client visits and mini-batches, we have
$\E(\bM_t\bM_t^\top\mid\mathcal G_{t-1}) =\bC_{S_{t-1}}+K\bGamma_T$.
Averaging over $S_{t-1}\sim\bpi$ and using
Lemma~\ref{lem:root_covariance_identification} gives
$\sum_i\pi_i\bC_i+K\bGamma_T=\bS_{\rm root}(\bGamma_T)$.

Recall that $N_{T-1,i}=\sum_{t=1}^{T-1}\mathbf1\{S_t=i\}$.
By Lemma~\ref{lem:weighted_chain_moment} with
$h(j)=\mathbf1\{j=i\}-\pi_i$ and $w_t=1/T$,
\begin{equation}
\label{eq:client_visitation_frequency_bound}
\E\left|\frac{N_{T-1,i}}T-\pi_i\right|^2 \le2\E\left|\frac1T\sum_{t=1}^{T-1} \{\mathbf1\{S_t=i\}-\pi_i\}\right|^2 +\frac{2\pi_i^2}{T^2}\le\frac CT.
\end{equation}
Thus $N_{T-1,i}/T\to_p\pi_i$ for every $i$.
Since $\bM_1=0$, we have
$
\frac1T\sum_{t=1}^T \E(\bM_t\bM_t^\top\mid\mathcal G_{t-1}) =\sum_{i=1}^M\frac{N_{T-1,i}}T\bC_i +\frac{T-1}{T}K\bGamma_T \to_p\sum_{i=1}^M\pi_i\bC_i+K\bGamma_\infty =\bS_{\rm root}(\bGamma_\infty).
$

The martingale central limit theorem for triangular arrays
\citepapp{hall_heyde_1980} therefore gives
$
\frac1{\sqrt T}\sum_{t=1}^T\bM_t \stackrel{d}{\to}N(0,\bS_{\rm root}(\bGamma_\infty)).
$
Combining \eqref{eq:population_shadow_linear_representation}
with Slutsky's theorem and
Lemma~\ref{lem:root_covariance_identification} yields
$\sqrt T(\bar\bvartheta_T-\btheta^\star) \stackrel{d}{\to}N(0,\bOmega(\bGamma_\infty))$,
where $\bOmega(\bGamma_\infty)=\bOmega_{\rm alg} +K^{-1}\bG^{-1}\bGamma_\infty\bG^{-\top}$
by \eqref{eq:finite_row_covariance_targets}.
\end{proof}
We next consider empirical sampling conditional on the local
datasets. The two conditions verified in the proof of
Proposition~\ref{prop:population_shadow_clt} also hold uniformly
over $\mathcal D\in E_n$, as shown below.
Throughout, $\bX_{n,T}=o_{\Pr_{\mathcal D}}(1)$ means
$\Pr_{\mathcal D}(\|\bX_{n,T}\|>\varepsilon)\to_p0$
for every $\varepsilon>0$.

\begin{lemma}[Conditional Lindeberg and covariance bounds]
\label{lem:uniform_empirical_shadow_array}
Suppose Assumptions~\ref{ass:routing_setup},
\ref{ass:sample_level_regularity}, and~\ref{ass:stepsize} hold.
Under empirical sampling, let $\bM_{t,\mathcal D}$ be defined
as in Lemma~\ref{lem:root_covariance_identification} and
suppose $\sup_{n,T}\|\bGamma_{n,T}\|_{\rm op}<\infty$.
Then, for every $\varepsilon>0$, uniformly over
$\mathcal D\in E_n$ of
Lemma~\ref{lem:sample_level_empirical_regularity}, we have
\begin{enumerate}[label=(\roman*),leftmargin=*,nosep,topsep=2pt]
\item
\begin{equation}
\label{eq:uniform_empirical_lindeberg}
\frac1T\sum_{t=1}^T\E_{\mathcal D}\!\left[ \|\bM_{t,\mathcal D}\|^2 \mathbf1\{\|\bM_{t,\mathcal D}\|>\varepsilon\sqrt T\} \,\middle|\,\mathcal G_{t-1}\right] \le\frac{C}{\varepsilon^2T}\quad\text{a.s.}
\end{equation}

\item
\begin{equation}
\label{eq:uniform_empirical_qv}
\E_{\mathcal D}\left\| \frac1T\sum_{t=1}^T \E_{\mathcal D}(\bM_{t,\mathcal D} \bM_{t,\mathcal D}^\top\mid\mathcal G_{t-1}) -\bS_{{\rm root},\mathcal D}(\bGamma_{n,T}) \right\|_F^2\le\frac CT.
\end{equation}
\end{enumerate}
\end{lemma}

\begin{proof}
\textit{(i)} By Lemma~\ref{lem:shadow_poisson_regularity}
and \eqref{eq:poisson_martingale_definition},
$\E_{\mathcal D}(\|\bM_{t,\mathcal D}\|^4 \mid\mathcal G_{t-1})\le C$
uniformly over $\mathcal D\in E_n$.
Applying \eqref{eq:root_lindeberg_bound} conditionally
on $\mathcal D$ proves \eqref{eq:uniform_empirical_lindeberg}.

\textit{(ii)} As in the proof of
Proposition~\ref{prop:population_shadow_clt}, define
$\bC_{i,\mathcal D}:= \left.\E_{\mathcal D}(\bM_{t,\mathcal D} \bM_{t,\mathcal D}^\top\mid S_{t-1}=i) \right|_{\bGamma_{n,T}=0}$.
The fourth-moment bound in (i) implies
$\sup_{\mathcal D\in E_n}\max_i\|\bC_{i,\mathcal D}\|_F\le C$.
By the independence of the Gaussian perturbations and
Lemma~\ref{lem:root_covariance_identification}, we have
$
\E_{\mathcal D}(\bM_{t,\mathcal D}\bM_{t,\mathcal D}^\top \mid\mathcal G_{t-1}) =\bC_{S_{t-1},\mathcal D}+K\bGamma_{n,T}, \ t\ge2\;\text{and}\; \bS_{{\rm root},\mathcal D}(\bGamma_{n,T}) =\sum_i\pi_i\bC_{i,\mathcal D}+K\bGamma_{n,T}.
$
Since $\bM_{1,\mathcal D}=0$, it follows that
$
\frac1T\sum_{t=1}^T \E_{\mathcal D}(\bM_{t,\mathcal D}\bM_{t,\mathcal D}^\top \mid\mathcal G_{t-1}) -\bS_{{\rm root},\mathcal D}(\bGamma_{n,T})=\sum_i\left(\frac{N_{T-1,i}}T-\pi_i\right) \bC_{i,\mathcal D}-\frac{K\bGamma_{n,T}}T.
$

By Assumption~\ref{ass:routing_setup} and
\eqref{eq:client_visitation_frequency_bound},
$\E_{\mathcal D}|N_{T-1,i}/T-\pi_i|^2 =\E|N_{T-1,i}/T-\pi_i|^2\le C/T$.
Since $M$ is fixed and $\sup_{n,T}\|\bGamma_{n,T}\|_{\rm op} <\infty$, we obtain
$\E_{\mathcal D}\left\| \sum_i\left(\frac{N_{T-1,i}}T-\pi_i\right) \bC_{i,\mathcal D}-\frac{K\bGamma_{n,T}}T \right\|_F^2 \le\frac CT+\frac C{T^2}\le\frac CT$,
which proves \eqref{eq:uniform_empirical_qv}.
\end{proof}

To compare the conditional distribution of the empirical
PR average with a normal distribution, we use the
bounded-Lipschitz distance. For probability distributions
$\mu$ and $\nu$ on $\mathbb R^d$, define
$d_{\rm BL}(\mu,\nu) :=\sup_h\left|\int h\,d\mu-\int h\,d\nu\right|$,
where the supremum is over all $h:\mathbb R^d\to\mathbb R$
satisfying $\sup_{\bx}|h(\bx)|\le1$ and
$|h(\bx)-h(\by)|\le\|\bx-\by\|$ for all $\bx,\by$.

\begin{lemma}[Empirical shadow CLT with Gaussian perturbations]
\label{lem:empirical_shadow_clt}
Suppose the conditions of
Lemma~\ref{lem:uniform_empirical_shadow_array} hold and
$T=O(n)$. Then, as $n,T\to\infty$,
\begin{enumerate}[label=(\roman*),leftmargin=*,nosep,topsep=2pt]
\item 
$
d_{\rm BL}\!\left[ \mathcal L_{\mathcal D} \{\sqrt T(\bar\bvartheta_{T,\mathcal D} -\btheta^\star_{\mathcal D})\}, N(0,\bOmega_{\mathcal D}(\bGamma_{n,T})) \right]\stackrel{p}{\to}0
$ for  empirical shadow recursion in
Definition~\ref{def:shadow_recursions} and 
$\bOmega_{\mathcal D}(\bGamma_{n,T})$ 
in \eqref{eq:finite_row_covariance_targets}.

\item $\bOmega_{{\rm alg},\mathcal D} \stackrel{p}{\to}\bOmega_{\rm alg}$.
If $\bGamma_{n,T}\to\bGamma_\infty$, then
$K^{-1}\bG_{\mathcal D}^{-1}\bGamma_{n,T} \bG_{\mathcal D}^{-\top} \stackrel{p}{\to} K^{-1}\bG^{-1}\bGamma_\infty\bG^{-\top}$.
\end{enumerate}
\end{lemma}

\begin{proof}
\textit{(i)} We first consider the modified empirical
shadow recursion for fixed $R\ge R_0$.
By Lemma~\ref{lem:shadow_pr_linearization},
$\sqrt T(\bar\bvartheta^{(R)}_{T,\mathcal D} -\btheta^\star_{\mathcal D}) =-(K\bG)^{-1}\frac1{\sqrt T} \sum_{t=1}^T\bM_{t,\mathcal D} +\bR^{(R)}_{T,\mathcal D}$.
Since $T=O(n)$ and $\nu_n=\sqrt{\log(n)/n}$, we have
$\sqrt T\nu_n^2=O(\log n/\sqrt n)$.
Thus \eqref{eq:uniform_empirical_pr_remainder} gives
$\sup_{\mathcal D\in E_n^{(R)}} (\E_{\mathcal D}\|\bR^{(R)}_{T,\mathcal D}\|^2)^{1/2} \le C\{T^{1/2-\alpha}+T^{-(1-\alpha)/2} +\log n/\sqrt n\}\to0$.
Since $\ell^{(R)}$ and $\ell$ coincide near
$\btheta^\star_{\mathcal D}$, the martingale differences
$\bM_{t,\mathcal D}$ are unchanged by the modification.

By \eqref{eq:uniform_empirical_lindeberg} and
\eqref{eq:uniform_empirical_qv}, $
\left\|\frac1T\sum_{t=1}^T \E_{\mathcal D}(\bM_{t,\mathcal D} \bM_{t,\mathcal D}^\top\mid\mathcal G_{t-1}) -\bS_{{\rm root},\mathcal D}(\bGamma_{n,T}) \right\|_{\rm op} =o_{\Pr_{\mathcal D}}(1)
$ and the conditional Lindeberg
condition holds.

The martingale central limit theorem for triangular arrays
\citepapp{hall_heyde_1980} therefore gives
\begin{equation}
\label{eq:empirical_martingale_normal_approximation}
d_{\rm BL}\!\left[ \mathcal L_{\mathcal D} \left\{\frac1{\sqrt T}\sum_{t=1}^T\bM_{t,\mathcal D}\right\}, N(0,\bS_{{\rm root},\mathcal D}(\bGamma_{n,T})) \right]\stackrel{p}{\to}0.
\end{equation}
To see this when $\bGamma_{n,T}$ need not converge, take
any subsequence of $(n,T)$. By boundedness of $\bGamma_{n,T}$
and Lemma~\ref{lem:empirical_curvature_covariance_continuity},
there exists a further subsequence along which
$\bGamma_{n,T}\to\bGamma_\infty$ for some $\bGamma_\infty$, and 
$\mathcal D\in E_n^{(R)}$ eventually almost surely, and
$\bS_{{\rm root},\mathcal D}(\bGamma_{n,T}) =K\bS_{{\rm loc},\mathcal D} +K^2\bS_{{\rm rw},\mathcal D}+K\bGamma_{n,T} \stackrel{\rm a.s.}{\longrightarrow} \bS_{\rm root}(\bGamma_\infty)$.
Along this subsequence, conditional on almost every sequence
of datasets, the martingale CLT gives convergence to
$N(0,\bS_{\rm root}(\bGamma_\infty))$.
The normal distribution in
\eqref{eq:empirical_martingale_normal_approximation}
has the same limit, proving the assertion by the
subsequence criterion.

By Lemma~\ref{lem:root_covariance_identification},
$\bOmega_{\mathcal D}(\bGamma_{n,T}) =(K\bG_{\mathcal D})^{-1} \bS_{{\rm root},\mathcal D}(\bGamma_{n,T}) (K\bG_{\mathcal D})^{-\top}$.
Since $\bG_{\mathcal D}\succeq(\mu/2)\bI_d$ on $E_n$
and $\bG\succeq\mu\bI_d$, we have
$\|\bG_{\mathcal D}^{-1}-\bG^{-1}\|_{\rm op} =\|\bG_{\mathcal D}^{-1}(\bG-\bG_{\mathcal D}) \bG^{-1}\|_{\rm op} \le\frac{2}{\mu^2}\|\bG_{\mathcal D}-\bG\|_{\rm op}$.
Together with Lemma~\ref{lem:empirical_curvature_covariance_continuity}
and the uniform bound on
$\|\bS_{{\rm root},\mathcal D}(\bGamma_{n,T})\|_{\rm op}$
on $E_n$, this gives
\begin{equation}
\label{eq:empirical_shadow_covariance_comparison}
\|(K\bG)^{-1}\bS_{{\rm root},\mathcal D}(\bGamma_{n,T}) (K\bG)^{-\top}-\bOmega_{\mathcal D}(\bGamma_{n,T})\|_{\rm op}  \le C\|\bG_{\mathcal D}-\bG\|_{\rm op} \stackrel{p}{\to}0.
\end{equation}
Combining \eqref{eq:empirical_martingale_normal_approximation},
\eqref{eq:empirical_shadow_covariance_comparison}, and
the bound on $\bR^{(R)}_{T,\mathcal D}$ yields
$$
d_{\rm BL}\!\left[ \mathcal L_{\mathcal D} \{\sqrt T(\bar\bvartheta^{(R)}_{T,\mathcal D} -\btheta^\star_{\mathcal D})\}, N(0,\bOmega_{\mathcal D}(\bGamma_{n,T})) \right]\stackrel{p}{\to}0.
$$

For the unmodified recursion, since $\sup_{\bx}|h(\bx)|\le1$,
\eqref{eq:empirical_path_comparison} gives, on $E_n^{(R)}$,
$$
d_{\rm BL}\!\left[ \mathcal L_{\mathcal D} \{\sqrt T(\bar\bvartheta_{T,\mathcal D}-\btheta^\star_{\mathcal D})\}, \mathcal L_{\mathcal D} \{\sqrt T(\bar\bvartheta^{(R)}_{T,\mathcal D} -\btheta^\star_{\mathcal D})\}\right]  \le2\Pr_{\mathcal D} (\bar\bvartheta_{T,\mathcal D} \ne\bar\bvartheta^{(R)}_{T,\mathcal D}) \le C/R^2.
$$
The triangle inequality, followed by $n,T\to\infty$
and then $R\to\infty$, proves (i).

\textit{(ii)} By Lemma~\ref{lem:empirical_curvature_covariance_continuity},
$\bG_{\mathcal D}\stackrel{p}{\to}\bG$,
$\bSigma_{i,\mathcal D}\stackrel{p}{\to}\bSigma_i$, and
$\bu_{i,\mathcal D}\stackrel{p}{\to}\bu_i$.
Since $(n_i-b)/(n_i-1)$ tends to one and $M$ is fixed,
$
\bS_{{\rm loc},\mathcal D} =\sum_i\pi_i\frac{n_i-b}{b(n_i-1)}\bSigma_{i,\mathcal D} \stackrel{p}{\to}\frac1b\sum_i\pi_i\bSigma_i =\bS_{\rm loc}\;\text{and}\;
    \bS_{{\rm rw},\mathcal D} =\bM_{u,\mathcal D} (\bD_\pi+\bD_\pi\bR_{\rm rw} +\bR_{\rm rw}^\top\bD_\pi)\bM_{u,\mathcal D}^\top \stackrel{p}{\to}\bS_{\rm rw}.
$
Since $\bG$ is positive definite,
$\bG_{\mathcal D}^{-1}\stackrel{p}{\to}\bG^{-1}$.
The continuous mapping theorem gives
$\bOmega_{{\rm alg},\mathcal D} =\bG_{\mathcal D}^{-1} \{K^{-1}\bS_{{\rm loc},\mathcal D} +\bS_{{\rm rw},\mathcal D}\}\bG_{\mathcal D}^{-\top} \stackrel{p}{\to}\bOmega_{\rm alg}$.
Similarly, if $\bGamma_{n,T}\to\bGamma_\infty$,
$K^{-1}\bG_{\mathcal D}^{-1}\bGamma_{n,T} \bG_{\mathcal D}^{-\top} \stackrel{p}{\to}K^{-1}\bG^{-1}\bGamma_\infty\bG^{-\top}$.
\end{proof}

\paragraph{Convergence rate of the empirical average.}
For the next analysis of the case $T/n\to\infty$,
we also need a bound that does not require $T=O(n)$.
For arbitrary $n,T\to\infty$ with
$\sup_{n,T}\|\bGamma_{n,T}\|_{\rm op}<\infty$, we have
\begin{equation}
\label{eq:empirical_original_average_bound}
\bar\btheta_{T,\mathcal D}-\btheta^\star_{\mathcal D} =O_p(T^{-1/2}+\nu_n^2).
\end{equation}
Indeed, for fixed $R\ge R_0$, by
Lemma~\ref{lem:unified_original_shadow_coupling}
and \eqref{eq:empirical_average_unscaled_bound},
uniformly over $\mathcal D\in E_n^{(R)}$, we have
$
    (\E_{\mathcal D}\|\bar\btheta^{(R)}_{T,\mathcal D} -\btheta^\star_{\mathcal D}\|^2)^{1/2}
    \le(\E_{\mathcal D}\|\bar\btheta^{(R)}_{T,\mathcal D} -\bar\bvartheta^{(R)}_{T,\mathcal D}\|^2)^{1/2} +(\E_{\mathcal D}\|\bar\bvartheta^{(R)}_{T,\mathcal D} -\btheta^\star_{\mathcal D}\|^2)^{1/2}
    \le CT^{-\alpha}+C(T^{-1/2}+\nu_n^2) \le C(T^{-1/2}+\nu_n^2).
$
For any $A>0$, Markov's inequality and
\eqref{eq:empirical_path_comparison} give
$
    \Pr_{\mathcal D}\{\|\bar\btheta_{T,\mathcal D} -\btheta^\star_{\mathcal D}\|>A(T^{-1/2}+\nu_n^2)\}
    \le\Pr_{\mathcal D} \{\|\bar\btheta^{(R)}_{T,\mathcal D} -\btheta^\star_{\mathcal D}\|>A(T^{-1/2}+\nu_n^2)\} +\Pr_{\mathcal D}(\bar\btheta_{T,\mathcal D} \ne\bar\btheta^{(R)}_{T,\mathcal D})
    \le\frac CA^2+\frac C{R^2}.
$
Since $\Pr(E_n^{(R)})$ tends to one for each fixed $R$,
$\Pr\{\|\bar\btheta_{T,\mathcal D} -\btheta^\star_{\mathcal D}\|>A(T^{-1/2}+\nu_n^2)\} \le\frac CA^2+\frac C{R^2}+\Pr\{(E_n^{(R)})^c\}$.
Letting $n,T\to\infty$ and then choosing $R$ and $A$
sufficiently large proves \eqref{eq:empirical_original_average_bound}.

\subsection{Proof of
Theorem~\ref{thm:algorithmic_clt_population_oracle}}
\label{app:proof_algorithmic_clt_population}

\begin{proof}
Taking $\bGamma_T=0$ in
Proposition~\ref{prop:population_shadow_clt} gives
$\sqrt T(\bar\bvartheta_T-\btheta^\star) \stackrel{d}{\to}N(0,\bOmega_{\rm alg})$.
By Lemma~\ref{lem:unified_original_shadow_coupling},
$\sqrt T(\bar\btheta_T-\bar\bvartheta_T)=o_p(1)$.
Thus, by Slutsky's theorem,
$
\sqrt T(\bar\btheta_T-\btheta^\star) =\sqrt T(\bar\bvartheta_T-\btheta^\star) +\sqrt T(\bar\btheta_T-\bar\bvartheta_T) \stackrel{d}{\to}N(0,\bOmega_{\rm alg}).
$
\end{proof}

\subsection{Proof of Theorem~\ref{thm:population_clt}}
\label{app:proof_finite_sample_clt}

\begin{proof}
Set $\bGamma_{n,T}=0$ and recall that
$\bar\btheta_{T,\mathcal D}$ denotes $\bar\btheta_T$
in the main text. We decompose the estimation error as
$$
\sqrt T(\bar\btheta_{T,\mathcal D}-\btheta^\star) =\underbrace{\sqrt T(\bar\btheta_{T,\mathcal D} -\btheta^\star_{\mathcal D})}_{\bX_T} +\underbrace{\sqrt T(\btheta^\star_{\mathcal D} -\btheta^\star)}_{\bY_n}.
$$
We first derive the limiting distributions of $\bX_T$ and
$\bY_n$ separately and then establish their joint convergence.

\smallskip
\noindent\textit{(i) Algorithmic error.}
Since $T/n\to\tau\in[0,\infty)$, we have $T=O(n)$.
By Lemma~\ref{lem:empirical_shadow_clt} with $\bGamma_{n,T}=0$,
$d_{\rm BL}\!\left[ \mathcal L_{\mathcal D} \{\sqrt T(\bar\bvartheta_{T,\mathcal D} -\btheta^\star_{\mathcal D})\}, N(0,\bOmega_{{\rm alg},\mathcal D}) \right]\stackrel{p}{\to}0$,
and $\bOmega_{{\rm alg},\mathcal D} \stackrel{p}{\to}\bOmega_{\rm alg}$.

To compare the original and shadow iterates, fix $R\ge R_0$.
By Lemma~\ref{lem:unified_original_shadow_coupling} and
\eqref{eq:empirical_path_comparison}, for any $\varepsilon>0$,
uniformly over $\mathcal D\in E_n^{(R)}$, we have
$
\Pr_{\mathcal D}\{\sqrt T \|\bar\btheta_{T,\mathcal D} -\bar\bvartheta_{T,\mathcal D}\|>\varepsilon\}\le\Pr_{\mathcal D}\{\sqrt T \|\bar\btheta^{(R)}_{T,\mathcal D} -\bar\bvartheta^{(R)}_{T,\mathcal D}\|>\varepsilon\} +\frac{C}{R^2}\le\frac{CT^{1-2\alpha}}{\varepsilon^2} +\frac{C}{R^2}.
$
Since $\alpha>1/2$ and $\Pr(E_n^{(R)})$ tends to one for fixed $R$,
letting $n,T\to\infty$ and then $R\to\infty$ gives
$\sqrt T(\bar\btheta_{T,\mathcal D} -\bar\bvartheta_{T,\mathcal D}) =o_{\Pr_{\mathcal D}}(1)$.

Moreover, $\bOmega_{{\rm alg},\mathcal D} \stackrel{p}{\to}\bOmega_{\rm alg}$ implies
$d_{\rm BL}\{N(0,\bOmega_{{\rm alg},\mathcal D}), N(0,\bOmega_{\rm alg})\}\stackrel{p}{\to}0$.
Combining these results by the triangle inequality gives
\begin{equation}
\label{eq:conditional_original_algorithmic_clt}
d_{\rm BL}\!\left[ \mathcal L_{\mathcal D}(\bX_T), N(0,\bOmega_{\rm alg}) \right]\stackrel{p}{\to}0.
\end{equation}

\smallskip
\noindent\textit{(ii) Sampling error.}
By Lemma~\ref{lem:empirical_to_population},
$\sqrt n(\btheta^\star_{\mathcal D}-\btheta^\star) \stackrel{d}{\to}N(0,\bOmega_{\rm sam})$.
Since $T/n\to\tau$, Slutsky's theorem gives
$\bY_n=\sqrt{\frac Tn}\sqrt n (\btheta^\star_{\mathcal D}-\btheta^\star) \stackrel{d}{\to}N(0,\tau\bOmega_{\rm sam})$.
In particular, $\bY_n\stackrel{p}{\to}0$ when $\tau=0$.

\smallskip
\noindent\textit{(iii) Joint convergence.}
Since $\bY_n$ depends only on the local datasets,
it is $\mathcal F_{D_n}$-measurable.
For fixed $\bs,\bv\in\mathbb R^d$, define
$\varphi_T(\bs):=\E\{\exp(i\bs^\top\bX_T)\mid\mathcal F_{D_n}\}$.
By \eqref{eq:conditional_original_algorithmic_clt},
$\varphi_T(\bs)\stackrel{p}{\to} \exp(-\bs^\top\bOmega_{\rm alg}\bs/2)$.
Since $|\varphi_T(\bs)|\le1$, we have
$\E\left|\varphi_T(\bs) -\exp(-\bs^\top\bOmega_{\rm alg}\bs/2)\right|\to0$.
Thus the joint characteristic function satisfies\[
\begin{aligned}
 &\E\exp(i\bs^\top\bX_T+i\bv^\top\bY_n)
 =\E\left[\exp(i\bv^\top\bY_n)
 \E\{\exp(i\bs^\top\bX_T)\mid\mathcal F_{D_n}\}\right]\\
 &=\exp(-\bs^\top\bOmega_{\rm alg}\bs/2)
 \E\exp(i\bv^\top\bY_n)+o(1)\\
 &\to\exp\left\{-\frac12\bs^\top\bOmega_{\rm alg}\bs
 -\frac{\tau}{2}\bv^\top\bOmega_{\rm sam}\bv\right\}.
\end{aligned}
\]
By L\'evy's continuity theorem,
$$
    \begin{pmatrix}
        \bX_T\\
        \bY_n
    \end{pmatrix}
    \stackrel{d}{\to}
    N\left\{0,
    \begin{pmatrix}
        \bOmega_{\rm alg}&0\\
        0&\tau\bOmega_{\rm sam}
    \end{pmatrix}
    \right\}.
$$
Finally, the continuous mapping theorem gives
$
\sqrt T(\bar\btheta_{T,\mathcal D}-\btheta^\star) =\bX_T+\bY_n \stackrel{d}{\to} N(0,\bOmega_{\rm alg}+\tau\bOmega_{\rm sam}).
$
\end{proof}

\subsection{Proof of Corollary~\ref{cor:sampling_dominated_clt}}

\begin{proof}
Decompose
$\sqrt n(\bar{\btheta}_{T,\mathcal D}-\btheta^\star) = (T/n)^{-1/2}\, \sqrt T(\bar{\btheta}_{T,\mathcal D} -\btheta^\star_{\mathcal D}) + \sqrt n(\btheta^\star_{\mathcal D}-\btheta^\star)$.

By \eqref{eq:empirical_original_average_bound} with zero covariance, we have
$
\sqrt n(\bar{\btheta}_{T,\mathcal D}-\btheta^\star_{\mathcal D}) =O_p\!\left((T/n)^{-1/2}+\frac{\log n}{\sqrt n}\right)=o_p(1).
$
Lemma~\ref{lem:empirical_to_population} gives the second term's
$N(0,\bOmega_{\rm sam})$ limit. Slutsky's theorem proves the assertion.
\end{proof}
\subsection{Proof of Theorem~\ref{thm:privatized_population_clt}}
\label{app:proof_privatized_population_clt}

\begin{proof}
We follow the proof of Theorem~\ref{thm:population_clt}
with $\bGamma_{n,T}=\sigma_{n,T}^2\bI_d$.
Let $\bX_T=\sqrt T(\bar\btheta_T^{\rm priv} -\btheta^\star_{\mathcal D})$ and
$\bY_n=\sqrt T(\btheta^\star_{\mathcal D}-\btheta^\star)$.

Since $\bGamma_{n,T}\to\sigma_\infty^2\bI_d$,
Lemma~\ref{lem:empirical_shadow_clt}(ii) gives
$
\bOmega_{\mathcal D}(\bGamma_{n,T}) =\bOmega_{{\rm alg},\mathcal D} +K^{-1}\bG_{\mathcal D}^{-1} \bGamma_{n,T}\bG_{\mathcal D}^{-\top}\stackrel{p}{\to}\bOmega_{\rm alg} +\frac{\sigma_\infty^2}{K}\bG^{-1}\bG^{-\top} =\bOmega_{\rm alg}+\bOmega_{\rm priv}.
$
Since $T=O(n)$, applying Lemma~\ref{lem:empirical_shadow_clt}(i)
and the argument leading to
\eqref{eq:conditional_original_algorithmic_clt} yields
$d_{\rm BL}\!\left[ \mathcal L_{\mathcal D}(\bX_T), N(0,\bOmega_{\rm alg}+\bOmega_{\rm priv}) \right]\stackrel{p}{\to}0$.
By Lemma~\ref{lem:empirical_to_population} and $T/n\to\tau$,
$\bY_n\stackrel{d}{\to}N(0,\tau\bOmega_{\rm sam})$.

Since $\bY_n$ is $\mathcal F_{D_n}$-measurable,
the same conditional characteristic function argument as
in part (iii) of the proof of Theorem~\ref{thm:population_clt}
establishes the asymptotic independence of $\bX_T$ and $\bY_n$.
Hence
$
\sqrt T(\bar\btheta_T^{\rm priv}-\btheta^\star) =\bX_T+\bY_n \stackrel{d}{\to} N(0,\bOmega_{\rm alg}+\bOmega_{\rm priv} +\tau\bOmega_{\rm sam}).
$
\end{proof}

\subsection{Proof of Corollary~\ref{cor:dp_calibration_rate}}

\begin{proof}
We show that, under the stated noise calibration, the
sampling error determines the limiting distribution of
$\sqrt n(\bar\btheta_T^{\rm priv}-\btheta^\star)$.
Write $L=\log(1/\delta)$ and recall from
Appendix~\ref{app:private_pr_mse_explicit} that
$V=1+d\sigma_{n,T}^2$,
$\bfe_t=\btheta_t^{\rm priv}-\btheta^\star$, and
$\bmm_{\mathcal D}^\star=g_{\mathcal D}(\btheta^\star)$.

By \eqref{eq:private_pr_noise_envelope} and the lower bound
on $T$ in Proposition~\ref{prop:private_pr_mse_explicit},
$V\le C\{1+TL/(n^2\varepsilon^2)\}$. Hence,
\begin{equation}
\label{eq:private_sampling_growth_controls}
\frac{nV}{T} \le C\left\{\frac nT+\frac{L}{n\varepsilon^2}\right\}\to0\quad\text{and}\quad \sqrt nVT^{-\alpha} \le C\sqrt nT^{-\alpha} +C\sqrt{\frac{T^{2-2\alpha}L}{n^2\varepsilon^2}} \sqrt{\frac{L}{n\varepsilon^2}}\to0.
\end{equation}

Indeed, since $T/n\to\infty$ and $\alpha>1/2$,
$\sqrt nT^{-\alpha}=n^{1/2-\alpha}(T/n)^{-\alpha}\to0$.
Moreover, the assumptions of the corollary and
Proposition~\ref{prop:private_pr_mse_explicit} give
$T^{2-2\alpha}L/(n^2\varepsilon^2)\to0$ and
$L/(n\varepsilon^2)\to0$.

We now multiply \eqref{eq:private_sampling_exact_decomposition}
by $\sqrt n$ and show that each term on the right-hand side
converges to zero in probability.
For the three terms bounded in
\eqref{eq:actual_pr_unconditional_terms}, their respective
bounds after multiplication by $\sqrt n$ satisfy
$$
\begin{aligned}
    &\sqrt{nV}(T^{-1/2}+T^{-\alpha}+T^{-1}) \le C\sqrt{\frac{nV}{T}}\to0,\\
    &\sqrt{nV}\,T^{-1+\alpha/2}+T^{\alpha-1} +\frac{\sqrt n}{T} =\sqrt{\frac{nV}{T}}T^{(\alpha-1)/2} +T^{\alpha-1}+\frac{\sqrt n}{T}\to0,\quad\text{and}\\
    &\sqrt{nV}\,T^{-\alpha} \le\sqrt nVT^{-\alpha}\to0,
\end{aligned}
$$
where we used \eqref{eq:private_sampling_growth_controls},
$V\ge1$, and $1/2<\alpha<1$.

For the difference between $g(\btheta_{t-1}^{\rm priv})$
and its linear approximation $\bG\bfe_{t-1}$, the proof of
Proposition~\ref{prop:private_pr_mse_explicit} gives
$\|g(\btheta_{t-1}^{\rm priv})-\bG\bfe_{t-1}\| \le C\|\bfe_{t-1}\|^2$.
Thus, by \eqref{eq:actual_private_second_moment},
$$
\frac{\sqrt n}{T}\E\left\|\sum_{t=1}^T \{g(\btheta_{t-1}^{\rm priv})-\bG\bfe_{t-1}\}\right\|\le\frac{C\sqrt n}{T}\sum_{t=1}^T\E\|\bfe_{t-1}\|^2 \le C\{\sqrt nVT^{-\alpha}+n^{-1/2}\}\to0.
$$

It remains to bound the difference between
$m_{i,\mathcal D}(\btheta_{t-1}^{\rm priv})$ and
$m_{i,\mathcal D}(\btheta^\star)$.
Recall that $m_{i,\mathcal D}(\btheta) =g_{i,\mathcal D}(\btheta)-g_i(\btheta)$.
On $E_n$, for $\btheta\in\mathcal B_0 =\overline B(\btheta^\star,r_0)$,
\eqref{eq:empirical_gradient_increment_bound} gives
$\max_i\|m_{i,\mathcal D}(\btheta) -m_{i,\mathcal D}(\btheta^\star)\| \le C\{\nu_n\|\btheta-\btheta^\star\|+n^{-2}\}$.
For $\|\btheta-\btheta^\star\|>r_0$,
\eqref{eq:sensitivity_global_gradient_growth} gives
$\max_i\|m_{i,\mathcal D}(\btheta) -m_{i,\mathcal D}(\btheta^\star)\| \le2b\Delta_{\rm DP} \le\frac{2b\Delta_{\rm DP}}{r_0^2} \|\btheta-\btheta^\star\|^2$.
Combining the two cases, for all $\btheta\in\mathbb R^d$,
$\max_i\|m_{i,\mathcal D}(\btheta) -m_{i,\mathcal D}(\btheta^\star)\| \le C\{\nu_n\|\btheta-\btheta^\star\| +n^{-2}+\|\btheta-\btheta^\star\|^2\}$.

By \eqref{eq:actual_private_second_moment} and
the Cauchy--Schwarz inequality,
$\E\|\bfe_t\|\le(\E\|\bfe_t\|^2)^{1/2} \le C\{\sqrt V\eta_t^{1/2}+n^{-1/2}\}$.
It follows that
$$
\begin{aligned}
    &\frac{\sqrt n}{T}\E\left[\mathbf1_{E_n} \left\|\sum_{t=1}^T \{m_{S_t,\mathcal D}(\btheta_{t-1}^{\rm priv}) -m_{S_t,\mathcal D}(\btheta^\star)\}\right\|\right]\\
    &\le\frac{C\sqrt n}{T}\sum_{t=1}^T \{\nu_n\E\|\bfe_{t-1}\|+n^{-2}+\E\|\bfe_{t-1}\|^2\}\\
    &\le C\sqrt n\left[ \nu_n\{\sqrt V T^{-\alpha/2}+n^{-1/2}\} +n^{-2}+VT^{-\alpha}+n^{-1}\right]\to0.
\end{aligned}
$$
Here $\nu_n=\sqrt{\log n/n}$ and
$\sqrt n\nu_n\sqrt V T^{-\alpha/2} =\sqrt{VT^{-\alpha}\log n} =\left\{\sqrt nVT^{-\alpha} \frac{\log n}{\sqrt n}\right\}^{1/2}\to0$
by \eqref{eq:private_sampling_growth_controls}.
Since $\Pr(E_n)$ tends to one, Markov's inequality gives
$\frac{\sqrt n}{T}\sum_{t=1}^T \{m_{S_t,\mathcal D}(\btheta_{t-1}^{\rm priv}) -m_{S_t,\mathcal D}(\btheta^\star)\}=o_p(1)$.

Substituting these bounds into
\eqref{eq:private_sampling_exact_decomposition} yields
$K\bG\sqrt n(\bar\btheta_T^{\rm priv}-\btheta^\star) +K\sqrt n\,g_{\mathcal D}(\btheta^\star)=o_p(1)$.
Hence
\begin{equation}
\label{eq:private_sampling_score_representation}
\sqrt n(\bar\btheta_T^{\rm priv}-\btheta^\star) =-\bG^{-1}\sqrt n\,g_{\mathcal D}(\btheta^\star)+o_p(1).
\end{equation}
By \eqref{eq:empirical_score_clt} in the proof of
Lemma~\ref{lem:empirical_to_population},
$\sqrt n\,g_{\mathcal D}(\btheta^\star) \stackrel{d}{\to}N(0,\sum_i\pi_i^2\bSigma_i/q_i)$.
Therefore, \eqref{eq:private_sampling_score_representation}
and Slutsky's theorem give
$
\sqrt n(\bar\btheta_T^{\rm priv}-\btheta^\star) \stackrel{d}{\to} N\left(0,\bG^{-1} \left\{\sum_{i=1}^M\frac{\pi_i^2}{q_i}\bSigma_i\right\} \bG^{-\top}\right) =N(0,\bOmega_{\rm sam}).
$
\end{proof}

\section{Consistency of Online Covariance Estimators}
\label{app:covariance_consistency}

The central limit theorems in
Appendix~\ref{app:central_limit_theory} identify two sources of
variation in the PR average. The first arises from the random client
visits, mini-batch sampling, and Gaussian perturbations, with covariance
$\bOmega_{\rm traj}=\bOmega_{\rm alg}+\bOmega_{\rm priv}$.
The second arises from the finite local datasets, with covariance
$\bOmega_{\rm sam}$ under the $\sqrt n$ scaling.

We first show that the OBM estimator constructed from the observed
iterates consistently estimates $\bOmega_{\rm traj}$.
Since centering the iterates by their PR average removes the common
shift $\btheta^\star_{\mathcal D}-\btheta^\star$, the OBM estimator
does not capture the sampling variation across local datasets.
We therefore prove the consistency of the online plug-in
estimator of $\bOmega_{\rm sam}$ using the estimated gradient
covariances and Hessians at each client.

\subsection{Proof of Theorem~\ref{thm:trajectory_obm_consistency}}
\label{app:proof_trajectory_obm}

The proof follows the comparison between the shadow and original
recursions in Appendix~\ref{app:shared_framework}. We first show
how differences between two sequences of iterates affect their
OBM estimates. For the shadow recursion, we approximate the sum
of the iterates over each block, centered at
$\btheta^\star_{\mathcal D}$, by the corresponding sum of
martingale differences in \eqref{eq:poisson_martingale_definition}.
We then use the covariance identity in
Lemma~\ref{lem:root_covariance_identification} to establish OBM
consistency for the shadow recursion and the coupling bound in
Lemma~\ref{lem:unified_original_shadow_coupling} to obtain the
result for the original recursion.

We begin by recalling the block lengths and normalization used
in the OBM estimator.

\paragraph{Block lengths and normalization.}
Keep $a(t)$, $l_t$, $A_T$, and $W_t$ from
Section~\ref{subsec:online_covariance} and \eqref{eq:obm_general}.
The interval $[a_m,a_{m+1}-1]$ has length
$h_m:=a_{m+1}-a_m$. Its prefix ending at $t$ has length
$l_t=t-a(t)+1$, so the prefixes used by OBM overlap within each interval.
The normalization $A_T$ is their total length. Let
$N_T=\max\{m:a_m\le T\}$; the last interval may be incomplete. Thus
$A_T =\frac12\sum_{m=1}^{N_T-1}h_m(h_m+1) +\frac12l_T(l_T+1)$, $N_T\asymp T^{1/\beta}$, and $A_T\asymp\sum_{m\le N_T}h_m^2\asymp N_T^{2\beta-1}$.
The main-text schedule gives
$a_m\asymp m^\beta$, $h_m\asymp m^{\beta-1}$, and
$\beta>1/(1-\alpha)$, with $\eta_t=\eta_0t^{-\alpha}$ and
$1/2<\alpha<1$ from Assumption~\ref{ass:stepsize}. In particular,
$h_m/a_m$ tends to zero and $h_m/a_m^\alpha$ tends to infinity.
The first relation controls step size variation within a block; the second
makes its length exceed the scale $a_m^\alpha$ in the scalar convolution estimates
of Lemma~\ref{lem:contraction_convolution}.
For a parameter trajectory $\{\bx_t\}$ in $\mathbb R^d$,
$W_t(\bx)$ is the centered prefix sum in \eqref{eq:obm_general}.

\begin{lemma}[OBM continuity under pointwise perturbations]
\label{lem:generic_obm_continuity}
\interlinepenalty=10000
Use the block schedule above with $a_m\asymp m^\beta$,
$h_m\asymp m^{\beta-1}$, $\beta>1/(1-\alpha)$, and
$1/2<\alpha<1$. Let $\{\bx_t\}$ and $\{\by_t\}$ be two parameter
trajectories in $\mathbb R^d$ on a common probability space.
If, for every $t\ge1$,
$\E\|\by_t-\bx_t\|^2\le Ct^{-2\alpha}$ and $\sup_T A_T^{-1}\sum_{t=1}^T\E\|W_t(\bx)\|^2<\infty$,
then
$
A_T^{-1}\sum_{t=1}^T\E\|W_t(\by)-W_t(\bx)\|^2\to0\;\text{and}\; \E\|\widehat{\bOmega}_T^{\rm BM}(\by)-\widehat{\bOmega}_T^{\rm BM}(\bx)\|_{\rm op}\to0.
$

\end{lemma}
\begin{proof}
For $a_m\le t<a_{m+1}$, Minkowski gives
$\{\E\|W_t(\by)-W_t(\bx)\|^2\}^{1/2} \le Ch_m(a_m^{-\alpha}+T^{-\alpha})$.
Hence
$
    A_T^{-1}\sum_{t=1}^T\E\|W_t(\by)-W_t(\bx)\|^2 \le C\frac{\sum_{m\le N_T}h_m^3a_m^{-2\alpha}} {\sum_{m\le N_T}h_m^2} +CT^{-2\alpha}\frac{\sum_{m\le N_T}h_m^3} {\sum_{m\le N_T}h_m^2}
    \le C\{N_T^{\beta(1-2\alpha)-1} +T^{1-2\alpha-1/\beta}\} \le CT^{1-2\alpha-1/\beta}\longrightarrow0.
$
Since $W_t(\cdot)$ is linear, we have
$W_t(\by)=W_t(\bx)+W_t(\by-\bx)$. Therefore,
$
    W_t(\by)W_t(\by)^\top-W_t(\bx)W_t(\bx)^\top=W_t(\bx)W_t(\by-\bx)^\top +W_t(\by-\bx)W_t(\bx)^\top +W_t(\by-\bx)W_t(\by-\bx)^\top.
$
Using $\|\bu\bv^\top\|_{\rm op}=\|\bu\|\|\bv\|$
and applying the Cauchy--Schwarz inequality to the two cross terms gives
\begin{align*}
&\E\|\widehat{\bOmega}_T^{\rm BM}(\by)
 -\widehat{\bOmega}_T^{\rm BM}(\bx)\|_{\rm op}\le\frac{2}{A_T}\sum_t
 \E\{\|W_t(\bx)\|\|W_t(\by-\bx)\|\}
 +\frac1{A_T}\sum_t\E\|W_t(\by-\bx)\|^2\\
&\le2\left\{A_T^{-1}\sum_t\E\|W_t(\bx)\|^2\right\}^{1/2}
 \left\{A_T^{-1}\sum_t\E\|W_t(\by-\bx)\|^2\right\}^{1/2}+A_T^{-1}\sum_t\E\|W_t(\by-\bx)\|^2.\qedhere
\end{align*}
\end{proof}
The next lemma gives the two bounds needed to prove
Theorem~\ref{thm:trajectory_obm_consistency}. Part~(i) identifies the
covariance estimated by OBM for the shadow recursion. Part~(ii) allows
us to apply Lemma~\ref{lem:generic_obm_continuity} when we replace the
shadow iterates by the original iterates.

\begin{lemma}[OBM consistency for the shadow recursion]
\label{lem:obm_linear_shadow_consistency}
Under the conditions of Theorem~\ref{thm:trajectory_obm_consistency},
fix $R\ge R_0$ and let
$\bfe^{(R)}_{k,\mathcal D}=\bvartheta^{(R)}_{k,\mathcal D} -\btheta^\star_{\mathcal D}$, where $\bvartheta^{(R)}_{k,\mathcal D}$
is defined in Definition~\ref{def:shadow_recursions}. Set
$\rho_{n,T}=T^{\alpha+1/\beta-1}+T^{-1/\beta} +\nu_n^2T^{1-\alpha-1/\beta}+\nu_n^4T^{1-1/\beta}$. Then, we have
\begin{enumerate}[label=(\roman*),leftmargin=*,nosep,topsep=2pt]
\item 
$
\sup_{\mathcal D\in E_n^{(R)}}\E_{\mathcal D} \left\|\widehat{\bOmega}_T^{\rm BM}(\bfe^{(R)}_{\mathcal D}) -(K\bG)^{-1}\bS_{{\rm root},\mathcal D}(\bGamma_{n,T})(K\bG)^{-\top}\right\|_{\rm op} \le C(\sqrt{\rho_{n,T}}+\rho_{n,T}),
$
where $\bS_{{\rm root},\mathcal D}(\bGamma_{n,T})$ is defined in
Lemma~\ref{lem:root_covariance_identification}.
\item The centered block sums satisfy
$\displaystyle\sup_{\mathcal D\in E_n^{(R)}}A_T^{-1} \sum_{t=1}^T\E_{\mathcal D}\|W_t(\bfe^{(R)}_{\mathcal D})\|^2 \le C(1+\rho_{n,T})$.
\end{enumerate}
Both bounds hold for the population shadow recursion with $\nu_n=0$
and covariance $\bOmega(\bGamma_{n,T})$ in part~(i).
\end{lemma}

\begin{proof}
Fix $\mathcal D\in E_n^{(R)}$. All bounds below are uniform over
these datasets. For $a=a(t)$, let
$\bJ_{a,t}=\sum_{k=a}^t\bM_{k,\mathcal D}$ and $\bJ_{a,a-1}=0$,
where $\bM_{k,\mathcal D}$ is defined in
\eqref{eq:poisson_martingale_definition}. Define $\bR^{(R)}_{a,t}$ by
\begin{equation}
\label{eq:nonlinear_block_abel}
\sum_{k=a}^t\bfe^{(R)}_{k,\mathcal D} =-(K\bG)^{-1}\bJ_{a,t}+\bR^{(R)}_{a,t}.
\end{equation}
Since $\bar{\bfe}^{(R)}_{T,\mathcal D} =T^{-1}\sum_{k=1}^T\bfe^{(R)}_{k,\mathcal D}$, \eqref{eq:obm_general} gives
$W_t(\bfe^{(R)}_{\mathcal D}) =-(K\bG)^{-1}\bJ_{a,t} +\bR^{(R)}_{a,t}-l_t\bar{\bfe}^{(R)}_{T,\mathcal D}$.
We first bound the last two terms over all blocks. We then show that
the normalized sum of $\bJ_{a,t}\bJ_{a,t}^\top$ estimates
$\bS_{{\rm root},\mathcal D}(\bGamma_{n,T})$.

\medskip\noindent
\textit{1. Bound the error on a single interval $[a,t]$.}
For this step only, suppress $(R)$ and $\mathcal D$ on the shadow
iterates and errors, and write
$V_k(\btheta)=(P_{{\rm aug},\mathcal D}U^{(R)}_{\mathcal D}) (\btheta,\mathsf Z_k)$ and
$\widetilde{\bM}_k=\mathcal M^{(R)}_{k,\mathcal D}(\bvartheta_{k-1}) -\bM_{k,\mathcal D}$.
For $a\ge2$, summing the shadow recursion from $a$ to $t$ as in
\eqref{eq:shadow_pr_explicit_remainder} gives
$$
\begin{aligned}
    K\bG\bR^{(R)}_{a,t} ={}&\eta_a^{-1}\bfe_{a-1}-\eta_t^{-1}\bfe_t +\sum_{k=a}^{t-1}(\eta_{k+1}^{-1}-\eta_k^{-1})\bfe_k\\
    &-\sum_{k=a}^t\mathfrak r^{(R)}_{\mathcal D}(\bfe_{k-1}) -\sum_{k=a}^t\widetilde{\bM}_k -\sum_{k=a}^{t-1}\{V_k(\bvartheta_k)-V_k(\bvartheta_{k-1})\}\\
    &+K\bG(\bfe_t-\bfe_{a-1})-V_{a-1}(\bvartheta_{a-1})+V_t(\bvartheta_{t-1}).
\end{aligned}
$$
We bound the three lines in order. Since $t\asymp a$ within a block,
$\eta_{k+1}^{-1}-\eta_k^{-1}\le Ck^{\alpha-1}$ and
$\E_{\mathcal D}\|\bfe_k\|^2\le Ck^{-\alpha}$ by
Lemma~\ref{lem:unified_shadow_moment_rates}, the first line satisfies
$$
\left(\E_{\mathcal D}\left\| \eta_a^{-1}\bfe_{a-1}-\eta_t^{-1}\bfe_t +\sum_{k=a}^{t-1}(\eta_{k+1}^{-1}-\eta_k^{-1})\bfe_k \right\|^2\right)^{1/2} \le C\left(a^{\alpha/2} +\sum_{k=a}^{t-1}k^{\alpha/2-1}\right)\le Ca^{\alpha/2}.
$$

For the first sum in the second line,
Lemma~\ref{lem:shadow_drift_remainder} and Minkowski's inequality give
$$
\left(\E_{\mathcal D}\left\| \sum_{k=a}^t\mathfrak r^{(R)}_{\mathcal D}(\bfe_{k-1})\right\|^2\right)^{1/2} \le C\sum_{k=a}^t(k^{-\alpha}+\nu_n k^{-\alpha/2}+\nu_n^2) \le Cl_t(a^{-\alpha}+\nu_n a^{-\alpha/2}+\nu_n^2).
$$

For the second sum, both $\bvartheta_{k-1}$ and
$\btheta^\star_{\mathcal D}$ are $\mathcal G_{k-1}$-measurable.
By \eqref{eq:poisson_martingale_definition},
$\E_{\mathcal D}(\widetilde{\bM}_k\mid\mathcal G_{k-1})=0$.
Thus for $j<k$,
$\E_{\mathcal D}(\widetilde{\bM}_j^\top\widetilde{\bM}_k) =\E_{\mathcal D}\{\widetilde{\bM}_j^\top \E_{\mathcal D}(\widetilde{\bM}_k\mid\mathcal G_{k-1})\}=0$.
Using \eqref{eq:shadow_poisson_increment_bounds} with $q=2$ gives
$\E_{\mathcal D}\left\|\sum_{k=a}^t\widetilde{\bM}_k\right\|^2 =\sum_{k=a}^t\E_{\mathcal D}\|\widetilde{\bM}_k\|^2 \le C\sum_{k=a}^t\E_{\mathcal D}\|\bfe_{k-1}\|^2 \le Cl_ta^{-\alpha}$.

For the third sum, Definition~\ref{def:shadow_recursions} gives
$\bvartheta_k-\bvartheta_{k-1} =-\eta_k\{\sum_{j=0}^{K-1}H^{(R)}(\bvartheta_{k-1},S_k,B_{k,j})+\bzeta_k\}$.
By \eqref{eq:uniform_empirical_inputs},
Lemma~\ref{lem:empirical_ball_modification}, and
$\E\|\bzeta_k\|^2=K\operatorname{tr}(\bGamma_{n,T})\le C$, we have 
$\E_{\mathcal D}\|\bvartheta_k-\bvartheta_{k-1}\|^2 \le C\eta_k^2(1+\E_{\mathcal D}\|\bfe_{k-1}\|^2)\le C\eta_k^2$.
Hence \eqref{eq:shadow_poisson_mean_lipschitz} and Minkowski's inequality give
$\left(\E_{\mathcal D}\left\|\sum_{k=a}^{t-1} \{V_k(\bvartheta_k)-V_k(\bvartheta_{k-1})\}\right\|^2\right)^{1/2} \le C\sum_{k=a}^{t-1}\eta_k\le Cl_ta^{-\alpha}$.
Finally, \eqref{eq:shadow_poisson_moment_growth} bounds the expected
squared norm of the last line by
$C(1+\E_{\mathcal D}\|\bfe_{a-1}\|^2+ \E_{\mathcal D}\|\bfe_{t-1}\|^2+\E_{\mathcal D}\|\bfe_t\|^2)\le C$.
Combining the bounds and using $\sqrt{x}\le 1+x$ for $x=l_ta^{-\alpha}$
and $1\le a^{\alpha/2}$ gives
\begin{equation}
\label{eq:nonlinear_block_remainder}
\left(\E_{\mathcal D}\|\bR^{(R)}_{a,t}\|^2\right)^{1/2} \le C\{a^{\alpha/2}+l_t(a^{-\alpha}+\nu_n a^{-\alpha/2}+\nu_n^2)\}.
\end{equation}
For $a=1$, the first block has fixed length $a_2-1$ and
$\bM_{1,\mathcal D}=0$. The bounded second moments in
\eqref{eq:nonlinear_block_abel} give \eqref{eq:nonlinear_block_remainder}
after increasing $C$.

\medskip\noindent
\textit{2. Sum the squared errors over all blocks.}
Let $b_m=\min(a_{m+1}-1,T)$ and $H_m=b_m-a_m+1$, so the last
block may be incomplete. Since $l_t$ runs from $1$ to $H_m$ in block $m$,
$\sum_{t=a_m}^{b_m}l_t^2\le H_m^3$. Squaring
\eqref{eq:nonlinear_block_remainder} and summing gives
$$
\begin{aligned}
    \frac1{A_T}\sum_{t=1}^T\E_{\mathcal D}\|\bR^{(R)}_{a(t),t}\|^2 &\le\frac C{A_T}\sum_{m=1}^{N_T} \{H_ma_m^\alpha+H_m^3(a_m^{-2\alpha}+\nu_n^2a_m^{-\alpha}+\nu_n^4)\}\\
    &\le C\{T^{\alpha+1/\beta-1}+T^{1-2\alpha-1/\beta} +\nu_n^2T^{1-\alpha-1/\beta}+\nu_n^4T^{1-1/\beta}\} \le C\rho_{n,T}.
\end{aligned}
$$
Indeed, $H_m\le Cm^{\beta-1}$, $a_m\asymp m^\beta$,
$N_T\asymp T^{1/\beta}$, and $A_T\asymp T^{2-1/\beta}$ give
$$
\frac1{A_T}\sum_m H_ma_m^\alpha\le\frac{T^{1+\alpha}}{A_T}\;\text{and}\;\frac1{A_T}\sum_mH_m^3a_m^{-p} \le C\frac{N_T^{(3-p)\beta-2}}{A_T} \le CT^{1-p-1/\beta},\ p\in\{0,\alpha,2\alpha\}.
$$
Also, $T^{1-2\alpha-1/\beta}\le T^{-1/\beta}$ since $\alpha>1/2$.
For the term due to subtracting the PR average, the case $p=0$ and
\eqref{eq:empirical_average_unscaled_bound} give
$\frac1{A_T}\sum_{t=1}^Tl_t^2\E_{\mathcal D}\|\bar{\bfe}^{(R)}_{T,\mathcal D}\|^2 \le CT^{1-1/\beta}(T^{-1}+\nu_n^4)\le C\rho_{n,T}$.
Thus the approximation at the start of the proof satisfies
\begin{equation}
\label{eq:obm_shadow_block_approximation}
\frac1{A_T}\sum_{t=1}^T\E_{\mathcal D} \|W_t(\bfe^{(R)}_{\mathcal D})+(K\bG)^{-1}\bJ_{a(t),t}\|^2 \le C\rho_{n,T}.
\end{equation}

\medskip\noindent
\textit{3. Identify the covariance estimated by the martingale sums.}
For $a_m\le j\le b_m$, the increment $\bM_{j,\mathcal D}$ occurs in
$\bJ_{a_m,t}$ for $t=j,\ldots,b_m$. Thus it occurs
$w_j=b_m-j+1$ times and $\sum_{j=1}^Tw_j=A_T$.
Expanding $\bJ_{a_m,j}=\bJ_{a_m,j-1}+\bM_{j,\mathcal D}$ and summing
the successive differences of the outer products gives
\begin{equation}
\label{eq:root_block_quadratic_expansion}
\sum_{t=1}^T\bJ_{a(t),t}\bJ_{a(t),t}^\top =\sum_{j=1}^Tw_j\bM_{j,\mathcal D}\bM_{j,\mathcal D}^\top  +\sum_{j=1}^Tw_j\{\bJ_{a(j),j-1}\bM_{j,\mathcal D}^\top +\bM_{j,\mathcal D}\bJ_{a(j),j-1}^\top\}.
\end{equation}
For the first sum, recall from the proof of
Lemma~\ref{lem:uniform_empirical_shadow_array} that
$\bC_{i,\mathcal D}$ is the conditional covariance of $\bM_{j,\mathcal D}$
given $S_{j-1}=i$ with the Gaussian noise set to zero. For $j\ge2$,
$
\E_{\mathcal D}(\bM_{j,\mathcal D}\bM_{j,\mathcal D}^\top \mid\mathcal G_{j-1})=\bC_{S_{j-1},\mathcal D}+K\bGamma_{n,T}, \; \E_{\mathcal D}(\|\bM_{j,\mathcal D}\|^4\mid\mathcal G_{j-1})\le C,\;\text{and}\;
    \bS_{{\rm root},\mathcal D}(\bGamma_{n,T}) =\sum_i\pi_i\bC_{i,\mathcal D}+K\bGamma_{n,T}.
$
Subtracting the conditional expectation gives matrices with conditional
mean zero, so the cross terms for distinct $j$ vanish. The fourth
moment bound then gives
$\E_{\mathcal D}\left\|\frac1{A_T}\sum_{j=2}^Tw_j \{\bM_{j,\mathcal D}\bM_{j,\mathcal D}^\top -\bC_{S_{j-1},\mathcal D}-K\bGamma_{n,T}\}\right\|_F^2 \le\frac C{A_T^2}\sum_{j=2}^Tw_j^2$.
To replace the conditional covariances by their stationary average,
apply Lemma~\ref{lem:weighted_chain_moment} with weights $w_j/A_T$ to obtain
$
\E_{\mathcal D}\left\|\frac1{A_T}\sum_{j=2}^Tw_j \left(\bC_{S_{j-1},\mathcal D}-\sum_i\pi_i\bC_{i,\mathcal D}\right) \right\|_F^2 \le\frac C{A_T^2}\sum_{j=2}^Tw_j^2 \le C\frac{\sum_mH_m^3}{A_T^2}\le CT^{-1}.
$
Since $\bM_{1,\mathcal D}=0$, the missing contribution is
$w_1\bS_{{\rm root},\mathcal D}(\bGamma_{n,T})/A_T$, whose norm is
at most $C/A_T$ because $w_1\le a_2-1$.

For the second sum in \eqref{eq:root_block_quadratic_expansion},
$\bJ_{a(j),j-1}$ is $\mathcal G_{j-1}$-measurable and
$\E_{\mathcal D}(\bM_{j,\mathcal D}\mid\mathcal G_{j-1})=0$.
Thus $\bJ_{a(j),j-1}\bM_{j,\mathcal D}^\top$ also has conditional mean
zero. Its second moment satisfies
\begin{align*}
    \E_{\mathcal D}\|\bJ_{a(j),j-1}\bM_{j,\mathcal D}^\top\|_F^2 &=\E_{\mathcal D}\{\|\bJ_{a(j),j-1}\|^2 \E_{\mathcal D}(\|\bM_{j,\mathcal D}\|^2\mid\mathcal G_{j-1})\}
    \\
    &\le C\sum_{k=a(j)}^{j-1}\E_{\mathcal D}\|\bM_{k,\mathcal D}\|^2 \le C(j-a(j)).
\end{align*}
Consequently,
$$
\E_{\mathcal D}\left\|\frac1{A_T}\sum_{j=1}^Tw_j \bJ_{a(j),j-1}\bM_{j,\mathcal D}^\top\right\|_F^2 \le\frac C{A_T^2}\sum_jw_j^2(j-a(j)) \le C\frac{\sum_mH_m^4}{A_T^2}\le CT^{-1/\beta},
$$
where $\sum_mH_m^4\le CN_T^{4\beta-3}$. The transpose has the same norm.
Combining the bounds in \eqref{eq:root_block_quadratic_expansion} gives
\begin{equation}
\label{eq:obm_shadow_martingale_covariance}
\E_{\mathcal D}\left\|\frac1{A_T}\sum_{t=1}^T\bJ_{a(t),t}\bJ_{a(t),t}^\top -\bS_{{\rm root},\mathcal D}(\bGamma_{n,T})\right\|_F \le C(T^{-1/2}+T^{-1/(2\beta)}+A_T^{-1})\le CT^{-1/(2\beta)}.
\end{equation}
Orthogonality and $\sum_jw_j=A_T$ give
$\frac1{A_T}\sum_{t=1}^T\E_{\mathcal D}\|\bJ_{a(t),t}\|^2 =\frac1{A_T}\sum_{j=1}^Tw_j\E_{\mathcal D}\|\bM_{j,\mathcal D}\|^2\le C$.

\medskip\noindent
\textit{4. Deduce (i) and (ii).}
For (i), apply the outer product bound from the proof of
Lemma~\ref{lem:generic_obm_continuity},
$\|\bx\bx^\top-\by\by^\top\|_{\rm op} \le 2\|\by\|\|\bx-\by\|+\|\bx-\by\|^2$,
with $\bx=W_t(\bfe^{(R)}_{\mathcal D})$ and
$\by=-(K\bG)^{-1}\bJ_{a(t),t}$. By Cauchy--Schwarz and
\eqref{eq:obm_shadow_block_approximation},
$
\E_{\mathcal D}\left\|\widehat{\bOmega}_T^{\rm BM}(\bfe^{(R)}_{\mathcal D}) -(K\bG)^{-1}\left(\frac1{A_T}\sum_{t=1}^T\bJ_{a(t),t}\bJ_{a(t),t}^\top\right) (K\bG)^{-\top}\right\|_{\rm op} \le C(\sqrt{\rho_{n,T}}+\rho_{n,T}).
$
Equation~\eqref{eq:obm_shadow_martingale_covariance} now gives (i)
since $T^{-1/(2\beta)}\le\sqrt{\rho_{n,T}}$.
For (ii), \eqref{eq:obm_shadow_block_approximation} gives
$$
\frac1{A_T}\sum_{t=1}^T\E_{\mathcal D}\|W_t(\bfe^{(R)}_{\mathcal D})\|^2 \le\frac2{A_T}\sum_{t=1}^T\E_{\mathcal D} \|(K\bG)^{-1}\bJ_{a(t),t}\|^2+C\rho_{n,T}\le C(1+\rho_{n,T}).
$$

For the population recursion, Lemma~\ref{lem:shadow_drift_remainder}
gives the bound in Step~1 with $\nu_n=0$. Also,
$\E\|\bar{\bvartheta}_T-\btheta^\star\|^2\le C/T$ by the second-moment
bounds in the proof of Lemma~\ref{lem:shadow_pr_linearization}.
Steps~2--4 then apply with $\bM_k$ in place of $\bM_{k,\mathcal D}$,
and Lemma~\ref{lem:root_covariance_identification} gives
$(K\bG)^{-1}\bS_{\rm root}(\bGamma_{n,T})(K\bG)^{-\top} =\bOmega(\bGamma_{n,T})$.
\end{proof}

\begin{proof}[Proof of Theorem~\ref{thm:trajectory_obm_consistency}]
Fix $R\ge R_0$. We first prove consistency for the modified shadow
recursion, then replace the shadow iterates by the original iterates,
and finally let $R\to\infty$.

\medskip\noindent
\textit{1. Establish consistency for the modified shadow recursion.}
To apply Lemma~\ref{lem:obm_linear_shadow_consistency}(i), we verify
that $\rho_{n,T}$ tends to zero. Since $1/\beta<1-\alpha$,
$T^{\alpha+1/\beta-1}+T^{-1/\beta}\to0$.
Using $T=O(n^2)$ and $\nu_n^2=(\log n)/n$ gives
$\nu_n^2T^{1-\alpha-1/\beta}\le C(\log n)n^{1-2\alpha-2/\beta}\to0$ and $\nu_n^4T^{1-1/\beta}\le C(\log n)^2n^{-2/\beta}\to0$.
Since $\alpha>1/2$, both powers of $n$ are negative.

We next identify the limit of the covariance in part~(i).
Lemma~\ref{lem:empirical_curvature_covariance_continuity} and
$(n_i-b)/(n_i-1)\to1$ give
$\bS_{{\rm loc},\mathcal D}\stackrel{p}{\to}\bS_{\rm loc}$ and
$\bS_{{\rm rw},\mathcal D}\stackrel{p}{\to}\bS_{\rm rw}$.
By \eqref{eq:empirical_root_covariance_decomposition} and
$\bGamma_{n,T}\to\bGamma_\infty$, we have
\begin{align*}
    (K\bG)^{-1}\bS_{{\rm root},\mathcal D}(\bGamma_{n,T})(K\bG)^{-\top} &=\bG^{-1}\{K^{-1}\bS_{{\rm loc},\mathcal D} +\bS_{{\rm rw},\mathcal D}+K^{-1}\bGamma_{n,T}\}\bG^{-\top}
    \\
    &\stackrel{p}{\to}\bOmega_{\rm alg} +K^{-1}\bG^{-1}\bGamma_\infty\bG^{-\top}=\bOmega_{\rm traj}.
\end{align*}
Subtracting the PR average cancels $\btheta^\star_{\mathcal D}$ in every block,
since
$W_t(\bvartheta^{(R)}_{\mathcal D}) =\sum_{k=a(t)}^t(\bvartheta^{(R)}_{k,\mathcal D} -\bar{\bvartheta}^{(R)}_{T,\mathcal D}) =\sum_{k=a(t)}^t(\bfe^{(R)}_{k,\mathcal D} -\bar{\bfe}^{(R)}_{T,\mathcal D})=W_t(\bfe^{(R)}_{\mathcal D})$.
Thus, part~(i) and conditional Markov's
inequality give
\begin{align*}
    &\Pr\left\{\left\|\widehat{\bOmega}_T^{\rm BM}(\bvartheta^{(R)}_{\mathcal D}) -(K\bG)^{-1}\bS_{{\rm root},\mathcal D}(\bGamma_{n,T})(K\bG)^{-\top} \right\|_{\rm op}>\varepsilon\right\}\\
   &\le\Pr\{(E_n^{(R)})^c\} +C\varepsilon^{-1}(\sqrt{\rho_{n,T}}+\rho_{n,T})\to0,
\end{align*}
for every $\varepsilon>0.$
Combining the two limits gives
$\widehat{\bOmega}_T^{\rm BM}(\bvartheta^{(R)}_{\mathcal D}) \stackrel{p}{\to}\bOmega_{\rm traj}$.

\medskip\noindent
\textit{2. Replace the modified shadow iterates by the modified original iterates.}
Lemma~\ref{lem:unified_original_shadow_coupling} and part~(ii) of
Lemma~\ref{lem:obm_linear_shadow_consistency} give, uniformly over
$\mathcal D\in E_n^{(R)}$,
$\E_{\mathcal D}\|\btheta^{(R)}_{t,\mathcal D} -\bvartheta^{(R)}_{t,\mathcal D}\|^2\le C\eta_t^2$ and $\frac1{A_T}\sum_{t=1}^T\E_{\mathcal D} \|W_t(\bvartheta^{(R)}_{\mathcal D})\|^2\le C(1+\rho_{n,T})\le C$.
Hence Lemma~\ref{lem:generic_obm_continuity} gives
$\sup_{\mathcal D\in E_n^{(R)}}\E_{\mathcal D} \|\widehat{\bOmega}_T^{\rm BM}(\btheta^{(R)}_{\mathcal D}) -\widehat{\bOmega}_T^{\rm BM}(\bvartheta^{(R)}_{\mathcal D})\|_{\rm op} \longrightarrow0$.
Since $\Pr(E_n^{(R)})$ tends to one, conditional Markov's inequality gives
$\widehat{\bOmega}_T^{\rm BM}(\btheta^{(R)}_{\mathcal D}) -\widehat{\bOmega}_T^{\rm BM}(\bvartheta^{(R)}_{\mathcal D})=o_p(1)$.
Together with Step~1, this gives $\widehat{\bOmega}_T^{\rm BM}(\btheta^{(R)}_{\mathcal D}) \stackrel{p}{\to}\bOmega_{\rm traj}$ for each fixed $R$.

\medskip\noindent
\textit{3. Remove the modification.}
The modified and unmodified original recursions give identical
OBM estimates whenever their iterates agree.
Thus, for every $\varepsilon>0$,
\eqref{eq:empirical_path_comparison} gives
$
    \Pr\{\|\widehat{\bOmega}_T^{\rm BM}(\btheta_{\mathcal D}) -\bOmega_{\rm traj}\|_{\rm op}>\varepsilon\} \le \Pr\{\|\widehat{\bOmega}_T^{\rm BM}(\btheta^{(R)}_{\mathcal D}) -\bOmega_{\rm traj}\|_{\rm op}>\varepsilon\}
 +\Pr\{(E_n^{(R)})^c\}+C/R^2.
$
For each fixed $R$, the first two probabilities on the right tend to zero.
The limit superior of the left side is therefore at most $C/R^2$,
with $C$ independent of $R$. Letting $R\to\infty$ proves the theorem.
\end{proof}

\begin{proof}[Proof of Corollary~\ref{cor:obm_postprocessing_dp}]
The PR average and OBM summaries are deterministic functions of the private
parameter trajectory in Algorithm~\ref{alg:rw_dp_sgd} and public quantities.
Post-processing therefore preserves the
$(\varepsilon_{\rm tr},\delta_{\rm tr})$-DP guarantee of
Proposition~\ref{prop:trajectory_dp_guarantee}.
\end{proof}

\subsection{Proof of Theorem~\ref{thm:online_plugin_finite_sample_correction}
    (Private online plug-in consistency)}
\label{app:proof_online_plugin_correction}

Having proved the consistency of the OBM estimator for
$\bOmega_{\rm traj}$, we now estimate the sampling covariance
$\bOmega_{\rm sam}=\bG^{-1}\bS_{\rm sam}\bG^{-\top}$.
We first show that the PR averages at which the plug-in queries
are evaluated approach $\btheta^\star$. We then show that, for
each client, the online estimates of the mean gradient, gradient
outer product, and Hessian converge to their population counterparts
at $\btheta^\star$, even with Gaussian perturbations.
Combining these estimates across clients yields consistent
estimators of $\bS_{\rm sam}$ and $\bG$, and hence of
$\bOmega_{\rm sam}$.

\begin{lemma}[Localization of the actual evaluation points]
\label{lem:online_plugin_evaluation_localization}
Under the conditions of Theorem~\ref{thm:online_plugin_finite_sample_correction},
for $p=1,2$ and each client $i$,
$
\frac1T\sum_{t=1}^T\|\bar{\btheta}_t^{\rm priv}-\btheta^\star\|^p\stackrel{p}{\to}0\;\text{and}\;\frac1{N_{T,i}}\sum_{t=1}^T\mathbf1\{S_t=i\} \|\bar{\btheta}_t^{\rm priv}-\btheta^\star\|^p\stackrel{p}{\to}0.
$

\end{lemma}

\begin{proof}
For each fixed $(n,T)$, recall that
$\bar{\btheta}_t^{\rm priv}=t^{-1}\sum_{s=1}^t\btheta_s^{\rm priv}$.
By Jensen's inequality and \eqref{eq:actual_private_second_moment}, we have
\begin{align*}
    &\E\|\bar{\btheta}_t^{\rm priv}-\btheta^\star\|^2 \le\frac1t\sum_{s=1}^t \E\|\btheta_s^{\rm priv}-\btheta^\star\|^2
    \\
    &\le C\left\{(1+d\sigma_{n,T}^2)\frac1t\sum_{s=1}^t\eta_s+n^{-1}\right\} \le C\{(1+d\sigma_{n,T}^2)t^{-\alpha}+n^{-1}\},
\end{align*}
where the last inequality follows from $\eta_s=\eta_0s^{-\alpha}$
and $\alpha<1$. Averaging over $t=1,\ldots,T$ gives
$\frac1T\sum_{t=1}^T \E\|\bar{\btheta}_t^{\rm priv}-\btheta^\star\|^2 \le C\{(1+d\sigma_{n,T}^2)T^{-\alpha}+n^{-1}\}\longrightarrow0$.
Under Theorem~\ref{thm:privatized_population_clt},
$\sigma_{n,T}^2\to\sigma_\infty^2<\infty$.
Under Corollary~\ref{cor:dp_calibration_rate},
\eqref{eq:private_sampling_growth_controls} implies that
$\sqrt n(1+d\sigma_{n,T}^2)T^{-\alpha}$ tends to zero.
Thus the above bound tends to zero in both cases.

For $p=1$, 
$
\frac1T\sum_{t=1}^T\E\|\bar{\btheta}_t^{\rm priv}-\btheta^\star\| \le\left\{\frac1T\sum_{t=1}^T \E\|\bar{\btheta}_t^{\rm priv}-\btheta^\star\|^2\right\}^{1/2} \longrightarrow0
$ by the Cauchy--Schwarz inequality.
Markov's inequality therefore gives
$T^{-1}\sum_{t=1}^T\|\bar{\btheta}_t^{\rm priv} -\btheta^\star\|^p\to_p0$ for $p=1,2$.

Finally, for each client $i$, $N_{T,i}/T\to_p\pi_i>0$.
On $\{N_{T,i}>0\}$,
$\frac1{N_{T,i}}\sum_{t=1}^T\mathbf1\{S_t=i\} \|\bar{\btheta}_t^{\rm priv}-\btheta^\star\|^p \le\frac{T}{N_{T,i}}\cdot\frac1T\sum_{t=1}^T \|\bar{\btheta}_t^{\rm priv}-\btheta^\star\|^p \stackrel{p}{\to}0$.
Since $\Pr(N_{T,i}=0)$ tends to zero, this proves the second assertion.
\end{proof}

\begin{lemma}[Clientwise private moment limits]
\label{lem:online_plugin_client_moments}
Under the conditions of Lemma~\ref{lem:online_plugin_evaluation_localization},
for every client $i$,
$
\widehat {\bmm}_{T,i}^{\rm loc}\stackrel{p}{\to} \bu_i, \widehat {\bQ}_{T,i}^{\rm loc}\stackrel{p}{\to} Q_i(\btheta^\star),\;\text{and}\; \widehat {\bG}_{T,i}^{\rm loc}\stackrel{p}{\to} G_i(\btheta^\star).
$
\end{lemma}
\begin{proof}
Fix a client $i$. By Assumption~\ref{ass:routing_setup} and
Lemma~\ref{lem:weighted_chain_moment},
$N_{T,i}/T\stackrel{p}{\to}\pi_i>0$, so $\Pr(N_{T,i}=0)$ tends to zero.
We work on $N_{T,i}>0$ and condition on $\mathcal G_T$ defined
before \eqref{eq:poisson_martingale_definition}.
This fixes the local datasets, the client visits, and the PR averages
$\bar{\btheta}_t^{\rm priv}$.

The plug-in queries in \eqref{eq:plugin_joint_query} are evaluated
at $\bar{\btheta}_t^{\rm priv}$, whereas the three population quantities
in the lemma are evaluated at $\btheta^\star$. To separate the effect
of this difference from mini-batch sampling and Gaussian perturbations,
write
$\bg_{ij}^\star:=\nabla_{\btheta}\ell(\btheta^\star,i,Z_{ij})$ and $\bH_{ij}^\star:=\nabla_{\btheta}^2\ell(\btheta^\star,i,Z_{ij})$.

For the three quantities in \eqref{eq:plugin_joint_query}, let
$(\bX_{t,ij},\bX_{ij}^\star)$ denote, respectively,
$(\bg_{t,ij},\bg_{ij}^\star)$, $(\bg_{t,ij}\bg_{t,ij}^\top, \bg_{ij}^\star(\bg_{ij}^\star)^\top)$, and $(\bH_{t,ij},\bH_{ij}^\star)$.
For each choice,
\begin{align*}
\frac1{bN_{T,i}}\sum_{t:S_t=i}\sum_{j\in I_t^{\rm plug}} \bX_{t,ij}-\frac1{n_i}\sum_j\bX_{ij}^\star &=\frac1{N_{T,i}}\sum_{t:S_t=i} \left\{\frac1b\sum_{j\in I_t^{\rm plug}}\bX_{ij}^\star -\frac1{n_i}\sum_j\bX_{ij}^\star\right\}
\\
&+\frac1{bN_{T,i}}\sum_{t:S_t=i}\sum_{j\in I_t^{\rm plug}} (\bX_{t,ij}-\bX_{ij}^\star).
\end{align*}
We show that both terms and the average Gaussian perturbation
converge to zero in probability.

\medskip
\noindent
\textit{1. Bound the mini-batch sampling error at $\btheta^\star$.}
By Assumption~\ref{ass:sample_level_regularity}.2,
$\|\bH_{ij}^\star\|_F\le\sqrt d\,L_i(Z_{ij})$.
Since $\alpha_0\ge4$, \eqref{eq:empirical_root_moment_bound}
gives, on $E_n$,
$\frac1{n_i}\sum_j\{\|\bg_{ij}^\star\|^4 +\|\bH_{ij}^\star\|_F^2+L_i(Z_{ij})^2\}\le C$.
In particular, $n_i^{-1}\sum_j\|\bX_{ij}^\star\|^2\le C$
for all three choices, where we use the Euclidean norm for vectors
and the Frobenius norm for matrices.

Write $\bar{\bX}_i^\star=n_i^{-1}\sum_j\bX_{ij}^\star$.
For each $t$ with $S_t=i$, uniform sampling without replacement gives,
for $j\ne k$,
$\Pr(j\in I_t^{\rm plug}\mid\mathcal G_T)=\frac b{n_i}$ and $\Pr(j,k\in I_t^{\rm plug}\mid\mathcal G_T) =\frac{b(b-1)}{n_i(n_i-1)}$.
Hence
$\E\{b^{-1}\sum_{j\in I_t^{\rm plug}}\bX_{ij}^\star \mid\mathcal G_T\}=\bar{\bX}_i^\star$.
Expanding the squared norm and using
$\sum_j(\bX_{ij}^\star-\bar{\bX}_i^\star)=0$ gives
\begin{align*}
    \E\left[\left.\left\| \frac1b\sum_{j\in I_t^{\rm plug}}\bX_{ij}^\star -\bar{\bX}_i^\star\right\|^2\,\right|\mathcal G_T\right]
    &=\frac1{b^2}\left\{\frac b{n_i} -\frac{b(b-1)}{n_i(n_i-1)}\right\} \sum_j\|\bX_{ij}^\star-\bar{\bX}_i^\star\|^2
    \\
    &=\frac{n_i-b}{b(n_i-1)} \frac1{n_i}\sum_j\|\bX_{ij}^\star-\bar{\bX}_i^\star\|^2 \le\frac1{bn_i}\sum_j\|\bX_{ij}^\star\|^2.
\end{align*}

Since the batches are conditionally independent across the
$N_{T,i}$ visits, the cross terms between different visits vanish.
Thus, on $E_n$,
$
\E\left[\left.\left\| \frac1{N_{T,i}}\sum_{t:S_t=i} \left\{\frac1b\sum_{j\in I_t^{\rm plug}}\bX_{ij}^\star -\bar{\bX}_i^\star\right\} \right\|^2\,\right|\mathcal G_T\right]  \le\frac1{bN_{T,i}}\frac1{n_i}\sum_j\|\bX_{ij}^\star\|^2 \le\frac C{N_{T,i}}\stackrel{p}{\to}0.
$

\medskip
\noindent
\textit{2. Bound the average Gaussian perturbation.}
By \eqref{eq:plugin_joint_query},
$\E(\bxi_t^{\rm plug}\mid\mathcal G_T)=0$ and
$\E(\|\bxi_t^{\rm plug}\|^2\mid\mathcal G_T) =(d+2d^2)\sigma_{{\rm plug},n,T}^2$.
Conditional independence across rounds gives
\begin{equation}
\label{eq:plugin_client_noise_second_moment}
\E\left[\left.\left\| \frac1{N_{T,i}}\sum_{t:S_t=i}\bxi_t^{\rm plug} \right\|^2\,\right|\mathcal G_T\right] =\frac1{N_{T,i}^2}\sum_{t:S_t=i} \E(\|\bxi_t^{\rm plug}\|^2\mid\mathcal G_T) =(d+2d^2)\frac{\sigma_{{\rm plug},n,T}^2}{T} \frac T{N_{T,i}}\stackrel{p}{\to}0,
\end{equation}
since $\sigma_{{\rm plug},n,T}^2/T$ tends to zero by
Theorem~\ref{thm:online_plugin_finite_sample_correction}
and $N_{T,i}/T\stackrel{p}{\to}\pi_i>0$.

\medskip
\noindent
\textit{3. Bound the error from evaluating the queries at
$\bar{\btheta}_t^{\rm priv}$ instead of $\btheta^\star$.}
By the triangle inequality and uniform sampling,
$
\E\left[\left.\left\| \frac1{bN_{T,i}}\sum_{t:S_t=i}\sum_{j\in I_t^{\rm plug}} (\bX_{t,ij}-\bX_{ij}^\star) \right\|\,\right|\mathcal G_T\right]  \le\frac1{N_{T,i}}\sum_{t:S_t=i} \frac1{n_i}\sum_j\|\bX_{t,ij}-\bX_{ij}^\star\|.
$
It therefore suffices to bound the right-hand side for the
gradients, their outer products, and the Hessians.

For the gradients and their outer products,
Assumption~\ref{ass:sample_level_regularity}.2 gives
$
    \|\bg_{t,ij}-\bg_{ij}^\star\| \le L_i(Z_{ij})\|\bar{\btheta}_t^{\rm priv}-\btheta^\star\|\;\text{and}\;
    \|\bg_{t,ij}\bg_{t,ij}^\top -\bg_{ij}^\star(\bg_{ij}^\star)^\top\|_F \le2L_i(Z_{ij})\|\bg_{ij}^\star\| \|\bar{\btheta}_t^{\rm priv}-\btheta^\star\| +L_i(Z_{ij})^2 \|\bar{\btheta}_t^{\rm priv}-\btheta^\star\|^2,
$
where the second inequality uses
$\|\ba\ba^\top-\bb\bb^\top\|_F \le2\|\bb\|\|\ba-\bb\|+\|\ba-\bb\|^2$.
On $E_n$, Cauchy--Schwarz and
\eqref{eq:empirical_root_moment_bound} imply
$\frac1{n_i}\sum_j \{L_i(Z_{ij})+L_i(Z_{ij})\|\bg_{ij}^\star\| +L_i(Z_{ij})^2\}\le C$.
Thus, for both choices of $\bX_{t,ij}$,
$
\frac1{N_{T,i}}\sum_{t:S_t=i} \frac1{n_i}\sum_j\|\bX_{t,ij}-\bX_{ij}^\star\|  \le\frac C{N_{T,i}}\sum_{t:S_t=i} \{\|\bar{\btheta}_t^{\rm priv}-\btheta^\star\| +\|\bar{\btheta}_t^{\rm priv}-\btheta^\star\|^2\} \stackrel{p}{\to}0
$
by Lemma~\ref{lem:online_plugin_evaluation_localization}
with $p=1,2$.

For the Hessians, recall from the proof of
Lemma~\ref{lem:uniform_empirical_moment_llns} that, on a fixed
compact ball $\mathcal B=\overline B(\btheta^\star,r)$,
$
 \omega_i(z,h):=
 \sup_{\substack{\btheta,\bvartheta\in\mathcal B\\
                  \|\btheta-\bvartheta\|\le h}}
 \|\nabla_{\btheta}^2\ell(\btheta,i,z)
       -\nabla_{\btheta}^2\ell(\bvartheta,i,z)\|_F
$
satisfies $0\le\omega_i(z,h)\le2\sqrt d\,L_i(z)$ and
$\E\omega_i(Z_i,h)$ tends to zero as $h\downarrow0$.
For any fixed $0<h\le r$,
$$
 \|\bH_{t,ij}-\bH_{ij}^\star\|_F
 \le
 \begin{cases}
 \omega_i(Z_{ij},h),
   &\|\bar{\btheta}_t^{\rm priv}-\btheta^\star\|\le h,\\
 2\sqrt d\,L_i(Z_{ij}),
   &\|\bar{\btheta}_t^{\rm priv}-\btheta^\star\|>h.
 \end{cases}
$$
Using
$\mathbf1\{\|\bar{\btheta}_t^{\rm priv}-\btheta^\star\|>h\} \le h^{-2}\|\bar{\btheta}_t^{\rm priv}-\btheta^\star\|^2$
gives
$
    \frac1{N_{T,i}}\sum_{t:S_t=i}\frac1{n_i}\sum_j \|\bH_{t,ij}-\bH_{ij}^\star\|_F
    \quad\le\frac1{n_i}\sum_j\omega_i(Z_{ij},h) +\frac{2\sqrt d}{h^2} \left\{\frac1{n_i}\sum_jL_i(Z_{ij})\right\} \frac1{N_{T,i}}\sum_{t:S_t=i} \|\bar{\btheta}_t^{\rm priv}-\btheta^\star\|^2.
$
For fixed $h$, the first term converges in probability to
$\E\omega_i(Z_i,h)$ by the law of large numbers, and the second
converges in probability to zero by
\eqref{eq:empirical_root_moment_bound} and
Lemma~\ref{lem:online_plugin_evaluation_localization}.
Letting $h\downarrow0$ proves that the left-hand side
converges to zero in probability.

\medskip
\noindent
\textit{4. Combine the three bounds.}
Since $\Pr(E_n)$ tends to one, conditional Markov's inequality applied to
Steps~1--3 shows that the mini-batch sampling error, the average
Gaussian perturbation, and the error from evaluating the queries
at $\bar{\btheta}_t^{\rm priv}$ are all $o_p(1)$.
By \eqref{eq:plugin_joint_query} and the definitions of the local
averages in Section~\ref{subsec:finite_sample_plugin_correction},
$
    \widehat{\bmm}_{T,i}^{\rm loc} =g_{i,\mathcal D}(\btheta^\star)+o_p(1) \stackrel{p}{\to}\bu_i,
    \widehat{\bQ}_{T,i}^{\rm loc} =Q_{i,\mathcal D}(\btheta^\star)+o_p(1) \stackrel{p}{\to}Q_i(\btheta^\star),\;\text{and}\;
    \widehat{\bG}_{T,i}^{\rm loc} =G_{i,\mathcal D}(\btheta^\star)+o_p(1) \stackrel{p}{\to}G_i(\btheta^\star),
$
where the three limits follow from
Lemma~\ref{lem:uniform_empirical_moment_llns}
evaluated at $\btheta^\star$.
\end{proof}

\begin{proof}[Proof of Theorem~\ref{thm:online_plugin_finite_sample_correction}]
By Lemma~\ref{lem:online_plugin_client_moments}, for each client $i$,
$\widehat{\bSigma}_{T,i}^{\rm loc} =\widehat{\bQ}_{T,i}^{\rm loc} -\widehat{\bmm}_{T,i}^{\rm loc} (\widehat{\bmm}_{T,i}^{\rm loc})^\top \stackrel{p}{\to} Q_i(\btheta^\star)-\bu_i\bu_i^\top=\bSigma_i$.
Since $M$ is fixed and $q_{i,n}\to q_i>0$,
$$
\widehat{\bG}_T^{\rm tran} =\sum_i\pi_i\widehat{\bG}_{T,i}^{\rm loc} \stackrel{p}{\to}\sum_i\pi_iG_i(\btheta^\star)=\bG\quad\text{and}\quad \widehat{\bS}_{{\rm sam},T}^{\rm tran} =\sum_i\frac{\pi_i^2}{q_{i,n}}\widehat{\bSigma}_{T,i}^{\rm loc} \stackrel{p}{\to}\sum_i\frac{\pi_i^2}{q_i}\bSigma_i =\bS_{\rm sam}.
$$
Since $\bG\succeq\mu\bI_d$,
$\Pr\{\widehat{\bG}_T^{\rm tran}\text{ is singular}\} \le\Pr\{\|\widehat{\bG}_T^{\rm tran}-\bG\|_{\rm op}\ge\mu\} \longrightarrow0$.
The continuous mapping theorem therefore gives
$
\widehat{\bOmega}_T^{\rm plug} =(\widehat{\bG}_T^{\rm tran})^{-1} \widehat{\bS}_{{\rm sam},T}^{\rm tran} (\widehat{\bG}_T^{\rm tran})^{-\top} \stackrel{p}{\to}\bG^{-1}\bS_{\rm sam}\bG^{-\top} =\bOmega_{\rm sam}.
$
\qedhere
\end{proof}

\section{Wald Inference and Coverage}
\label{app:wald_coverage}

We combine the central limit theorems in
Appendix~\ref{app:central_limit_theory} with the consistency
of the covariance estimators in
Appendix~\ref{app:covariance_consistency} to establish the
asymptotic coverage of the Wald confidence intervals for
$\bc^\top\btheta^\star$.
Depending on the relative growth of $T$ and $n$, the limiting
variance is determined by the trajectory variation, the sampling
variation, or both. We show that using the corresponding covariance
estimators yields an asymptotically standard normal statistic
in each case.

We then extend the privacy and inference results to the projected
algorithm by showing that projection has a negligible effect on
the PR average at the corresponding asymptotic scale.

\subsection{Proof of Corollary~\ref{cor:finite_sample_corrected_wald}}
\label{app:proof_wald_intervals}
\subsection{Proof of Corollary~\ref{cor:finite_sample_corrected_wald}}

\begin{proof}
Recall that the estimated variance of
$\bc^\top\bar\btheta_T^{\rm priv}$ is
\[
\widehat V_c :=
\begin{cases}
 T^{-1}\bc^\top\widehat{\bOmega}_T^{\rm BM}
 (\btheta^{\rm priv})\bc,
 & T/n\to0,\\[2pt]
 T^{-1}\bc^\top\widehat{\bOmega}_{\rm tot,T}\bc,
 & T/n\to\tau\in(0,\infty),\\[2pt]
 n^{-1}\bc^\top\widehat{\bOmega}_T^{\rm plug}\bc,
 & T/n\to\infty.
\end{cases}
\]
We consider the three cases separately.

For $T/n\to\tau\in(0,\infty)$, Theorems
\ref{thm:trajectory_obm_consistency} and
\ref{thm:online_plugin_finite_sample_correction} give
$\widehat{\bOmega}_{\rm tot,T} =\widehat{\bOmega}_T^{\rm BM}(\btheta_{\mathcal D}) +(T/n)\widehat{\bOmega}_T^{\rm plug} \stackrel{p}{\to}\bOmega_{\rm traj}+\tau\bOmega_{\rm sam} =\bOmega_{\rm tot}$.
Since $\bc^\top\bOmega_{\rm tot}\bc>0$,
Theorem~\ref{thm:privatized_population_clt} and Slutsky's theorem give
$
\frac{\sqrt T\,\bc^\top(\bar{\btheta}_T^{\rm priv}-\btheta^\star)} {(\bc^\top\widehat{\bOmega}_{\rm tot,T}\bc)^{1/2}} \stackrel{d}{\to}N(0,1).
$

For $T/n\to0$, the same conclusion holds with
$\widehat{\bOmega}_T^{\rm BM}(\btheta_{\mathcal D})$ replacing
$\widehat{\bOmega}_{\rm tot,T}$, by Theorems
\ref{thm:privatized_population_clt} and
\ref{thm:trajectory_obm_consistency}.
For $T/n\to\infty$, Corollary~\ref{cor:dp_calibration_rate} and
Theorem~\ref{thm:online_plugin_finite_sample_correction} give
the same conclusion with $\sqrt n$ and
$\widehat{\bOmega}_T^{\rm plug}$ replacing $\sqrt T$ and
$\widehat{\bOmega}_{\rm tot,T}$, respectively.
Continuity of the standard normal distribution yields
asymptotic coverage $1-\alpha_{\rm CI}$ in all three cases.
\end{proof}

\subsection{Proof of Proposition~\ref{prop:projected_private_inference}}
\label{app:projected_private_inference}
Projection keeps all query points in $\Theta$, which allows us to use the sensitivity bounds on this set. For inference, the main question is whether projecting each local update changes the limiting distribution of the PR average or the limits of the covariance estimators. Let $\Pi_\Theta$ denote Euclidean projection and start at $\btheta_0\in\Theta$.
With $\btheta_{t,0}=\btheta_{t-1}$ and $\btheta_t=\btheta_{t,K}$, the projected version of Algorithm~\ref{alg:rw_dp_sgd} is
\begin{equation}
\label{eq:projected_local_update}
\btheta_{t,k+1}=\Pi_\Theta\!\left[\btheta_{t,k} -\eta_t\{H(\btheta_{t,k},S_t,B_{t,k})+\bzeta_{t,k}\}\right], \qquad 0\le k<K .
\end{equation}

\begin{proof}
\textbf{Joint privacy (Proposition~\ref{prop:plug_in_dp_guarantee}).}
Both $\btheta_{t,k}$ and $\bar\btheta_t=t^{-1}\sum_{s\le t}\btheta_s$ lie in $\Theta$, by \eqref{eq:projected_local_update} and convexity. Conditional on the client visits and preceding noisy outputs, the training and plug-in queries therefore satisfy the sensitivity bounds on $\Theta$. Once a noisy update is available, projecting it onto $\Theta$ is a post-processing step. Applying \eqref{eq:plugin_dp_calibration} to the $KT$ training and $T$ plug-in queries and then projecting the noisy updates gives the stated guarantee.

\textbf{Comparison with an unprojected recursion.}
We construct unprojected iterates $\by_t$ with the same limiting
covariances as in the main text. Let $\bar\by_T=T^{-1}\sum_{t=1}^T\by_t$
and $D_T=\sum_{t=1}^T\|\btheta_t-\by_t\|$.
Since $\|\bar\btheta_T-\bar\by_T\|\le D_T/T$, it suffices to show
$$
D_T/\sqrt T=o_p(1)\ \text{for Theorem~\ref{thm:privatized_population_clt}}\quad\text{and}\quad \sqrt nD_T/T=o_p(1)\ \text{for Corollary~\ref{cor:dp_calibration_rate}}.
$$

The iterates $\by_t$ may leave $\Theta$. We therefore construct a loss
$\ell^e$ on $\mathbb R^d$ that preserves the gradient and Hessian near
$\btheta^\star$ and satisfies
$\E\nabla^2\ell^e(\btheta,i,Z_i)\succeq\mu\bI_d$ for every $\btheta$ and $i$.
Write $B_j=B(\btheta^\star,jr)$ with
$\overline B_3\subset\operatorname{int}(\Theta)$.
As in Lemma~\ref{lem:empirical_ball_modification}, choose a smooth
$0\le\chi\le1$ equal to one on $B_2$ and zero outside $B_3$.
Set $\ell_\chi(\btheta,i,z)=\chi(\btheta) \{\ell(\btheta,i,z)-\ell(\btheta^\star,i,z)\}$ on $B_3$ and zero elsewhere.

Multiplication by $\chi$ preserves the Hessian on $B_2$ but can
introduce negative eigenvalues outside $B_2$. To bound them, note that
replacing one record in \eqref{eq:plugin_joint_query} changes its
gradient and Hessian by at most $b\Delta_{\rm plug}$ each.
Comparison with one fixed record per client and continuity on the
compact set $\Theta$ give $C_g=\sup_{\Theta,i,z}\|\nabla\ell\|<\infty$
and $C_J=\sup_{\Theta,i,z}\|\nabla^2\ell\|_{\rm op}<\infty$.
Since $|\ell(\btheta,i,z)-\ell(\btheta^\star,i,z)|\le3rC_g$ on $B_3$,
the product rule gives
$\|\nabla^2\ell_\chi\|_{\rm op}\le L_\chi :=C_J+2C_g\sup\|\nabla\chi\|+3rC_g\sup\|\nabla^2\chi\|_{\rm op}$.

To ensure $\nabla^2\ell^e\succeq\mu\bI_d$ outside $B_2$, set
$\ell^e=\ell_\chi+A p(s)$, where $s=\|\btheta-\btheta^\star\|$,
$p(0)=p'(0)=0$ and $p''(s)=\min\{1,2(s-r)_+/r\}$.
Then $p=0$ on $[0,r]$. For $s>0$ and $\bv=(\btheta-\btheta^\star)/s$,
$\nabla_{\btheta}^2p(s) =p''(s)\bv\bv^\top+\frac{p'(s)}s(\bI_d-\bv\bv^\top)$.
Both coefficients lie in $[0,1]$. For $s\ge2r$, $p''(s)=1$ and
$p'(s)/s=s^{-1}\int_0^sp''(u)\,du\ge(s-3r/2)/s\ge1/4$.
Thus $\nabla_{\btheta}^2p(s)\succeq\bI_d/4$ outside $B_2$.
Taking $A=4(L_\chi+\mu)$ and using
Assumption~\ref{ass:sample_level_regularity}.1 on $B_2$ gives
$$
\begin{aligned}
    &\btheta\in B_2:\quad \E\nabla^2\ell^e(\btheta,i,Z_i) =G_i(\btheta)+A\nabla_{\btheta}^2p(s)\succeq\mu\bI_d,\\
    &\btheta\notin B_2:\quad \nabla^2\ell^e(\btheta,i,z) \succeq(A/4-L_\chi)\bI_d=\mu\bI_d.
\end{aligned}
$$
On $B_1$, $\chi=1$ and $p=0$, so the gradient and Hessian agree
with those of $\ell$. Hence $\btheta^\star,\bG,\bu_i$ and $\bSigma_i$
are unchanged.

Run Algorithm~\ref{alg:rw_dp_sgd} with $\ell^e$ and the same initial
point, client visits, batches and noises as \eqref{eq:projected_local_update}.
Write $\by_{t,0}=\by_{t-1}$ and $\by_t=\by_{t,K}$.
Since $\|\nabla^2\ell^e\|_{\rm op}\le L_\chi+A$ and
$A\nabla_{\btheta}p(s)$ cancels when one record is replaced,
the sample Hessians and gradient differences between records are
uniformly bounded. The proofs of Theorems~\ref{thm:privatized_population_clt}
and~\ref{thm:trajectory_obm_consistency} and
Corollary~\ref{cor:dp_calibration_rate} therefore apply to $\by_t$.

To bound $D_T$ conditional on the data, we need a lower bound on
each empirical client Hessian. With $E_n$ from
Lemma~\ref{lem:sample_level_empirical_regularity}, let
$\mathcal E_n=E_n\cap\big\{\btheta^\star_{\mathcal D}\in B_{1/2},\ \min_i\inf_{\btheta\in\Theta}\lambda_{\min} (G_{i,\mathcal D}(\btheta))\ge\mu/2\big\}$.
Equations~\eqref{eq:empirical_root_rate} and~\eqref{eq:uniform_hessian_lln}
give $\Pr(\mathcal E_n)\to1$. On $\mathcal E_n$, replacing $G_i$ by
$G_{i,\mathcal D}$ in the first inequality above gives the lower bound
$(\mu/2)\bI_d$ on $B_2$. Outside $B_2$, the bound $\mu\bI_d$ holds
for every record and hence also for the empirical average.

\textbf{CLT and OBM consistency for finite $T/n$
(Theorems~\ref{thm:privatized_population_clt}
and~\ref{thm:trajectory_obm_consistency}).}
We show that $D_T=O_p(1)$. First, for $m\ge2$, let
$F_{m,T}=\{\by_{t,k}\in B_1:\ m\le t\le T,\ 0\le k\le K\}$.
On this event, every local update of the unprojected recursion
from round $m$ onward stays in the region where the gradients agree
and projection leaves the update unchanged.

By \eqref{eq:actual_private_fourth_moment},
$\E\|\by_{t-1}-\btheta^\star\|^4\le C(\eta_{t-1}^2+n^{-2})$.
Since the extended gradients grow at most linearly and the Gaussian
fourth moments are bounded, iterating the $K$ local updates gives
$\max_{k\le K}\E\|\by_{t,k}-\by_{t-1}\|^4\le C\eta_t^4$.
Thus Markov's inequality and a union bound give
$\Pr(F_{m,T}^c) \le r^{-4}\sum_{t=m}^T\sum_{k=0}^K\E\|\by_{t,k}-\btheta^\star\|^4 \le C_r\left(\sum_{t\ge m-1}\eta_t^2+T/n^2\right)$.
Since $\sum_t\eta_t^2<\infty$ and $T=O(n)$,
$\lim_{m\to\infty}\limsup_{n,T\to\infty}\Pr(F_{m,T}^c)=0$.

Earlier projections may still leave $\btheta_m\ne\by_m$.
To bound the effect of this difference, start a second projected
recursion at $\widetilde{\btheta}_m=\Pi_\Theta\by_m$ and use
\eqref{eq:projected_local_update} with the same client visits,
batches and noises as $\btheta_t$ for $t>m$.
On $F_{m,T}$, $\widetilde{\btheta}_m=\by_m$ and each subsequent
local update agrees with that of $\by_t$. Hence
$\widetilde{\btheta}_t=\by_t$ for all $m\le t\le T$.

We bound the distance between the two projected recursions
without conditioning on $F_{m,T}$, since this event depends on
future batches and noises. The projection inequality
$\langle\bx-\Pi_\Theta\bx,\bz-\Pi_\Theta\bx\rangle\le0$
for $\bz\in\Theta$, applied with $\bz=\Pi_\Theta\by$ and then
with $\bx,\by$ interchanged, gives
$\|\Pi_\Theta\bx-\Pi_\Theta\by\|\le\|\bx-\by\|$.
Thus it suffices to bound the distance before projection.

For the two current iterates $\bx,\by\in\Theta$, put
$\bfd=\bx-\by$ and
$\Delta H=H(\bx,S_t,B_{t,k})-H(\by,S_t,B_{t,k})$.
The common Gaussian noise cancels, leaving $\bfd-\eta_t\Delta H$.
On $\mathcal E_n$, $G_{S_t,\mathcal D}\succeq(\mu/2)\bI_d$
on $\Theta$ and $\|\Delta H\|\le L\|\bfd\|$ by the sample Hessian
bound. Hence, as in \eqref{eq:coupling_batch_noise_bound},
\begin{equation}
\label{eq:projected_common_step}
\begin{aligned}
    &\E_{\mathcal D}(\|\bfd-\eta_t\Delta H\|^2\mid\mathcal F_{t,k})=\|\bfd\|^2-2\eta_t\langle\bfd, g_{S_t,\mathcal D}(\bx)-g_{S_t,\mathcal D}(\by)\rangle +\eta_t^2\E_{\mathcal D}(\|\Delta H\|^2\mid\mathcal F_{t,k})\\
    &\le(1-\mu\eta_t+L^2\eta_t^2)\|\bfd\|^2.
\end{aligned}
\end{equation}
Choose $m$ large enough that $L^2\eta_t\le\mu/2$ for $t>m$.
Iterating \eqref{eq:projected_common_step} over the $K$ local
updates in each round gives
$\left(\E_{\mathcal D}\|\btheta_t-\widetilde{\btheta}_t\|^2\right)^{1/2} \le\operatorname{diam}(\Theta) \exp\left(-c\sum_{s=m+1}^t\eta_s\right)$.
For fixed $m$, the right-hand side is summable in $t$ by
Lemma~\ref{lem:contraction_convolution}. On $F_{m,T}$,
$D_T=\sum_{t=1}^m\|\btheta_t-\by_t\| +\sum_{t=m+1}^T\|\btheta_t-\widetilde{\btheta}_t\|$.
The first sum has bounded expectation for fixed $m$ by compactness
of $\Theta$ and the fourth-moment bound for $\by_t$.
The second has conditional expectation at most $C_m$ on $\mathcal E_n$.
Thus, for any $A>0$,
$\Pr(D_T>A)\le\Pr(F_{m,T}^c)+\Pr(\mathcal E_n^c)+C_m/A$.
Choosing $m$ large and then $A$ large gives $D_T=O_p(1)$.

It follows that $\sqrt T\|\bar\btheta_T-\bar\by_T\| \le D_T/\sqrt T=o_p(1)$, so the CLT for $\bar\by_T$ also holds
for $\bar\btheta_T$. For OBM, \eqref{eq:obm_general} gives
$
\|W_t(\btheta)-W_t(\by)\| \le\sum_{k=a(t)}^t\|\btheta_k-\by_k\| +l_t\|\bar\btheta_T-\bar\by_T\| \le(1+l_t/T)D_T\le2D_T.
$
Since $A_T\asymp T^{2-1/\beta}$ by Appendix~\ref{app:proof_trajectory_obm}, let
$R_T:=A_T^{-1}\sum_t\|W_t(\btheta)-W_t(\by)\|^2 \le4TD_T^2/A_T=o_p(1)$.
Applying Cauchy--Schwarz as in the proof of
Lemma~\ref{lem:generic_obm_continuity} gives
$
\|\widehat\bOmega_T^{\rm BM}(\btheta) -\widehat\bOmega_T^{\rm BM}(\by)\|_{\rm op} \le R_T+2\{R_T\operatorname{tr}\widehat\bOmega_T^{\rm BM}(\by)\}^{1/2} =o_p(1),
$
since $\widehat\bOmega_T^{\rm BM}(\by)\stackrel{p}{\to}\bOmega_{\rm traj}$.

\textbf{Sampling-dominated CLT (Corollary~\ref{cor:dp_calibration_rate}).}
Here $v=1+d\sigma_{n,T}^2$ may grow. The preceding argument used bounded fourth moments of the Gaussian perturbations to keep the unprojected path in $B_1$. With growing noise, we instead track the size of each correction and how long it affects following iterates. We bound the accumulated projection errors to show $\sqrt nD_T/T=o_p(1)$. Let $\bfe_{t,k}=\btheta_{t,k}-\btheta^\star_{\mathcal D}$, $\ba_{t,k}=H(\btheta_{t,k},S_t,B_{t,k})+\bzeta_{t,k}$, and $\bw_{t,k}=\btheta_{t,k}-\eta_t\ba_{t,k}$. Denote the length of the projection correction by $\rho_{t,k}=\|\bw_{t,k}-\btheta_{t,k+1}\|$. We use the fact that the ball of radius $r$ around $\btheta^\star_{\mathcal D}$ lies in $\Theta$ on $\mathcal E_n$. Choosing a point in this ball in the direction of $\bw_{t,k}-\btheta_{t,k+1}$ gives a term proportional to $\rho_{t,k}$ in the projection inequality. When $\rho_{t,k}>0$, apply the projection characterization with $\bx=\bw_{t,k}$ and $\bz=\btheta^\star_{\mathcal D}+r(\bw_{t,k}-\btheta_{t,k+1})/\rho_{t,k}\in\Theta$ on $\mathcal E_n$. Expanding $\|\bw_{t,k}-\btheta^\star_{\mathcal D}\|^2$ gives, also for $\rho_{t,k}=0$,
$\frac{2r\rho_{t,k}}{\eta_t} \le \frac{\|\bfe_{t,k}\|^2-\|\bfe_{t,k+1}\|^2}{\eta_t} -2\langle\bfe_{t,k},\ba_{t,k}\rangle+\eta_t\|\ba_{t,k}\|^2$.
The first difference on the right telescopes within each round. The inner product will also give a bound on the squared distance to $\btheta^\star_{\mathcal D}$, which we will need when the two losses have different gradients. Sum over $t,k$ and take $\E_{\mathcal D}$. By \eqref{eq:finite_gradient} and centered noise, $\E_{\mathcal D}(\ba_{t,k}\mid\mathcal F_{t,k})=g_{S_t,\mathcal D}(\btheta_{t,k})$. For $i=S_t$, write $\bu_{i,\mathcal D}=g_{i,\mathcal D}(\btheta^\star_{\mathcal D})$. Strong convexity yields $-2\langle\bfe_{t,k},g_{i,\mathcal D}(\btheta_{t,k})-\bu_{i,\mathcal D}\rangle\le-\mu\|\bfe_{t,k}\|^2$.

With $V_t=\|\btheta_t-\btheta^\star_{\mathcal D}\|^2$, the first term on the right sums to $V_0/\eta_1-V_T/\eta_T+\sum_{t<T}(\eta_{t+1}^{-1}-\eta_t^{-1})V_t$. Since $V_t=\|\bfe_{t+1,0}\|^2$ and $\eta_{t+1}^{-1}-\eta_t^{-1}=O(t^{\alpha-1})$, at most half the negative quadratic term is needed to absorb this sum for large $t$.

It remains to bound the contribution of $\bu_{S_t,\mathcal D}$. The empirical minimizer solves the aggregate score equation, so the individual client scores can still be nonzero there. We use the Poisson equation to express their contribution in terms of changes in the iterates between successive rounds. 

Since $\sum_i\pi_i\bu_{i,\mathcal D}=0$, the resolvent in \eqref{eq:population_explicit_poisson_solution} gives $h(i)=\sum_j(\bI_M+\bR_{\rm rw})_{ij}\bu_{j,\mathcal D}$ with $h(i)-(\bP h)(i)=\bu_{i,\mathcal D}$ and $\max_i\|h(i)\|\le C$. In expectation against $\bfe_{t,0}$, $(\bP h)(S_t)$ can be replaced by $h(S_{t+1})$ by Assumption~\ref{ass:routing_setup}. Telescoping then gives
$\left|\sum_{t=1}^T\E_{\mathcal D}\langle\bfe_{t,0},\bu_{S_t,\mathcal D}\rangle\right| \le C\left(1+\sum_{t=2}^T\E_{\mathcal D}\|\btheta_{t-1}-\btheta_{t-2}\|\right)$.
Indeed the two endpoint terms are bounded on $\Theta$, and consecutive coefficients differ by $\bfe_{t,0}-\bfe_{t-1,0}=\btheta_{t-1}-\btheta_{t-2}$. Since $\E_{\mathcal D}\|\ba_{t,k}\|^2\le Cv$ and $\|\btheta_{t,k+1}-\btheta_{t,k}\|\le\eta_t\|\ba_{t,k}\|$, both the sum of these increments and the cost of replacing $\bfe_{t,k}$ by $\bfe_{t,0}$ in the client score term are $O(\sqrt v\sum_{t\le T}\eta_t)$ for fixed $K$. Collecting terms yields
\begin{equation}
\label{eq:projected_correction_sum}
\sum_{t=1}^T\sum_{k=0}^{K-1}\E_{\mathcal D} \big(\|\bfe_{t,k}\|^2+\rho_{t,k}/\eta_t\big) \le C(1+vT^{1-\alpha}).
\end{equation}

There are two ways where the updates can be different even when they start at the same point. The extension can change the gradient outside $B_1$, and projection can move the proposed update back into $\Theta$. The two terms on the left of \eqref{eq:projected_correction_sum} control these effects, respectively. To convert \eqref{eq:projected_correction_sum} into a bound for $D_T$, set $d_{t,k}=\E_{\mathcal D}\|\btheta_{t,k}-\by_{t,k}\|$. At $\btheta_{t,k}\in B_1$ the two losses have identical gradients. On $\Theta\setminus B_1$, both gradients are bounded and $\|\bfe_{t,k}\|\ge r/2$ on $\mathcal E_n$, so their difference is at most $C\|\bfe_{t,k}\|^2$. Apply \eqref{eq:projected_common_step} to the extended gradients at $\btheta_{t,k},\by_{t,k}$ and use conditional Cauchy--Schwarz. Adding the gradient difference at $\btheta_{t,k}$ and the projection correction gives, for large $t$,
$d_{t,k+1}\le(1-c\eta_t)d_{t,k} +C\eta_t\E_{\mathcal D}\|\bfe_{t,k}\|^2+\E_{\mathcal D}\rho_{t,k}$.
Since $D_T$ sums distances over all rounds, we must count the effect of each error on every later round as well as the round in which it occurs.

An error introduced at round $j$ has total weight at most $C/\eta_j$ in the sum of subsequent distances. For $j\le t\le2j$, $\prod_{s=j+1}^t(1-c\eta_s)\le e^{-c'(t-j)\eta_j}$, and for $t>2j$ this product is at most $e^{-c't^{1-\alpha}}$. A fixed number of early factors changes only $C$. Summing the recursion and using \eqref{eq:projected_correction_sum} gives $\E_{\mathcal D}D_T\le C(1+vT^{1-\alpha})$ on $\mathcal E_n$. By \eqref{eq:private_sampling_growth_controls}, $\sqrt n\,vT^{-\alpha}$ tends to zero, so $\sqrt nD_T/T=o_p(1)$. Slutsky's theorem transfers the limit in Corollary~\ref{cor:dp_calibration_rate}.

\textbf{Plug-in consistency and Wald coverage (Theorem~\ref{thm:online_plugin_finite_sample_correction} and Corollary~\ref{cor:finite_sample_corrected_wald}).}
The plug-in queries use the entire sequence of PR averages. To apply Lemma~\ref{lem:online_plugin_client_moments}, we therefore verify the two average error bounds in Lemma~\ref{lem:online_plugin_evaluation_localization} for the projected iterates. We treat the early rounds separately because the bound $D_T/t$ on the difference between the two averages is largest for small $t$. For either regime and fixed $0<\epsilon<1$, $\max_{t\ge\epsilon T}\|\bar\btheta_t-\bar\by_t\|\le D_T/(\epsilon T)=o_p(1)$. For $p=1,2$, the first $\epsilon T$ rounds contribute at most $\epsilon\operatorname{diam}(\Theta)^p$ to $T^{-1}\sum_t\|\bar\btheta_t-\btheta^\star\|^p$. Apply Lemma~\ref{lem:online_plugin_evaluation_localization} to $\bar\by_t$ on the remaining rounds and let $\epsilon\downarrow0$. This gives the same moment bound $o_p(1)$ for $\bar\btheta_t$, also over visits to each client since $N_{T,i}/T\stackrel{p}{\to}\pi_i>0$.

The proof of Lemma~\ref{lem:online_plugin_client_moments} now applies at $\bar\btheta_t$ and yields $\widehat\bOmega_T^{\rm plug}\stackrel{p}{\to}\bOmega_{\rm sam}$ by the sandwich formula in Section~\ref{subsec:finite_sample_plugin_correction}. Substituting this limit and, for finite $T/n$, the OBM limit into the proof of Corollary~\ref{cor:finite_sample_corrected_wald} gives the claimed coverage.
\end{proof}

\par\emergencystretch=\proofstretchsaved\relax

\section{Supplementary Simulation Design and Results}
\label{app:supplementary_simulations}

\subsection{Additional implementation parameters}

After each noisy local update we project onto $\{\btheta:\|\btheta\|_2\le R\}$, with $R=2$ for linear regression and $R=1.25$ for logistic regression. The point estimate averages all $T$ round-end iterates. At the current running average, the active client forms the joint query in \eqref{eq:plugin_joint_query} from a fresh batch. We encode each symmetric matrix by its upper triangular entries, multiplying off-diagonal entries by $\sqrt{2}$, and add isotropic Gaussian noise to the resulting 15-dimensional vector. At each $(n,T)$ we start a new run and jointly calibrate the $KT$ training and $T$ plug-in queries by \eqref{eq:plugin_dp_calibration}.

For linear regression we use $\ell(\btheta,i,(\bX,Y))=(Y-\bX^\top\btheta)^2/2$. The bounded errors have mean zero and variance one, and the population target is $\btheta^\star=0.22\bv$. For logistic regression, numerical integration of the population score equation gives $\btheta^\star\approx0.05462146(1,1,1)^\top$. Both models in Section~\ref{subsec:simulation_studies} omit the intercept. 
\begin{table}[H]
\centering
\caption{Additional implementation settings and diagnostics for the balanced coverage experiments.}
\label{tab:simulation_locked_design}
\small
\setlength{\tabcolsep}{5pt}
\begin{tabular}{lcc}
\toprule
Quantity & Linear & Logistic \\
\midrule
Step size $(\eta_0,\alpha)$ & $(1/3,0.55)$ & $(8/3,0.55)$ \\
Initial parameter & $0.15\bv$ & $\mathbf0$ \\
OBM parameters $(\beta,k)$ & $(4,48)$ & $(3,48)$ \\
Hessian eigenvalue floor $\tau_H$ & $0.30$ & $0.06$ \\

Training sensitivity bound $\Delta_{\rm tr}$ & $6.3000$ & $0.7769$ \\
Plug-in sensitivity bound $\Delta_{\rm plug}$ & $86.2776$ & $1.1842$ \\
Plug-in/training noise-multiplier ratio & $1$ & $1$ \\
\midrule
Projection rate: all updates (\%) & $0.05723$--$0.10851$ & $0.14352$--$0.27161$ \\
\quad First 10\% of rounds (\%) & $0.57102$--$1.06165$ & $1.37952$--$2.37208$ \\
\quad Middle 80\% of rounds (\%) & $0.00016$--$0.00293$ & $0.00695$--$0.04294$ \\
\quad Last 10\% of rounds (\%) & $0$ & $0.0000012$--$0.0004414$ \\

\bottomrule
\end{tabular}

\end{table}

Each balanced-design curve uses $n=300{,}000$, $310{,}000$, $\ldots$, $400{,}000$, with $T/n=5$ for linear regression and $T/n=10$ for logistic regression. The additional long-trajectory and data-rich curves use logistic regression only. Their sample sizes are $n=900{,}000$, $910{,}000$, $\ldots$, $1{,}000{,}000$ and $n=10{,}000{,}000$, $12{,}000{,}000$, $\ldots$, $30{,}000{,}000$, with $T/n=100$ and $T/n=0.01$, respectively. Every checkpoint uses 2,000 independent dataset-and-trajectory replications and a separately calibrated full privacy budget. For the \emph{Theory} intervals, we evaluate population moments at
$\btheta^\star$ by deterministic integration under the Winsorized Gaussian
covariate distribution. In each coordinate, we apply a 36-node
Gauss--Legendre rule to the normal-density integral over $(-1,1)$ and
add the point masses $\Pr(Z\leq-1)$ and $\Pr(Z\geq1)$ at $-1$ and $1$,
respectively, where $Z\sim N(0,1)$.

All $K$ updates in round $t$ use $\eta_t=\eta_0t^{-\alpha}$, starting at $t=1$ with no offset. The balanced linear design uses the parameters in Table~\ref{tab:simulation_locked_design}. In the order of the balanced, long-trajectory, and data-rich logistic designs, $(\eta_0,\alpha,\beta)$ equals $(8/3,0.55,3)$, $(8/3,0.55,3)$, and $(32/3,0.51,4)$, with zero initialization throughout. The OBM block starts satisfy $a_1=1$ and $a_m=\max\{a_{m-1}+1,\lfloor Cm^\beta\rfloor\}$, where $C=500{,}000/(k+0.5)^\beta$ is fixed across sample sizes within a design. We use $k=48$ and equal plug-in and training noise multipliers, except in the data-rich logistic design, where $k=96$ and the plug-in multiplier is four times the training multiplier. The additional logistic designs keep the same sensitivities as in the table. Their training noise standard deviations are $8.97464\to8.54689$ in the long-trajectory design and $0.68552\to0.67449$ in the data-rich design; the corresponding plug-in standard deviations are $13.68035\to13.02831$ and $4.17986\to4.11260$.

After aggregating the private client estimates as in Section~\ref{subsec:finite_sample_plugin_correction}, we symmetrize $\widehat\bS_{{\rm sam},T}^{\rm tran}$ and replace its negative eigenvalues by zero to obtain $\bS_+$. We symmetrize $\widehat\bG_T^{\rm tran}$ and replace each eigenvalue $\lambda$ by $\max(\lambda,\tau_H)$ to obtain $\bG_{\tau_H}$. The balanced linear design uses $\tau_H=0.30$; the balanced, long-trajectory, and data-rich logistic designs use $0.06$, $0.06$, and $0.12$, respectively. The proposed interval uses covariance $T^{-1}\widehat\bOmega_T^{\rm BM}(\btheta^{\rm priv})+n^{-1}\bG_{\tau_H}^{-1}\bS_+\bG_{\tau_H}^{-\top}$ and critical value $z_{0.975}$. 

The four Q--Q panels use the largest sample size in each displayed design: $n=400{,}000$ for balanced linear and logistic regression, $n=1{,}000{,}000$ for long-trajectory logistic regression, and $n=30{,}000{,}000$ for data-rich logistic regression. Each panel uses the 2,000 Proposed statistics $(\bar\theta_{T,1}-\theta_1^\star)/\sqrt{\widehat V_1}$ from that checkpoint.

\subsection{Effects of local updates and random walk}
\label{app:local_update_sensitivity}
\label{app:varying_routing_benchmark}

The covariance decomposition in
Theorem~\ref{thm:algorithmic_clt_population_oracle} shows that
the number of local updates and the transition probabilities of
the random walk affect the algorithmic covariance in different ways.
Increasing $K$ reduces the contribution of mini-batch sampling
through the factor $1/K$, while the contribution of the random
walk depends on the transition matrix and remains unchanged with $K$.
We conduct an additional experiment to examine whether these
theoretical predictions are reflected in the empirical covariance
of the PR averages. We use the nonprivate algorithm to isolate
these two sources of variation from Gaussian perturbations.

We use the linear and logistic data-generating mechanisms in
Section~\ref{subsec:simulation_studies}, with $n=100{,}000$ and $b=4$.
The sample shares are $\mathbf q=(0.10,0.15,0.20,0.25,0.30)$ and the target
weights are $\pi_i=1/5$. We start at zero and project each local update
onto the Euclidean ball of radius $R=2$ for linear regression and
$R=1.25$ for logistic regression. All $K$ updates in round $t$ use
$\eta_t=\eta_0t^{-0.65}$, with $\eta_0=1/3$ and $T=200{,}000$ for
linear regression, and $\eta_0=4/3$ and $T=400{,}000$ for logistic
regression. 

The route starts in stationarity with
$\bP_\rho=\rho\bI_M+(1-\rho)\mathbf1\bpi^\top$.
We vary $K=1,\ldots,10$ at $\rho=0.5$, and then vary
$\rho=0,0.1,\ldots,0.9$ at $K=5$.
Since $\sum_i\pi_i\bu_i=0$,
Theorem~\ref{thm:algorithmic_clt_population_oracle} gives
$
 \operatorname{tr}\{\bOmega_{\rm alg}\}
 =\frac{A}{K}+B\frac{1+\rho}{1-\rho},
$
where
$
 A=\operatorname{tr}(\bG^{-1}\bS_{\rm loc}\bG^{-\top}),\quad
 B=\sum_i\pi_i\|\bG^{-1}\bu_i\|_2^2.
$
The population moments are evaluated by the quadrature described above.
The resulting $(A,B)$ are approximately $(2.29124,1.28260)$ for linear
regression and $(5.44216,1.52564)$ for logistic regression.

Each setting uses $L=5{,}000$ 
replications which
regenerate the client datasets; every local update independently draws
a batch uniformly without replacement within the active client.
To isolate algorithmic variation, we center at the weighted empirical
minimizer
\[
 \btheta_{\mathcal D_r}^\star
 =\arg\min_{\btheta}\sum_{i=1}^M\frac{\pi_i}{n_i}
       \sum_{j=1}^{n_i}\ell(\btheta,i,Z_{ij}^{(r)}),\qquad
 Z_r=\sqrt T(\bar\btheta_T^{(r)}-\btheta_{\mathcal D_r}^\star).
\]
We compute this minimizer by weighted least squares for linear
regression and Newton iteration for logistic regression.
The Monte Carlo covariance is
$\widehat\bOmega_{\rm MC}=(L-1)^{-1}\sum_r
(Z_r-\bar Z)(Z_r-\bar Z)^\top$.
Writing $W_r=\|Z_r-\bar Z\|_2^2$ and
$\bar W=L^{-1}\sum_r W_r$, the plotted trace has error bars
$\operatorname{tr}(\widehat\bOmega_{\rm MC})
\pm1.96\{\sum_r(W_r-\bar W)^2/[L(L-1)]\}^{1/2}$.

\begin{figure}[!htbp]
\centering
\includegraphics[width=\textwidth]{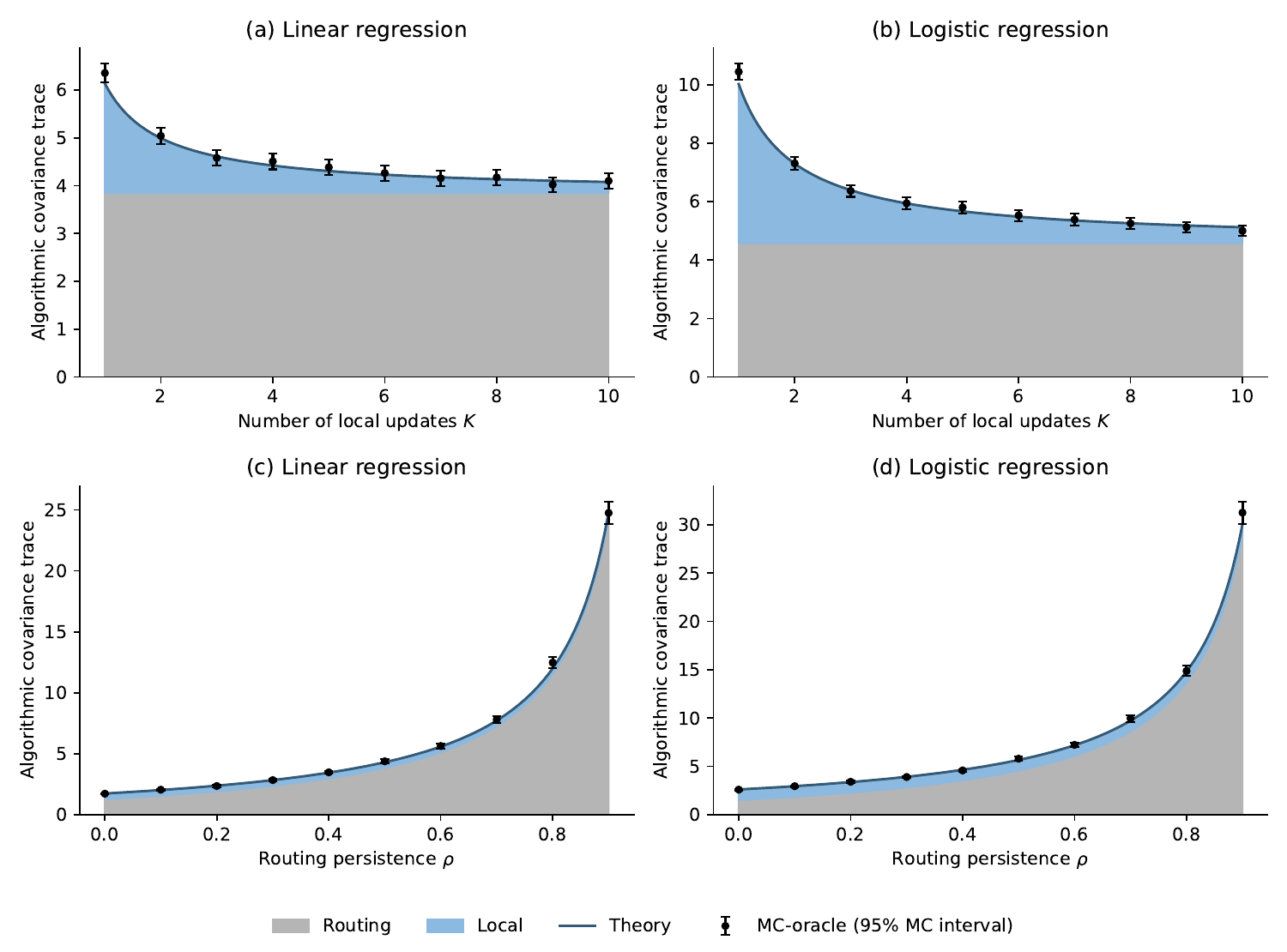}
\caption{Effects of local updates and random walk persistence on the
nonprivate algorithmic covariance trace. Panels (a) and (b) vary $K$
with $\rho=0.5$; panels (c) and (d) vary $\rho$ with $K=5$. Gray and blue shading give the theoretical random walk and
local-gradient contributions; their upper boundary is the total in theory.}

\label{fig:appendix_k_rho_sensitivity}
\end{figure}

Figure~\ref{fig:appendix_k_rho_sensitivity} shows close agreement with
the theoretical decomposition. The empirical-to-theoretical trace
ratios range from $0.980$ to $1.040$ for linear regression and from
$0.976$ to $1.042$ for logistic regression. Increasing $K$ reduces the
local-gradient contribution but leaves a random walk variance floor;
at fixed $T$, this reduction uses more local computation, with $TKb$
record-level gradient evaluations. Increasing $\rho$ amplifies the
random walk contribution. Even at $\rho=0$, independent client visits
contribute variance when the client mean gradients differ.

\FloatBarrier

\section{Supplementary Real-Data Details}
\label{app:sparcs_supplement}

\paragraph{Cohort and estimand.}
The cohort, outcome, model, and reference categories are defined in
Section~\ref{subsec:sparcs_real_data}. The five age groups are 0--17,
18--29, 30--49, 50--69, and 70 or older.
Table~\ref{tab:sparcs_hsa_ring} gives the eligible counts and routing
order. We treat discharges as independent within HSA.

\begin{table}[htbp]
\centering\small
\caption{Eligible 2024 discharges and in-hospital deaths by HSA, in routing order.}
\label{tab:sparcs_hsa_ring}
\begin{tabular}{rlrr}
\toprule
Position & HSA & Discharges & Deaths\\
\midrule
1 & New York City       & 818,265 & 20,884\\
2 & Long Island         & 304,908 &  6,736\\
3 & Hudson Valley       & 208,252 &  4,753\\
4 & Capital/Adirondacks & 114,608 &  3,874\\
5 & Western NY          & 121,525 &  4,270\\
6 & Finger Lakes        & 110,636 &  3,591\\
7 & Central NY          & 113,665 &  4,049\\
8 & Southern Tier       &  19,652 &    642\\
\midrule
  & Total               & 1,811,511 & 48,799\\
\bottomrule
\end{tabular}
\end{table}

\paragraph{Private training and online inference.}
For HSA $i$ with $n_i$ eligible discharges, write $q_i=n_i/n$.
The starting HSA has distribution $\mathbf q$. Each of the two
neighbors in Table~\ref{tab:sparcs_hsa_ring} is proposed with probability
0.225, with positions 1 and 8 adjacent. The transition probability to
a neighbor $j$ is $0.225\min(1,q_j/q_i)$, and the remaining mass is
assigned to staying at $i$. This gives stationary weights $\pi_i=q_i$.

We compute a fixed public vector from the 2023 discharges, keeping
recorded age groups, female or male gender, and elective or emergency
admission, with the same response and seven-variable coding as in 2024.
For the resulting $n_{23}=1{,}762{,}366$ records, let $X_{23}$ and
$\mathbf y_{23}$ denote the pooled design matrix and outcome vector. Set
$
 \btheta_{\rm pub}
 =(X_{23}^\top X_{23})^{-1}X_{23}^\top\mathbf y_{23}.
$
This public fit is computed without regularization and is held fixed
throughout the 2024 analysis.

Starting at $\btheta_0=\btheta_{\rm pub}$, the active HSA takes $K=5$ updates
per visit for $T=2{,}000{,}000$ visits. Each update uses a fresh batch
of $b=64$ records sampled uniformly without replacement. For the loss
$(y-\bx^\top\btheta)^2/2$, the record gradient and Hessian are
$g=\bx(\bx^\top\btheta-y)$ and $A=\bx\bx^\top$.
After each noisy gradient step, we project the iterate onto the
public ball $\Theta=\{\btheta:\|\btheta-\btheta_{\rm pub}\|_2\leq0.25\}$.
The unrestricted 2024 pooled OLS fit is at a distance 0.00268 from
$\btheta_{\rm pub}$ and hence also minimizes the constrained empirical
objective. The private point estimator averages all $T$ end-of-visit
iterates.

For the run in Table~\ref{tab:sparcs_private_inference}, all local
updates in visit $t$ use $\eta_t=0.9t^{-0.55}$, for $t=1,\ldots,T$.
The OBM block starts satisfy $a_1=1$ and
$a_m=\max\{a_{m-1}+1,\lfloor Cm^6\rfloor\}$, where
$C=2.476658435125244\times10^{-6}$ is fixed before the run.
This gives 96 block starts for the overlapping prefixes in
\eqref{eq:obm_general}.

After the local updates at visit $t$, the HSA evaluates
$(g,gg^\top,A)$ at the current running average using an independent
batch of 64 records and adds Gaussian noise to the three batch means.
Write $\widetilde m_i$, $\widetilde Q_i$, and $\widetilde G_i$ for the
averages of the noisy releases over visits to HSA $i$. If $[B]_+$
denotes symmetrization followed by projection onto the positive
semidefinite cone, the plug-in uses
\[
 G_+=\Big[\sum_i q_i\widetilde G_i\Big]_+,\qquad
 S_+=\Big[\sum_i q_i
       (\widetilde Q_i-\widetilde m_i\widetilde m_i^\top)\Big]_+.
\]
We divide the OBM estimate in \eqref{eq:obm_general} by $T$ to estimate
the trajectory covariance and add the sampling covariance
$G_+^{-1}S_+G_+^{-\top}/n$. At the end of the run, we apply
$[\,\cdot\,]_+$ to each covariance component and their sum.
In the reported run, the noisy Hessian was positive definite, with
smallest eigenvalue 0.01833, so the sandwich uses its ordinary inverse.
Projection was triggered in 1.07858\% of local updates.
\paragraph{Centralized oracle and reported inference.}
Let $X$ be the pooled $n\times7$ design matrix, with row $\bx_r^\top$
for discharge $r$, and let $\mathbf y=(y_1,\ldots,y_n)^\top$.
The centralized oracle uses all eligible discharges to compute
$
 \widehat{\btheta}_{\rm OLS}
 = (X^\top X)^{-1}X^\top\mathbf y,\
 \widehat e_r=y_r-\bx_r^\top\widehat{\btheta}_{\rm OLS}.
    $
Index discharges within HSA $i$ by $j$, and write
$\widehat g_{ij}=-\bx_{ij}\widehat e_{ij}$ and
$\bar g_i=n_i^{-1}\sum_{j=1}^{n_i}\widehat g_{ij}$.
With the HSA sample sizes fixed, we use the sandwich covariance
\[
 \widehat V_{\rm oracle}
 = (X^\top X)^{-1}
   \left\{\sum_{i=1}^{8}\sum_{j=1}^{n_i}
      (\widehat g_{ij}-\bar g_i)(\widehat g_{ij}-\bar g_i)^\top\right\}
   (X^\top X)^{-1}.
\]
This estimates $\bG^{-1}\{\sum_i q_i\bSigma_i\}\bG^{-\top}/n$,
the sampling contribution in Section~\ref{subsec:finite_sample_plugin_correction}
when $\pi_i=q_i$.

For either method, let $\widehat V$ denote its estimated covariance
and $s_j=\sqrt{\widehat V_{jj}}$. We report the nominal 95\% Wald
interval $\widehat\theta_j\pm z_{0.975}s_j$ and the two-sided normal
$p$-value $2\Phi(-|\widehat\theta_j|/s_j)$.
For the proposed method, this uses the balanced-regime covariance in
Section~\ref{subsec:total_covariance_wald} and
Corollary~\ref{cor:finite_sample_corrected_wald}.
Estimates, standard errors, and interval endpoints are multiplied
by 100 for reporting in percentage points.

\paragraph{Privacy accounting.}
We take the HSA sizes as public and define neighboring data sets by
replacing one eligible discharge within the same HSA. The five age groups, two genders, and two admission types yield
20 possible covariate patterns. Together with the binary outcome,
these give 40 record types. We obtain the sensitivity bounds in
Table~\ref{tab:sparcs_implementation_settings} by evaluating the
uniform bounds over the parameter ball for every pair of record
types under replace-one adjacency and dividing by the batch size $b=64$.
For a pair $(x,y),(u,v)$, put $A=xx^\top$, $B=uu^\top$, and $R=0.25$.
The gradient difference has norm at most
$
 d=R\|A-B\|_{\rm op}
   +\|(A-B)\btheta_{\rm pub}-yx+vu\|_2.
$
Set $a=(|x^\top\btheta_{\rm pub}-y|+R\|x\|_2)^2$ and
$c=(|u^\top\btheta_{\rm pub}-v|+R\|u\|_2)^2$.
The squared residuals belong to $[0,a]$ and $[0,c]$, so convexity
bounds the difference of the score outer products in Frobenius norm by
$
 L=\max\{\|aA\|_F,\|cB\|_F,\|aA-cB\|_F\}.
$
Maximizing $d/b$ and
$\sqrt{d^2+L^2+\|A-B\|_F^2}/b$ over all pairs bounds the training
and joint plug-in sensitivities, respectively.

\begin{table}[htbp]
\centering\small
\caption{Replace-one sensitivity bounds and fixed Gaussian noise standard deviations.}
\label{tab:sparcs_implementation_settings}
\begin{tabular}{lrr}
\toprule
Query & Sensitivity bound & Gaussian standard deviation\\
\midrule
Gradient batch mean       & 0.046332 & 1.917450\\
Joint plug-in batch means & 0.165168 & 3.417713\\
\bottomrule
\end{tabular}
\end{table}

Before generating the route, we fix the sampling bound
$\gamma=b/\min_i n_i=64/19{,}652$ and jointly calibrate the $KT$
training queries and $T$ plug-in queries using
\eqref{eq:fixed_size_gaussian_rdp}. With noise multipliers
$z_{\rm tr}$ and $z_{\rm plug}=z_{\rm tr}/2$, the full-transcript
RDP budget at order $\lambda$ is bounded by
$
 KT\rho(\lambda;\gamma,z_{\rm tr})+
 T\rho(\lambda;\gamma,z_{\rm plug}).
$
We optimize the conversion to approximate DP over orders
$\lambda=2,\ldots,20$, with $\delta=n^{-1.1}$, and calibrate to
$\varepsilon\leq3.99$.
The fixed standard deviations in
Table~\ref{tab:sparcs_implementation_settings} apply at every visit.

\bibliographystyleapp{refstyle}
\bibliographyapp{reference}

\end{document}